\documentclass[dvipsnames]{fairmeta}
\usepackage{report-style}
\newif\ifFinLeanDisplay
\FinLeanDisplaytrue
\IfFileExists{./assets/optimistic.tfm}{}{\FinLeanDisplayfalse}
\IfFileExists{./assets/Optimistic.ttf}{}{\FinLeanDisplayfalse}
\IfFileExists{./assets/T1-WGL4.enc}{}{\FinLeanDisplayfalse}
\ifFinLeanDisplay
  \pdfmapline{=optimistic < ./assets/Optimistic.ttf <./assets/T1-WGL4.enc}
  \def\FinLeanFace{[0.88]./assets/optimistic}
\else
  \def\FinLeanFace{[0.895]ec-qhvb}
\fi
\DeclareFontShape{T1}{optimistic}{m}{n}{<->s*\FinLeanFace}{}
\DeclareFontShape{T1}{optimistic}{b}{n}{<->s*\FinLeanFace}{}
\DeclareFontShape{T1}{optimistic}{bx}{n}{<->s*\FinLeanFace}{}

\ifdefined\pdfglyphtounicode
  \IfFormatAtLeastTF{2025-11-01}{}{%
    \pdfglyphtounicode{parenleftbig}{0028 FE01}%
    \pdfglyphtounicode{parenrightbig}{0029 FE01}%
    \pdfglyphtounicode{bracketleftbig}{005B FE01}%
    \pdfglyphtounicode{bracketrightbig}{005D FE01}%
    \pdfglyphtounicode{vextendsingle}{20D3}%
    \pdfglyphtounicode{slashbig}{002F FE01}%
    \pdfglyphtounicode{parenleftbigg}{0028 FE03}%
    \pdfglyphtounicode{parenrightbigg}{0029 FE03}%
    \pdfglyphtounicode{parenleftBigg}{0028 FE04}%
    \pdfglyphtounicode{parenrightBigg}{0029 FE04}%
    \pdfglyphtounicode{braceleftBigg}{007B FE04}%
    \pdfglyphtounicode{bracerightBigg}{007D FE04}%
    \pdfglyphtounicode{summationtext}{2211 FE01}%
    \pdfglyphtounicode{summationdisplay}{2211 FE02}%
    \pdfglyphtounicode{bracehtipdownleft}{23DF}%
    \pdfglyphtounicode{bracehtipdownright}{23DF}%
    \pdfglyphtounicode{bracehtipupleft}{23DE}%
    \pdfglyphtounicode{bracehtipupright}{23DE}%
  }
\fi

\usepackage{amsthm}
\theoremstyle{definition}

\title{FinLean: Towards Autonomous Discovery\\and Formal Verification of Financial Theories}
\author[1]{Wentao Zhang}
\author[1]{Yilei Zhao}
\author[1]{Guangyan Gan}
\author[2]{Shuo Sun}
\author[1,\ast]{Lin William Cong}
\affiliation[1]{\small\,Nanyang Technological University}
\affiliation[2]{\small\,The Hong Kong University of Science and Technology (Guangzhou)}
\metadata[$^{\ast}$\,Corresponding author]{Lin William Cong\hfill
  \protect\metadataformat[Contact]{Wentao Zhang \protect\email{zhangwent963@gmail.com}}}
\hypersetup{
  bookmarksdepth=2,
  pdftitle={FinLean: Towards Autonomous Discovery and Formal Verification of Financial Theories},
  pdfauthor={Wentao Zhang, Yilei Zhao, Guangyan Gan, Shuo Sun, Lin William Cong}
}

\usepackage{tikz}
\usetikzlibrary{arrows.meta,positioning}
\definecolor{flink}{HTML}{283630}
\definecolor{flslate}{HTML}{56645D}
\definecolor{flaxis}{HTML}{89998F}
\definecolor{flrule}{HTML}{D8DFD8}
\definecolor{flfog}{HTML}{F3F5F1}
\definecolor{flpaper}{HTML}{C7D4CA}
\definecolor{flpine}{HTML}{19634F}
\definecolor{fljade}{HTML}{38836B}
\definecolor{flsage}{HTML}{A8C9B6}
\definecolor{flmint}{HTML}{E0EFE6}
\definecolor{flclay}{HTML}{A0482A}
\definecolor{flterra}{HTML}{CF7850}
\definecolor{flpeach}{HTML}{F8E5D7}
\definecolor{flplum}{HTML}{714D68}
\definecolor{flmauve}{HTML}{97758B}
\definecolor{flpetal}{HTML}{F1E9EF}
\definecolor{flocher}{HTML}{BB8A40}
\definecolor{flgold}{HTML}{FAE9BA}
\colorlet{deep}{flink}
\colorlet{lake}{flpine}
\colorlet{rust}{flclay}
\colorlet{mist}{flfog}
\colorlet{tint}{flmint}
\colorlet{sand}{flpeach}

\newcommand{\figurelinks}{\hypersetup{linkcolor=flpine,citecolor=flpine,urlcolor=flpine}}
\AtBeginEnvironment{figure}{\figurelinks}
\tikzset{
 every picture/.append style={text=deep},
 grayline/.style={draw=flslate,line width=0.9pt,dashed},
 orangeLine/.style={draw=rust,line width=1pt,dash pattern=on 1pt off 1pt},
 tealLine/.style={draw=lake,line width=1.1pt},
 tile/.style={minimum width=10.4pt,minimum height=9.3pt,inner sep=0pt,font=\scriptsize},
 improves/.style={tile,fill=lake,text=white,execute at begin node={$-$}},
 worsens/.style={tile,fill=sand,text=rust,execute at begin node={$+$}},
 unchanged/.style={tile,fill=mist,text=flslate,execute at begin node={$=$}}
}
\newtheorem{theorem}{Theorem}
\newtheorem{proposition}[theorem]{Proposition}
\newcommand{\bench}{FinLean-Bench}
\newcommand{\agent}{FinLean-Agent}
\newcommand{\fl}{FinLean}
\newcommand{\feat}{\phi}
\newcommand{\op}{\mathcal O}
\newcommand{\vs}{\mathcal V}
\newcommand{\ind}{\mathbf{1}}
\newcommand{\code}[1]{\texttt{#1}}
\newcommand{\appref}[1]{Appendix~\ref{#1}}
\newcommand{\taskRate}{%
6.8\%%
}
\newcommand{\sourceRate}{%
4.4\%%
}
\newcommand{\mainRows}{%
\textbf{E1 Proof} & Direct $\to$ Unfold & Goals proved $\uparrow$ & $1/44$ & \cellcolor{flmint}\boldmath\bfseries $3/44$ \\
\midrule
\textbf{E2 Types} & Relax all $\to$ Full & Valid calls accepted $\uparrow$ & $7/7$ & $7/7$ \\
 &  & Mismatches caught $\uparrow$ & $0/11$ & \cellcolor{flmint}\boldmath\bfseries $11/11$ \\
 &  & Numeric errors caught $\uparrow$ & $0/7$ & $0/7$ \\
\midrule
\textbf{E3 Search} & All $\to$ Pruned & Goals solved at 64 $\uparrow$ & $0/3$ & \cellcolor{flmint}\boldmath\bfseries $3/3$ \\
 & $\leq$ first $\to$ $<$ first & Correct at equality $\uparrow$ & $43/48$ & \cellcolor{flmint}\boldmath\bfseries $48/48$ \\
 &  & Rules verified $\uparrow$ & $0/3$ & \cellcolor{flmint}\boldmath\bfseries $3/3$ \\
\midrule
\textbf{E4 Queries} & Skip $\to$ Balanced & Labels for Both $\downarrow$ & $28.3\,\pm\,11.7$ & \cellcolor{flmint}\boldmath\bfseries $21.8\,\pm\,8.5$ \\
 &  & Labels for Up $\downarrow$ & $19.9\,\pm\,7.8$ & \cellcolor{flmint}\boldmath\bfseries $14.5\,\pm\,5.4$ \\
 &  & Labels for Down $\downarrow$ & $20.3\,\pm\,8.1$ & \cellcolor{flmint}\boldmath\bfseries $14.7\,\pm\,5.4$ \\
 &  & Labels for 811 functions $\downarrow$ & $20.25\,\pm\,0.48$ & \cellcolor{flmint}\boldmath\bfseries $15.89\,\pm\,0.03$ \\
\midrule
\textbf{E5 Disclosure} & Signal $\to$ Coin & Batch wins ($n\leq12$) & 8/78 & 45/78 \\
 &  & First win ($k=4$) & $n=11$ & $n=5$ \\
\midrule
\textbf{E6 Exchange} & $\leq$ first $\to$ $<$ first & Correct at equality $\uparrow$ & $0/48$ & \cellcolor{flmint}\boldmath\bfseries $48/48$ \\
 &  & Rules verified $\uparrow$ & $0/1$ & \cellcolor{flmint}\boldmath\bfseries $1/1$ \\%
}
\newcommand{\resourceRows}{%
Reference replay & 40.1 & 537 \\
E1 & 78.8 & 805 \\
E2 & 12.5 & 534 \\
E3 & 9.9 & 548 \\
E4 & 25.1 & 552 \\
E5 & 17.9 & 679 \\
E6 & 24.4 & 636 \\%
}
\newcommand{\queryPlot}{%
\begin{tikzpicture}[x=1pt,y=1pt,every node/.style={inner sep=0pt,font=\footnotesize}]
\node[anchor=west,font=\small] at (0,205) {\textbf{(a) Fraction identified by each query budget}};
\node[anchor=west,font=\small] at (0,80) {\textbf{(b) Labels to identify the rule}};
\draw[grayline] (223,205)--(235,205) node[right=3pt,deep] {Random};
\draw[orangeLine] (285,205)--(297,205) node[right=3pt,deep] {Skip unanimous};
\draw[tealLine] (376,205)--(388,205) node[right=3pt,deep] {Balanced split};
\begin{scope}[xshift=45pt]
\node at (60,188) {\textbf{Both}};
\draw[deep!14] (0,110) -- (120,110);
\node[anchor=east] at (-5,110) {0};
\draw[deep!14] (0,142) -- (120,142);
\node[anchor=east] at (-5,142) {0.5};
\draw[deep!14] (0,174) -- (120,174);
\node[anchor=east] at (-5,174) {1};
\node at (0.0,101) {0};
\draw[deep!13] (0.0,6) -- (0.0,66);
\node at (0.0,-3) {0};
\node at (30.0,101) {16};
\draw[deep!13] (30.0,6) -- (30.0,66);
\node at (30.0,-3) {16};
\node at (60.0,101) {32};
\draw[deep!13] (60.0,6) -- (60.0,66);
\node at (60.0,-3) {32};
\node at (90.0,101) {48};
\draw[deep!13] (90.0,6) -- (90.0,66);
\node at (90.0,-3) {48};
\node at (120.0,101) {64};
\draw[deep!13] (120.0,6) -- (120.0,66);
\node at (120.0,-3) {64};
\draw[deep!50] (0,174)--(0,110)--(120,110);
\draw[deep!50,densely dotted] (60,110)--(60,174);
\draw[grayline] plot[const plot] coordinates {(0,110.000) (1.875,110.000) (3.75,110.000) (5.625,110.000) (7.5,110.000) (9.375,110.000) (11.25,110.000) (13.125,110.000) (15,110.000) (16.875,110.000) (18.75,110.000) (20.625,110.000) (22.5,110.000) (24.375,110.064) (26.25,110.064) (28.125,110.064) (30,110.064) (31.875,110.128) (33.75,110.192) (35.625,110.256) (37.5,110.320) (39.375,110.320) (41.25,110.320) (43.125,110.384) (45,110.512) (46.875,110.512) (48.75,110.640) (50.625,110.832) (52.5,110.832) (54.375,111.088) (56.25,111.344) (58.125,111.600) (60,112.048) (61.875,112.496) (63.75,113.264) (65.625,114.032) (67.5,114.800) (69.375,115.312) (71.25,115.888) (73.125,116.592) (75,117.616) (76.875,118.768) (78.75,120.176) (80.625,121.328) (82.5,122.416) (84.375,123.504) (86.25,125.552) (88.125,128.240) (90,129.904) (91.875,131.824) (93.75,134.576) (95.625,137.072) (97.5,139.696) (99.375,142.000) (101.25,145.008) (103.125,147.504) (105,150.192) (106.875,153.840) (108.75,157.040) (110.625,160.240) (112.5,162.864) (114.375,165.808) (116.25,169.072) (118.125,171.312) (120,174.000)};
\node[anchor=east,text=deep!76] at (-5,60) {Random};
\draw[deep!76,line width=.9pt] (80.3388,60)--(113.986,60);
\draw[deep!76,line width=.8pt] (80.3388,57.5)--(80.3388,62.5);
\draw[deep!76,line width=.8pt] (113.986,57.5)--(113.986,62.5);
\fill[deep!76] (97.1625,60) circle (2.5pt);
\node[anchor=east,text=deep!76] at (75.3388,60) {51.8};
\draw[orangeLine] plot[const plot] coordinates {(0,110.000) (1.875,110.000) (3.75,110.000) (5.625,110.000) (7.5,110.000) (9.375,110.000) (11.25,110.000) (13.125,110.000) (15,110.000) (16.875,110.320) (18.75,110.768) (20.625,111.728) (22.5,113.136) (24.375,114.352) (26.25,115.440) (28.125,117.104) (30,119.216) (31.875,121.328) (33.75,124.400) (35.625,127.472) (37.5,130.416) (39.375,132.720) (41.25,134.896) (43.125,137.264) (45,139.440) (46.875,142.256) (48.75,143.856) (50.625,145.264) (52.5,146.800) (54.375,148.400) (56.25,150.320) (58.125,151.152) (60,152.752) (61.875,153.840) (63.75,155.120) (65.625,156.592) (67.5,157.936) (69.375,158.768) (71.25,160.048) (73.125,161.520) (75,162.480) (76.875,163.632) (78.75,164.912) (80.625,165.616) (82.5,166.384) (84.375,167.728) (86.25,168.304) (88.125,168.880) (90,169.584) (91.875,170.288) (93.75,170.672) (95.625,171.120) (97.5,171.952) (99.375,172.272) (101.25,172.656) (103.125,172.784) (105,172.912) (106.875,173.296) (108.75,173.616) (110.625,173.744) (112.5,173.872) (114.375,173.936) (116.25,173.936) (118.125,174.000) (120,174.000)};
\node[anchor=east,text=rust] at (-5,44) {Skip};
\draw[rust,line width=.9pt] (31.0971,44)--(75.1217,44);
\draw[rust,line width=.8pt] (31.0971,41.5)--(31.0971,46.5);
\draw[rust,line width=.8pt] (75.1217,41.5)--(75.1217,46.5);
\fill[rust] (53.1094,44) circle (2.5pt);
\node[anchor=west,text=rust] at (80.1217,44) {28.3};
\draw[tealLine] plot[const plot] coordinates {(0,110.000) (1.875,110.000) (3.75,110.000) (5.625,110.000) (7.5,110.000) (9.375,110.000) (11.25,110.000) (13.125,111.088) (15,113.328) (16.875,115.888) (18.75,117.680) (20.625,120.240) (22.5,121.392) (24.375,123.504) (26.25,126.320) (28.125,128.368) (30,130.416) (31.875,133.040) (33.75,134.256) (35.625,136.624) (37.5,138.608) (39.375,140.208) (41.25,142.768) (43.125,145.712) (45,148.272) (46.875,150.000) (48.75,152.112) (50.625,155.056) (52.5,157.168) (54.375,159.664) (56.25,162.096) (58.125,164.976) (60,166.960) (61.875,168.496) (63.75,169.968) (65.625,171.056) (67.5,172.080) (69.375,172.976) (71.25,173.232) (73.125,173.552) (75,173.744) (76.875,173.808) (78.75,173.808) (80.625,174.000) (82.5,174.000) (84.375,174.000) (86.25,174.000) (88.125,174.000) (90,174.000) (91.875,174.000) (93.75,174.000) (95.625,174.000) (97.5,174.000) (99.375,174.000) (101.25,174.000) (103.125,174.000) (105,174.000) (106.875,174.000) (108.75,174.000) (110.625,174.000) (112.5,174.000) (114.375,174.000) (116.25,174.000) (118.125,174.000) (120,174.000)};
\node[anchor=east,text=lake] at (-5,28) {Balanced};
\draw[lake,line width=.9pt] (24.7994,28)--(56.8531,28);
\draw[lake,line width=.8pt] (24.7994,25.5)--(24.7994,30.5);
\draw[lake,line width=.8pt] (56.8531,25.5)--(56.8531,30.5);
\fill[lake] (40.8263,28) circle (2.5pt);
\node[anchor=west,text=lake] at (61.8531,28) {21.8};
\node[anchor=east,text=deep] at (-5,12) {Teacher};
\fill[deep] (11.125,10) rectangle ++(4,4);
\node[anchor=west] at (19.125,12) {7};
\end{scope}
\begin{scope}[xshift=186pt]
\node at (60,188) {\textbf{Up}};
\draw[deep!14] (0,110) -- (120,110);
\draw[deep!14] (0,142) -- (120,142);
\draw[deep!14] (0,174) -- (120,174);
\node at (0.0,101) {0};
\draw[deep!13] (0.0,6) -- (0.0,66);
\node at (0.0,-3) {0};
\node at (30.0,101) {16};
\draw[deep!13] (30.0,6) -- (30.0,66);
\node at (30.0,-3) {16};
\node at (60.0,101) {32};
\draw[deep!13] (60.0,6) -- (60.0,66);
\node at (60.0,-3) {32};
\node at (90.0,101) {48};
\draw[deep!13] (90.0,6) -- (90.0,66);
\node at (90.0,-3) {48};
\node at (120.0,101) {64};
\draw[deep!13] (120.0,6) -- (120.0,66);
\node at (120.0,-3) {64};
\draw[deep!50] (0,174)--(0,110)--(120,110);
\draw[deep!50,densely dotted] (60,110)--(60,174);
\draw[grayline] plot[const plot] coordinates {(0,110.000) (1.875,110.000) (3.75,110.000) (5.625,110.000) (7.5,110.000) (9.375,110.000) (11.25,110.000) (13.125,110.000) (15,110.000) (16.875,110.000) (18.75,110.000) (20.625,110.064) (22.5,110.064) (24.375,110.320) (26.25,110.448) (28.125,110.640) (30,110.832) (31.875,111.024) (33.75,111.344) (35.625,111.664) (37.5,112.304) (39.375,113.008) (41.25,113.520) (43.125,114.608) (45,115.504) (46.875,116.464) (48.75,117.744) (50.625,118.512) (52.5,119.920) (54.375,121.584) (56.25,122.928) (58.125,124.080) (60,125.616) (61.875,127.728) (63.75,129.328) (65.625,131.888) (67.5,133.872) (69.375,135.792) (71.25,138.224) (73.125,139.952) (75,142.384) (76.875,144.240) (78.75,146.160) (80.625,148.080) (82.5,150.448) (84.375,152.240) (86.25,154.096) (88.125,156.208) (90,158.448) (91.875,159.792) (93.75,162.160) (95.625,163.696) (97.5,164.848) (99.375,166.448) (101.25,167.728) (103.125,168.624) (105,169.520) (106.875,170.736) (108.75,171.440) (110.625,172.208) (112.5,172.912) (114.375,173.424) (116.25,173.744) (118.125,174.000) (120,174.000)};
\draw[deep!76,line width=.9pt] (55.0702,60)--(95.7173,60);
\draw[deep!76,line width=.8pt] (55.0702,57.5)--(55.0702,62.5);
\draw[deep!76,line width=.8pt] (95.7173,57.5)--(95.7173,62.5);
\fill[deep!76] (75.3937,60) circle (2.5pt);
\node[anchor=east,text=deep!76] at (50.0702,60) {40.2};
\draw[orangeLine] plot[const plot] coordinates {(0,110.000) (1.875,110.000) (3.75,110.000) (5.625,110.000) (7.5,110.000) (9.375,110.000) (11.25,110.000) (13.125,110.000) (15,110.256) (16.875,111.728) (18.75,113.520) (20.625,116.336) (22.5,119.600) (24.375,123.184) (26.25,126.192) (28.125,130.800) (30,135.984) (31.875,140.336) (33.75,144.688) (35.625,147.504) (37.5,150.640) (39.375,152.688) (41.25,155.248) (43.125,157.680) (45,159.280) (46.875,161.328) (48.75,162.288) (50.625,163.376) (52.5,164.912) (54.375,165.936) (56.25,166.896) (58.125,167.600) (60,168.560) (61.875,169.456) (63.75,169.776) (65.625,170.544) (67.5,170.992) (69.375,171.376) (71.25,171.952) (73.125,172.464) (75,172.720) (76.875,172.976) (78.75,173.168) (80.625,173.360) (82.5,173.424) (84.375,173.552) (86.25,173.744) (88.125,173.872) (90,173.936) (91.875,173.936) (93.75,173.936) (95.625,173.936) (97.5,174.000) (99.375,174.000) (101.25,174.000) (103.125,174.000) (105,174.000) (106.875,174.000) (108.75,174.000) (110.625,174.000) (112.5,174.000) (114.375,174.000) (116.25,174.000) (118.125,174.000) (120,174.000)};
\draw[rust,line width=.9pt] (22.5921,44)--(51.9579,44);
\draw[rust,line width=.8pt] (22.5921,41.5)--(22.5921,46.5);
\draw[rust,line width=.8pt] (51.9579,41.5)--(51.9579,46.5);
\fill[rust] (37.275,44) circle (2.5pt);
\node[anchor=west,text=rust] at (56.9579,44) {19.9};
\draw[tealLine] plot[const plot] coordinates {(0,110.000) (1.875,110.000) (3.75,110.000) (5.625,110.000) (7.5,110.000) (9.375,110.000) (11.25,110.000) (13.125,112.048) (15,117.872) (16.875,123.248) (18.75,127.856) (20.625,132.208) (22.5,136.304) (24.375,140.976) (26.25,145.776) (28.125,150.000) (30,153.712) (31.875,157.360) (33.75,159.536) (35.625,162.800) (37.5,164.336) (39.375,165.488) (41.25,167.344) (43.125,168.944) (45,170.160) (46.875,171.120) (48.75,171.696) (50.625,172.912) (52.5,173.552) (54.375,173.872) (56.25,174.000) (58.125,174.000) (60,174.000) (61.875,174.000) (63.75,174.000) (65.625,174.000) (67.5,174.000) (69.375,174.000) (71.25,174.000) (73.125,174.000) (75,174.000) (76.875,174.000) (78.75,174.000) (80.625,174.000) (82.5,174.000) (84.375,174.000) (86.25,174.000) (88.125,174.000) (90,174.000) (91.875,174.000) (93.75,174.000) (95.625,174.000) (97.5,174.000) (99.375,174.000) (101.25,174.000) (103.125,174.000) (105,174.000) (106.875,174.000) (108.75,174.000) (110.625,174.000) (112.5,174.000) (114.375,174.000) (116.25,174.000) (118.125,174.000) (120,174.000)};
\draw[lake,line width=.9pt] (17.2017,28)--(37.342,28);
\draw[lake,line width=.8pt] (17.2017,25.5)--(17.2017,30.5);
\draw[lake,line width=.8pt] (37.342,25.5)--(37.342,30.5);
\fill[lake] (27.2719,28) circle (2.5pt);
\node[anchor=west,text=lake] at (42.342,28) {14.5};
\fill[deep] (9.25,10) rectangle ++(4,4);
\node[anchor=west] at (17.25,12) {6};
\end{scope}
\begin{scope}[xshift=327pt]
\node at (60,188) {\textbf{Down}};
\draw[deep!14] (0,110) -- (120,110);
\draw[deep!14] (0,142) -- (120,142);
\draw[deep!14] (0,174) -- (120,174);
\node at (0.0,101) {0};
\draw[deep!13] (0.0,6) -- (0.0,66);
\node at (0.0,-3) {0};
\node at (30.0,101) {16};
\draw[deep!13] (30.0,6) -- (30.0,66);
\node at (30.0,-3) {16};
\node at (60.0,101) {32};
\draw[deep!13] (60.0,6) -- (60.0,66);
\node at (60.0,-3) {32};
\node at (90.0,101) {48};
\draw[deep!13] (90.0,6) -- (90.0,66);
\node at (90.0,-3) {48};
\node at (120.0,101) {64};
\draw[deep!13] (120.0,6) -- (120.0,66);
\node at (120.0,-3) {64};
\draw[deep!50] (0,174)--(0,110)--(120,110);
\draw[deep!50,densely dotted] (60,110)--(60,174);
\draw[grayline] plot[const plot] coordinates {(0,110.000) (1.875,110.000) (3.75,110.000) (5.625,110.000) (7.5,110.000) (9.375,110.000) (11.25,110.000) (13.125,110.000) (15,110.000) (16.875,110.000) (18.75,110.128) (20.625,110.128) (22.5,110.128) (24.375,110.256) (26.25,110.448) (28.125,110.704) (30,110.768) (31.875,111.152) (33.75,111.536) (35.625,111.728) (37.5,112.176) (39.375,112.688) (41.25,113.584) (43.125,114.096) (45,114.992) (46.875,115.568) (48.75,116.976) (50.625,118.384) (52.5,119.792) (54.375,121.520) (56.25,123.248) (58.125,125.040) (60,126.320) (61.875,127.920) (63.75,130.096) (65.625,132.464) (67.5,134.512) (69.375,136.624) (71.25,137.904) (73.125,140.336) (75,141.872) (76.875,144.624) (78.75,146.544) (80.625,148.592) (82.5,150.256) (84.375,152.176) (86.25,153.904) (88.125,155.568) (90,157.680) (91.875,159.792) (93.75,161.648) (95.625,163.504) (97.5,165.488) (99.375,166.960) (101.25,168.496) (103.125,169.776) (105,170.736) (106.875,171.888) (108.75,172.720) (110.625,173.168) (112.5,173.360) (114.375,173.744) (116.25,173.808) (118.125,174.000) (120,174.000)};
\draw[deep!76,line width=.9pt] (55.1697,60)--(95.0928,60);
\draw[deep!76,line width=.8pt] (55.1697,57.5)--(55.1697,62.5);
\draw[deep!76,line width=.8pt] (95.0928,57.5)--(95.0928,62.5);
\fill[deep!76] (75.1312,60) circle (2.5pt);
\node[anchor=east,text=deep!76] at (50.1697,60) {40.1};
\draw[orangeLine] plot[const plot] coordinates {(0,110.000) (1.875,110.000) (3.75,110.000) (5.625,110.000) (7.5,110.000) (9.375,110.000) (11.25,110.064) (13.125,110.256) (15,110.640) (16.875,111.664) (18.75,113.648) (20.625,115.824) (22.5,119.088) (24.375,122.672) (26.25,126.704) (28.125,130.992) (30,135.152) (31.875,139.440) (33.75,142.512) (35.625,145.712) (37.5,148.784) (39.375,151.344) (41.25,153.264) (43.125,155.888) (45,158.000) (46.875,159.920) (48.75,161.648) (50.625,162.864) (52.5,164.144) (54.375,164.976) (56.25,166.320) (58.125,167.088) (60,168.112) (61.875,168.560) (63.75,169.328) (65.625,169.968) (67.5,170.928) (69.375,171.248) (71.25,171.504) (73.125,172.144) (75,172.336) (76.875,172.528) (78.75,172.912) (80.625,173.168) (82.5,173.360) (84.375,173.616) (86.25,173.808) (88.125,173.872) (90,173.872) (91.875,173.872) (93.75,173.936) (95.625,174.000) (97.5,174.000) (99.375,174.000) (101.25,174.000) (103.125,174.000) (105,174.000) (106.875,174.000) (108.75,174.000) (110.625,174.000) (112.5,174.000) (114.375,174.000) (116.25,174.000) (118.125,174.000) (120,174.000)};
\draw[rust,line width=.9pt] (22.8083,44)--(53.148,44);
\draw[rust,line width=.8pt] (22.8083,41.5)--(22.8083,46.5);
\draw[rust,line width=.8pt] (53.148,41.5)--(53.148,46.5);
\fill[rust] (37.9781,44) circle (2.5pt);
\node[anchor=west,text=rust] at (58.148,44) {20.3};
\draw[tealLine] plot[const plot] coordinates {(0,110.000) (1.875,110.000) (3.75,110.000) (5.625,110.000) (7.5,110.000) (9.375,110.000) (11.25,110.000) (13.125,112.176) (15,116.784) (16.875,122.224) (18.75,127.920) (20.625,132.336) (22.5,137.008) (24.375,140.784) (26.25,145.392) (28.125,149.040) (30,152.944) (31.875,156.464) (33.75,158.640) (35.625,161.456) (37.5,163.632) (39.375,165.616) (41.25,167.344) (43.125,168.496) (45,169.648) (46.875,170.416) (48.75,171.696) (50.625,172.720) (52.5,173.744) (54.375,173.936) (56.25,174.000) (58.125,174.000) (60,174.000) (61.875,174.000) (63.75,174.000) (65.625,174.000) (67.5,174.000) (69.375,174.000) (71.25,174.000) (73.125,174.000) (75,174.000) (76.875,174.000) (78.75,174.000) (80.625,174.000) (82.5,174.000) (84.375,174.000) (86.25,174.000) (88.125,174.000) (90,174.000) (91.875,174.000) (93.75,174.000) (95.625,174.000) (97.5,174.000) (99.375,174.000) (101.25,174.000) (103.125,174.000) (105,174.000) (106.875,174.000) (108.75,174.000) (110.625,174.000) (112.5,174.000) (114.375,174.000) (116.25,174.000) (118.125,174.000) (120,174.000)};
\draw[lake,line width=.9pt] (17.3229,28)--(37.7309,28);
\draw[lake,line width=.8pt] (17.3229,25.5)--(17.3229,30.5);
\draw[lake,line width=.8pt] (37.7309,25.5)--(37.7309,30.5);
\fill[lake] (27.5269,28) circle (2.5pt);
\node[anchor=west,text=lake] at (42.7309,28) {14.7};
\fill[deep] (9.25,10) rectangle ++(4,4);
\node[anchor=west] at (17.25,12) {6};
\end{scope}
\end{tikzpicture}%
}
\newcommand{\socialPlot}{%
\begin{tikzpicture}[x=11.1pt,y=10pt,font=\scriptsize]
\node at (6.5,13.55) {\small\textbf{Follow the signal}};
\node at (1,12.35) {1};
\node at (-0.2,11) {1};
\node[unchanged] at (1,11) {};
\node at (2,12.35) {2};
\node at (-0.2,10) {2};
\node[unchanged] at (1,10) {};
\node[unchanged] at (2,10) {};
\node at (3,12.35) {3};
\node at (-0.2,9) {3};
\node[unchanged] at (1,9) {};
\node[unchanged] at (2,9) {};
\node[worsens] at (3,9) {};
\node at (4,12.35) {4};
\node at (-0.2,8) {4};
\node[unchanged] at (1,8) {};
\node[unchanged] at (2,8) {};
\node[worsens] at (3,8) {};
\node[worsens] at (4,8) {};
\node at (5,12.35) {5};
\node at (-0.2,7) {5};
\node[unchanged] at (1,7) {};
\node[unchanged] at (2,7) {};
\node[worsens] at (3,7) {};
\node[worsens] at (4,7) {};
\node[worsens] at (5,7) {};
\node at (6,12.35) {6};
\node at (-0.2,6) {6};
\node[unchanged] at (1,6) {};
\node[unchanged] at (2,6) {};
\node[worsens] at (3,6) {};
\node[worsens] at (4,6) {};
\node[worsens] at (5,6) {};
\node[worsens] at (6,6) {};
\node at (7,12.35) {7};
\node at (-0.2,5) {7};
\node[unchanged] at (1,5) {};
\node[unchanged] at (2,5) {};
\node[worsens] at (3,5) {};
\node[worsens] at (4,5) {};
\node[worsens] at (5,5) {};
\node[worsens] at (6,5) {};
\node[worsens] at (7,5) {};
\node at (8,12.35) {8};
\node at (-0.2,4) {8};
\node[unchanged] at (1,4) {};
\node[unchanged] at (2,4) {};
\node[improves] at (3,4) {};
\node[worsens] at (4,4) {};
\node[worsens] at (5,4) {};
\node[worsens] at (6,4) {};
\node[worsens] at (7,4) {};
\node[worsens] at (8,4) {};
\node at (9,12.35) {9};
\node at (-0.2,3) {9};
\node[unchanged] at (1,3) {};
\node[unchanged] at (2,3) {};
\node[improves] at (3,3) {};
\node[worsens] at (4,3) {};
\node[worsens] at (5,3) {};
\node[worsens] at (6,3) {};
\node[worsens] at (7,3) {};
\node[worsens] at (8,3) {};
\node[worsens] at (9,3) {};
\node at (10,12.35) {10};
\node at (-0.2,2) {10};
\node[unchanged] at (1,2) {};
\node[unchanged] at (2,2) {};
\node[improves] at (3,2) {};
\node[worsens] at (4,2) {};
\node[worsens] at (5,2) {};
\node[worsens] at (6,2) {};
\node[worsens] at (7,2) {};
\node[worsens] at (8,2) {};
\node[worsens] at (9,2) {};
\node[worsens] at (10,2) {};
\node at (11,12.35) {11};
\node at (-0.2,1) {11};
\node[unchanged] at (1,1) {};
\node[unchanged] at (2,1) {};
\node[improves] at (3,1) {};
\node[improves] at (4,1) {};
\node[worsens] at (5,1) {};
\node[worsens] at (6,1) {};
\node[worsens] at (7,1) {};
\node[worsens] at (8,1) {};
\node[worsens] at (9,1) {};
\node[worsens] at (10,1) {};
\node[worsens] at (11,1) {};
\node at (12,12.35) {12};
\node at (-0.2,0) {12};
\node[unchanged] at (1,0) {};
\node[unchanged] at (2,0) {};
\node[improves] at (3,0) {};
\node[improves] at (4,0) {};
\node[improves] at (5,0) {};
\node[worsens] at (6,0) {};
\node[worsens] at (7,0) {};
\node[worsens] at (8,0) {};
\node[worsens] at (9,0) {};
\node[worsens] at (10,0) {};
\node[worsens] at (11,0) {};
\node[worsens] at (12,0) {};
\node at (12.8,12.35) {$k$};
\node at (-0.2,12.35) {$n$};
\node at (24.5,13.55) {\small\textbf{Flip a fair coin}};
\node at (19,12.35) {1};
\node at (17.8,11) {1};
\node[unchanged] at (19,11) {};
\node at (20,12.35) {2};
\node at (17.8,10) {2};
\node[unchanged] at (19,10) {};
\node[unchanged] at (20,10) {};
\node at (21,12.35) {3};
\node at (17.8,9) {3};
\node[unchanged] at (19,9) {};
\node[improves] at (20,9) {};
\node[worsens] at (21,9) {};
\node at (22,12.35) {4};
\node at (17.8,8) {4};
\node[unchanged] at (19,8) {};
\node[improves] at (20,8) {};
\node[unchanged] at (21,8) {};
\node[worsens] at (22,8) {};
\node at (23,12.35) {5};
\node at (17.8,7) {5};
\node[unchanged] at (19,7) {};
\node[improves] at (20,7) {};
\node[improves] at (21,7) {};
\node[improves] at (22,7) {};
\node[worsens] at (23,7) {};
\node at (24,12.35) {6};
\node at (17.8,6) {6};
\node[unchanged] at (19,6) {};
\node[improves] at (20,6) {};
\node[improves] at (21,6) {};
\node[improves] at (22,6) {};
\node[worsens] at (23,6) {};
\node[worsens] at (24,6) {};
\node at (25,12.35) {7};
\node at (17.8,5) {7};
\node[unchanged] at (19,5) {};
\node[improves] at (20,5) {};
\node[improves] at (21,5) {};
\node[improves] at (22,5) {};
\node[improves] at (23,5) {};
\node[worsens] at (24,5) {};
\node[worsens] at (25,5) {};
\node at (26,12.35) {8};
\node at (17.8,4) {8};
\node[unchanged] at (19,4) {};
\node[improves] at (20,4) {};
\node[improves] at (21,4) {};
\node[improves] at (22,4) {};
\node[improves] at (23,4) {};
\node[improves] at (24,4) {};
\node[worsens] at (25,4) {};
\node[worsens] at (26,4) {};
\node at (27,12.35) {9};
\node at (17.8,3) {9};
\node[unchanged] at (19,3) {};
\node[improves] at (20,3) {};
\node[improves] at (21,3) {};
\node[improves] at (22,3) {};
\node[improves] at (23,3) {};
\node[improves] at (24,3) {};
\node[improves] at (25,3) {};
\node[worsens] at (26,3) {};
\node[worsens] at (27,3) {};
\node at (28,12.35) {10};
\node at (17.8,2) {10};
\node[unchanged] at (19,2) {};
\node[improves] at (20,2) {};
\node[improves] at (21,2) {};
\node[improves] at (22,2) {};
\node[improves] at (23,2) {};
\node[improves] at (24,2) {};
\node[improves] at (25,2) {};
\node[improves] at (26,2) {};
\node[worsens] at (27,2) {};
\node[worsens] at (28,2) {};
\node at (29,12.35) {11};
\node at (17.8,1) {11};
\node[unchanged] at (19,1) {};
\node[improves] at (20,1) {};
\node[improves] at (21,1) {};
\node[improves] at (22,1) {};
\node[improves] at (23,1) {};
\node[improves] at (24,1) {};
\node[improves] at (25,1) {};
\node[improves] at (26,1) {};
\node[worsens] at (27,1) {};
\node[worsens] at (28,1) {};
\node[worsens] at (29,1) {};
\node at (30,12.35) {12};
\node at (17.8,0) {12};
\node[unchanged] at (19,0) {};
\node[improves] at (20,0) {};
\node[improves] at (21,0) {};
\node[improves] at (22,0) {};
\node[improves] at (23,0) {};
\node[improves] at (24,0) {};
\node[improves] at (25,0) {};
\node[improves] at (26,0) {};
\node[improves] at (27,0) {};
\node[worsens] at (28,0) {};
\node[worsens] at (29,0) {};
\node[worsens] at (30,0) {};
\node at (30.8,12.35) {$k$};
\node at (17.8,12.35) {$n$};
\node[improves] at (0.8,-1.6) {}; \node[anchor=west] at (1.25,-1.6) {\footnotesize Batch better};
\node[unchanged] at (12,-1.6) {}; \node[anchor=west] at (12.45,-1.6) {\footnotesize Equal};
\node[worsens] at (21,-1.6) {}; \node[anchor=west] at (21.45,-1.6) {\footnotesize Immediate better};
\end{tikzpicture}%
}

\newcommand{\repairRows}{%
Fixed record & 33 & 26 & 24 & 3 & 0 & 0 \\
Restore on conflict & 47 & 36 & 0 & 3 & 0 & 24 \\
Query only & 58 & 0 & 28 & 0 & 29 & 0 \\
Restore all, then query & 86 & 0 & 0 & 0 & 43 & 78 \\
Query and restore on conflict & 86 & 0 & 0 & 0 & 39 & 28 \\%
}

\newcommand{\transferRows}{%
Never & None & 0 & 0 & 0 & 2 & 898 & 0 & 71.93 \\
All & None & 0 & 1,800 & 0 & 0 & 900 & 6 & 83.77 \\
On conflict & None & 0 & 1,486 & 0 & 2 & 898 & 6 & 83.71 \\
\addlinespace[1.5pt]
Never & Uniform & 200 & 0 & 0 & 2 & 898 & 0 & 71.96 \\
Never & Coverage & 258 & 0 & 1 & 3 & 896 & 4 & 71.97 \\
\addlinespace[1.5pt]
All & Uniform & 7,200 & 1,800 & 0 & 0 & 900 & 14 & 85.06 \\
All & Coverage & 7,200 & 1,800 & 0 & 0 & 900 & 14 & 85.06 \\
\addlinespace[1.5pt]
On conflict & Uniform & 7,200 & 1,589 & 0 & 2 & 898 & 14 & 85.04 \\
On conflict & Coverage & 7,200 & 1,498 & 1 & 69 & 830 & 17 & 85.04 \\%
}

\newcommand{\feedbackRows}{%
Auction surplus & 0 & 0 & 0 & 28 & 84 & 900 & 673 \\
Bank withdrawal & 0 & 0 & 0 & 9 & 59 & 900 & 809 \\
Dealer quote & 0 & 1 & 6 & 18 & 59 & 888 & 760 \\
Option coverage & 6 & 9 & 15 & 96 & 100 & 836 & 323 \\
Replication cost & 0 & 0 & 0 & 0 & 0 & 900 & 900 \\
Investment timing & 0 & 0 & 0 & 1 & 39 & 900 & 864 \\
Variance limit & 0 & 1 & 1 & 10 & 80 & 893 & 746 \\
Expected shortfall & 0 & 0 & 0 & 8 & 67 & 900 & 785 \\
Funding limit & 0 & 0 & 0 & 0 & 17 & 900 & 888 \\
\midrule
\textbf{All trials} & 6 & 11 & 22 & 170 & 505 & 8,017 & 6,748 \\%
}

\newcommand{\accessRows}{%
Keep masked & \textbf{0} & 200 & 0 & 217 & \textbf{7} & 85 & 0 & 92 \\
Restore at start & \textbf{22} & 7,117 & 1,800 & 8,017 & \textbf{505} & 5,848 & 1,800 & 6,748 \\
Both on conflict & \textbf{21} & 7,121 & 1,766 & 8,021 & \textbf{508} & 5,831 & 1,786 & 6,731 \\
Fewest on conflict & \textbf{20} & 7,128 & 1,589 & 8,028 & \textbf{510} & 5,829 & 1,743 & 6,729 \\%
}

\abstract{
Financial theories predict how changes in market rules affect prices and
incentives. Automated theorem provers can help researchers explore these
predictions and verify their derivations. Translating a financial claim
into formal language can erase a distinction that determines the answer.
A record may preserve every holding and every risk tolerance yet omit
which investor holds which position. Two markets consistent with that
record can then disagree on whether a short-sale ban raises the price
above a threshold. We introduce \fl{}, a framework for discovering and
verifying the conditions under which financial claims hold. \bench{}
links tasks to their sources in financial economics and classifies them
by what a solver must discover. The \fl{} language makes information,
payment dates and trading constraints explicit in Lean. \agent{} selects
tests that distinguish a proposed rule from competing explanations. Lean
checks a proof of the rule or a counterexample that guides its revision.
In a market with quadratic utility, we derive the minimum number of
holdings needed to resolve the price question. The agent recovers the
rule within a supplied grammar, yet we show that any finite sample
admits a rival that fails in a larger market. In a separate experiment
using calculations from FinQA, a dataset of financial report questions,
the agent matches a greedy policy's accuracy while asking fewer
questions under the same budget.
}

\begin{document}
{\figurelinks\maketitle}
\begin{figure}[!ht]
\captionsetup{skip=6pt}
\centering
\includegraphics[width=\linewidth]{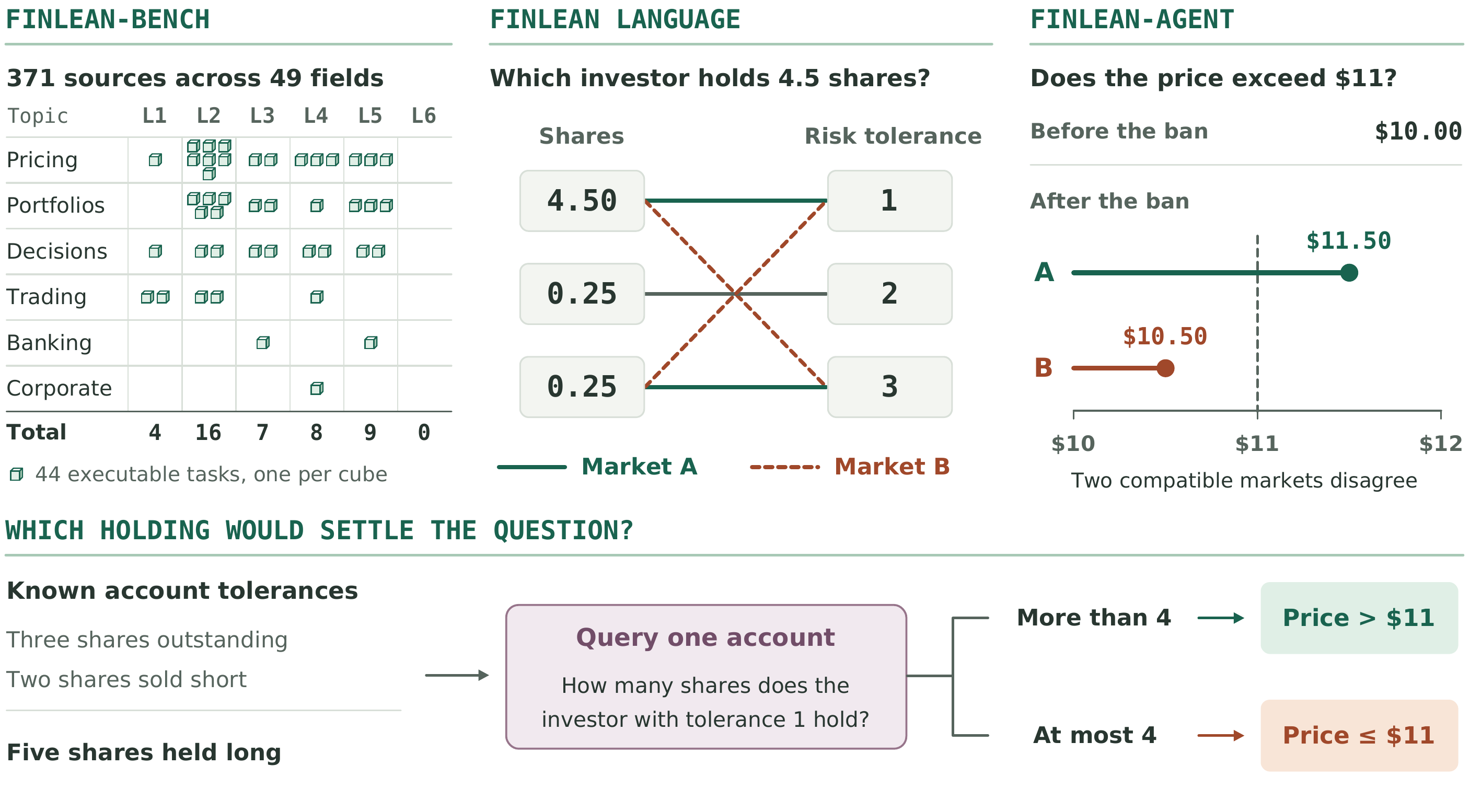}
\caption{\textbf{What must a financial record preserve?}
Both markets clear at \$10. Who holds 4.5 shares determines whether
the price exceeds \$11 after a short-sale ban (Section~\ref{sec:minimum}).}
\label{fig:overview}
\end{figure}

\clearpage
\setcounter{tocdepth}{2}
\begingroup
\hypersetup{linkcolor=black,linktoc=all}
\makeatletter
\patchcmd{\l@section}{1.0em}{.45em}{}{\PackageWarning{FinLean}{Using default contents spacing}}
\makeatother
\tableofcontents
\endgroup
\clearpage
\section{Introduction}
\label{sec:intro}

A ban on short selling can raise the price of a share \citep{miller}.
Early access to information can give a trader an advantage \citep{kyle}.
Financial theory explains when such effects arise. Applying a theory
to a new market requires knowing which assumptions drive its prediction
and whether the available evidence is sufficient to check them.

Research agents can now extract questions from papers, propose
conjectures and check deductions in Lean~4 \citep{lean4,aftd,formalecon}.
A proof establishes the claim as formalized. Deciding whether that claim
answers the source question requires a separate argument.
For example, \citet[Question~8]{jooken} asks for the minimum order $m$
of a bipartite hypotraceable graph. AFTD verifies a construction
showing $m\leq150<200$ and its December~15 archive marks OP-1950
as settled \citep{aftd1950}. This construction leaves smaller orders open.

\textbf{In finance the distinction can reverse the answer.}
In a growing economy with constant dividends, under a negative steady-state
net interest rate without the asset, \citet[Proposition~1(c)]{tirole}
predicts a unique equilibrium with a bubble. \citet[Proposition~C]{phamToda}
construct an economy with a unique bubbleless equilibrium. Capital per
worker stays positive at each date and tends to zero. Imposing a uniform
positive lower bound would remove the counterexample (Section~\ref{sec:e2}).

Even a record containing every number can lose something essential.
In Figure~\ref{fig:overview} three accounts hold $4.5$, $0.25$ and
$0.25$ shares. The risk tolerances are $1$, $2$ and $3$. Which investor
holds the largest position determines whether a ban raises the price
by more than a dollar. Translating the lists into Lean and back into English can reproduce
every number while silently losing the link between them.
Both markets clear at \$10 before the ban. Afterwards one clears at
\$11.50 and the other at \$10.50. A different disclosure problem
arises if account identities and tolerances are known but individual
positions are hidden. Here one named account suffices to settle
the question. Three challenges follow.

\textbf{CH1. Which distinctions must survive translation?}
Interchanging two dated values preserves their sum and can reverse
the sign of their difference. How can an agent determine whether an
omitted relation changes the answer to the question at hand?

\textbf{CH2. How much evidence is necessary?}
For the price question, which accounts must we inspect? A sufficient
set gives a procedure. A lower bound must also explain why inspecting
fewer accounts can fail, even when each choice depends on earlier replies.

\textbf{CH3. When does a conjecture generalize?}
In every market with two long accounts, one holding determines the
other. Even exhaustive testing at that size cannot tell us whether
one inspection always suffices. An agent needs to choose a market
where the competing rules disagree and establish which rule holds
beyond the markets it tested.

\textbf{Our approach.}
We use proposals to choose experiments and the financial model to
judge conclusions. A claim follows from a record if the record admits
at least one market and the claim holds in every market it admits.
When compatible markets disagree, they show which information is
missing. We make three contributions.
\begin{itemize}
\item \textbf{\bench{}} links 44 executable tasks to 19 of 371 catalogue
sources. Six levels distinguish the work a solver must do, from
encoding a definition to resolving an open question. Each task records
the assumptions under which a proof or counterexample answers it.
\item \textbf{The \fl{} language} represents financial information,
settlement and trading constraints in Lean. In a quadratic exchange
we derive sharp demand bounds and prove the minimum number of holdings
needed to decide a price comparison. Intermediate short interest
can require inspecting all but one account.
\item \textbf{\agent{}} chooses tests that separate conjectures.
It identifies the disclosure rule in a supplied grammar. We prove
that a proposed ceiling of $r$ inspections first becomes refutable
at $r+2$ long accounts. In a separate study of financial report
calculations, we show how the agent can check a correct suggestion
quickly while preserving a query budget for all alternatives.
\end{itemize}

\clearpage
\section{Related Work}
\label{sec:related}

\textbf{From a source to a theorem.}
FormalEcon links formal assumptions to economic passages and uses
independent review to resolve, for example, weak versus strict
preference \citep[Figure~3]{formalecon}. AFTD proposes questions
from papers and checks translations with an independent rendering
and formalization \citep[Appendix~C]{aftd}. FormalEcon traces one
verification through nine roles \citep[Figure~4]{formalecon}. Following
that example, we trace five financial claims from their assumptions
to the evidence for each conclusion (\appref{app:examples}).
Our agent works on a supplied model
and uses one search procedure per question (Figure~\ref{fig:loop}).
ProofNet, BEq and ITPEval
provide complementary tests of statement translation and equivalence
\citep{proofnet,beq,itpeval}. Refuto tests whether verified theorems
constrain the interpretations of their symbols \citep{refuto}.
In our ledger test we hold transactions and prices fixed and change
one balance that the accounting convention leaves free.
A formal target and its round trip can agree on the same mistaken
restriction. We seek an admissible financial path on which the
reference and both translations disagree.

\textbf{Evidence for discovery.}
LeanDojo studies proof search, Formal Conjectures distinguishes open
questions from solved and supporting statements, and COMPOSE evaluates
proposals derived from earlier formal structure
\citep{leandojo,conjectures26,compose26}. The distinction between a
special case, a general claim and an announced solution also matters
in recent work on Millennium Prize problems involving Anthropic and
OpenAI models \citep{nsOpenAI,hodgeOpenAI,alpoege,clayUpdate}.
We document the evidence available to the learner and identify the parts of
each proof supplied by researchers.

\textbf{Financial modeling in Lean.}
Compositional contracts, LeanContracts and MathFinLib provide precedents
for executable financial specifications \citep{contracts,leancontracts,coelho2026}.
ChronosProof checks information timing \citep{filtration}.
Our models combine timing with settlement, probability roles and
admissible trading plans (\appref{app:scope}). Like FLARE's verified
reformulations in optimization \citep{flare26}, a change of financial
representation needs a preservation argument. For example, we prove that dropping the liquidation entry preserves exactly
the self-financing strategies.

\textbf{Identifying an answer from partial information.}
A certain answer holds in every compatible database \citep{libkin14}.
Partial identification similarly considers the set of conclusions
consistent with observations and economic restrictions
\citep{manski,kline24}. We use this principle for executable financial
claims. FinQA and TAT-QA provide annotated computations on financial
reports \citep{chen-etal-2021-finqa,zhu-etal-2021-tat}. We ask when a
computation is still determined after an operand loses its assignment.
For a market equilibrium the completions themselves must clear the
market. We derive the cost of identifying a price decision in the
worst-case decision tree model \citep{buhrman02}.

\textbf{Selecting evidence.}
Membership queries, generalized binary search and teaching sets
identify targets within a specified class \citep{angluin,gbs,teaching}.
Counterexample-guided synthesis and abstraction refinement
\citep{sketch,cegar} use failures to revise a program or refine its
representation. Active acquisition requests features or labels
\citep{activefields}, and active testing estimates performance
\citep{activetesting}. We separate the proposals that guide queries
from the larger set of answers that a certificate must cover.
The objective follows algorithms with predictions
\citep{mitzenmacher2020predictions}. We optimize the path of a
specific proposed behavior subject to a hard depth bound on the
entire tree. Even a split that leaves enough binary codes for each
child may fail when financial tests cannot realize those codes.
Our short proofs of inconsistency exploit the interval case of
Helly's theorem \citep{basu21}. We also use the classical minority
count and discernibility tests \citep{corels,discernibility} to
quantify what a coarse record can support.

\clearpage
\section{FinLean}
\label{sec:finlean}

A conclusion is safe to report if at least one compatible case exists
and every such case gives the same answer. We specify what a solver observes, encode the admissible markets and choose
tests that separate them.

\subsection{FinLean-Bench}
\label{sec:bench}

A portfolio manager asks whether buying a call and selling a put gives the same
exposure as a forward. The trading desk needs to know what the position pays at
expiry. The valuation team needs to know what to pay for it today. An auditor
comparing two contract specifications might instead ask whether a mismatch in
strikes could go undetected. All three questions arise from put--call parity,
but they require different assumptions and different evidence. In \bench{}, the
unit of evaluation is a claim with a specified scope. We retain the connection to
the source so that a reader can inspect how the claim arose and what remains
outside its scope.

\begin{figure}[!ht]
\centering
\resizebox{\linewidth}{!}{\input{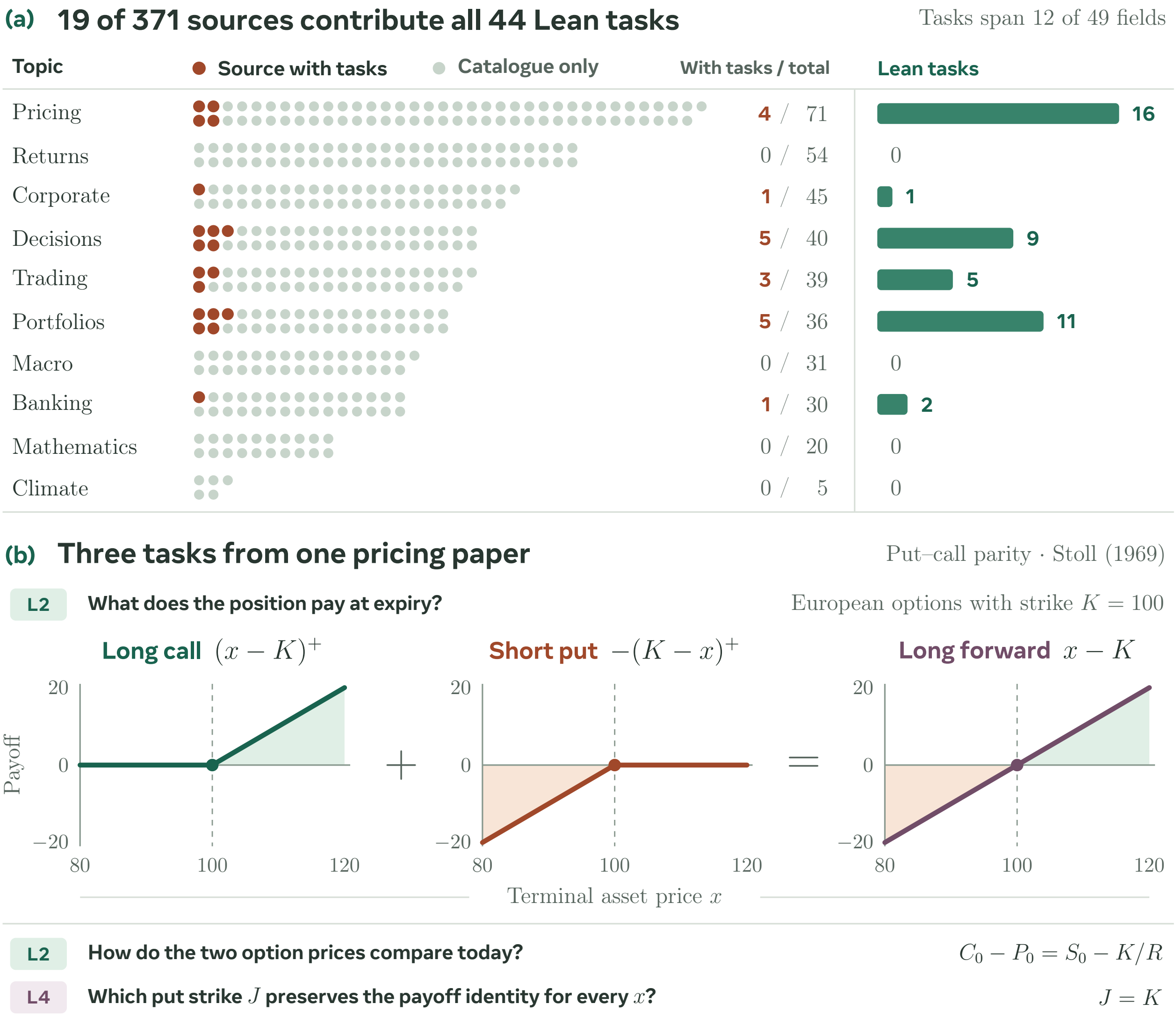}}
\caption{From the \bench{} catalogue to executable tasks. (a) We group 49 fields
into ten topics for display. Four pricing sources contribute 16 tasks.
(b) We use \citet{stoll} to illustrate how one paper motivates several tasks.
The two option payoffs sum to the forward payoff at every terminal price.
The price equation also assumes a one-period market without dividends or
arbitrage and a common gross borrowing and lending rate $R>0$.}
\label{fig:catalogue}
\end{figure}

\subsubsection{The source catalogue}

The catalogue covers 371 sources in 49 areas of financial economics. For each
source we select a question, identify the economic objects and assumptions
needed to interpret it, and describe a possible formalization. A separate field
records a modeling choice that could change the meaning of the question. The
record links both to the paper and to evidence relevant to the selected claim.
This distinction lets us associate a later correction or counterexample with
the paper that motivated the question. A separate list links 11 additional
questions and follow-up results to existing records.

Two annotations guide the choice of a formalization target. The first describes
the evidence. A mathematical result can have a proof under stated conditions,
a counterexample, a reported resolution or correction, or a partial result.
We also identify papers that introduce a model and questions whose open status
requires review. For empirical claims we distinguish support in a particular
sample, lack of support, and mixed evidence. A return forecast can fail against
a benchmark over one period and outperform it over another. Neither comparison
alone settles a claim about every market. A single admissible
loss distribution can disprove a proposed universal inequality for a risk
measure \citep{artzner}.

The second annotation estimates the difficulty of encoding the selected target.
D1 covers definitions and algebra (24 records), D2 finite constructions (87),
D3 probability and optimization (114), D4 equilibrium and advanced probability
(88), and D5 stochastic analysis and frontier questions (58). These judgments apply
to the proposed target in the catalogue. A narrower task drawn from the same
paper may require much less machinery. For example, the entry for \citet{kyle}
proposes a one-auction equilibrium with Gaussian noise and assigns it D4.
Two executable tasks isolate the information available to a dealer. They use
integer orders and leave the equilibrium price and the insider's optimal demand
unspecified.

We chose tasks with tractable models, assumptions we could vary and
predictions we could check against known cases. The 12 represented fields
contain 137 sources, of which 19 supply all 44 tasks (Figure~\ref{fig:catalogue}).
These 19 date from 1952 to 2002. None of the 118 later sources contributes a task.
The single task in the corporate group concerns real options. The separate
field of corporate finance has 23 sources and no tasks. The three most
represented sources supply 15 tasks. None of the D5 entries contributes
an executable question. We therefore report coverage separately from
solver performance (Section~\ref{sec:tactics}).

Each task in \code{tasks.jsonl} points to a record in \code{theories.jsonl}.
For example, \citet{artzner} motivates both the counterexample to
subadditivity of value at risk and two tasks on coherent risk measures.
Of the 19 linked sources, 14 supply conditional results, four introduce
models and one gives a counterexample. They contribute 30, 11 and
three tasks, respectively.

\begin{figure}[!ht]
\centering
\resizebox{\linewidth}{!}{\input{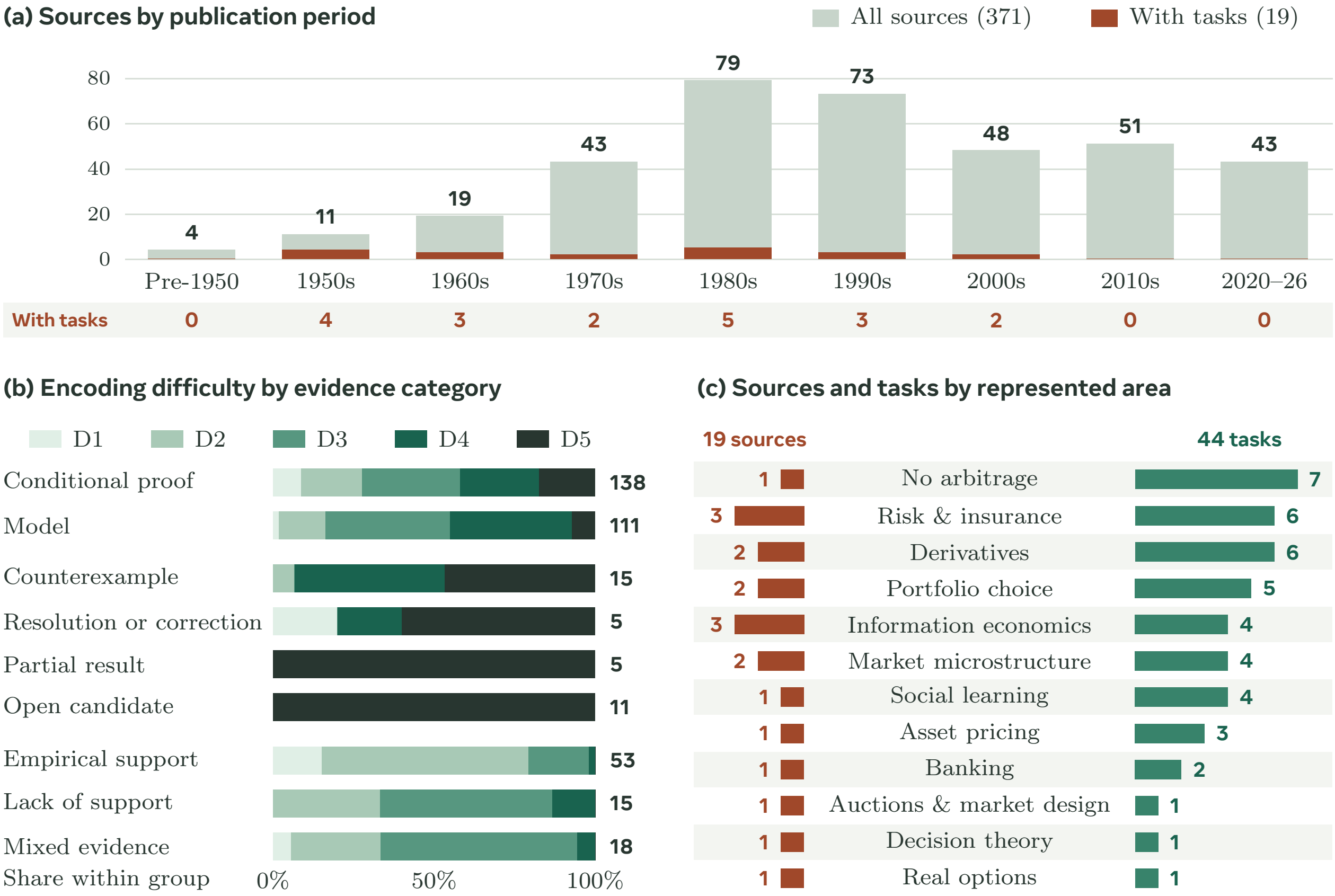}}
\caption{Coverage of the executable benchmark. (a) Publication dates of the
371 sources. Dark segments show the 19 sources linked to executable tasks.
The earliest period starts in 1900. (b) Encoding difficulty within each
evidence category. Numbers give group totals. (c) Sources and executable
tasks by field. A paper can motivate several tasks with different proof obligations.}
\label{fig:coverage}
\end{figure}

\textbf{Where coverage stops.}
The 86 empirical records in Figure~\ref{fig:coverage} contribute no executable
tasks. A formal model of earnings surprises can require that analysts publish
their forecasts before the announcement. Testing whether surprises predict
abnormal returns also requires observations and a return benchmark. Of the
11 open candidates, one appears as a question in the task file. All require
independent review and none counts toward the score.

\subsubsection{From a pricing question to three formal statements}

The entry for \citet{stoll} identifies European exercise, a shared strike and
maturity, and the absence of dividends. It flags early exercise as a risk to
the argument. A right to exercise before maturity changes the decisions
available to the holder. Comparing two terminal payment formulas would leave
those decisions unexamined. We restrict the contracts to European exercise
and use the following decomposition.

\textbf{Terminal payment.}
The task \code{put-call-payoff} asks for equality at every fixing of the
underlying. Let $x$ be its terminal value, $K$ the common strike, and
$z^+=\max(z,0)$. The claim is
\[
    (x-K)^+-(K-x)^+=x-K .
\]
The Lean statement allows the underlying itself to be a contract. It quantifies
over its expression, the currency, the settlement date, the strike, and all
assignments of rational values to the underlying assets. The identity can
therefore be reused when the underlying is a portfolio. No investor beliefs,
market prices today, or probabilities enter this step.

\textbf{Prices at inception.}
For \code{put-call-price} we specialize to a stock in the one-period market of
\citet{crr}. Write $S_0$ for its price, $S_d,S_u$ for the two terminal prices,
and $R>0$ for the common gross borrowing and lending rate. The market requires
$S_d<RS_0<S_u$ and permits signed rational positions. For each option quote
we require that every portfolio of stock, cash and that option with nonnegative
payoffs in both states have nonnegative initial cost. Under these restrictions
the two quotes satisfy $C_0-P_0=S_0-K/R$. The financing term follows from
buying a share and borrowing the present value of $K$. An answer that only
reproduces the terminal identity leaves the restriction on today's quotes
unproved.

\textbf{Recovering an assumption.}
The task \code{matched-strikes} keeps the call and forward strike at $K$ and
allows the put strike $J$ to vary. For one underlying asset the formal target is
\[
 \left[\forall x\in\mathbb Q,\quad
       (x-K)^+-(J-x)^+=x-K\right] \quad\Longleftrightarrow\quad J=K .
\]
Evaluating at $x=K$ rules out $J>K$ and evaluating at $x=J$ rules out $J<K$.
The reverse direction reuses the first task. The universal quantifier matters.
If all observed fixings exceed both strikes, the put expires worthless and
both sides agree even when $J\ne K$. This last question is a variation we
introduce to test the necessity of an assumption. The catalogue links it to
the pricing question that motivates it.

\subsubsection{Research levels and evaluation protocols}

Every task record contains a stable identifier, a source link through the
catalogue, a question, a scope statement, and a level. Executable records also
carry a Lean proposition. A research level specifies what the investigator
must produce. L1 encodes a restriction, L2 proves a supplied claim, and L3
constructs a counterexample. At L4 the investigator must find and justify a
condition. L5 extends a model and recovers a known case. L6 requires an
independent review of the problem's open status and a resolution in its full
generality. In the example above, both payment and price arguments are L2,
although the second needs a richer market. Recovering the restriction on
strikes is L4.

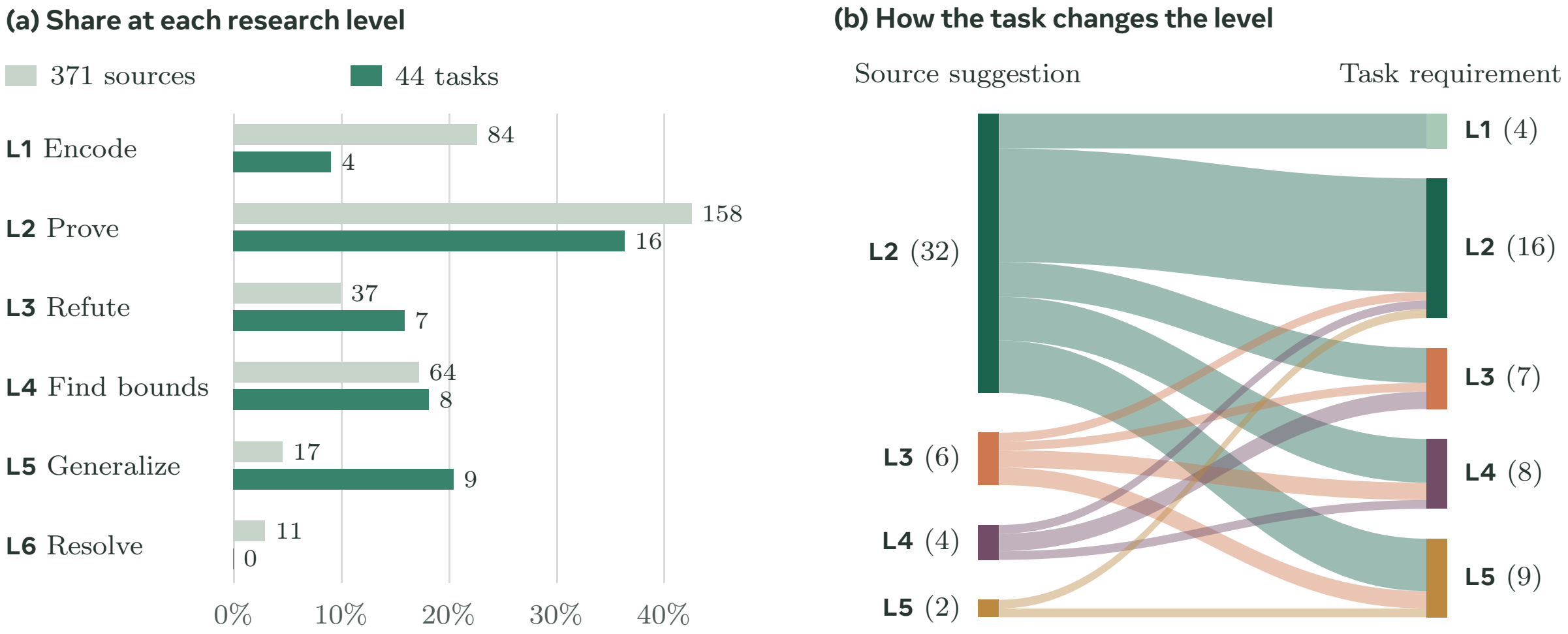
\begin{figure}[!htb]
\centering
\resizebox{\linewidth}{!}{
\begingroup
\colorlet{lev1}{flsage}
\colorlet{lev2}{flpine}
\colorlet{lev3}{flterra}
\colorlet{lev4}{flplum}
\colorlet{lev5}{flocher}
\colorlet{lev6}{flslate}
\begin{tikzpicture}[x=1pt,y=-1pt,every node/.style={inner sep=0pt,outer sep=0pt,font=\footnotesize,text=deep}]
\node[anchor=west,font=\small] at (0,5) {\textbf{(a) Share at each research level}};
\node[anchor=west,font=\small] at (240,5) {\textbf{(b) How the task changes the level}};
\fill[flpaper] (0,18) rectangle ++(9,6);
\node[anchor=west] at (13,21) {371 sources};
\fill[fljade] (100,18) rectangle ++(9,6);
\node[anchor=west] at (113,21) {44 tasks};
\fill[deep!18] (66,32) rectangle ++(0.46,136);
\node[text=deep!80] at (66,177) {0\%};
\fill[deep!18] (97.2,32) rectangle ++(0.46,136);
\node[text=deep!80] at (97.2,177) {10\%};
\fill[deep!18] (128.4,32) rectangle ++(0.46,136);
\node[text=deep!80] at (128.4,177) {20\%};
\fill[deep!18] (159.6,32) rectangle ++(0.46,136);
\node[text=deep!80] at (159.6,177) {30\%};
\fill[deep!18] (190.8,32) rectangle ++(0.46,136);
\node[text=deep!80] at (190.8,177) {40\%};
\node[anchor=west] at (0,42) {\textbf{L1}  Encode};
\fill[flpaper] (66,35) rectangle ++(70.6415,6);
\node[anchor=west,font=\scriptsize] at (139.642,38) {84};
\fill[fljade] (66,43) rectangle ++(28.3636,6);
\node[anchor=west,font=\scriptsize] at (97.3636,46) {4};
\node[anchor=west] at (0,65) {\textbf{L2}  Prove};
\fill[flpaper] (66,58) rectangle ++(132.873,6);
\node[anchor=west,font=\scriptsize] at (201.873,61) {158};
\fill[fljade] (66,66) rectangle ++(113.455,6);
\node[anchor=west,font=\scriptsize] at (182.455,69) {16};
\node[anchor=west] at (0,88) {\textbf{L3}  Refute};
\fill[flpaper] (66,81) rectangle ++(31.1159,6);
\node[anchor=west,font=\scriptsize] at (100.116,84) {37};
\fill[fljade] (66,89) rectangle ++(49.6364,6);
\node[anchor=west,font=\scriptsize] at (118.636,92) {7};
\node[anchor=west] at (0,111) {\textbf{L4}  Find bounds};
\fill[flpaper] (66,104) rectangle ++(53.8221,6);
\node[anchor=west,font=\scriptsize] at (122.822,107) {64};
\fill[fljade] (66,112) rectangle ++(56.7273,6);
\node[anchor=west,font=\scriptsize] at (125.727,115) {8};
\node[anchor=west] at (0,134) {\textbf{L5}  Generalize};
\fill[flpaper] (66,127) rectangle ++(14.2965,6);
\node[anchor=west,font=\scriptsize] at (83.2965,130) {17};
\fill[fljade] (66,135) rectangle ++(63.8182,6);
\node[anchor=west,font=\scriptsize] at (132.818,138) {9};
\node[anchor=west] at (0,157) {\textbf{L6}  Resolve};
\fill[flpaper] (66,150) rectangle ++(9.25067,6);
\node[anchor=west,font=\scriptsize] at (78.2507,153) {11};
\fill[fljade] (66,158) rectangle ++(0,6);
\node[anchor=west,font=\scriptsize] at (69,161) {0};
\node[] at (279,21) {Source suggestion};
\node[] at (419,21) {Task requirement};
\fill[lev2,opacity=.43] (288,32) .. controls (341,32) and (359,32) .. (412,32) -- (412,42.12) .. controls (359,42.12) and (341,42.12) .. (288,42.12) -- cycle;
\fill[lev2,opacity=.43] (288,42.12) .. controls (341,42.12) and (359,50.79) .. (412,50.79) -- (412,83.68) .. controls (359,83.68) and (341,75.01) .. (288,75.01) -- cycle;
\fill[lev2,opacity=.43] (288,75.01) .. controls (341,75.01) and (359,99.94) .. (412,99.94) -- (412,110.06) .. controls (359,110.06) and (341,85.13) .. (288,85.13) -- cycle;
\fill[lev2,opacity=.43] (288,85.13) .. controls (341,85.13) and (359,126.32) .. (412,126.32) -- (412,138.97) .. controls (359,138.97) and (341,97.78) .. (288,97.78) -- cycle;
\fill[lev2,opacity=.43] (288,97.78) .. controls (341,97.78) and (359,155.23) .. (412,155.23) -- (412,170.41) .. controls (359,170.41) and (341,112.96) .. (288,112.96) -- cycle;
\fill[lev3,opacity=.43] (288,124.52) .. controls (341,124.52) and (359,83.68) .. (412,83.68) -- (412,86.21) .. controls (359,86.21) and (341,127.05) .. (288,127.05) -- cycle;
\fill[lev3,opacity=.43] (288,127.05) .. controls (341,127.05) and (359,110.06) .. (412,110.06) -- (412,112.59) .. controls (359,112.59) and (341,129.58) .. (288,129.58) -- cycle;
\fill[lev3,opacity=.43] (288,129.58) .. controls (341,129.58) and (359,138.97) .. (412,138.97) -- (412,144.03) .. controls (359,144.03) and (341,134.64) .. (288,134.64) -- cycle;
\fill[lev3,opacity=.43] (288,134.64) .. controls (341,134.64) and (359,170.41) .. (412,170.41) -- (412,175.47) .. controls (359,175.47) and (341,139.7) .. (288,139.7) -- cycle;
\fill[lev4,opacity=.43] (288,151.26) .. controls (341,151.26) and (359,86.21) .. (412,86.21) -- (412,88.74) .. controls (359,88.74) and (341,153.79) .. (288,153.79) -- cycle;
\fill[lev4,opacity=.43] (288,153.79) .. controls (341,153.79) and (359,112.59) .. (412,112.59) -- (412,117.65) .. controls (359,117.65) and (341,158.85) .. (288,158.85) -- cycle;
\fill[lev4,opacity=.43] (288,158.85) .. controls (341,158.85) and (359,144.03) .. (412,144.03) -- (412,146.56) .. controls (359,146.56) and (341,161.38) .. (288,161.38) -- cycle;
\fill[lev5,opacity=.43] (288,172.94) .. controls (341,172.94) and (359,88.74) .. (412,88.74) -- (412,91.27) .. controls (359,91.27) and (341,175.47) .. (288,175.47) -- cycle;
\fill[lev5,opacity=.43] (288,175.47) .. controls (341,175.47) and (359,175.47) .. (412,175.47) -- (412,178) .. controls (359,178) and (341,178) .. (288,178) -- cycle;
\fill[lev2] (282,32) rectangle ++(6,80.96);
\node[anchor=east] at (277,72.48) {\textbf{L2} (32)};
\fill[lev3] (282,124.52) rectangle ++(6,15.18);
\node[anchor=east] at (277,132.11) {\textbf{L3} (6)};
\fill[lev4] (282,151.26) rectangle ++(6,10.12);
\node[anchor=east] at (277,156.32) {\textbf{L4} (4)};
\fill[lev5] (282,172.94) rectangle ++(6,5.06);
\node[anchor=east] at (277,175.47) {\textbf{L5} (2)};
\fill[lev1] (412,32) rectangle ++(6,10.12);
\node[anchor=west] at (423,37.06) {\textbf{L1} (4)};
\fill[lev2] (412,50.79) rectangle ++(6,40.48);
\node[anchor=west] at (423,71.03) {\textbf{L2} (16)};
\fill[lev3] (412,99.94) rectangle ++(6,17.71);
\node[anchor=west] at (423,108.795) {\textbf{L3} (7)};
\fill[lev4] (412,126.32) rectangle ++(6,20.24);
\node[anchor=west] at (423,136.44) {\textbf{L4} (8)};
\fill[lev5] (412,155.23) rectangle ++(6,22.77);
\node[anchor=west] at (423,166.615) {\textbf{L5} (9)};
\end{tikzpicture}
\endgroup}
\caption{Research levels of catalogue entries and executable tasks.
(a) Bar lengths give shares within each collection. Labels give counts.
(b) Each band follows tasks from the level suggested by their source to the
level of the actual question. The same 44 tasks appear on both sides.
Band width counts tasks.}
\label{fig:levels}
\end{figure}

The executable set contains four L1 tasks, 16 at L2, seven at L3,
eight at L4, nine at L5 and none at L6.
Figure~\ref{fig:levels} shows why we assign levels twice. Of the 44 executable
tasks, 32 come from sources whose proposed starting point is a theorem proof.
Only 13 of those 32 ask for such a proof. The other 19 ask for an encoding,
a counterexample, a missing assumption, or a generalization. Across all sources,
16 tasks retain the level of the proposed starting point. The difference
reflects the question we chose to ask about the source.

In the fixed-statement protocol the solver receives the proposition and model
definitions. We ask Lean to check a proof of that exact statement. The two L1
dealer tasks illustrate how a positive and a negative requirement work together.
There must exist a policy that reports the sum of informed and noise orders, yet
no policy using only that sum may recover the informed component in every state.
A reviewer must still judge whether the stipulated observations capture the
economic restriction.

All eight L4 reference propositions already contain the candidate
condition. A solver that sees the statement of \code{matched-strikes}
knows to try $J=K$. A translation system receives a question with
the proposition body hidden. A discovery procedure may receive only
market records and an oracle for checking a proposed law. We score
these settings separately even when the resulting theorem is identical.

The information supplied to the solver also matters at L3. In
\code{safer-asset}, motivated by \citet{markowitz}, the solver must exhibit
positive unequal variances and an interior portfolio weight for which mixing
uncorrelated assets raises variance relative to the safer asset. In
\code{var-pooling}, the formal statement already specifies the joint loss
distribution. Success there certifies the proposed witness. In the discovery
protocol we instead supply a model, question, search vocabulary, and budget.
The agent must propose a witness or condition and obtain a certificate.
A successful search establishes a result within that vocabulary. A search
that exhausts its budget leaves the question unresolved.

At L5 we check what the extension preserves. For example, \code{stress-family}
allows a nonempty finite collection of probability laws and takes the largest
expected loss across those laws. The task requires both a coherence proof and
a proof that placing unit mass on each scenario in turn recovers worst-case
loss. At L6, Conjecture~III.5 of \citet{kanoria} asks whether Bayesian agents on any infinite regular tree make errors with
probability at most that of majority voting at every round.
The task file records the question with no formal proposition. Its status and
scope await independent review, and it contributes to no score.

\newpage
\subsection{FinLean Language}
\label{sec:language}

A trader with no initial cash proposes to buy a share for ten dollars and sell it tomorrow.
To evaluate the proposal, we need to know when the trader learns the sale price, how the
purchase is financed, and whose probabilities enter the decision. These questions arise
at different stages of a formalization. Lean can reject a position chosen with tomorrow's
signal as soon as we try to place it in today's portfolio. Checking a borrowing limit
requires the cash balance after the trade. Establishing that a change in financing terms
benefits the investor requires a comparison over feasible strategies.

We implement \fl{} as a domain-specific language embedded in Lean~4. We use type indices
for distinctions that must survive composition, such as the currency of a cash flow and
the date of a decision. A model supplies the values of prices, signals, and preferences.
Predicates on these values express restrictions such as a borrowing limit or the absence
of a profitable deviation. The functions that evaluate a proposed trade also appear
in the statements that quantify over trades.

\subsubsection{Keeping the values and losing their assignments}
\label{sec:binding}

Suppose a report lists revenues of 5,829 and 5,735 for two years.
A sum survives a swap. The reported change can be either $94$ or $-94$.
Both subtractions are well typed. A check of the units alone cannot
resolve which value belongs to the later year. A translation that
uses the first number for the later year on both passes will be stable
even if the order is wrong.

\textbf{Records with missing links.}
An expression $e$ contains rational constants and numbered references.
Every occurrence of the same reference reads the same slot.
In $(x_1-x_2)/x_2$, for instance, both occurrences of $x_2$ move
together. A complete record assigns each slot a value.
A partially linked record contains a multiset $V$ of values and
a set $K$ of known slot--value pairs. Its compatible assignments are
\[
  \mathcal X(V,K)=\{x:\ x\text{ is a permutation of }V,\quad
                    x_i=v\ \text{for every }(i,v)\in K\}.
\]
We certify a value $a$ only if $\mathcal X(V,K)$ is nonempty and
$e(x)$ is defined and equal to $a$ on every such assignment.
A pair $x,x'$ in this set with two distinct defined values refutes
every constant answer. We treat an inconsistent record separately from an undefined result, such
as division by zero.

\textbf{What the verifier checks.}
The program language supports addition, subtraction, multiplication,
division and strict comparison. We encode a Boolean comparison by 0 or 1.
In Lean, \code{assignments\_iff} proves that recursively inserting
one fact into all positions enumerates exactly the permutations.
The theorem \code{check\_iff} establishes equivalence between the
executable check and the universal specification above.
For a disputed answer, \code{conflict\_blocks} needs only the two
assignments and the computation. These proofs are independent of
the program that selected the witnesses. The input parser that maps
a report annotation to $e$ remains outside the proof.

\textbf{Why swapping two entries once can miss a conflict.}
Consider four reported balances $1,2,3,4$. A covenant requires the
first two designated balances to sum to more than six. Starting from
the sorted list, each of the six possible single swaps still gives a
sum at most six. Assigning 3 and 4 to the two designated accounts
makes the sum seven. Lean checks all seven negative tests and the
positive witness. If the first balance is known to be 2, Lean
proves that every remaining assignment fails the strict test.
Section~\ref{sec:reports} tests how often these distinctions matter
in two independently developed collections of reporting programs.

\subsubsection{Which positions determine a counterfactual price?}
\label{sec:minimum}

The same question arises when the calculation is a market equilibrium.
In Figure~\ref{fig:overview} the original price is \$10. Would banning
short sales raise it by \emph{more than} one dollar? We show that the
identity of the large holder can settle the question. We then solve
the inspection problem for an arbitrary finite population.

Each investor has valuation $v_i$ and positive risk tolerance $\tau_i$.
At price $p$, the investor chooses a position $x$ maximizing
$(v_i-p)x-x^2/(2\tau_i)$. Completing the square gives
$x=\tau_i(v_i-p)$, truncated at zero under a short-sale ban.
Section~\ref{sec:exchange} derives this from cash balances and
portfolio feasibility. Let supply
be $Q>0$ and aggregate short interest be $S\ge0$. For clarity one
short account holds $-S$ at the unrestricted equilibrium price $p_0$.
Its tolerance is one. The other $n\ge1$ accounts have known positive
risk tolerances $\tau_i$. Their nonnegative unrestricted holdings
$x_i$ sum to $T=Q+S$. The valuations are latent. Every such vector
is economically feasible. Give the short account the original supply
and set $v_{\rm short}=p_0-S$ and $v_i=p_0+x_i/\tau_i$ for the others.
The unrestricted orders then clear at $p_0$. Each counterfactual keeps
these valuations fixed when imposing the ban. Different completions
can have different valuations.

For a proposed gap $b>0$, write $c_i=b\tau_i$. At price $p_0+b$
the short account's demand under the ban is zero. Each other
account demands $(x_i-c_i)^+$. Aggregate demand is nonincreasing
and the clearing price at positive supply is unique. Thus
\begin{equation}
  p_{\rm ban}>p_0+b \quad\Longleftrightarrow\quad
  D_b(x)=\sum_{i=1}^n(x_i-c_i)^+>Q .
  \label{eq:excess}
\end{equation}

Take $p_0=10$, $Q=3$, $S=2$, $b=1$, and positions $(4.5,0.25,0.25)$.
With tolerances $(1,2,3)$ the largest holder alone demands $3.5$
at price 11. The market clears at 11.5. With $(3,2,1)$ the
same holder demands only $1.5$ and the market clears at 10.5.
Lean proves both prices and rules out any readout invariant to this
reassignment. Both lists of values can be available in full.
To decide the price question, we need to know how the two lists are linked.

\textbf{Which holding can settle the comparison?}
Now suppose the identities of the three tolerances are known but
the positions are hidden. At price 11 only one fact is needed.
If the account with tolerance one holds more than four shares,
it demands more than three. Otherwise the two other accounts,
whose combined holding is $5-x_1$, demand at most $(5-x_1-2)^+$.
Adding $(x_1-1)^+$ gives a total at most three for $0\le x_1\le4$.
At $x_1=4$ the price equals 11, so the strict answer is negative.
The other two holdings can stay private.

\begin{theorem}[Sharp demand bounds]\label{thm:demand}
Let $K$ be the observed accounts, $U$ the other accounts,
$R=T-\sum_{i\in K}x_i$ and $A=\sum_{i\in K}(x_i-c_i)^+$.
For any feasible record with $U\ne\varnothing$, the smallest and
largest values of $D_b$ among compatible markets are
\[
    L=A+\left(R-\sum_{i\in U}c_i\right)^+,\qquad
    H=A+\left(R-\min_{i\in U}c_i\right)^+ .
\]
If $U=\varnothing$, both values equal $A$.
\end{theorem}
\begin{proof}
The hidden accounts can absorb at most $\sum_{i\in U}c_i$ units
before contributing positive demand. Fill them up to these amounts
in sequence and assign any surplus to the last account.
This attains $L$. If some account contributes positive demand,
the total deducted from $R$ is at least the smallest $c_i$.
Concentrating all $R$ on an account attaining that minimum yields $H$.
Both allocations clear the original market at $p_0$ under the valuations
constructed above.
\end{proof}

When $L>Q$ the answer is yes. When $H\le Q$ it is no.
Otherwise the two allocations are compatible counterexamples to
a common answer. They certify the need for additional information.
The bounds concern demand at a given price.

\subsubsection{The minimum number of disclosures}

One query reveals the exact unrestricted holding of a named account.
A deterministic strategy can condition the next choice on every
previous reply. The goal is zero error on every nonnegative allocation
with the specified total. Write $C_U=\sum_{i\in U}c_i$ and
$C=\sum_i c_i$.

\begin{theorem}[Minimum disclosure]\label{thm:minimum}
The minimum worst-case number of queries is
\begin{equation}
 k^\star=\begin{cases}
 0 & S>C,\\[2pt]
 \min\{n-1,\ |\{i:c_i<S\}|\} & S\le C .
 \end{cases}\label{eq:minimum}
\end{equation}
A fixed list attains this bound, with optional early stopping.
\end{theorem}
\begin{proof}
If $S>C$ the lower bound in Theorem~\ref{thm:demand} already exceeds
$Q$. Otherwise query only accounts with $c_i<S$, stopping after
$n-1$ queries at the latest since the total determines the last
position. If every remaining $c_i\ge S$, then
\[
 H=\max\left\{A,\ T-\sum_{i\in K}\min(x_i,c_i)-\min_{i\in U}c_i\right\}
 \le \max\{A,Q\}.
\]
Thus $A>Q$ decides yes and $A\le Q$ decides no.

For the lower bound let $S\le C$. If the strategy asks about
$j\in U$, reply
\[
   x_j=\min(S,C_U)-\min(S,C_{U\setminus\{j\}}).
\]
This answer lies between zero and $c_j$. By telescoping, after
any history the revealed contribution is zero and the hidden
total is $Q+\min(S,C_U)$ for the current $U$.
Before $k^\star$ queries there are at least two unobserved accounts,
including one with $c_i<S$. Strict positivity of the other capacities
implies $\min_{i\in U}c_i<\min(S,C_U)$. Consequently $L\le Q<H$.
Two feasible allocations still agree on every reply. The construction applies even when the next query depends on earlier
replies.
\end{proof}

\begin{figure}[!htb]
\centering
\begin{tikzpicture}[x=.01\linewidth,y=1mm,every node/.style={font=\small\sffamily,inner sep=0pt}]
\path (0,0) rectangle (100,1);
\node[anchor=west,text=deep] at (1,37) {\textbf{Worst-case queries}};
\node[anchor=east,text=flslate] at (96,37) {Four long-side accounts};
\draw[flrule] (6,9) -- (96,9);\node[anchor=east] at (4.8,9) {0};
\draw[flrule] (6,16) -- (96,16);\node[anchor=east] at (4.8,16) {1};
\draw[flrule] (6,23) -- (96,23);\node[anchor=east] at (4.8,23) {2};
\draw[flrule] (6,30) -- (96,30);\node[anchor=east] at (4.8,30) {3};
\node at (6,5) {0};
\node at (15,5) {1};
\node at (24,5) {2};
\node at (33,5) {3};
\node at (42,5) {4};
\node at (51,5) {5};
\node at (60,5) {6};
\node at (69,5) {7};
\node at (78,5) {8};
\node at (87,5) {9};
\node at (96,5) {10};
\draw[flclay,line width=1.3pt] (6,9) -- (15,9);
\fill[flclay] (15,9) circle[radius=1.7pt];
\draw[flclay,line width=.7pt,fill=flclay] (6,9) circle[radius=1.6pt];
\draw[flpine,line width=1.3pt] (15,16) -- (24,16);
\fill[flpine] (24,16) circle[radius=1.7pt];
\draw[flpine,line width=.7pt,fill=white] (15,16) circle[radius=1.6pt];
\draw[flpine,line width=1.3pt] (24,23) -- (33,23);
\fill[flpine] (33,23) circle[radius=1.7pt];
\draw[flpine,line width=.7pt,fill=white] (24,23) circle[radius=1.6pt];
\draw[flpine,line width=1.3pt] (33,30) -- (87,30);
\fill[flpine] (87,30) circle[radius=1.7pt];
\draw[flpine,line width=.7pt,fill=white] (33,30) circle[radius=1.6pt];
\draw[flclay,line width=1.3pt] (87,9) -- (96,9);
\fill[flclay] (96,9) circle[radius=1.7pt];
\draw[flclay,line width=.7pt,fill=white] (87,9) circle[radius=1.6pt];
\node at (51,0) {Total shares sold short $S$};
\end{tikzpicture}
\caption{\textbf{The most demanding audits occur at intermediate short interest.}
For $Q=3$, $b=1$ and tolerances $(1,2,3,3)$, at most one share sold
short guarantees a price rise of at most one dollar. More than nine
guarantees a larger rise. At exactly nine, all three queries can
still be necessary. Hollow circles mark the open ends of the steps.}
\label{fig:cost}
\end{figure}
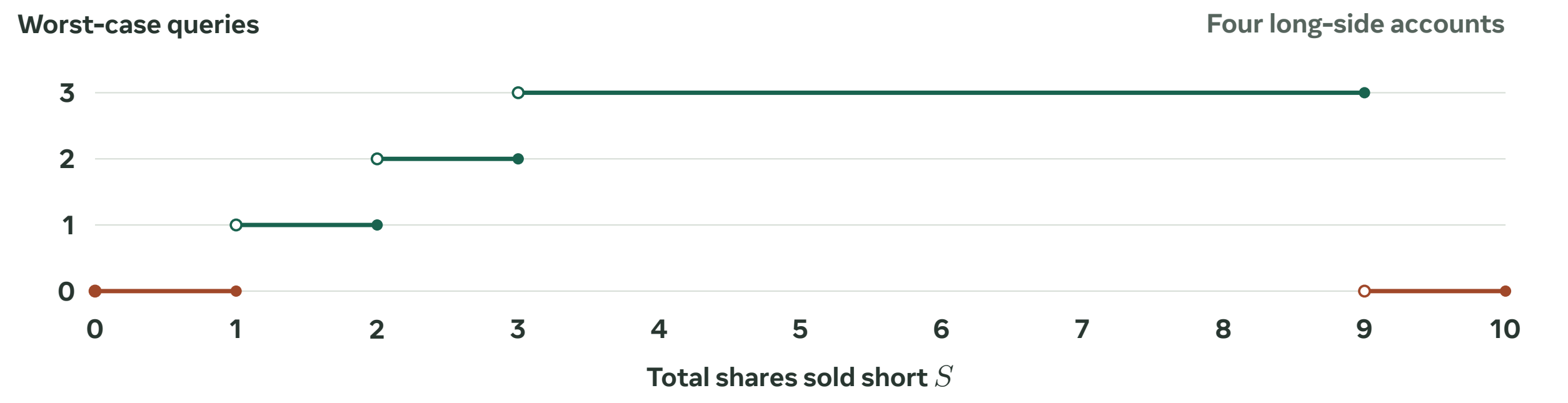

\textbf{What the formal proof covers.}
In Lean, \code{price\_gap\_iff} links the demand test to the
existing competitive equilibrium. \code{attainable\_iff} and
\code{Public.identified\_iff} connect compatible allocations to
the constructed markets. \code{Solves} describes a decision tree
whose branch at each nonnegative reply subtracts that holding from
the residual total and its demand from the residual threshold.
\code{minimax\_iff} proves the exact budget for this recursion over
rational quantities. The proof requires exact individual responses,
known tolerances, a known total, divisible holdings and unrestricted
cash borrowing. The worst-case statement leaves open how much early
stopping saves on a specific distribution.

\subsubsection{Decisions under partial information}

For participant $i$ at date $t$, write $s_{it}\colon\Omega\to S_{it}$ for the observation
available in state $\omega$. The type \code{Info} pairs a signal space with its observation
map. A \code{Policy} takes the corresponding signal as input. Thus a pure policy
$\pi_{it}\colon S_{it}\to A$ induces a state-dependent action $a_{it}$ satisfying
\begin{equation}
 a_{it}=\pi_{it}\circ s_{it},\qquad
 s_{it}(\omega)=s_{it}(\omega')\ \Longrightarrow\
 a_{it}(\omega)=a_{it}(\omega').
 \label{eq:policy}
\end{equation}
Indexing the policy by the map matters even when two participants receive signals of
the same type. In the order-flow example motivated by \citet{kyle}, both the dealer's
total volume and an informed trader's order are integers. The pairs of informed and
noise orders $(1,-1)$ and $(0,0)$ give the dealer the same volume. Recovering the informed order would require two outputs for the same
volume, violating~\eqref{eq:policy}.

For decisions over time, \code{Timeline} requires a way to reconstruct an earlier
observation from a later one and a proof that this reconstruction is correct in every
state. We can build such a timeline directly from dated reports. At $t$, the participant
receives the history of reports through $t$, and restricting this history recovers any
earlier prefix. A decision carries both a participant index and a date index, even
when two participants' messages coincide. A holding over $(t,t+1]$ uses a decision
at $t$. The participant can carry an earlier decision forward by reconstructing its
inputs.

In the share purchase example, the first report carries no information about the
direction of the price move. At date one the report reveals the direction. The
following excerpt from \code{examples/PaperLanguage.lean} defines a single participant
and two ways to choose a position.

\begin{verbatim}
def news (_ : Unit) (t : Nat) (up : Bool) :=
  if t == 0 then none else some up
def tape := Timeline.ofReports (S := fun _ _ => Option Bool) news
def release (t : Nat) :=
  Timeline.onRelease (S := fun _ _ => Option Bool) news () t

def buy : Funding.Strategy tape () :=
  fun t => (release t).map (fun _ => 1)
def bet := (release 1).map (fun s => if s == some true then (1 : Rat) else -1)

#check_failure (bet : tape.Decision () 0 Rat)
\end{verbatim}

The strategy \code{buy} holds one share irrespective of the report. The order \code{bet}
uses the date-one report to go long on a rise and short on a fall.
The last line checks that Lean rejects this particular order at date zero.
A separate proof in the example excludes \emph{every} date-zero implementation of
the same behavior. The two states produce identical histories at date zero, so their
orders must agree by~\eqref{eq:policy}. This argument also identifies exactly what a
reviewer should check in the model. If the trader learned the direction before placing the order, the two
histories would already differ at date zero.

The experiments on financial assumptions extend these same
information constraints to contract execution, financing and
probability laws (Section~\ref{sec:e2}).

\subsection{FinLean-Agent}
\label{sec:method}

\agent{} proposes a rule, selects a market where alternatives
disagree and asks Lean to check the result. A counterexample can
supply the next observation. A proposal can guide the choice of test. A proof must cover every
admissible case, including those the agent never queried.

\subsubsection{How quickly can we check a proposed rule?}
\label{sec:hints}

The agent must identify every behavior in a specified class within
$D$ binary questions. Subject to that constraint it minimizes the
number of questions when its proposal is right. This objective
requires no estimate of the proposal's accuracy.

Let $V$ be a set of distinct response vectors on a finite panel of
permitted tests. We restrict attention to tests $q$ that partition $V$ into nonempty sets
$V_0,V_1$ according to the reply. A proposed vector $h\in V$ specifies
one preferred branch $a=h(q)$. All other vectors remain possible.
Write $F(V,d)$ if some binary test tree distinguishes $V$ in at most
$d$ further tests. A singleton satisfies $F$ immediately. A larger
set requires $d>0$ and a split with $F(V_0,d-1)$ and $F(V_1,d-1)$.

\begin{theorem}[Checking a proposal under a deadline]\label{thm:guard}
For a proposal $h\in V$, the shortest possible path to $h$ in
a correct tree of height at most $d$ has length
\begin{equation}
  K(V,h,d)=1+
  \min_{q:\, F(V_{1-a},d-1)} K(V_a,h,d-1),
  \qquad a=h(q).
  \label{eq:hint}
\end{equation}
Here $K=0$ on a singleton. An empty minimum or a nonsingleton
with no time left has cost infinity. Every finite answer $k$ satisfies
\begin{equation}
  |V|-1+2^{d-k}\le 2^d .
  \label{eq:leaf}
\end{equation}
\end{theorem}
\begin{proof}
The first test of any feasible tree leaves a branch on which the
proposal fails. This branch needs its own feasible continuation.
The other branch inherits the original objective with one less test.
Conversely we can join any such continuation to a shortest feasible
tree for the predicted reply. Induction gives~\eqref{eq:hint}.
A leaf at depth $k$ occupies $2^{d-k}$ positions at depth $d$ in
the complete binary tree. Each of the other behaviors needs at least
one disjoint position. This proves~\eqref{eq:leaf}.
\end{proof}

\textbf{Why a single extra question can save many.}
Consider identifying a price band among $N$ ordered possibilities by
asking whether the price exceeds a boundary. A proposed band has
rank $r$, counting from one. Let $B=2^{d-k}$ for $k\le d$. A depth-$d$ tree can reach this band
within $k$ tests if and only if some integer $0\le j<2^k$ satisfies
\[
       r-1\le jB,\qquad N-r\le 2^d-(j+1)B .
\]
Indeed a leaf for this band occupies an aligned block of at least $B$
positions. Leaves for lower and higher prices must fit to its left
and right. Conversely place the proposed band on that block, place
the other bands in order on unused positions, and contract branches
with only one possible answer. Each remaining split asks for a
price boundary. For $N=2^d-1$ and $r=1$, a deadline of $d$ requires
$d-1$ tests even on a correct proposal. A deadline of $d+1$ allows
the agent to test the lowest band first and still identify any other
band. With restricted tests even the capacity bound can be too
optimistic. Section~\ref{sec:programs} quantifies the effect.

\textbf{Implementation.}
We try increasing path lengths, cache feasibility by candidate set
and budget, and prune with~\eqref{eq:leaf}. After a hint fails we try
balanced splits until one works. This offline Python search can visit
exponentially many subsets. Lean checks every tree's height, queries
and answers. Python establishes optimality over the test menu. Lean
also certifies optimality whenever the leaf bound is tight.

\subsubsection{Verifying a rule for profitable trades}
\label{sec:agent}
\begin{figure}[!htb]
\centering
\resizebox{\linewidth}{!}{
\begin{tikzpicture}[x=1pt,y=1pt,font=\small,text=deep,
  box/.style={rounded corners=5pt,line width=.65pt},
  arrow/.style={-{Stealth[length=4pt,width=4pt]},line width=.9pt,draw=deep!70},
  head/.style={font=\sffamily\bfseries\small},
  note/.style={font=\footnotesize,align=center}]
\foreach \x/\ink/\title in {71/flplum/1\quad Propose,235/flclay/2\quad Challenge,399/flpine/3\quad Check in Lean}{
  \draw[box,draw=\ink!43,fill=\ink!5] (\x-70,29) rectangle (\x+70,116);
  \node[head,text=\ink] at (\x,102) {\title};
  \draw[draw=\ink!22] (\x-60,91)--(\x+60,91);
}
\node[note] at (71,77) {Both fit 48 markets};
\node[text=flplum] at (71,59) {$f \leq \delta\quad\text{or}\quad f<\delta$};
\node[note] at (71,41) {Try the weak bound first};
\node[note] at (235,77) {Find a disagreement};
\node[text=flclay] at (235,59) {$f=\delta=1$};
\node[note] at (235,41) {Best gain in either state is 0};
\node[note] at (399,77) {Check the failed market};
\node[text=flpine] at (399,59) {$f<\delta$};
\node[note] at (399,41) {Prove the revised condition};
\draw[arrow] (143,71)--(163,71);
\draw[arrow] (307,71)--(327,71);
\draw[arrow,rounded corners=5pt] (399,29)--(399,11)--(71,11)--(71,28);
\node[note,fill=white,inner xsep=6pt] at (235,11) {On refutation, add the market and revise};
\end{tikzpicture}}
\caption{\textbf{Can an informed trader profit in both states after fees?}
Only one of 16 remaining markets separates a strict fee bound from a
weak one. Lean checks the counterexample at equality and the revised
rule on the full domain. \appref{case:forward} repeats the test with
the strict comparison hidden.}
\label{fig:loop}
\end{figure}
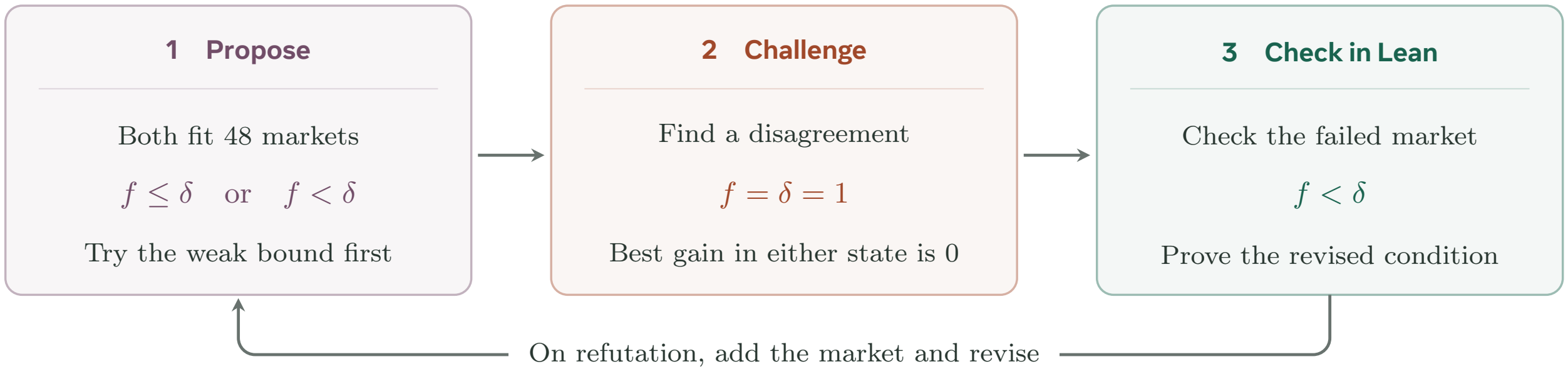

\textbf{Who supplies what?}
Researchers specify the market, objective, search space and budget.
The agent selects the conjecture and observations. It can request a
label, a new market or a missing field (Section~\ref{sec:panel}).
The translation model plays no role in search. As in \citet{aftd},
a formal verdict requires a checkable proof. Reviewing the economic
assumptions remains a separate task.

\textbf{What does Lean check?}
For a market $m\in\mathcal M$ let $Y(m)$ mean that some feasible
strategy achieves the specified objective. From comparisons $\phi(m)$
the agent constructs a predicate $h$ and submits the claim
\begin{equation}
 \forall m\in\mathcal M,\qquad Y(m)\ \longleftrightarrow\ h(\phi(m)).
 \label{eq:discovery}
\end{equation}
A positive prediction requires a feasible strategy. A negative one
must exclude every such strategy. Section~\ref{sec:forward} shows
when finitely many markets suffice to establish both directions.
\FloatBarrier

\clearpage
\section{Experiments and Analysis}
\label{sec:results}

We first ask which experiments separate competing financial rules. We then
measure query costs and examine errors in translation and transfer.
Table~\ref{tab:modules} summarizes the controls E1--E6.

\subsection{Discovering a Disclosure Rule from Small Markets}
\label{sec:price-experiment}

One account settles the price question in Figure~\ref{fig:overview}.
Can an agent infer how many holdings it must inspect in other markets?
One training label gives the minimum worst-case number of inspections
for an entire market design. An inspection reveals a single holding.

We designed this retrospective experiment after proving
Theorem~\ref{thm:minimum}. An independent solver recovers valuations
for each integer allocation and clears the market by removing accounts
with nonpositive demand. A second solver sees just the allocations
and price decisions. It finds the minimum depth by trying every next
account and every reply, without access to~\eqref{eq:minimum}.
We also test every fixed subset of accounts for sufficiency.

\subsubsection{From two accounts to four}
We use $p_0=10$, $b=1$, all nondecreasing tolerance lists from
$\{1,2,3\}$ and all integer short positions from zero through $C+1$.
For $n=2,3$ we fix $Q=3$, and for $n=4$ we use $Q\in\{1,3\}$.
We distinguish account identities even when tolerances agree.
Across the 416 designs, 51,715 integer allocations include
5,763 exact price ties at the threshold. We checked the endpoints
against all 337,858 distinct partial records. Exactly 13,242 have
two possible decisions. Separately, removing the matching between
positions and tolerances gives 4,841 pairs of multisets, of which
763 admit opposite decisions. These counts refer to different
information restrictions.

\subsubsection{A market that separates the two surviving rules}
We give a symbolic learner the 36 two-account designs and their
minimum depths. It receives no holdings, price labels, decision
trees or optimal actions. Two of 53,361 expressions fit
(\appref{app:program-replay}). Both predict zero inspections when
short interest $S$ exceeds the total capacity $C$. For $S\le C$, let $m$ count the accounts whose capacity $c_i$ is below $S$.
The two predictions are
\[
   k_A=\min\{1,m\},\qquad k_B=\min\{n-1,m\}.
\]
With two accounts, learning one holding reveals the other because
their sum is public. The two rules therefore agree on every market
of that size, even if we vary the supply and risk tolerances.

The learner compares the predictions on 80 three-account designs
and requests the optimal depth for the first disagreement.
The chosen market has $c=(1,1,1)$, $Q=3$ and $S=2$.
Rule $A$ predicts one inspection and rule $B$ predicts two.
Whichever account the inspector names first, the reply can be zero.
The other accounts hold five shares in total. At the threshold price of
\$11, two allocations consistent with that reply give
\[
  \begin{aligned}
   (5,0) &\quad\Longrightarrow\quad D_b=4+0=4>Q
         &&\quad\Longrightarrow\quad p_{\rm ban}>\$11,\\
   (3,2) &\quad\Longrightarrow\quad D_b=2+1=3=Q
         &&\quad\Longrightarrow\quad p_{\rm ban}=\$11 .
  \end{aligned}
\]
The first reply leaves both outcomes possible. A second reply fixes
the last holding and resolves the comparison. This single depth
observation selects rule $B$, which then predicts the correct depth
on all 300 four-account designs. Rule $A$ makes 186 errors.
Lean checks the generated definition against the independently
written theorem for arbitrary finite populations.

\textbf{How large are the savings?}
Both exhaustive solvers match~\eqref{eq:minimum} on all 416 designs.
Of the 257 requiring observations, just 29 allow fewer than $n-1$
inspections in the worst case. The depths sum to 657, compared with
698 for full reconstruction and $685\frac13$ in expectation for
a random order with exact stopping. In the other 228 designs the
inspector may need to reconstruct the entire portfolio to answer
one yes-or-no question.
\subsubsection{How large must a market be to refute a proposed rule?}
\label{sec:scale}

Of the 80 three-account designs, 40 separate rules $A$ and $B$. A uniform
draw resolves the choice with probability $1/2$. Comparing predictions
before requesting a label guarantees a decisive observation. Does that
observation still suffice if we expand the search space?

\textbf{A harder alternative.}
After the original search, we let a candidate place a fixed ceiling
$r$ on its prediction. Write $k_r=\min\{r,k_B\}$.
The original rival $A$ coincides with $k_1$ for $n\ge2$.
The new rival $k_2$ survives every two- and three-account design,
including the agent's chosen test. On the four-account designs it
underestimates the cost in 174 of 300 cases. A ceiling of three
survives all 416 designs. We can determine exactly which
market will reveal such an error.

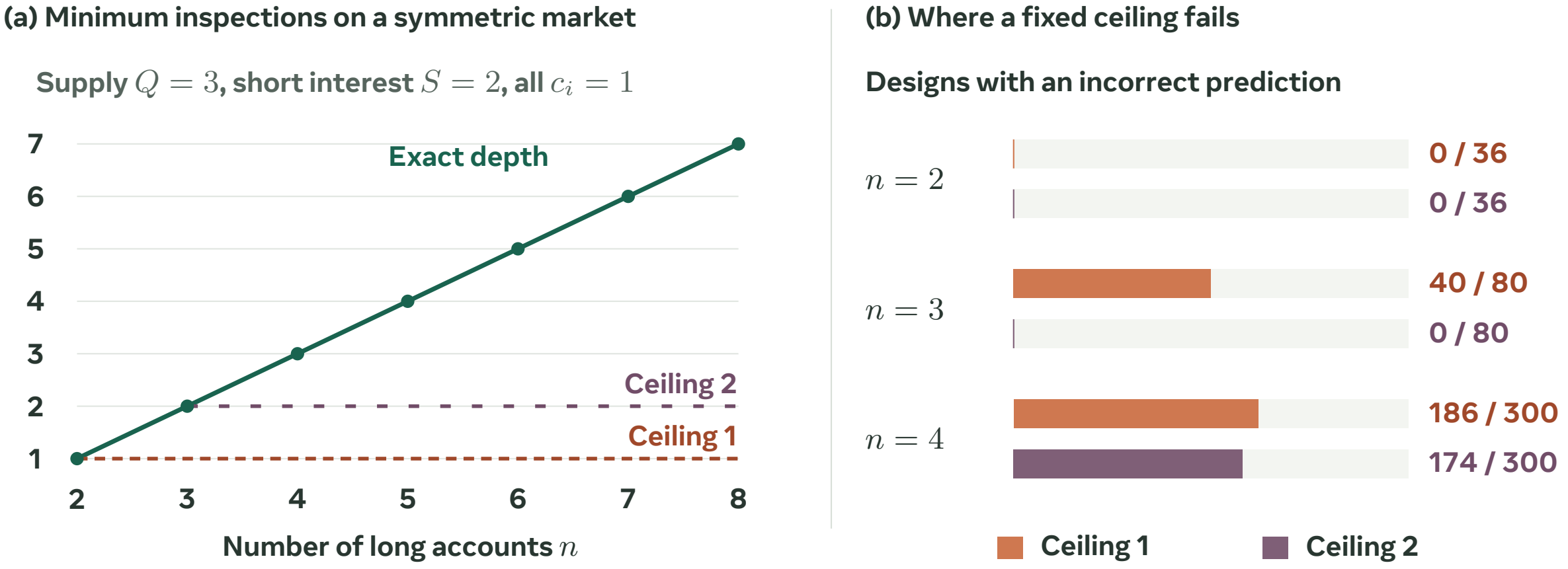
\begin{figure}[!htb]
\centering
\begin{tikzpicture}[x=.01\linewidth,y=1mm,every node/.style={font=\small\sffamily,inner sep=0pt}]
\path (0,0) rectangle (100,1);
\node[anchor=west,text=deep] at (0,53) {\textbf{(a) Minimum inspections on a symmetric market}};
\node[anchor=west,text=deep] at (52,53) {\textbf{(b) Where a fixed ceiling fails}};
\draw[flrule] (50,2) -- (50,54);
\node[anchor=west,text=deep] at (52,46.5) {Designs with an incorrect prediction};
\node[anchor=west,text=flslate] at (2,46.5) {Supply $Q=3$, short interest $S=2$, all $c_i=1$};
\draw[flrule!78] (4.5,9.0) -- (44.4,9.0);\node[text=deep] at (2,9.0) {1};
\draw[flrule!78] (4.5,14.25) -- (44.4,14.25);\node[text=deep] at (2,14.25) {2};
\draw[flrule!78] (4.5,19.5) -- (44.4,19.5);\node[text=deep] at (2,19.5) {3};
\draw[flrule!78] (4.5,24.75) -- (44.4,24.75);\node[text=deep] at (2,24.75) {4};
\draw[flrule!78] (4.5,30.0) -- (44.4,30.0);\node[text=deep] at (2,30.0) {5};
\draw[flrule!78] (4.5,35.25) -- (44.4,35.25);\node[text=deep] at (2,35.25) {6};
\draw[flrule!78] (4.5,40.5) -- (44.4,40.5);\node[text=deep] at (2,40.5) {7};
\draw[flpine,line width=1.3pt] (4.5,9.0) -- (11.15,14.25) -- (17.8,19.5) -- (24.45,24.75) -- (31.1,30.0) -- (37.75,35.25) -- (44.4,40.5);
\draw[flclay,line width=1.05pt,densely dashed] (4.5,9.0) -- (44.4,9.0);\node[anchor=south east,text=flclay] at (44.4,9.6) {Ceiling 1};
\draw[flplum,line width=1.05pt,loosely dashed] (11.15,14.25) -- (44.4,14.25);\node[anchor=south east,text=flplum] at (44.4,14.85) {Ceiling 2};
\fill[flpine] (4.5,9.0) circle[radius=1.9pt];\node[text=deep] at (4.5,5) {2};
\fill[flpine] (11.15,14.25) circle[radius=1.9pt];\node[text=deep] at (11.15,5) {3};
\fill[flpine] (17.8,19.5) circle[radius=1.9pt];\node[text=deep] at (17.8,5) {4};
\fill[flpine] (24.45,24.75) circle[radius=1.9pt];\node[text=deep] at (24.45,5) {5};
\fill[flpine] (31.1,30.0) circle[radius=1.9pt];\node[text=deep] at (31.1,5) {6};
\fill[flpine] (37.75,35.25) circle[radius=1.9pt];\node[text=deep] at (37.75,5) {7};
\fill[flpine] (44.4,40.5) circle[radius=1.9pt];\node[text=deep] at (44.4,5) {8};
\node[anchor=east,text=flpine] at (33,39) {Exact depth};
\node[text=deep] at (24,0) {Number of long accounts $n$};
\node[anchor=west,text=deep] at (52,37) {$n=2$};
\fill[flfog] (61,38.05) rectangle (84.8,40.95);
\draw[flterra] (61,38.05) -- (61,40.95);
\node[anchor=west,text=flclay] at (86,39.5) {0 / 36};
\fill[flfog] (61,33.05) rectangle (84.8,35.95);
\draw[flplum!90] (61,33.05) -- (61,35.95);
\node[anchor=west,text=flplum] at (86,34.5) {0 / 36};
\node[anchor=west,text=deep] at (52,24) {$n=3$};
\fill[flfog] (61,25.05) rectangle (84.8,27.95);
\fill[flterra] (61,25.05) rectangle (72.9,27.95);
\node[anchor=west,text=flclay] at (86,26.5) {40 / 80};
\fill[flfog] (61,20.05) rectangle (84.8,22.95);
\draw[flplum!90] (61,20.05) -- (61,22.95);
\node[anchor=west,text=flplum] at (86,21.5) {0 / 80};
\node[anchor=west,text=deep] at (52,11) {$n=4$};
\fill[flfog] (61,12.05) rectangle (84.8,14.95);
\fill[flterra] (61,12.05) rectangle (75.756,14.95);
\node[anchor=west,text=flclay] at (86,13.5) {186 / 300};
\fill[flfog] (61,7.05) rectangle (84.8,9.95);
\fill[flplum!90] (61,7.05) rectangle (74.804,9.95);
\node[anchor=west,text=flplum] at (86,8.5) {174 / 300};
\fill[flterra] (60,-1) rectangle (61.55,1.2);\node[anchor=west,text=deep] at (62.6,0) {Ceiling 1};
\fill[flplum!90] (76,-1) rectangle (77.55,1.2);\node[anchor=west,text=deep] at (78.6,0) {Ceiling 2};
\end{tikzpicture}
\caption{\textbf{A larger market can rule out a false limit on disclosure.}
(a) Each green point is the depth of an optimal tree computed from
prices for every integer allocation of five shares. Dashed segments
show where the two capped rules stop increasing.
(b) The bars give the fraction of designs where each ceiling changes
the correct depth. Counts cover the full grid at each size, including
designs where the price question needs no inspection.}
\label{fig:scale}
\end{figure}

\begin{proposition}[Smallest separating market]\label{prop:scale}
For an integer $r\ge1$, the smallest number of long accounts needed
to distinguish $k_B$ from every $k_j$ with $1\le j\le r$ is $r+2$.
One depth observation at that size distinguishes all $r+1$ rules
from one another. No finite collection of markets identifies $k_B$
against all finite ceilings.
\end{proposition}
\begin{proof}
For $n\le r+1$, the public total gives $k_B\le n-1\le r$.
Thus $k_r$ agrees with $k_B$ regardless of the supply, short interest
or risk tolerances. Now take $n=r+2$, $Q=3$, $S=2$ and every $c_i=1$.
Answer zero to the first $r$ inspections of distinct accounts in
any order. The two remaining accounts can still hold $(5,0)$ or
$(3,2)$, which give opposite price decisions. One more inspection
suffices, so the depth is $r+1$. Each capped rule predicts its own
ceiling. Finally, any finite collection has a largest market size,
so some finite ceiling agrees with all its labels and fails on a
larger market.
\end{proof}

\textbf{What establishes the extrapolation?}
For each symmetric market with two through eight long accounts,
we enumerated every integer allocation of the same five shares.
We solved both equilibrium prices and then searched all inspection
orders, allowing each decision to depend on earlier replies.
The optimal depth grows from one to seven even though supply
and short interest never change (Figure~\ref{fig:scale}a).

Lean checks Proposition~\ref{prop:scale} for rational designs using
Theorem~\ref{thm:minimum}. We supplied the grammar and the general proof. The agent's contribution was
to select a formula and a market to test it. For any finite experiment, the
proposition constructs a rival that would have passed every test and
specifies where that rival fails.

\FloatBarrier

\newpage
\subsection{Query Efficiency on Financial Report Calculations}
\label{sec:programs}

The previous experiment asks which market separates two laws.
To isolate the cost of choosing tests among many alternatives, we
use FinQA, a dataset of questions about financial reports with
annotated calculations \citep{chen-etal-2021-finqa}. An annotation
lets us change the inputs and compute the answer to each proposed
test. These calculations are separate from the theory tasks in
\bench{}.

For example, an increase from $x$ to $y$ can be expressed as an
amount $y-x$ or a growth rate $(y-x)/x$. At $x=1$ the two coincide.
At $x=10$ and $y=20$, asking whether the result strictly exceeds one
distinguishes them. We hide the source calculation and measure how
many such questions an agent needs to predict all the comparisons
on a fixed panel. We do not score retrieval of facts from the report.

\subsubsection{A library derived from financial reports}

\textbf{Constructing the alternatives.}
Of 6,251 programs in the FinQA training split, 5,242 parse into
expressions with two distinct numerical facts. We use both orientations
of each expression, keeping repeated references linked. The initially
smaller fact defines slot $x$ and the larger defines $y$. The names
stay fixed when we change the inputs, even if $x$ becomes larger than
$y$. The same convention applies separately to each proposed program.
It lets us compare calculation rules even when a proposer retrieved
different numbers.

One test chooses $(x,y)\in\{0.5,1,2,10,100,1000\}^2$ and asks
whether the output strictly exceeds $0$, $0.01$, $1$ or $100$.
These include sign, fractional and percentage comparisons. We
remove training programs undefined on a test, leaving 5,225.
We merge equal 144-bit vectors, obtaining 124 distinct behaviors.
This is the resolution of the experiment. Two formulas can agree
on this panel and differ on another amount or threshold.

\textbf{What the agent sees.}
The agent knows the library and the tests. A proposed program, if
available, supplies one suggested behavior. The agent sees no source
formula, original answer or labels for unasked tests.
The evaluator executes the withheld annotation with exact arithmetic
to answer each question. These are simulated interventions. We do
not assume that a reader of the original financial statement could
answer every such question reliably.

\textbf{Public test programs and proposals.}
The two-fact subset of Section~\ref{sec:reports} contains 959 FinQA
programs and 607 TAT-QA programs. We retain all of them, including
behaviors missing from the library. The FinQA authors distribute
a file of 1,050 example predictions \citep{finqaExamples}.
It overlaps 880 of our 959 examples. We use each proposal as
distributed if it produces a two-fact behavior in the library.
The file documents a submission format and does not establish
which model produced it. We therefore assess the value of these
hints without attributing them to a particular model. There are
no hints for TAT-QA.

\textbf{One audit.}
The first FinQA test program subtracts 5,735 from 5,829. Its proposed
rule is $y-x$. With eight questions available, the agent first asks
if the result at $(10,1000)$ exceeds 100. Yes leaves 47 of 124
possibilities. At $(1,2)$ the result equals one, so a strict test
against one returns no and leaves seven. At $(0.5,2)$ the answer
to the same test is yes. Only one behavior survives. The other 141
responses now follow within the library. Committing to a maximum of
seven questions would have required five tests on this same proposal.

\subsubsection{A tradeoff between early answers and the worst case}

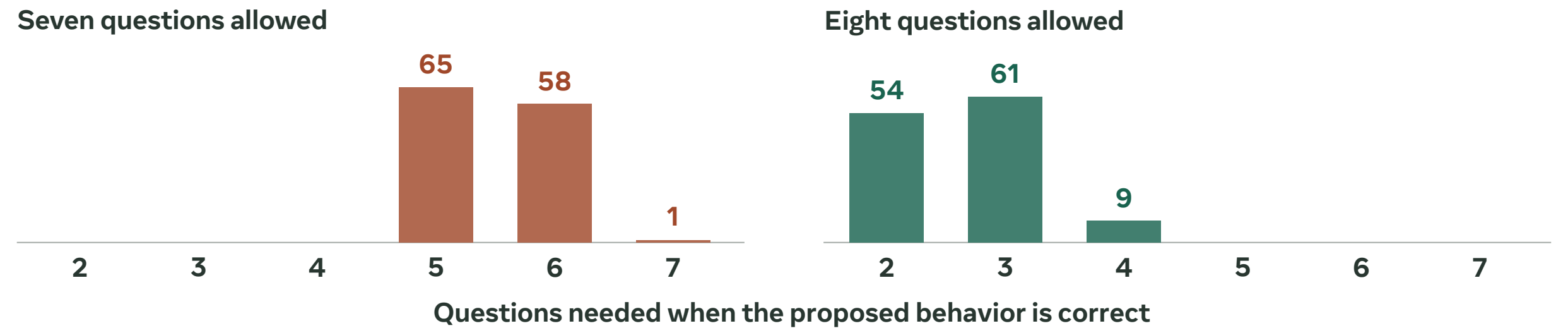
\begin{figure}[!htb]
\centering
\begin{tikzpicture}[x=.01\linewidth,y=1mm,every node/.style={font=\small\sffamily,inner sep=0pt}]
\path (0,0) rectangle (100,1);
\node[anchor=west,text=deep,font=\bfseries\sffamily\small] at (1,30) {Seven questions allowed};
\draw[deep!40] (1,7)--(47,7);
\node[text=deep] at (5.0,4.4) {2};
\node[text=deep] at (12.5,4.4) {3};
\node[text=deep] at (20.0,4.4) {4};
\fill[flclay!82] (25.15,7) rectangle (29.85,23.25);
\node[text=flclay,font=\small\bfseries\sffamily] at (27.5,25.7) {65};
\node[text=deep] at (27.5,4.4) {5};
\fill[flclay!82] (32.65,7) rectangle (37.35,21.5);
\node[text=flclay,font=\small\bfseries\sffamily] at (35.0,23.95) {58};
\node[text=deep] at (35.0,4.4) {6};
\fill[flclay!82] (40.15,7) rectangle (44.85,7.25);
\node[text=flclay,font=\small\bfseries\sffamily] at (42.5,9.7) {1};
\node[text=deep] at (42.5,4.4) {7};
\node[anchor=west,text=deep,font=\bfseries\sffamily\small] at (52,30) {Eight questions allowed};
\draw[deep!40] (52,7)--(98,7);
\fill[flpine!82] (53.65,7) rectangle (58.35,20.5);
\node[text=flpine,font=\small\bfseries\sffamily] at (56.0,22.95) {54};
\node[text=deep] at (56.0,4.4) {2};
\fill[flpine!82] (61.15,7) rectangle (65.85,22.25);
\node[text=flpine,font=\small\bfseries\sffamily] at (63.5,24.7) {61};
\node[text=deep] at (63.5,4.4) {3};
\fill[flpine!82] (68.65,7) rectangle (73.35,9.25);
\node[text=flpine,font=\small\bfseries\sffamily] at (71.0,11.7) {9};
\node[text=deep] at (71.0,4.4) {4};
\node[text=deep] at (78.5,4.4) {5};
\node[text=deep] at (86.0,4.4) {6};
\node[text=deep] at (93.5,4.4) {7};
\node[text=deep] at (50,-.6) {Questions needed when the proposed behavior is correct};
\end{tikzpicture}
\caption{\textbf{One extra question in reserve shortens every correct proposal path.}
Each panel counts the same 124 possible proposals once. At a deadline
of seven, even a correct proposal needs five to seven questions.
At eight, the longest correct path takes four. The two panels have
identical test menus and behaviors.}
\label{fig:depth}
\end{figure}

\textbf{First compare all possible pairs.}
Each of the 124 proposals is paired with every possible true
behavior, giving 15,376 tests of each policy. At least seven binary
questions are necessary in the worst case since $2^6<124$. Our trees
achieve seven for every proposal. At that deadline
\eqref{eq:leaf} also gives $k\ge5$ on the correct path. Exactly 65
proposals attain five. A further 58 require six questions and one
requires seven. The latter 59 cases illustrate the cost of restricting
the questions to available financial comparisons. Increasing the
deadline to eight reduces the corresponding optimal depths to
two, three and four on 54, 61 and nine proposals respectively
(Figure~\ref{fig:depth}). The Lean kernel checks all 248 trees,
including the answers on wrong branches.

\begin{table}[!htb]
\centering
\caption{\textbf{What does a prediction save?}
Late counts pairs exceeding the deadline among all 15,376 combinations.
Match is the mean path length across 124 correct proposals for
hint-aware policies. Right and Wrong are total queries on the 679
correct and 144 incorrect hints with supported targets. Total also
counts 129 supported targets without a usable hint and seven
unsupported ones. Exact and Held count full behaviors recovered
and answers withheld out of 959 FinQA programs. All rows make seven
errors outside the library.}
\label{tab:main}
\small
\setlength{\tabcolsep}{2.5pt}
\begin{tabular*}{\linewidth}{@{\extracolsep{\fill}}lrrrrrrr@{}}
\toprule
& \multicolumn{2}{c}{All pairs} & \multicolumn{5}{c}{FinQA test programs}\\
\cmidrule(lr){2-3}\cmidrule(lr){4-8}
Policy & Late & Match & Right & Wrong & Total & Exact & Held\\
\midrule
\multicolumn{8}{l}{\emph{At most 7 comparisons}}\\
Balanced, feasible & 0 & \textendash & 4,711 & 988 & 6,640 & 952 & 0 \\
Frequency, feasible & 0 & \textendash & 4,740 & 1,005 & 6,693 & 952 & 0 \\
Greedy, size check & 620 & 5.56 & 3,434 & 993 & 5,375 & 939 & 13 \\
Greedy, feasible & 0 & 5.74 & 3,497 & 993 & 5,431 & 952 & 0 \\
\textbf{Shortest feasible path} & 0 & 5.48 & 3,474 & 995 & 5,410 & 952 & 0 \\
\midrule
\multicolumn{8}{l}{\emph{At most 8 comparisons}}\\
Balanced, feasible & 0 & \textendash & 4,764 & 1,009 & 6,725 & 952 & 0 \\
Frequency, feasible & 0 & \textendash & 4,037 & 945 & 5,807 & 952 & 0 \\
Greedy, size check & 10 & 3.23 & 2,157 & 1,040 & 4,152 & 952 & 0 \\
Greedy, feasible & 0 & 3.23 & 2,157 & 1,040 & 4,152 & 952 & 0 \\
\textbf{Shortest feasible path} & 0 & 2.64 & 1,815 & 1,063 & 3,831 & 952 & 0 \\
\bottomrule
\end{tabular*}

\end{table}

\textbf{Matching the information and stopping rules.}
Balanced and Frequency minimize the larger branch by size and training
count, respectively. Both ignore hints. Greedy minimizes the size of
the predicted branch, preferring splits that leave enough bits to
encode either child (size check) or requiring a valid subtree on
both sides (feasible). The final row minimizes the entire predicted
path by~\eqref{eq:hint}. It shares feasible greedy's balanced fallback
when a hint fails. Each policy stops at a singleton or the deadline.

\textbf{What the full search buys.}
With seven questions, optimizing the complete path saves only 21
queries across 959 items relative to feasible greedy. With eight
it saves 321 (7.7\%), from 4,152 to 3,831, at identical coverage.
Correct proposals save 342 questions, while incorrect proposals
cost 23 more. The other cases save two. The reduction against Frequency is 34.0\%.
The size check ties feasible greedy here but misses ten deadlines
when we vary the proposal independently of the target.

\textbf{How much can a wrong library cost?}
We first ran the experiment on the 19 expression trees occurring
at least ten times in training. They yield 27 behaviors.
Here every correct proposal can be verified in exactly three questions
with five reserved for the worst case. Lean proves both lower bounds
and checks all 27 witnesses. But 39 FinQA and five TAT-QA programs
fall outside this smaller class. A singleton rule then gives 44
wrong releases. Expanding to every supported training expression
was a subsequent analysis. It reduces those errors to seven and two.
The unchanged larger library identifies 605 of 607 TAT-QA behaviors.
With no suggestions, the eight-question policy uses 4,252 comparisons
there, more than the frequency control's 3,847. This distinguishes
the value of an informative hint from the value of search alone.

\textbf{How much depends on the particular suggestions?}
These comparisons reuse programs and financial behaviors. At eight
questions, full search beats feasible greedy on 355 FinQA programs,
ties on 570 and loses on 34. Aggregating savings within each of
98 issuers gives 74 gains, 20 ties and four losses. Omitting any
one issuer leaves savings of 287 to 322 questions. The proposals
themselves matter more. Randomly reassigning the observed hints,
including missing ones, raises the exact expected total from 3,831
to 6,434.44, above the frequency control's 5,807. For each target we average over the observed distribution of hints.
\FloatBarrier

\subsubsection{Can the question alone supply a useful proposal?}
\label{sec:question-transfer}

The example predictions in Table~\ref{tab:main} have an unknown
generation process. We repeat the comparison with a reproducible
source of proposals on two public development splits. We fix the
124 behaviors, the two budgets and the query policies before
scoring this follow-up. The proposer sees only a question, with
digit strings replaced by a common token. It retrieves the closest
FinQA training question by cosine similarity of binary word and
adjacent word-pair features. We exclude exact normalized matches and, within
FinQA, all training questions from the same issuer. The library and
frequency control still use all training issuers. The nearest
neighbor supplies its annotated behavior. A second condition takes
the most frequent behavior among the first five, with ties broken by
retrieval order. For equal cosine scores, we prefer the earlier
training identifier in lexicographic order.

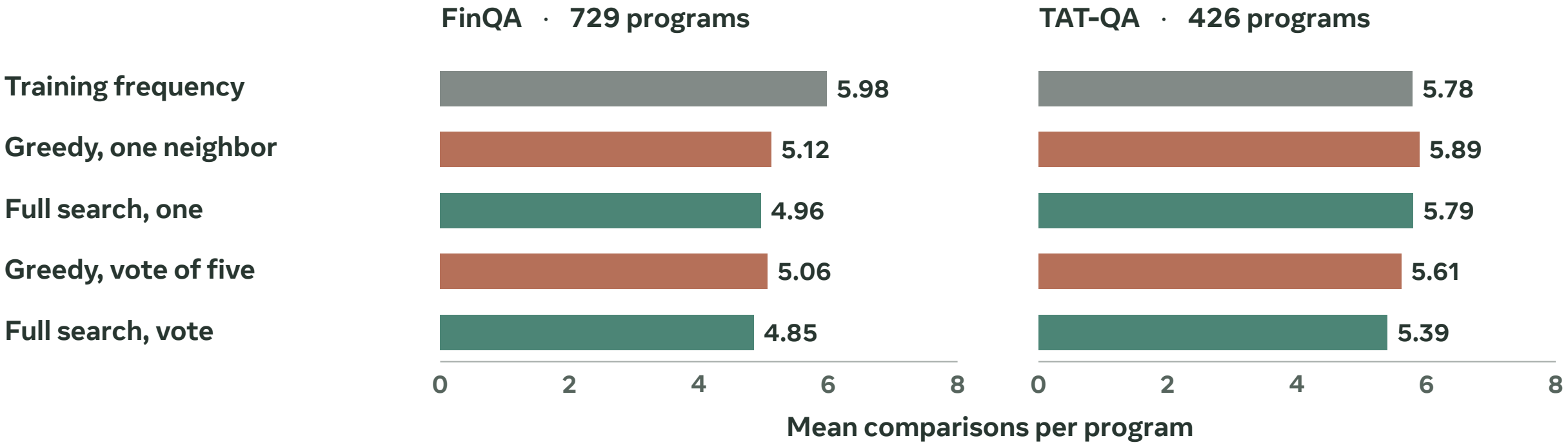
\begin{figure}[!htb]
\centering
\begin{tikzpicture}[x=.01\linewidth,y=1mm,every node/.style={font=\small\sffamily,inner sep=0pt}]
\path (0,0) rectangle (100,1);
\node[anchor=west,text=deep] at (0,31.0) {Training frequency};
\node[anchor=west,text=deep] at (0,24.75) {Greedy, one neighbor};
\node[anchor=west,text=deep] at (0,18.5) {Full search, one};
\node[anchor=west,text=deep] at (0,12.25) {Greedy, vote of five};
\node[anchor=west,text=deep] at (0,6.0) {Full search, vote};
\node[anchor=west,text=deep,font=\small\bfseries\sffamily] at (27,38) {FinQA \enspace $\cdot$ \enspace 729 programs};
\fill[deep!58] (27,29.2) rectangle (50.90672153635117,32.8);
\node[anchor=west,text=deep,font=\footnotesize\sffamily] at (51.45672153635117,31.0) {5.98};
\fill[flclay!78] (27,22.95) rectangle (47.471879286694104,26.55);
\node[anchor=west,text=deep,font=\footnotesize\sffamily] at (48.0218792866941,24.75) {5.12};
\fill[flpine!78] (27,16.7) rectangle (46.84636488340192,20.3);
\node[anchor=west,text=deep,font=\footnotesize\sffamily] at (47.396364883401915,18.5) {4.96};
\fill[flclay!78] (27,10.45) rectangle (47.24691358024691,14.05);
\node[anchor=west,text=deep,font=\footnotesize\sffamily] at (47.79691358024691,12.25) {5.06};
\fill[flpine!78] (27,4.2) rectangle (46.412894375857334,7.8);
\node[anchor=west,text=deep,font=\footnotesize\sffamily] at (46.96289437585733,6.0) {4.85};
\draw[deep!40] (27,3)--(59,3);
\node[text=flslate,font=\footnotesize\sffamily] at (27,.7) {0};
\node[text=flslate,font=\footnotesize\sffamily] at (35,.7) {2};
\node[text=flslate,font=\footnotesize\sffamily] at (43,.7) {4};
\node[text=flslate,font=\footnotesize\sffamily] at (51,.7) {6};
\node[text=flslate,font=\footnotesize\sffamily] at (59,.7) {8};
\node[anchor=west,text=deep,font=\small\bfseries\sffamily] at (64,38) {TAT-QA \enspace $\cdot$ \enspace 426 programs};
\fill[deep!58] (64,29.2) rectangle (87.12676056338029,32.8);
\node[anchor=west,text=deep,font=\footnotesize\sffamily] at (87.67676056338028,31.0) {5.78};
\fill[flclay!78] (64,22.95) rectangle (87.54929577464789,26.55);
\node[anchor=west,text=deep,font=\footnotesize\sffamily] at (88.09929577464789,24.75) {5.89};
\fill[flpine!78] (64,16.7) rectangle (87.17370892018779,20.3);
\node[anchor=west,text=deep,font=\footnotesize\sffamily] at (87.72370892018779,18.5) {5.79};
\fill[flclay!78] (64,10.45) rectangle (86.4319248826291,14.05);
\node[anchor=west,text=deep,font=\footnotesize\sffamily] at (86.9819248826291,12.25) {5.61};
\fill[flpine!78] (64,4.2) rectangle (85.5774647887324,7.8);
\node[anchor=west,text=deep,font=\footnotesize\sffamily] at (86.1274647887324,6.0) {5.39};
\draw[deep!40] (64,3)--(96,3);
\node[text=flslate,font=\footnotesize\sffamily] at (64,.7) {0};
\node[text=flslate,font=\footnotesize\sffamily] at (72,.7) {2};
\node[text=flslate,font=\footnotesize\sffamily] at (80,.7) {4};
\node[text=flslate,font=\footnotesize\sffamily] at (88,.7) {6};
\node[text=flslate,font=\footnotesize\sffamily] at (96,.7) {8};
\node[text=deep] at (61,-4) {Mean comparisons per program};
\end{tikzpicture}
\caption{\textbf{The usefulness of a hint changes across collections.}
The same FinQA training index supplies both panels. The horizontal
scale runs from zero to the common eight-question deadline. The two
policies within a pair receive the same hint. All five rows recover
726 of 729 FinQA behaviors and all 426 in this TAT-QA subset.
The three other FinQA behaviors lie outside the library.}
\label{fig:questions}
\end{figure}

\textbf{Different samples, fixed test menu.}
Of 883 FinQA development programs we exclude 36 table operations
or powers, 114 outside the two-fact restriction, one undefined
under reassignment and three undefined on a test. The 729 remaining
programs come from 97 issuers. TAT-QA development provides derivations
without the test split's separate fact and constant annotations.
We therefore require two distinct literals in the written expression,
both present in its table, and exclude likely constants. Of 718
arithmetic derivations, we exclude 16 by syntax, 195 by arity, 28
for possible constants and 53 for unmatched table values.
We treat absolute values in $\{0,1,2,3,4,5,10,100,1000\}$ as
potential constants and discard the entire expression if any occurs. The remaining
426 come from 227 tables. We use the written units before any display
conversion. This more restrictive selection precludes a direct
comparison of error rates across collections.

\textbf{When a proposal is worth using.}
The nearest neighbor is correct on 385 of 729 FinQA questions.
At eight queries, full search uses 3,617 comparisons to feasible
greedy's 3,731. On TAT-QA only 162 of 426 hints are correct.
The corresponding totals are 2,468 and 2,508. Frequency alone uses
2,463, five fewer than full search. Voting improves the number of
correct hints to 406 and 195, respectively. With these hints full
search uses 3,538 and 2,298 comparisons. At a deadline of seven the
advantage over feasible greedy with one neighbor falls to four
questions on FinQA and zero on TAT-QA. The change in deadline matters
even with a different proposer. The evaluator still obtains replies
from the source computation. The question alone would not supply
that feedback.

\textbf{Where does the transfer gain come from?}
On the 162 correct TAT-QA hints, full search saves 134 comparisons
against feasible greedy. On the other 264 it spends 94 more.
Aggregating by source table, full search uses fewer questions on
88 tables, the same number on 80 and more on 59. Across FinQA
issuers the corresponding counts are 51, 32 and 14. These splits
share the training index and many calculation patterns. They test
sensitivity to the source of a proposal, with no assumption of
independent replication at the question level.
\FloatBarrier

\subsection{Choosing Which Evidence to Collect}
\label{sec:panel}

\textbf{A payment date can matter twice.}
Consider a bond with two payments of present values $x$ and $y$ at
dates 1 and $z$. Does its duration exceed two years? If every bond
available for testing pays at dates 1 and 3, a rule that substitutes
3 for the second date will always pass. To expose the substitution
we need a different bond. To apply the corrected rule to a new bond
we also need to know when it pays. We test whether one procedure can
recognize both requirements without being told which restriction is
active.

\subsubsection{What can a market experiment identify?}
\label{sec:identification}

In the forward example the agent can design a market with a specific
fee. A trading system that later applies the rule might see only an
indicator that the fee lies below a threshold. These are separate
information restrictions. We now allow both to vary.

Let $H$ index the candidate laws still consistent with all observed
labels. Each law $Y_h\colon\mathcal M\to\{0,1\}$ answers the same
economic question on a fully specified market. The agent may obtain
labels on a panel $P\subseteq\mathcal M$. At prediction time it sees
only a record $\rho(x)$ of the new market $x$. A panel can include
markets the agent has yet to query. A record can omit information the
agent used to design an experiment.

\begin{theorem}[Identification from a panel and a record]\label{thm:identify}
There exists a single function $g$ such that
\[
 g(Y_h|_P,\rho(x))=Y_h(x)
 \qquad\text{for every }h\in H,\ x\in\mathcal M
\]
if and only if both conditions hold.
\begin{enumerate}
\item \textbf{Record sufficiency.} For every $h$ and all $x,x'$,
$\rho(x)=\rho(x')$ implies $Y_h(x)=Y_h(x')$.
\item \textbf{Panel separation.} For all $h,h'$,
$Y_h|_P=Y_{h'}|_P$ implies $Y_h=Y_{h'}$ on $\mathcal M$.
\end{enumerate}
\end{theorem}
\begin{proof}
Hold the law fixed and vary the market while preserving its record.
Both inputs of $g$ stay the same, proving the first condition.
Hold the market fixed and vary the law while preserving all answers
on the panel. This proves the second condition.

Conversely, given panel labels $b$ and a record $r$, output one if
some $h'$ and $x'$ satisfy $Y_{h'}|_P=b$, $\rho(x')=r$ and
$Y_{h'}(x')=1$. Otherwise output zero. If the true answer is one,
the actual law and market witness this test. Any positive witness
must agree with the actual law everywhere by panel separation and
with its answer at the actual market by record sufficiency.
\end{proof}

\textbf{Which failure calls for which intervention?}
A pair of observed markets with equal records and opposite labels
rules out every predictor on that record. More labels may expose
further conflicts, but the first one already justifies changing the
record. A collision predicted by only one candidate is weaker evidence.
The agent can ask for its endpoints. If the outcomes agree, the
candidate itself may be eliminated. Conversely, two distinct laws
that agree on the entire panel cannot be separated by any sequence
of queries inside it. The agent must expand the panel, justify a
restriction on the laws, or report the ambiguity.

\textbf{From possibility to a decision.}
Lean checks \code{identified\_iff} in \code{Observation.lean} for
arbitrary types of markets and records. The result is a factorization
criterion. It assumes the truth lies among the candidates and grants
access to all panel labels. It says neither how many queries suffice
nor how to generate the candidates. In the forward model,
Theorem~\ref{thm:cells} supplies the economic argument that makes a
finite panel adequate. In Section~\ref{sec:primitive} the same test
exhibits a panel that is too small even with full records.

For a finite list of prediction vectors we implement the following
policy. Remove every vector that contradicts an observed label.
If none remains, report a contradiction. If labels conflict on a
record, request a field that separates the pair. Otherwise, while
distinct vectors remain, choose a market that splits their predictions
as evenly as possible, preferring disagreements inside the panel.
When one vector remains, check whether it is constant on each record.
Confirm any predicted collision by querying its missing endpoints
before opening a field. Release the vector only after it passes the
record test. Stop unresolved if the required observation is unavailable.
We test this policy and simpler alternatives below.

\subsubsection{One policy across four models}

We constructed four small models using catalogue sources that supplied
none of the 44 executable tasks. Each question compares a financial
margin with zero. The four candidate answers use the actual third
coordinate $z$ or a fixed reference $z_0$, and compare the resulting
margin with zero strictly or weakly. All four readings serve as targets
in turn. The papers motivate the quantities. We chose which assumptions to vary.

\begin{itemize}
\item \textbf{Equity at maturity} \citep{merton74}. Starting with firm
value $x$ and promised debt $y$, we add a senior resolution charge
$z$. The residual before limited liability is $x-y-z$, with $z_0=0$.
\item \textbf{Bond duration} \citep{macaulay38}. With the payments above,
the margin is $(x+zy)/(x+y)-2$, with $z_0=3$. Present values stay
fixed when we vary the payment date.
\item \textbf{Dividend valuation} \citep{gordon56}. Let $x$ be the
next dividend as a percentage of today's price, $y$ the discount
rate and $z$ the growth rate in the same units. The margin of the
implied value over price is $x/(y-z)-1$, with $z_0=0$ and $y>z$.
\item \textbf{Log growth} \citep{kelly56}. With win probability
$p=x/6$, stake fraction $a=y/6$ and net odds $z$, the derivative
of expected log wealth with respect to the stake is
$pz/(1+az)-(1-p)/(1-a)$. Here $z_0=1$.
\end{itemize}

All grids use $x=1,\ldots,5$ and $z=z_0,z_0+1,z_0+2$. We use
$y=1,\ldots,5$ except for dividend valuation, where $y=3,\ldots,6$.
The four grids contain 285 markets. For each target the initial panel
contains either the entire grid or only markets with $z=z_0$.
The permitted record for prediction is either $(x,y,z)$ or $(x,y)$.
This yields $4\times4\times2\times2=64$ settings. In each setting we
shuffle rows ten times and reveal the first four labels inside the
panel. The 640 runs measure sensitivity to row order on these
constructed models. We report them separately from benchmark scores.

\textbf{Information and stopping.}
The agent sees anonymous candidate prediction vectors on the design
grid, the panel membership of each row, the permitted records and the
four labels. It receives neither a model name nor the target index.
It can ask for at most four further labels. An outside label counts
both as a query and as a use of a market outside the original panel.
Opening a field makes $z$ available for all future predictions.
A release requires a single surviving prediction vector and a
well-defined answer for each permitted record. The evaluator compares
this answer with every target label, including those the agent never
requested.

\textbf{One trace.}
For duration with seed zero, the initial bonds have $(x,y)$ equal
to $(5,5),(5,2),(5,4),(5,3)$ and all have $z=3$. All four answers
are negative. The first excludes the weak comparisons because its
duration is exactly two. The two strict rules agree on the entire
panel. The agent tests $(4,3,4)$ and then asks about $(4,3,3)$.
The actual durations are
\[
 \frac{4+4\cdot3}{4+3}=\frac{16}{7}>2
 \qquad\text{and}\qquad
 \frac{4+3\cdot3}{4+3}=\frac{13}{7}<2.
\]
The first answer rules out the fixed date. The second contributes
nothing to choosing between rules, since all four already predict it.
Its value is to certify a collision on the record $(4,3)$ using two
observed labels. The agent now requests the payment date.

\subsubsection{How much evidence is necessary?}

\textbf{Two lower bounds.}
On each restricted panel the fixed and varying readings of $z$
agree for every market when both use the same comparison at zero. They disagree somewhere on the full
grid. Thus each of the 320 restricted runs needs at least one outside
label to identify its target. In 160 runs the true rule varies
within at least one group sharing $(x,y)$ and the prediction record
omits $z$. Every exact predictor in these runs needs the third field.
The requirements overlap in 80 runs. Of the other 240 runs requiring
neither change, 75 already identify the target and 165 need further
labels inside the panel. These counts follow from the design and the
realized starting observations. The selector never sees them.

\begin{figure}[!htb]
\centering
\resizebox{\linewidth}{!}{
\begin{tikzpicture}[x=1pt,y=1pt,every node/.style={inner sep=0pt,text=deep,font=\footnotesize}]
\node[anchor=west] at (0,157) {\textbf{Policy}};
\node[anchor=west] at (103,157) {\textbf{Exact identifications}};
\node[anchor=west] at (268,157) {\textbf{Fields opened}};
\node[anchor=west] at (371,157) {\textbf{Outside labels}};
\fill[flpine,rounded corners=.6pt] (103,138.5) rectangle ++(10.000,7);
\node[anchor=west] at (117,142) {By 2 labels};
\fill[flsage,rounded corners=.6pt] (176,138.5) rectangle ++(10.000,7);
\node[anchor=west] at (190,142) {By 4 labels};
\node[anchor=west] at (268,142) {Out of 320};
\node[anchor=west] at (371,142) {Across 640 runs};
\node[anchor=west] at (0,122) {\textbf{Panel first}};
\fill[flfog,rounded corners=.6pt] (103,117.5) rectangle ++(111.000,9);
\fill[flfog,rounded corners=.6pt] (268,117.5) rectangle ++(65.000,9);
\fill[flfog,rounded corners=.6pt] (371,117.5) rectangle ++(71.000,9);
\fill[flsage,rounded corners=.6pt] (103,117.5) rectangle ++(111.000,9);
\fill[flpine,rounded corners=.6pt] (103,117.5) rectangle ++(103.022,9);
\node[anchor=west] at (220,122) {640};
\fill[flmauve,rounded corners=.6pt] (268,117.5) rectangle ++(32.500,9);
\node[anchor=west] at (338,122) {160};
\fill[flterra,rounded corners=.6pt] (371,117.5) rectangle ++(22.720,9);
\node[anchor=west] at (447,122) {320};
\node[anchor=west] at (0,103) {First split};
\fill[flfog,rounded corners=.6pt] (103,98.5) rectangle ++(111.000,9);
\fill[flfog,rounded corners=.6pt] (268,98.5) rectangle ++(65.000,9);
\fill[flfog,rounded corners=.6pt] (371,98.5) rectangle ++(71.000,9);
\fill[flsage,rounded corners=.6pt] (103,98.5) rectangle ++(111.000,9);
\fill[flpine,rounded corners=.6pt] (103,98.5) rectangle ++(100.767,9);
\node[anchor=west] at (220,103) {640};
\fill[flmauve,rounded corners=.6pt] (268,98.5) rectangle ++(32.500,9);
\node[anchor=west] at (338,103) {160};
\fill[flterra,rounded corners=.6pt] (371,98.5) rectangle ++(22.720,9);
\node[anchor=west] at (447,103) {320};
\node[anchor=west] at (0,84) {Global split};
\fill[flfog,rounded corners=.6pt] (103,79.5) rectangle ++(111.000,9);
\fill[flfog,rounded corners=.6pt] (268,79.5) rectangle ++(65.000,9);
\fill[flfog,rounded corners=.6pt] (371,79.5) rectangle ++(71.000,9);
\fill[flsage,rounded corners=.6pt] (103,79.5) rectangle ++(111.000,9);
\fill[flpine,rounded corners=.6pt] (103,79.5) rectangle ++(103.369,9);
\node[anchor=west] at (220,84) {640};
\fill[flmauve,rounded corners=.6pt] (268,79.5) rectangle ++(32.500,9);
\node[anchor=west] at (338,84) {160};
\fill[flterra,rounded corners=.6pt] (371,79.5) rectangle ++(28.684,9);
\node[anchor=west] at (447,84) {404};
\node[anchor=west] at (0,65) {Full record};
\fill[flfog,rounded corners=.6pt] (103,60.5) rectangle ++(111.000,9);
\fill[flfog,rounded corners=.6pt] (268,60.5) rectangle ++(65.000,9);
\fill[flfog,rounded corners=.6pt] (371,60.5) rectangle ++(71.000,9);
\fill[flsage,rounded corners=.6pt] (103,60.5) rectangle ++(111.000,9);
\fill[flpine,rounded corners=.6pt] (103,60.5) rectangle ++(111.000,9);
\node[anchor=west] at (220,65) {640};
\fill[flmauve,rounded corners=.6pt] (268,60.5) rectangle ++(65.000,9);
\node[anchor=west] at (338,65) {320};
\fill[flterra,rounded corners=.6pt] (371,60.5) rectangle ++(22.720,9);
\node[anchor=west] at (447,65) {320};
\node[anchor=west] at (0,46) {Uniform};
\fill[flfog,rounded corners=.6pt] (103,41.5) rectangle ++(111.000,9);
\fill[flfog,rounded corners=.6pt] (268,41.5) rectangle ++(65.000,9);
\fill[flfog,rounded corners=.6pt] (371,41.5) rectangle ++(71.000,9);
\fill[flsage,rounded corners=.6pt] (103,41.5) rectangle ++(66.253,9);
\fill[flpine,rounded corners=.6pt] (103,41.5) rectangle ++(38.503,9);
\node[anchor=west] at (220,46) {382};
\fill[flmauve,rounded corners=.6pt] (268,41.5) rectangle ++(19.094,9);
\node[anchor=west] at (338,46) {94};
\fill[flterra,rounded corners=.6pt] (371,41.5) rectangle ++(67.734,9);
\node[anchor=west] at (447,46) {954};
\node[anchor=west] at (0,27) {Fixed record};
\fill[flfog,rounded corners=.6pt] (103,22.5) rectangle ++(111.000,9);
\fill[flfog,rounded corners=.6pt] (268,22.5) rectangle ++(65.000,9);
\fill[flfog,rounded corners=.6pt] (371,22.5) rectangle ++(71.000,9);
\fill[flsage,rounded corners=.6pt] (103,22.5) rectangle ++(83.250,9);
\fill[flpine,rounded corners=.6pt] (103,22.5) rectangle ++(83.250,9);
\node[anchor=west] at (220,27) {480};
\node[anchor=west] at (338,27) {0};
\fill[flterra,rounded corners=.6pt] (371,22.5) rectangle ++(22.720,9);
\node[anchor=west] at (447,27) {320};
\node[anchor=west] at (0,8) {Fixed panel};
\fill[flfog,rounded corners=.6pt] (103,3.5) rectangle ++(111.000,9);
\fill[flfog,rounded corners=.6pt] (268,3.5) rectangle ++(65.000,9);
\fill[flfog,rounded corners=.6pt] (371,3.5) rectangle ++(71.000,9);
\fill[flsage,rounded corners=.6pt] (103,3.5) rectangle ++(55.500,9);
\fill[flpine,rounded corners=.6pt] (103,3.5) rectangle ++(51.337,9);
\node[anchor=west] at (220,8) {320};
\fill[flmauve,rounded corners=.6pt] (268,3.5) rectangle ++(16.250,9);
\node[anchor=west] at (338,8) {80};
\node[anchor=west] at (447,8) {0};
\end{tikzpicture}}
\caption{\textbf{Evidence required to identify a rule.}
In the first column of bars, the darker part counts correct releases
within two queries and the full bar within four. The numbers give
four-query totals out of 640. The other bars count newly opened
fields and outside labels through stopping. A procedure that leaves
cases unresolved can spend less. Compare costs at equal coverage.}
\label{fig:panel}
\end{figure}
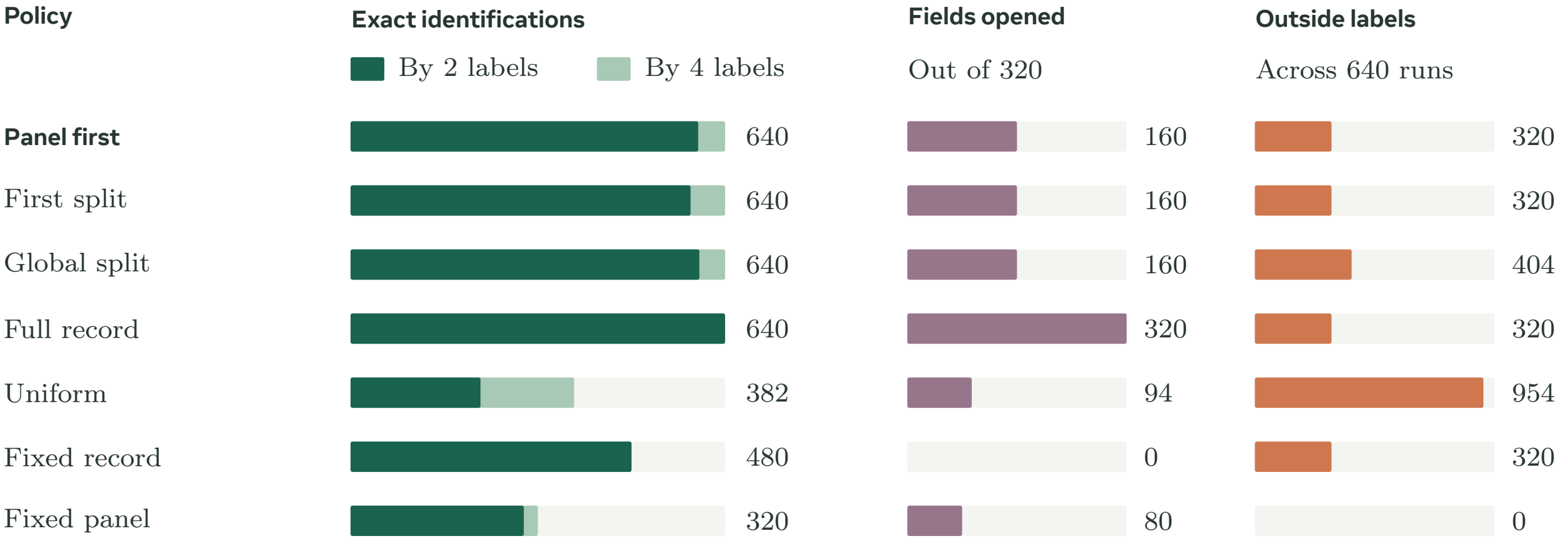

\textbf{How the policy compares.}
The panel-first procedure of Section~\ref{sec:identification}
achieves both lower bounds. It identifies 76, 342, 594 and 640
targets with zero through three additional labels. One of the 76
initial releases requires opening a field after an observed collision.
Simply taking the first disagreement in the same panel order also
reaches both bounds and identifies all targets, five of them only
with the fourth query. Balancing reduces the total labels from 917
to 908. A global split that ignores panel priority uses 906 labels
but asks for 404 outside the panel. Opening every field at the start
saves 138 labels at the price of 160 extra field openings.
No single policy dominates on all resources (Figure~\ref{fig:panel}).

While several candidates survive, the uniform control takes the next
unlabeled market in shuffled order, regardless of panel membership.
It identifies 382 targets. Fixing the record caps exact recovery at
480 and fixing the panel caps it at 320. Both restricted policies
attain their respective ceilings. All policies that require a
collision to open a field use the same confirmation rule. They prefer
pairs with fewer missing labels, then fewer missing labels outside
the panel, breaking ties by row order.

\textbf{What if the correct explanation is absent?}
In a post hoc test we remove the correct vector before each run and
keep its answers unchanged. The same policy detects a contradiction
in 223 runs and releases a wrong rule in 417. In the duration trace,
only the strict fixed-date rule now survives the initial observations.
It is a valid function of $(x,y)$, so the agent immediately releases
it and never tests a later payment. Of the 417 errors, 311 change only
the treatment of $z$, 79 change only the comparison at zero and 27
change both.

\textbf{Would a few independent tests catch these errors?}
Suppose we spend every unused query on a uniform sample without
replacement from the remaining grid. A wrong rule with $e$ errors
among $u$ unseen rows passes all $b$ checks with probability
$\binom{u-e}{b}/\binom{u}{b}$. Summing these probabilities gives
an expected 223.48 wrong releases still undetected, out of 417.
This is an exact expectation under the sampling rule, rounded to
two decimals. The 223 contradictions above are observed outcomes
of the original search. An exhaustive check against the financial
model would reject all 417 wrong rules.

\textbf{Verification scope.}
Lean evaluates the four margins by integer comparisons after clearing
positive denominators. The resulting 1,140 labels match an independent
rational computation. Lean also checks constancy on triples,
agreement on the reference slices, disagreement on the full grids
and separation from every rival for 669 distinct combinations of
model, released target and observed row set. These checks certify
finite comparisons. The researchers selected the sources, designed
the alternative readings and supplied the simulator. The experiment
tests selection of evidence given those inputs.
\FloatBarrier

\subsubsection{Checking an answer outside the proposal list}
\label{sec:affine}

What should the agent trust if the list itself can be wrong?
We separate a small list $P_0$ of proposed label vectors from a
structural assumption used to check a decision. On a finite panel
of $N$ markets, each market $i$ has two financial scores $a_i,b_i$.
An unknown common intensity $\lambda$ interpolates between the two
regimes. A common cutoff $t$ is also unknown. The admissible labels are
\begin{equation}
 s_i(\lambda)=(1-\lambda)a_i+\lambda b_i,\qquad
 y_i=\ind\{s_i(\lambda)>t\},\qquad 0\le\lambda\le1 .
 \label{eq:affine}
\end{equation}
For example, an equity holder can bear part of a senior charge.
The scores are the residual value before and after the entire charge.
On a finite panel weak thresholds also have this representation,
since a cutoff can move just below a tied group. The researcher
specifies the endpoint scores. The agent receives the induced orders
and the proposals, with no marked cutoff. It can use a proposal to
choose a test. It must justify a release against every permitted cut.

\begin{theorem}[Local evidence for an unobserved decision]
\label{thm:three}
Suppose the observed labels admit at least one explanation
in~\eqref{eq:affine}. If they determine the answer at a new market,
at most three of those observations already determine that answer.
\end{theorem}
\begin{proof}
Append the opposite answer to the observations. For a fixed
$\lambda$ a common cutoff exists exactly when every positive
score strictly exceeds every negative score. With both labels
present, choose the largest negative score as the cutoff.
With one label present, a constant answer is feasible.
Thus each positive--negative pair $i,j$ imposes one interval
constraint on $[0,1]$,
\[
     (1-\lambda)(a_i-a_j)+\lambda(b_i-b_j)>0.
\]
If one interval is empty it refutes the extension alone.
Otherwise infeasibility requires a lower and an upper limit
that cannot both hold. The two comparisons attaining them suffice,
including equality at an excluded endpoint. At least one of these
comparisons must involve the new market, since the original
observations are feasible. At most three observed markets remain.
\end{proof}

\textbf{A certificate the kernel can check.}
Let $d=(a_i-a_j,b_i-b_j)$ and $e$ be the difference vectors of
the conflicting pairs. A nonnegative weight $w$ with both components
of $d+we$ nonpositive proves inconsistency. Interpolation preserves
these two inequalities, whereas both comparisons being strict
would make their weighted sum positive. One impossible comparison
uses $w=0$. For opposing limits, order the pairs so $d$ imposes the
lower bound and choose $w=-d_1/e_1$. Here $e_1>0$ and the
inconsistent bounds give $d_2+we_2\le0$.
Lean proves this implication for all rational intensities and cutoffs.
The interval argument above justifies existence. The bound concerns
the size of a proof for one label after the search. Finding the
relevant observations may take many more than three queries.

\textbf{Generating the alternatives.}
We compute all crossings of the $N$ affine scores in $(0,1)$,
sort them and evaluate one midpoint in each open interval.
At that order, assign one to each possible upper segment, keeping
ties intact. A labeling attained exactly at a crossing also occurs
arbitrarily close to it. Every positive--negative difference is
strict there and the grid is finite. The same argument covers
the endpoints. Taking the union of the resulting vectors and
removing duplicates therefore covers the continuum. This requires
at most $1+\binom{N}{2}$ orders and $N+1$ cuts per order before
deduplication. It is practical for the small panels studied here.

\textbf{How proposals affect queries.}
After removing inconsistent cuts let $V$ be the distinct remaining
vectors and $P=P_0\cap V$. At market $i$, write $v_b$ and $p_b$ for
the counts in $V$ and $P$ predicting $b$. A balanced split maximizes
$\min(v_0,v_1)$. A proposal-guided split maximizes, in lexicographic order,
\[
 \big(\min(p_0,p_1),\quad p_1v_0+p_0v_1,\quad\min(v_0,v_1)\big).
\]
The first term separates plausible proposals. The second counts the
alternatives eliminated across the proposed replies. The third reduces
to balanced search when all proposals have failed. Both methods
break ties by the same shuffled order, reject an empty $V$ and
withhold an answer if the budget expires during disagreement.
A singleton $V$ still has to pass the record test in
Section~\ref{sec:identification}. Section~\ref{sec:check-proposals}
compares the methods when a proposal is correct, all are wrong,
and the structural assumption itself fails.

\subsubsection{Can the agent recover an omitted rule?}
\label{sec:check-proposals}

The 417 errors arise because removing the correct proposal removes
the only way to express the answer. To separate this effect from
query selection we repeat each of the 640 trials four times. We
omit a different proposal each time. The agent always sees three
proposals and the same four initial observations. The correct rule
is present in 1,920 runs and missing in 640. We report them separately.
The repetitions share the original 64 designs. A success requires
a correct decision on \emph{every} market and a sufficient record
for making those decisions.

\textbf{Which extra structure is available?}
First we supply two weak orders of the markets, ranked by the
margin at $z_0$ and by the margin at $z$. We allow any upper
segment of either order. This gives 20, 57, 36 and 80 distinct
cuts for equity, duration, dividend valuation and log growth.
It makes no reference to a special cutoff at zero. An order is
informative even when the corresponding proposal is wrong.
For example, if a bond with a later payment falls below the
duration cutoff, every lower-ranked bond must also fall below it.

Table~\ref{tab:orders} in \appref{app:program-replay} reports every
policy, including contradictions and unresolved searches.

\textbf{Matching information and cost.}
The fit-only baseline is the original selector. The remaining policies
receive the same orders for each comparison and use the same stopping
rule. Uniform samples without replacement. First takes the first
unresolved cut disagreement. Proposals first prioritizes a disagreement
between live proposals, then defaults to First. Balanced and Guided
use the objectives in Section~\ref{sec:affine}. We permit all policies
to query outside the initial panel, counting each such query once.
The order-based policies can also query an outside market when the
initial panel still has disagreements. The fit-only baseline prefers
the panel. Consequently its comparison with the order-based rows
measures a change of method and information. The within-block contrasts
isolate query choice.

\textbf{The cost of a bad hint.}
With two orders and four queries, guidance adds 413 exact recoveries
when the target is proposed, but costs 39 when it is absent.
On the latter runs, guidance uses 646 outside labels and balanced
search uses 760. Neither policy releases a wrong answer under these
assumptions. This safety follows from including the truth among the
cuts. Coverage at fixed cost distinguishes the policies.

\subsubsection{When the family used for verification is wrong}
\label{sec:intensity}

A policy change may be implemented only partially. Consider the
intermediate coordinate $(z+z_0)/2$. Of eight strict and weak
targets across the four models, seven fall outside both endpoint
orders. We run these seven targets with all four omissions, both
panel choices, both record choices and ten shuffles. The eighth
is already an endpoint cut. Even with a proof for every release
relative to the supplied orders, the agent can be wrong about
the economic question.

\begin{figure}[!htb]
\centering
\begin{tikzpicture}[x=.01\linewidth,y=1mm,every node/.style={font=\small\sffamily,inner sep=0pt}]
\path (0,0) rectangle (100,1);
\fill[flpine] (1,33) rectangle (2.55,35.2);\node[anchor=west,text=deep] at (3.6,34) {Correct};
\fill[flpeach] (26,33) rectangle (27.55,35.2);\node[anchor=west,text=deep] at (28.6,34) {Wrong};
\fill[flmauve!58] (50,33) rectangle (51.55,35.2);\node[anchor=west,text=deep] at (52.6,34) {Withheld or rejected};
\node[anchor=west,text=deep] at (1,25) {Endpoints only, 4};
\fill[flpeach] (26.150,21.3) rectangle (81.158,28.7);
\node[text=deep] at (53.654,25) {\textbf{953}};
\fill[flmauve!58] (81.458,21.3) rectangle (90.850,28.7);
\node[text=deep] at (86.154,25) {\textbf{167}};
\node[anchor=west,text=deep] at (1,15) {Continuous, 4};
\fill[flpine] (26.150,11.3) rectangle (61.600,18.7);
\node[text=white] at (43.875,15) {\textbf{616}};
\fill[flmauve!58] (61.900,11.3) rectangle (90.850,18.7);
\node[text=deep] at (76.375,15) {\textbf{504}};
\node[anchor=west,text=deep] at (1,5) {Continuous, 8};
\fill[flpine] (26.150,1.2999999999999998) rectangle (89.805,8.7);
\node[text=white] at (57.978,5) {\textbf{1,102}};
\fill[flmauve!58] (90.105,1.2999999999999998) rectangle (90.850,8.7);
\node[text=deep] at (94.500,5) {\textbf{18}};
\end{tikzpicture}
\caption{\textbf{Extra scrutiny within the wrong family can still fail.}
Each row covers the same 1,120 runs with half exposure and three
endpoint proposals. With four queries the endpoint orders alone
exclude the true rule and permit 953 wrong releases. Under the
continuous family, guided search resolves 616 cases with four
queries and 1,102 with eight. The remaining 18 take a ninth query.}
\label{fig:orderstress}
\end{figure}
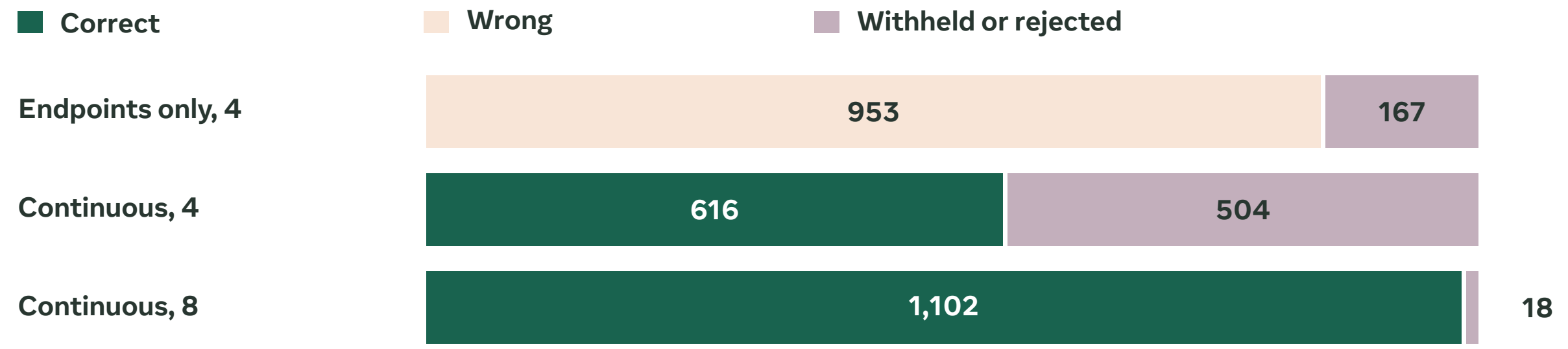

\textbf{Allowing any exposure.}
After this stress test we let $z_\lambda=z_0+\lambda(z-z_0)$.
Use scores $x-y-z_\lambda$ for equity and
$(x+z_\lambda y)/(x+y)-2$ for duration.
For dividends and stakes we clear positive denominators and use
$x-y+z_\lambda$ and $(x-y)z_\lambda-(6-x)$ respectively.
These transformations preserve the decision at zero. A free cutoff
in the transformed units is a modeling choice and can change
the ordering away from zero. We therefore treat the continuous
model as a separate prior. The four designs yield 2, 81, 2 and 7
open intervals of intensities and 36, 275, 32 and 92 distinct cuts.
The selector receives these orders without the correct intensity,
cutoff or target vector.

\textbf{How much do the proposed rules help?}
At four queries the continuous model makes the choice especially
consequential. Guidance recovers 1,860 of 1,920 proposed targets,
against 1,158 for balanced search. With the target missing the
counts are 313 and 386 of 640. The 313 successes comprise
120 equity, 20 duration, 134 dividend and 39 stake trials out of
160 each. At eight queries balanced search covers all 640 omitted
targets, spending 2,665 additional labels. Guidance covers 636
with 2,945 labels. When a correct proposal is present both cover
all 1,920 at eight, but guidance uses 4,820 labels to balanced
search's 7,995. An agent expecting substantial proposal error has
a concrete reason to favor balanced search.

\textbf{Testing other cutoffs.}
We remove the constant vectors and all endpoint and half-exposure
targets from the 435 cuts. We then test each of the other 403
distinct model--cut combinations once with no proposals, a complete
record, an unrestricted panel and the order at seed zero.
Balanced search finds 98 at four queries and all 403 at eight,
compared with 73 and 271 for First. This exhausts the other
cuts on the chosen grids. It does not sample new economic models.

\textbf{Independent verification.}
Across the 4,083 completed guided searches in the continuous model,
including the no-hint control, we recover 2,109 distinct sets of
labeled observations within model. A separate rational solver constructs
a feasible intensity and cutoff for each of the 435 possible vectors.
For each unobserved row of each distinct transcript it tries the
opposite label. Of 134,541 exclusions, 132,548 use one observed row,
1,842 use two and 151 use three. These are witness sizes found by
the solver, with no claim of minimality. Python checks membership of
the witnesses and their correspondence to the scores. Lean verifies
1,710 distinct numerical contradictions by the general implication
in Theorem~\ref{thm:three}. Alternative search, row selection and
the conversion from economic primitives to scores remain outside
this kernel check.
\FloatBarrier

\subsection{Statement Translation and Proof Search}
\label{sec:e1}
\subsubsection{When is a financial calculation invariant to lost links?}
\label{sec:reports}

We test the language on programs created independently of \fl{}.
FinQA provides a public test split with 1,147 programs
\citep{chen-etal-2021-finqa}. TAT-QA provides 1,663 public test
questions, including 699 arithmetic derivations \citep{zhu-etal-2021-tat}.
We start from the authors' computations, hide a specified relation,
and measure which results remain determined. No system here reads
the report and predicts a program. This intervention allows us to
hold the arithmetic and the retrieved numbers exactly fixed.

\textbf{One transformation across both collections.}
Keep the operators, fixed constants, intermediate references and
repeated uses of a fact. Replace distinct numerical facts by slots,
then supply their values as an unordered multiset. For example,
the first FinQA test item uses \code{subtract(5829,5735)} for a
revenue change. The transformed calculation is $x_1-x_2$ with
facts $\{5735,5829\}$. The two answers are $94$ and $-94$. The
original annotation can resolve the ambiguity. The agent cannot
see the binding until it asks.

We include total programs over two to six distinct fact values
expressible in the language of Section~\ref{sec:binding}. FinQA
contributes 1,051 programs across 99 issuer identifiers and TAT-QA
contributes 664 across 273 table identifiers. The filters use program
syntax, fact annotations and definedness under all permutations.
We retain a program regardless of whether its numerical result
agrees with the published answer. All original bindings reproduce
the numeric answers within the precision checks in
\appref{app:program-replay}.

\begin{figure}[!htb]
\centering
\begin{tikzpicture}[x=.01\linewidth,y=1mm,every node/.style={font=\small\sffamily,inner sep=0pt}]
\path (0,0) rectangle (100,1);
\fill[flpine] (1,24) rectangle (2.55,26.2);\node[anchor=west,text=deep] at (3.6,25) {Invariant};
\fill[flmauve!58] (23,24) rectangle (24.55,26.2);\node[anchor=west,text=deep] at (25.6,25) {Different answers, no sign reversal};
\fill[flpeach] (73,24) rectangle (74.55,26.2);\node[anchor=west,text=deep] at (75.6,25) {Both signs possible};
\node[anchor=west,text=deep] at (1,15) {\textbf{FinQA}};
\fill[flpine] (15.150,11.3) rectangle (28.029,18.7);
\node[text=white] at (21.589,15) {\textbf{171}};
\fill[flmauve!58] (28.329,11.3) rectangle (62.094,18.7);
\node[text=deep] at (45.211,15) {\textbf{442}};
\fill[flpeach] (62.394,11.3) rectangle (95.850,18.7);
\node[text=deep] at (79.122,15) {\textbf{438}};
\node[anchor=west,text=deep] at (1,5) {\textbf{TAT-QA}};
\fill[flpine] (15.150,1.2999999999999998) rectangle (31.806,8.7);
\node[text=white] at (23.478,5) {\textbf{139}};
\fill[flmauve!58] (32.106,1.2999999999999998) rectangle (41.687,8.7);
\node[text=deep] at (36.897,5) {\textbf{81}};
\fill[flpeach] (41.987,1.2999999999999998) rectangle (95.850,8.7);
\node[text=deep] at (68.919,5) {\textbf{444}};
\end{tikzpicture}
\caption{\textbf{A calculation can survive the loss of its operands' roles.}
Each bar covers all included programs in one collection. Invariant
programs give exactly the same rational value on every assignment.
A sign reversal requires both a strictly positive and a strictly
negative result. A change between zero and a positive value falls
in the middle segment.}
\label{fig:bindings}
\end{figure}
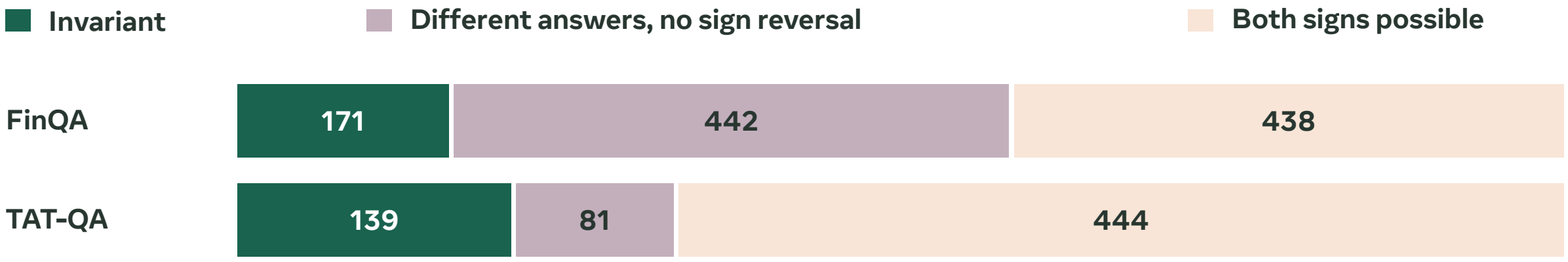

\textbf{Which results remain defensible?}
The kernel certifies 310 invariant answers and 1,405 pairs of
assignments yielding different answers. Both signs occur for
882 programs (Figure~\ref{fig:bindings}). These counts describe
loss under deliberate erasure. They are neither errors in the original
reports nor the frequency of such erasures in language models.
A system assigning the sorted facts in first-occurrence order
would return 418 incorrect FinQA answers and 306 incorrect TAT-QA
answers. Refusing all unlinked inputs would forgo 310 safe answers.
An ordinary exhaustive interpreter supplied the same assignments
agrees with all classifications. The added evidence from Lean is an
independently checked implication from the encoded inputs.

\textbf{How strong is the simplest control?}
Testing all single swaps of the sorted binding detects all 1,405
conflicts here. Fully 1,566 programs have just two slots.
Among the 149 larger programs, 53 admit multiple answers.
The covenant in Section~\ref{sec:binding} exhibits the limitation
of single swaps. The two public collections supply no observed
accuracy advantage for full enumeration over this control.

\textbf{Restoring a link.}
A query names one slot and returns its exact value. For each program
we solve the finite decision tree by partitioning the remaining
assignments by each possible response. The cost is zero for a constant
answer and otherwise one plus the smallest worst child cost over
choices of slot. Summing these worst-case costs over programs gives
909 and 534 queries respectively. Reconstructing every binding from
all but one slot costs 1,170 and 744. A fixed prefix with exact
early stopping costs 925 and 543. The best subset chosen in advance
ties the adaptive optimum on every program. A fixed list also attains the
optimal guarantee in the exchange of Section~\ref{sec:minimum}.

\subsubsection{Translating the question into Lean and back}
\textbf{Protocol.}
For each of the 44 tasks we give GPT-6.3 Astra a short English question, a local
vocabulary and the outer universal binders when present. The body of
the Lean proposition and the reference proof are hidden.
A second condition adds the task's scope note. We then render the
second output into English and generate another Lean statement from
that rendering. Each stage uses a fresh session. We first test whether
Lean can elaborate the statement and whether it is definitionally
equal to the reference. For the scoped and return passes we also audit
all remaining well-typed outputs by comparing their predicates
at fixed financial inputs (Appendices~\ref{app:translation} and~\ref{app:translation-audit}).
For example, the tests $2c<a+b$ and $c<(a+b)/2$ agree for each rational
triple. Proving two closed theorems would miss this distinction, since
any two true statements imply each other. We check the predicates
before quantifying over the financial inputs.

\textbf{What extra context changes.}
Of 44 questions, 39 brief outputs and 42 scoped outputs elaborate.
Definitionally matching the reference goes from 25 to 36, with 13 gains
and two losses. For example, the brief version says to conserve mass
at an action. The model sums the two branches at the original scale.
The scope note gives the denominator change, and the model multiplies
the original mass by six. The return pass matches 35 references by
definition. Its one additional discrepancy evaluates demand at a
price already constrained to equal the reference price.

\textbf{A stable translation error.}
The scoped and return passes yield 41 matching propositions by
definitional equality among the 42 pairs that elaborate.
Local Lean proofs account for five scoped and six return differences
from the reference, including the demand substitution. This leaves
41 reference-preserving translations on each pass, two elaboration
failures and one stable substantive error. The two counts of 41 mask
different decisions. A test based solely on stability would reject
the equivalent demand substitution and accept a faulty ledger
(\appref{case:ledger}). We observe no additional substantive loss on
the return pass in these assisted translations of benchmark prompts.

\textbf{A counterexample at every horizon.}
The reference asks whether an interim ledger $b$ is self-financing
exactly when it agrees with the computed balances $B$ before liquidation.
The model produces
\[
 \underbrace{\forall\omega,t<T,\ b_{\omega t}=B_{\omega t}}_{\text{reference condition}}
 \qquad\text{versus}\qquad
 \underbrace{\forall\omega,t\le T,\ b_{\omega t}=B_{\omega t}}_{\text{condition on both passes}} .
\]
Choose $b=B$ except at $T$, where $b_{\omega T}=B_{\omega T}+1$.
The source accounting identities never inspect that entry. Lean proves
this counterexample for every nonempty state space, market, strategy
and horizon, and proves the correction in Section~\ref{sec:language}.

\subsubsection{How much can a prover do once given the statement?}
\label{sec:tactics}

We now supply the exact target to every solver. This removes errors in
interpreting a question and isolates the difficulty of constructing the
requested proof object.

\textbf{Matched proof attempts.}
In E1, for each proposition we run \code{rfl}, \code{decide +kernel}, \code{simp}
and \code{grind} independently, importing only the model definitions.
We also run \code{decide +kernel} and \code{grind} after attempting to
unfold each directly mentioned model definition once. Table~\ref{tab:modules}
compares these last two tactics with their direct counterparts. Each
setting gets two attempts on each of the same 44 tasks, with identical
limits per attempt. We count a task once if either proof passes the
kernel and axiom checks.

\textbf{Proof coverage.}
All 44 reference proofs replay. Without expansion, the matched pair
proves only \code{var-pooling}. Expansion preserves that success and
adds \code{tie-reversal} and \code{variance-gap}. The other two direct
tactics solve no additional tasks. The 264 attempts thus yield four
accepted proofs of three distinct statements (\taskRate{}). By level
the counts are 0/4 at L1, 1/16 at L2, 2/7 at L3, 0/8 at L4 and 0/9 at
L5. The L6 question awaits independent review and receives no score.

\textbf{What a success looks like.}
The direct decision procedure solves \code{var-pooling}. The target specifies
a loss distribution and asks for three quantiles. Each of two disjoint loss
events has probability $0.04$. The individual losses have mass $0.96$ at zero,
whereas the sum has mass $0.92$ there. The lower $0.95$ quantile therefore jumps
from zero for either individual position to 100 for the combined portfolio.
The counterexample is contained in the statement. Constructing this distribution
without a supplied witness would require a separate search.

For \code{tie-reversal}, the fixed target gives ten investors and four isolated
decisions. Expanding the definition exposes a finite comparison of two losses
for each tie rule. For \code{variance-gap}, expansion exposes the polynomial in
\eqref{eq:variancegap}. The success of the latter script demonstrates the effect
of a small change in the presentation of the same mathematical obligation.

\textbf{What a failure leaves open.}
Consider \code{order-flow}, which asks for a policy that returns the sum of an
informed order and a noise order from their public sum. A witness is the identity
map on the observation. None of the six scripts supplies it. A low solve rate
can therefore reflect a mismatch between the requested proof object and the
tactics on offer. In particular the scripts have no general step for proposing
an observation-dependent strategy. Calling the six attempts on every target
also makes failures visible on tasks that a more specialized procedure could
dispatch immediately.

\begin{figure}[!ht]
\centering
\resizebox{\linewidth}{!}{
\begingroup
\colorlet{lev1}{flsage}
\colorlet{lev2}{flpine}
\colorlet{lev3}{flterra}
\colorlet{lev4}{flplum}
\colorlet{lev5}{flocher}
\colorlet{lev6}{flslate}
\begin{tikzpicture}[x=1pt,y=-1pt,every node/.style={inner sep=0pt,outer sep=0pt,font=\footnotesize,text=deep}]
\node[anchor=west,font=\small] at (0,4) {\textbf{Goals per source}};
\fill[lake] (249,4) circle (3.4pt);
\node[anchor=west] at (257,4) {Proved in E1};
\draw[deep!56] (336,4) circle (3.1pt);
\node[anchor=west] at (344,4) {Unsolved in E1};
\node[anchor=east] at (121,22) {Jouini \& Kallal (1995)};
\draw[deep!56] (133,22) circle (3.25pt);
\draw[deep!56] (145,22) circle (3.25pt);
\draw[deep!56] (157,22) circle (3.25pt);
\draw[deep!56] (169,22) circle (3.25pt);
\draw[deep!56] (181,22) circle (3.25pt);
\draw[deep!56] (193,22) circle (3.25pt);
\draw[deep!56] (205,22) circle (3.25pt);
\node[anchor=east] at (121,34.3) {Bikhchandani et al. (1992)};
\fill[lake] (133,34.3) circle (3.25pt);
\draw[deep!56] (145,34.3) circle (3.25pt);
\draw[deep!56] (157,34.3) circle (3.25pt);
\draw[deep!56] (169,34.3) circle (3.25pt);
\node[anchor=east] at (121,46.6) {Markowitz (1952)};
\fill[lake] (133,46.6) circle (3.25pt);
\draw[deep!56] (145,46.6) circle (3.25pt);
\draw[deep!56] (157,46.6) circle (3.25pt);
\draw[deep!56] (169,46.6) circle (3.25pt);
\node[anchor=east] at (121,58.9) {Artzner et al. (1999)};
\fill[lake] (133,58.9) circle (3.25pt);
\draw[deep!56] (145,58.9) circle (3.25pt);
\draw[deep!56] (157,58.9) circle (3.25pt);
\node[anchor=east] at (121,71.2) {Cox et al. (1979)};
\draw[deep!56] (133,71.2) circle (3.25pt);
\draw[deep!56] (145,71.2) circle (3.25pt);
\draw[deep!56] (157,71.2) circle (3.25pt);
\node[anchor=east] at (121,83.5) {Sharpe (1964)};
\draw[deep!56] (133,83.5) circle (3.25pt);
\draw[deep!56] (145,83.5) circle (3.25pt);
\draw[deep!56] (157,83.5) circle (3.25pt);
\node[anchor=east] at (121,95.8) {Stoll (1969)};
\draw[deep!56] (133,95.8) circle (3.25pt);
\draw[deep!56] (145,95.8) circle (3.25pt);
\draw[deep!56] (157,95.8) circle (3.25pt);
\node[anchor=east] at (121,108.1) {Aumann (1976)};
\draw[deep!56] (133,108.1) circle (3.25pt);
\draw[deep!56] (145,108.1) circle (3.25pt);
\node[anchor=east] at (121,120.4) {Diamond \& Dybvig (1983)};
\draw[deep!56] (133,120.4) circle (3.25pt);
\draw[deep!56] (145,120.4) circle (3.25pt);
\node[anchor=east] at (121,132.7) {Glosten \& Milgrom (1985)};
\draw[deep!56] (133,132.7) circle (3.25pt);
\draw[deep!56] (145,132.7) circle (3.25pt);
\node[anchor=east] at (358,22) {Kyle (1985)};
\draw[deep!56] (370,22) circle (3.25pt);
\draw[deep!56] (382,22) circle (3.25pt);
\node[anchor=east] at (358,34.3) {Rockafellar \& Uryasev (2002)};
\draw[deep!56] (370,34.3) circle (3.25pt);
\draw[deep!56] (382,34.3) circle (3.25pt);
\node[anchor=east] at (358,46.6) {Allais (1953)};
\draw[deep!56] (370,46.6) circle (3.25pt);
\node[anchor=east] at (358,58.9) {Blackwell (1953)};
\draw[deep!56] (370,58.9) circle (3.25pt);
\node[anchor=east] at (358,71.2) {Grossman \& Stiglitz (1980)};
\draw[deep!56] (370,71.2) circle (3.25pt);
\node[anchor=east] at (358,83.5) {McDonald \& Siegel (1986)};
\draw[deep!56] (370,83.5) circle (3.25pt);
\node[anchor=east] at (358,95.8) {Rockafellar \& Uryasev (2000)};
\draw[deep!56] (370,95.8) circle (3.25pt);
\node[anchor=east] at (358,108.1) {Tobin (1958)};
\draw[deep!56] (370,108.1) circle (3.25pt);
\node[anchor=east] at (358,120.4) {Vickrey (1961)};
\draw[deep!56] (370,120.4) circle (3.25pt);
\end{tikzpicture}
\endgroup}
\caption{The 44 executable goals grouped by source. Each dot represents
one goal. Filled dots identify the three solved by at least one E1 script.
The reference proof for every dot passes the separate replay check.}
\label{fig:sources}
\end{figure}
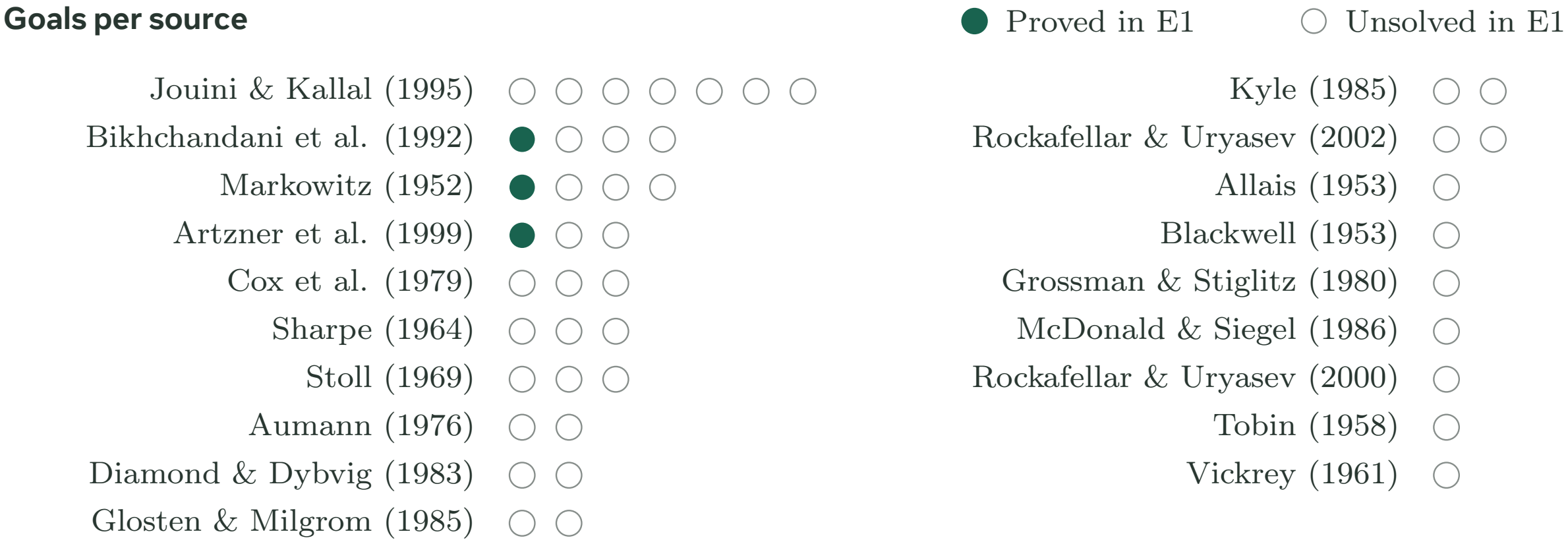

\textbf{Dependence on the source mix.}
Figure~\ref{fig:catalogue} counts each source once, even when it motivates
multiple tasks. The five pricing fields account for 71 of 371 sources.
Four sources across three of those fields contribute 16 of the 44 goals.
One source alone accounts for all seven no-arbitrage tasks.
Figure~\ref{fig:sources} shows how these clusters affect the interpretation
of the proof experiment.

\textbf{Weighting tasks and sources.}
Let $T_s$ be the set of executable goals linked to source $s$ and $z_i$ indicate
that at least one E1 tactic solves goal $i$. The same proof attempts give two
descriptive rates,
\begin{equation}
 \frac{1}{44}\sum_i z_i\approx\taskRate,\qquad
 \frac{1}{19}\sum_s\frac{1}{|T_s|}\sum_{i\in T_s}z_i\approx\sourceRate,
 \label{eq:weighting}
\end{equation}
rounded to one decimal place. The three successes in Figure~\ref{fig:sources} come from the groups associated
with \citet{markowitz}, \citet{bhw}, and \citet{artzner}, contributing one success
among four, four, and three goals, respectively. The other sixteen groups contribute
zero. Equal source weights reduce the influence of sources with multiple tasks.
Different sources can still share a model or proof technique.

Giving equal weight to each of the 12 represented fields yields 5.1\%
(\appref{app:catalogue}). Each rate describes the same six scripts.
The limited coverage of the catalogue precludes an estimate of general
proof difficulty across financial economics.

\subsubsection{Hiding the answer in a portfolio inequality}
\label{sec:coefficient}
Take two assets with variances $a,b$ and covariance $c$. An investor
assigns weight $0<w<1$ to the first asset. When is portfolio variance
$V=w^2a+(1-w)^2b+2w(1-w)c$ below the weighted average of the two
variances? The fixed L4 statement gives the candidate coefficient.
We now withhold it, supply the family $rc<a+b$ for $r=1,\ldots,6$
and let the agent try coefficients in increasing order.

At $r=1$ the proof attempt fails. A separate witness search tries equal weights
and equal variances, starting at $a=b=c=1$. These values describe perfectly
correlated unit-variance assets. The proposed test $1<2$ succeeds, but both
the weighted average and the mixture variance are one. Lean checks the
negated equivalence at this input. For $r=2$ the general proof succeeds by
factoring the difference,
\begin{equation}
 wa+(1-w)b-V=w(1-w)(a+b-2c).
 \label{eq:variancegap}
\end{equation}
The product $w(1-w)$ is positive. Its sign yields the desired equivalence over
rational inputs, even without assuming a particular distribution of returns.

For $a=1$, $b=9$, $c=0$ and $w=1/2$, the mixed variance $5/2$
beats the weighted average of five but exceeds the safer asset's
variance of one. The chosen benchmark matters just as much as the
coefficient. This search tests one unknown in a supplied expression.
In Section~\ref{sec:primitive} the learner constructs the entire expression
from holdings, risk tolerances and valuations.

\subsection{Preservation of Financial Assumptions}
\label{sec:e2}

A disagreement with a reference proposition tells us where to inspect
the translation. It leaves open a second question. Could a well-typed
statement agree with its own documentation and still exclude the
financial scenario that motivated it? We start with the source case
from Section~\ref{sec:intro}, then vary individual restrictions in a
controlled setting.

\subsubsection{A source audit of bubble necessity}
\label{sec:source-audit}
Does positive capital at every date justify imposing a positive lower bound
on capital over time? We audited this distinction in the counterexample of
\citet[Proposition~C]{phamToda} to \citet[Proposition~1(c)]{tirole}.
For a unit dividend, population $2^t$, saving rate $1/2$ and production
per worker $16k\log(1+1/k)$, the gross interest rate without the asset
at the positive steady state is below one. Yet for $0<k_0\leq 1/2048$
the equilibrium equations yield, at every date $t$,
\[
  0< k_t \leq \frac{1}{2048\cdot 4^t},
  \qquad R_{t+1}\geq 256\cdot 2^t,
  \qquad 0\leq P_t-V_t(n)\leq\frac{1}{256\cdot 2^t\cdot 512^n}.
\]
Here $P_t$ is the asset price and $V_t(n)$ discounts the next $n$ dividends.
The final bound implies a bubbleless price. Replacing
$\forall t\; k_t>0$ by $\exists c>0\;\forall t\; k_t\geq c$
would silently exclude every such path.
We derived and verified these bounds in Lean using the source equations
and elementary analytic assumptions (\appref{app:source-audit}).
The published analysis supplies existence and uniqueness.
We omit this guided audit from scoring.

\subsubsection{Contracts, portfolios, and execution}

The type \code{Cash "USD" 1} represents a signed dollar amount payable at date one.
Addition and subtraction require a common currency and date. A conversion specifies
both endpoints and a positive factor. For instance, rolling a negative balance from
date zero to date one produces a signed amount we can add to the proceeds of a sale
at date one. The factor is part of the market specification, so changing the cost of
borrowing changes an explicit input to the calculation.

A \code{Contract} describes how to compute a payment from terminal asset prices.
Starting with cash and asset deliveries, we form portfolios by addition, subtraction,
and scaling. Taking a positive part gives an option payoff, and a conditional expression
selects a payment by comparing two contract values. Each expression has one asset
universe, currency, and settlement date. A \code{Position} pairs a contract with a
signed quantity chosen at an earlier date. If the participant can observe the terminal
prices of all assets read by the contract, we prove that the participant can also
observe the payment on the position at settlement.

The contract exposes two operations for this proof. The first, \code{reads}, lists
the assets that occur in the expression. It includes both alternatives of a
conditional payment, even when only one will be paid. The second, \code{settle},
evaluates the expression given terminal prices. By induction on the expression,
two price assignments that agree on the listed assets yield the same payment.
This gives a sufficient information requirement that applies to a portfolio of any
size. It can overestimate what the holder needs to observe. For instance, a
portfolio containing equal and opposite positions in the same stock still lists
that stock even though its net payment is zero.

For a strategy that rebalances, \code{Funding.Market} computes the cash account
from the initial cash and the sequence of holdings. Between trades, the account
accrues interest at the rate appropriate to its sign. At the next date, the previous
holding earns the dividend and the change in shares trades at the ask for a purchase
or the bid for a sale. At maturity the trader closes the position. We prove that any proposed
interim ledger satisfies the self-financing identities exactly when it agrees with
the computed balances at every trading date and state. This gives a direct way to
check a proposed financing plan for unrecorded transfers.

\textbf{Separating trading dates from liquidation.}
An interim ledger $b$ can be a function on all dates with the convention
that the trading equations inspect only $t<T$. That convention is easy
to lose when translating an English description (Section~\ref{sec:e1}).
We therefore also provide a ledger indexed by \code{Fin T}, the dates
$0,\ldots,T-1$. The terminal payment is a separate cash flow. Write
$\rho_T b$ for restriction to the trading dates and $B$ for the balances
computed from the strategy. Lean proves
\[
  \operatorname{SelfFinancing}(b)
  \quad\Longleftrightarrow\quad
  \rho_T b=\rho_T B .
\]
The interface fixes the boundary once a reviewer has identified which
payments the source treats as interim. It leaves the size and sign of
every payment open to economic analysis.

Even a price inside the spread can give a misleading answer to a feasibility question.
Suppose a trader has ten dollars and cannot borrow. The bid is nine dollars and
the ask is eleven. A purchase of one share at the midpoint would leave a zero balance.
Execution at the ask leaves a debt of one dollar. The L3 task \code{marked-budget-gap}
uses this trade to refute the claim that feasibility at an interior price suffices for
feasibility under the original quotes.

\subsubsection{Probability laws and admissible deviations}

A \code{Law} stores a finite list of weighted states with proofs of nonnegativity
and unit total mass. Expectations use exact rational arithmetic. The state space
itself can be infinite, and repeated entries contribute their combined weight.
We distinguish three roles for such a law. An investor evaluates utility under
a subjective law $P_i$. A risk manager computes capital under a physical law $P$.
Valuation by discounted expectation takes a pricing law $Q$. In the binomial model
of Section~\ref{sec:bench}, the up-state weight $(RS_0-S_d)/(S_u-S_d)$ follows
from replication. The role assigned
to an arbitrary $Q$ alone gives no such guarantee. Section~\ref{sec:e2} tests
this distinction by changing a law's role and its numerical weights separately.

Individual beliefs also enter the definition of a best response. In a Bayesian game,
a profile assigns each participant a policy using that participant's observation map.
A unilateral deviation replaces one policy, holding the others fixed. With action
constraints specified separately at each signal, we prove that a feasible profile
is a Nash equilibrium in ex ante expected utility exactly when each participant
chooses a posterior best response at every signal of positive probability under
their own prior.

The signal restriction on feasibility is essential to the argument. A player who
can improve at one positive-probability signal can replace the action there and keep
all other actions unchanged. Conversely, a profitable policy change must improve the
conditional payoff on at least one such signal. At a signal of probability zero,
\code{Law.posterior} returns no distribution and the policy must still prescribe
an allowed action. A constraint coupling choices across signals, such as a bound on
the tail risk of terminal wealth, calls for evaluating the strategy as a whole.

\subsubsection{A financing comparison under a risk budget}

\begin{figure}[!htbp]
\centering
\begin{tikzpicture}[x=1pt,y=1pt,font=\small,
  every node/.style={inner sep=0pt,outer sep=0pt,align=center},
  head/.style={font=\small\sffamily\bfseries,text=deep},
  panel/.style={rounded corners=3pt,minimum height=46pt,text width=106pt,text=deep},
  pathline/.style={line width=.9pt,draw=flplum!80},
  go/.style={-{Stealth[length=4pt,width=4pt]},line width=1pt}]
\node[head] at (56,73) {Order at date 0};
\node[head] at (207,73) {Sale at date 1};
\node[head] at (390,73) {Evaluation};
\node[panel,fill=flpetal,minimum height=71pt] (buy) at (56,0)
  {\textcolor{flplum}{\textbf{Buy one share}}\\Borrow \$10\\Pay \$10\\Balance $-\$10$};
\node[panel,fill=mist] (up) at (207,31)
  {\textbf{Price rises to \$12}\\Wealth $+\$2$};
\node[panel,fill=mist] (down) at (207,-31)
  {\textbf{Price falls to \$8}\\Wealth $-\$2$};
\node[panel,text width=130pt,fill=flmint] (value) at (390,31)
  {\textcolor{flpine}{\textbf{Investor}}\\Expected utility $=2$};
\node[panel,text width=130pt,fill=flpeach] (risk) at (390,-31)
  {\textcolor{flclay}{\textbf{Risk manager}}\\Required capital $=\$2$};
\draw[pathline] (buy.east)--(130,0);
\draw[pathline,go,rounded corners=4pt] (130,0) |- (up.west);
\draw[pathline,go,rounded corners=4pt] (130,0) |- (down.west);
\fill[flplum] (130,0) circle (2pt);
\draw[go,flpine] (up.east)--node[above=4pt] {$P_i(\uparrow)=1$} (value.west);
\draw[go,flclay] (down.east)--node[above=4pt] {$P(\downarrow)=1$} (risk.west);
\end{tikzpicture}
\caption{One order under two probability laws. The investor has linear utility and
assigns all mass to a rise. The risk manager assigns all mass to a fall and measures
95\% expected shortfall. Both use the same wealth after loan repayment. The arrows
on the right show which outcomes receive positive weight in this example.}
\label{fig:mandate-flow}
\end{figure}
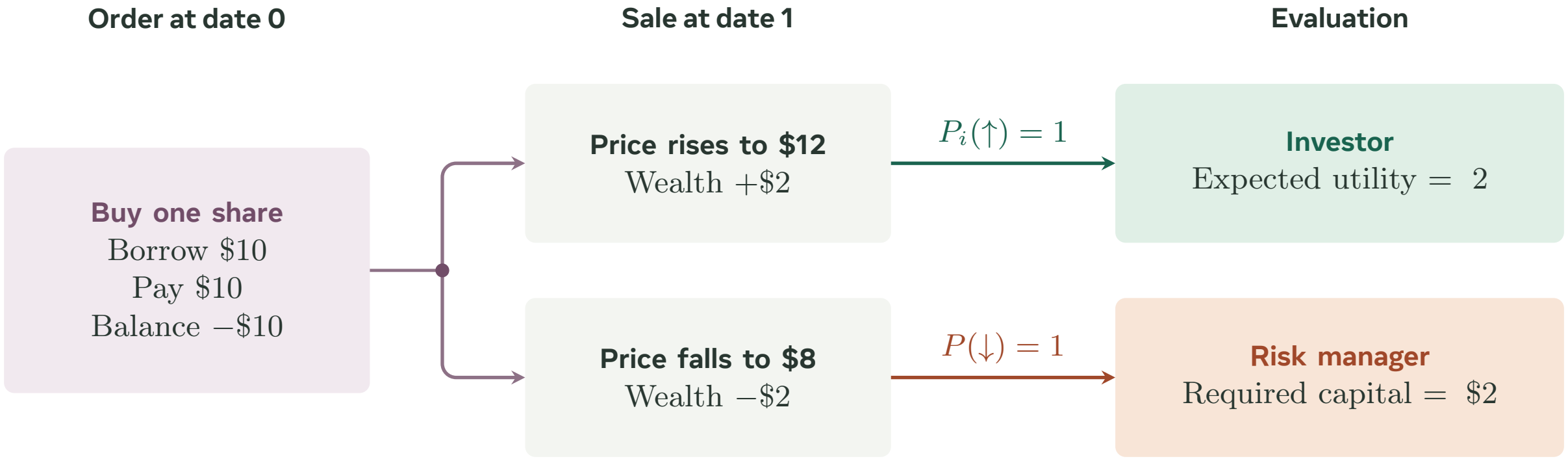

Return to the trader who borrows ten dollars to buy a share. The gross return on the
loan is one. The share pays no dividend and closes at twelve or eight dollars.
Figure~\ref{fig:mandate-flow} uses two deliberately extreme beliefs to show which
calculations depend on each law.

A \code{Mandate} specifies the investor, initial cash, lower bounds on cash and
holdings, the physical law, a confidence level $\alpha$, and a capital budget $B$.
With borrowing allowed, the purchase in Figure~\ref{fig:mandate-flow} fails a
one-dollar capital limit and meets a two-dollar limit. If the fund prohibits
borrowing, the initial balance of $-10$ excludes the trade even with the larger
capital budget. Checking only the terminal loss distribution would miss this
violation.

More generally, let $W_m^\pi$ denote wealth after liquidating strategy $\pi$ at a
finite horizon in market $m$. Write $\mathcal A_m$ for the strategies satisfying
the interim bounds in every state and the terminal requirement
$\operatorname{ES}_{\alpha,P}(-W_m^\pi)\le B$. The negative sign converts net wealth
to loss. We compute expected shortfall at a lower quantile, accounting for the
fraction of a probability atom that falls inside the tail \citep{rockafellar2002}.

Consider another market $m'$ on the same timeline, with identical dividends,
initial cash, and mandate. At each date in every state, bids and deposit factors
weakly increase while asks and borrowing factors weakly decrease. Any old strategy
can use exactly the same reports and choose the same holdings in both markets.
The improved terms weakly increase its cash balances through liquidation.
Consequently, its required capital weakly decreases under $P$, and its expected
utility weakly increases under $P_i$ for any nondecreasing utility $U$. For
attained optima, the L5 task \code{mandate-comparison} establishes
\begin{equation}
 \max_{\pi\in\mathcal A_m} \mathbb E_{P_i}\!\left[U(W_m^\pi)\right]
 \ \leq\
 \max_{\pi\in\mathcal A_{m'}} \mathbb E_{P_i}\!\left[U(W_{m'}^\pi)\right].
 \label{eq:mandate}
\end{equation}
The two laws can even have disjoint supports, as in the example. The argument
compares wealth state by state before either party takes an expectation.
\appref{app:scope} states the accounting assumptions and proves the
comparison for all feasible plans.

\subsubsection{Controlled changes to the financial interface}
E2 starts with seven valid calls covering cash netting, option exercise, position settlement,
order aggregation, pricing, risk, and expected utility. We introduce 11 single-index
mismatches and seven numerical changes with all indices intact. For each ablation,
only the required input indices become polymorphic. The bodies and 25 call sites stay
fixed. Lean checks that each variant agrees with its native operation on correctly
indexed inputs and independently verifies every returned number.

\begin{figure}[!htb]
\centering
\resizebox{\linewidth}{!}{
\begin{tikzpicture}[x=1pt,y=1pt,every node/.style={inner sep=0pt,font=\footnotesize},
  guide/.style={draw=deep!15,line width=.45pt},
  axis/.style={draw=deep!55,line width=.6pt}]
\node[anchor=west,font=\small] at (0,156) {\textbf{(a) Index relaxed}};
\node[anchor=west,font=\small] at (175,156) {\textbf{(b) Numerical edits with all indices intact}};
\draw[axis] (68,27) -- (68,144);
\node[text=deep] at (68,18) {0};
\draw[guide] (103,27) -- (103,144);
\node[text=deep] at (103,18) {5};
\draw[guide] (138,27) -- (138,144);
\node[text=deep] at (138,18) {10};
\node[] at (90,4) {Mismatches accepted (out of 11)};
\node[anchor=east] at (62,135) {None};
\draw[lake,fill=white,line width=1pt] (68,135) circle (2pt);
\node[anchor=west,text=lake,fill=white,inner sep=.6pt] at (73,135) {0};
\node[anchor=east] at (62,119) {Currency};
\fill[lake] (68,115) rectangle (82,123);
\node[anchor=west,text=lake,fill=white,inner sep=.6pt] at (87,119) {2};
\node[anchor=east] at (62,103) {Settlement date};
\fill[lake] (68,99) rectangle (82,107);
\node[anchor=west,text=lake,fill=white,inner sep=.6pt] at (87,103) {2};
\node[anchor=east] at (62,87) {Order owner};
\fill[lake] (68,83) rectangle (82,91);
\node[anchor=west,text=lake,fill=white,inner sep=.6pt] at (87,87) {2};
\node[anchor=east] at (62,71) {Decision date};
\fill[lake] (68,67) rectangle (82,75);
\node[anchor=west,text=lake,fill=white,inner sep=.6pt] at (87,71) {2};
\node[anchor=east] at (62,55) {Probability role};
\fill[lake] (68,51) rectangle (89,59);
\node[anchor=west,text=lake,fill=white,inner sep=.6pt] at (94,55) {3};
\node[anchor=east] at (62,39) {All five};
\fill[lake] (68,35) rectangle (145,43);
\node[anchor=west,text=lake,fill=white,inner sep=.6pt] at (150,39) {11};
\draw[guide] (295,27) -- (295,144);
\node[text=deep] at (295,18) {\(-100\%\)};
\draw[guide] (327,27) -- (327,144);
\node[text=deep] at (327,18) {\(-50\%\)};
\draw[axis] (359,27) -- (359,144);
\node[text=deep] at (359,18) {\(0\%\)};
\draw[guide] (391,27) -- (391,144);
\node[text=deep] at (391,18) {\(50\%\)};
\draw[guide] (423,27) -- (423,144);
\node[text=deep] at (423,18) {\(100\%\)};
\node[] at (359,4) {Relative change in output};
\node[anchor=east] at (268,135) {Shortfall (\(1/25\!\to\!1/100\))};
\fill[rust] (359,131) rectangle (311,139);
\node[anchor=east,text=rust,fill=white,inner sep=.6pt] at (307,135) {\(80\!\to\!20\)};
\node[anchor=east] at (268,119) {Cash netting (\(8\!\to\!-8\))};
\fill[rust] (359,115) rectangle (338.52,123);
\node[anchor=east,text=rust,fill=white,inner sep=.6pt] at (334.52,119) {\(50\!\to\!34\)};
\node[anchor=east] at (268,103) {Order total (\(1\!\to\!2\))};
\fill[lake] (359,99) rectangle (375,107);
\node[anchor=west,text=lake,fill=white,inner sep=.6pt] at (379,103) {\(4\!\to\!5\)};
\node[anchor=east] at (268,87) {Call payoff (\(100\!\to\!90\))};
\fill[lake] (359,83) rectangle (391,91);
\node[anchor=west,text=lake,fill=white,inner sep=.6pt] at (395,87) {\(20\!\to\!30\)};
\node[anchor=east] at (268,71) {Price (\(1/2\!\to\!3/4\))};
\fill[lake] (359,67) rectangle (391,75);
\node[anchor=west,text=lake,fill=white,inner sep=.6pt] at (395,71) {\(50\!\to\!75\)};
\node[anchor=east] at (268,55) {Settlement (\(1\!\to\!2\))};
\fill[lake] (359,51) rectangle (423,59);
\node[anchor=west,text=lake,fill=white,inner sep=.6pt] at (427,55) {\(20\!\to\!40\)};
\node[anchor=east] at (268,39) {Utility (\(1/4\!\to\!1/2\))};
\fill[lake] (359,35) rectangle (423,43);
\node[anchor=west,text=lake,fill=white,inner sep=.6pt] at (427,39) {\(25\!\to\!50\)};
\end{tikzpicture}}
\caption{Two ways a financial call can go wrong. (a) Bars count the mismatches
that pass type checking among the same 11 trials. (b) Bars show relative
changes in outputs after a numerical edit. Parentheses give input changes
and the values at the bars give outputs in each operation's own units.
All seven edits pass every type check.}
\label{fig:interfaces}
\end{figure}
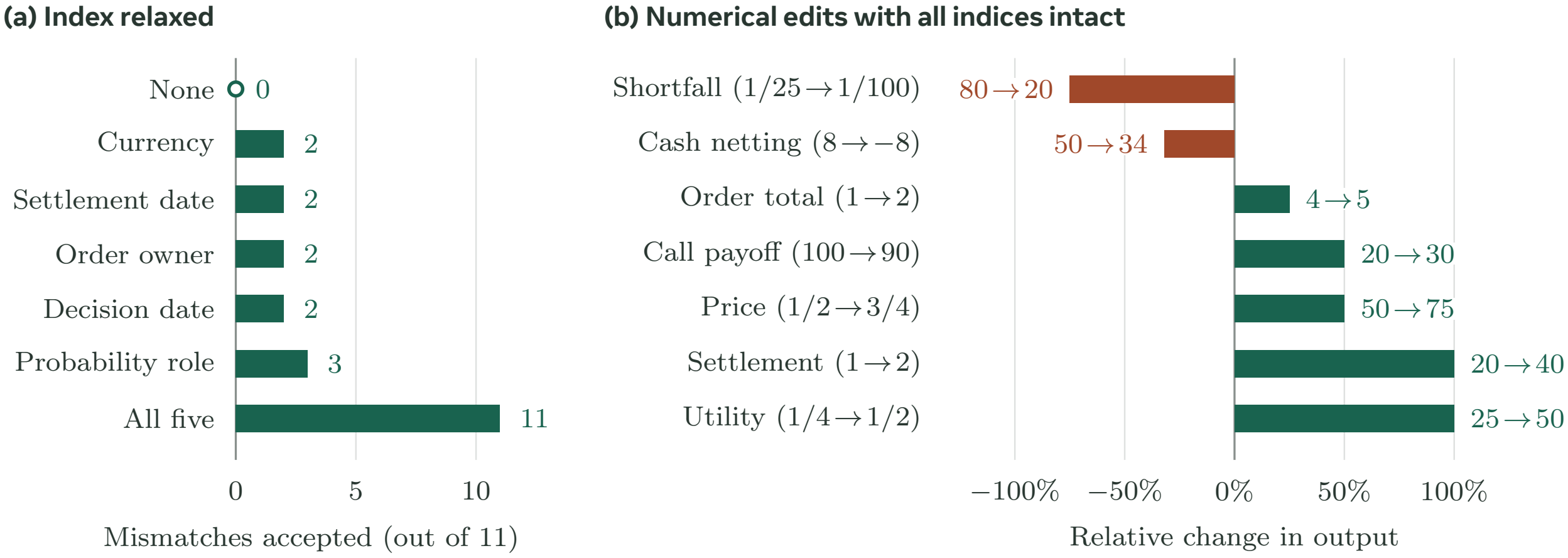

All seven configurations accept all seven valid calls. Relaxing all indices
admits all 11 mismatches, while the intact interface rejects all 11
(Figure~\ref{fig:interfaces}a). For instance,
using tomorrow's order at today's decision point changes the computed payment from
$20$ to $-20$ when the check is relaxed. Every configuration accepts all seven numerical
errors. Changing a physical loss probability from $1/25$ to $1/100$ changes the
95\% expected shortfall of a loss of 100 from 80 to 20 without changing its type.
This targeted test identifies a boundary of type checking. It cannot measure the
frequency of such errors in financial modeling practice.

\textbf{Following a single call.}
At date zero the settling desk places an order for one unit. The spot price of
120 and strike of 100 give a payment of 20. In the owner mutation, we keep the
decision date but supply another desk's order. In the date mutation, we keep
the desk but take its order one period later. Each alternative order sells
one unit in the evaluation state, leading to a payment of $-20$ when accepted.
The two errors have the same numerical consequence and require different
indices to detect them.

For each syntactically accepted call we also check its value by a separate
closed Lean goal. A negative test must produce a type diagnostic at the
mutated call site. A failure to build the surrounding file would invalidate
the trial. Across the seven configurations, the checker verifies 49 operation
equivalences and 120 evaluations. Figure~\ref{fig:interfaces}b isolates the seven
changes that survive every interface.

The 75\% decline in expected shortfall shows why retaining the entire tail matters. With a $5\%$ tail and
a $4\%$ probability of losing 100, the tail contains four percentage points of
loss and one of zero. Its mean is 80. Reducing the loss probability to $1\%$
leaves four percentage points of zero in that same tail. Both inputs define
normalized physical laws. To distinguish them a reviewer would need evidence
about how the loss mass was set. Checking the role of the law alone cannot distinguish these probabilities.

\subsubsection{What can be recovered after an assumption is omitted?}
\label{sec:loss}
The type checker can inspect only the distinctions a modeler has
encoded. We therefore run a complementary test on the forward market
of Section~\ref{sec:method}. Holding the underlying markets and their
outcomes fixed, we remove one field from the record available to a
reader. Do the remaining fields determine the answer?

This is the record condition of Theorem~\ref{thm:identify} for a
specified objective. With all outcomes known, the interval in
Theorem~\ref{thm:audit} collapses to a single value.
Consider a finite set of markets with labels $y_i$ and a chosen representation
$z_i$. For each distinct input $z$, let $N_0(z)$ and $N_1(z)$ count its negative
and positive observations. Among all deterministic Boolean functions of the
retained inputs, the minimum number of incorrect predictions is
\begin{equation}
 \min_h\sum_i\ind[h(z_i)\ne y_i]
 =\sum_z\min\{N_0(z),N_1(z)\}.
 \label{eq:collision}
\end{equation}
The classifier assigns one answer to an entire group with a common input.
It therefore misses at least the smaller class in the group, and choosing
the larger class attains that bound. This calculation gives a lower bound
for every restricted grammar. A zero value alone gives no guarantee that
a particular grammar can express a correct function, or that the observations
cover the economic model.

\begin{figure}[!htb]
\centering
\resizebox{\linewidth}{!}{
\begin{tikzpicture}[x=1pt,y=1pt,font=\footnotesize,text=deep,every node/.style={inner sep=0pt,outer sep=0pt}]
\node[anchor=west,font=\small\sffamily\bfseries] at (0,95) {Minimum errors across 64 markets};
\fill[lake] (288,91.5) rectangle ++(10,7);
\node[anchor=west] at (302,95) {Both};
\fill[flmauve] (345,91.5) rectangle ++(10,7);
\node[anchor=west] at (359,95) {Up};
\fill[flterra] (402,91.5) rectangle ++(10,7);
\node[anchor=west] at (416,95) {Down};
\draw[deep!60] (12,0) -- (446,0);
\node[anchor=east] at (7,0) {0};
\draw[deep!13] (12,18) -- (446,18);
\node[anchor=east] at (7,18) {1};
\draw[deep!13] (12,36) -- (446,36);
\node[anchor=east] at (7,36) {2};
\draw[deep!13] (12,54) -- (446,54);
\node[anchor=east] at (7,54) {3};
\draw[deep!13] (12,72) -- (446,72);
\node[anchor=east] at (7,72) {4};
\node at (43,-10) {Early $E$};
\fill[lake] (23,0) rectangle ++(12,36);
\node at (29,42) {2};
\fill[flmauve] (37,0) rectangle ++(12,72);
\node at (43,78) {4};
\fill[flterra] (51,0) rectangle ++(12,72);
\node at (57,78) {4};
\node at (105,-10) {Buy $B$};
\fill[lake] (85,0) rectangle ++(12,36);
\node at (91,42) {2};
\fill[flmauve] (99,0) rectangle ++(12,72);
\node at (105,78) {4};
\draw[flterra,line width=1.2pt] (113,0) -- (125,0);
\node at (119,6) {0};
\node at (167,-10) {Sell $S$};
\fill[lake] (147,0) rectangle ++(12,36);
\node at (153,42) {2};
\draw[flmauve,line width=1.2pt] (161,0) -- (173,0);
\node at (167,6) {0};
\fill[flterra] (175,0) rectangle ++(12,72);
\node at (181,78) {4};
\node at (229,-10) {Reset $R$};
\fill[lake] (209,0) rectangle ++(12,36);
\node at (215,42) {2};
\fill[flmauve] (223,0) rectangle ++(12,72);
\node at (229,78) {4};
\fill[flterra] (237,0) rectangle ++(12,72);
\node at (243,78) {4};
\node at (291,-10) {$f<\delta$};
\fill[lake] (271,0) rectangle ++(12,18);
\node at (277,24) {1};
\fill[flmauve] (285,0) rectangle ++(12,36);
\node at (291,42) {2};
\fill[flterra] (299,0) rectangle ++(12,36);
\node at (305,42) {2};
\node at (353,-10) {$f\leq\delta$};
\draw[lake,line width=1.2pt] (333,0) -- (345,0);
\node at (339,6) {0};
\draw[flmauve,line width=1.2pt] (347,0) -- (359,0);
\node at (353,6) {0};
\draw[flterra,line width=1.2pt] (361,0) -- (373,0);
\node at (367,6) {0};
\node at (415,-10) {$f=0$};
\draw[lake,line width=1.2pt] (395,0) -- (407,0);
\node at (401,6) {0};
\draw[flmauve,line width=1.2pt] (409,0) -- (421,0);
\node at (415,6) {0};
\draw[flterra,line width=1.2pt] (423,0) -- (435,0);
\node at (429,6) {0};
\node[align=center,fill=white,inner sep=2pt] at (384,48) {All three rules remain\\exact after either omission.};
\draw[deep!60,->] (363,35) -- (353,14);
\draw[deep!60,->] (405,35) -- (415,14);
\draw[deep!45] (17,-17) -- ++(0,-3) -| (255,-17);
\node at (136,-28) {32 distinct inputs after omitting a flag};
\draw[deep!45] (265,-17) -- ++(0,-3) -| (441,-17);
\node at (353,-28) {48 distinct inputs after omitting a fee test};
\end{tikzpicture}}
\caption{Minimum errors after omitting one feature from \eqref{eq:features}.
Each bar gives the fewest mistakes any Boolean function of the remaining
inputs can make on all 64 markets. With all seven features, each goal has
zero errors.}
\label{fig:loss}
\end{figure}
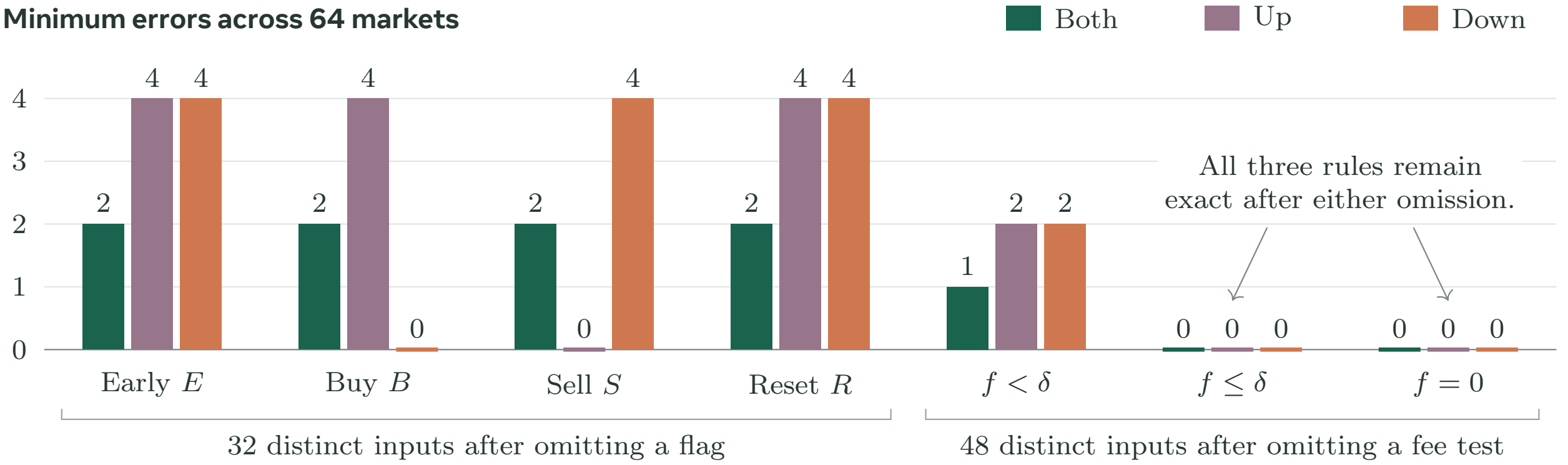

We apply \eqref{eq:collision} to the forward market after dropping each
feature separately, keeping all 64 labels for each objective.
Figure~\ref{fig:loss} explains why the two one-sided rules have different
permission requirements. Without a buy indicator we cannot distinguish
a trader who can capitalize on an upward move from one who must abstain.
The Down objective remains fully identifiable, since selling and abstention
suffice. Dropping the weak comparison or the zero-fee flag merges only cells that
agree on all three answers.

\begin{proposition}[Minimal information among the seven comparisons]\label{prop:five}
Among subsets of the coordinates in \eqref{eq:features}, the unique smallest
subset sufficient to determine all three forward objectives consists of
$E,B,S,R$ and $\ind[f<\delta]$. Each of these five coordinates is necessary even for Both alone over the
full rational domain.
\end{proposition}
\begin{proof}
Without early disclosure, any nonzero order loses money in one state.
With early disclosure, repricing removes the gain, as does a fee at
least as large as the price move. Under a fixed quote and a lower fee,
a gain on
a rise requires permission to buy, and a gain on a fall requires
permission to sell. With the required permissions the trader can take
the profitable side in each desired state and abstain otherwise. These
conditions suffice for all three decisions. For necessity take a
fixed strike, early disclosure, both permissions, $\delta=2$, and $f=1$.
Both is true. Flip any one of the four flags. The answer changes while
all other features stay fixed. For the remaining comparison reduce $\delta$
to one while retaining $f=1$ and the original flags. The weak bound remains
true, the fee remains nonzero, and the best gain is now zero. In each case a
function of the remaining inputs must give the same answer to the two markets.
\end{proof}

\code{PaperFeatures.five\_suffice} and \code{PaperFeatures.necessary} check
these statements in Lean. The second result quantifies over predicates on
the remaining observations. Removing a literal from one formula, as in Section~\ref{sec:forward},
only refutes that particular simplification. The paired markets here rule out
\emph{every} replacement formula that sees the same reduced inputs. The result
is relative to the original seven comparisons. A new feature could summarize
several of them at once. Moreover, compressing the vocabulary after learning
the target would change the identification problem in E4. E4 therefore uses all seven comparisons at every step.

\textbf{What can a reader recover from a summary?}
Let $z(m)$ be the record of market $m$ retained in a formalization. A reader
who sees only a summary $g(z(m))$ must give the same answer for any two markets
with identical records. Let $L_Y(z)$ be the minimum error count in \eqref{eq:collision} for $Y$.
Every deterministic summary $g$ satisfies
\[
                      L_Y(g\circ z)\ \geq\ L_Y(z).
\]
Indeed, a rule that reads the summary can be applied to the original record by
first generating that summary. The reverse may be impossible. For
\emph{Both}, \code{PaperFeatures.no\_recovery} proves in Lean that
after any of the five omissions in Proposition~\ref{prop:five}, no such
rendering and reader can recover the correct answer for every market.

Consider two successive omissions. First the record drops the right to sell.
Then the summary drops whether the trader learns the price before the order.
The 64 markets yield 32 distinct records and then 16 summaries. For \emph{Both}
the minimum error count rises from zero to two and stays at two. Only two
markets admit a guaranteed gain, so predicting failure everywhere already
attains this bound. For \emph{Up} the counts are zero, zero and four. In fact,
\code{PaperFeatures.up\_without\_sale} proves that disabling sales preserves
\emph{Up} throughout the rational model. A trader can abstain on a fall, but
still needs to recognize a rise in time to buy.

These counts measure the consequences of specified omissions. They give no
estimate of how often a human or a language model makes them. A summary can
also flag a missing condition and send the reader back to the source. In the
forward example of Section~\ref{sec:intro}, the relevant evidence is the
order deadline relative to the announcement. Consulting the source
can restore information absent from the formal record.

\subsection{Inferring Conditions for Profitable Trading}
\label{sec:forward}

\subsubsection{Proposing a condition for a two-state forward}
\textbf{A two-state forward.}
A counterparty commits to a zero-premium, one-unit forward. Terminal spot is $100+2\delta$
in the up state and $100$ in the down state, where $\delta>0$. The initial strike is
$100+\delta$. Four bits indicate early disclosure $E$, permission to buy $B$, permission
to sell $S$, and a commitment to reset the strike upon early disclosure $R$. The
per-trade fee is $f\geq 0$ at settlement. Both parameters are rational.
Write $u=1$ for up and $u=-1$ for down. For an allowed position
$a_u\in\{-1,0,1\}$, the terminal net payment is
\begin{equation}
 X_u(a_u)=a_u\,u\delta(1-ER)-|a_u|f .
 \label{eq:payoff}
\end{equation}
Without early disclosure, \eqref{eq:policy} imposes $a_1=a_{-1}$.
We ask whether an admissible order earns strictly positive payoffs in both states
(\emph{Both}), a strict gain up and no loss down (\emph{Up}), or a strict gain down and
no loss up (\emph{Down}). We denote existence of such an order by $\op_g(r)$ for goal
$g$ and market $r$. The three goals share the same payoff function.

\begin{figure}[!ht]
\centering
\begin{tikzpicture}[x=1pt,y=1pt,font=\footnotesize]
\node[anchor=west,inner sep=0] at (0,131) {\textbf{(a)}\quad Net payoff per unit of price movement};
\begin{scope}[shift={(18,56)}]
\fill[tint] (0,0) -- (0,43)-- (84,0) -- cycle;
\foreach \j in {-1,0,1}{
 \draw[flrule] (0,43*\j)--(168,43*\j);
 \node[anchor=east] at (0,43*\j) {$\j$};}
\draw[flaxis] (0,-43)--(0,43) (0,0)--(168,0);
\draw[rust,densely dashed] (84,-43)--(84,49);
\draw[lake,line width=1.3pt] (0,43)--(168,-43);
\foreach \x/\y in {0/43,42/21.5,84/0,168/-43}{
  \draw[draw=lake,fill=white,line width=1pt] (\x,\y) circle (2.5pt);}
\node[anchor=west,text=lake] at (6,9) {Gain};
\node[anchor=west,text=rust,align=left] at (89,27) {Break-even\\fee};
\foreach \x/\a in {0/0,42/{1/2},84/1,168/2}{
  \node[anchor=north] at (\x,-43) {$\a$};}
\node[anchor=north] at (84,-59) {Fee relative to move $f/\delta$};
\end{scope}
\begin{scope}[shift={(214,0)}]
\node[anchor=west,inner sep=0] at (0,131) {\textbf{(b)}\quad Payoffs with early disclosure and $f<\delta$};

\draw[deep!54,->] (58,30)--(222,30);
\draw[deep!54,->] (58,21)--(58,116);
\draw[lake,densely dashed] (58,96)--(184,96)--(184,30);
\draw[deep!34,dotted] (58,30)--(184,96);
\foreach \x/\y in {58/96,184/30,184/96}
  \filldraw[fill=lake,draw=white,line width=.6pt] (\x,\y) circle (3pt);
\draw[deep,fill=white] (58,30) circle (2.6pt);
\node[anchor=east] at (54,30) {$0$};
\node[anchor=east] at (54,96) {$\delta-f$};
\node[anchor=north] at (184,27) {$\delta-f$};
\node[rotate=90] at (12,70) {Payoff if down};
\node at (134,6) {Payoff if up};
\node[anchor=west,text=lake] at (62,105) {Sell on fall};
\node[anchor=east,text=lake] at (182,42) {Buy on rise};
\node[anchor=west,text=lake] at (187,97) {\textbf{Both}};
\node[anchor=west] at (62,21) {Abstain};
\end{scope}
\end{tikzpicture}
\caption{A correctly directed order has net payoff $\delta-f$ at a fixed
strike. (a) Circles mark four representative fee ratios. (b) The four points
give the attainable nonnegative payoff pairs with both permissions. A ban
on selling removes the two upper points. A ban on buying removes the two
points on the right.}
\label{fig:fees}
\end{figure}
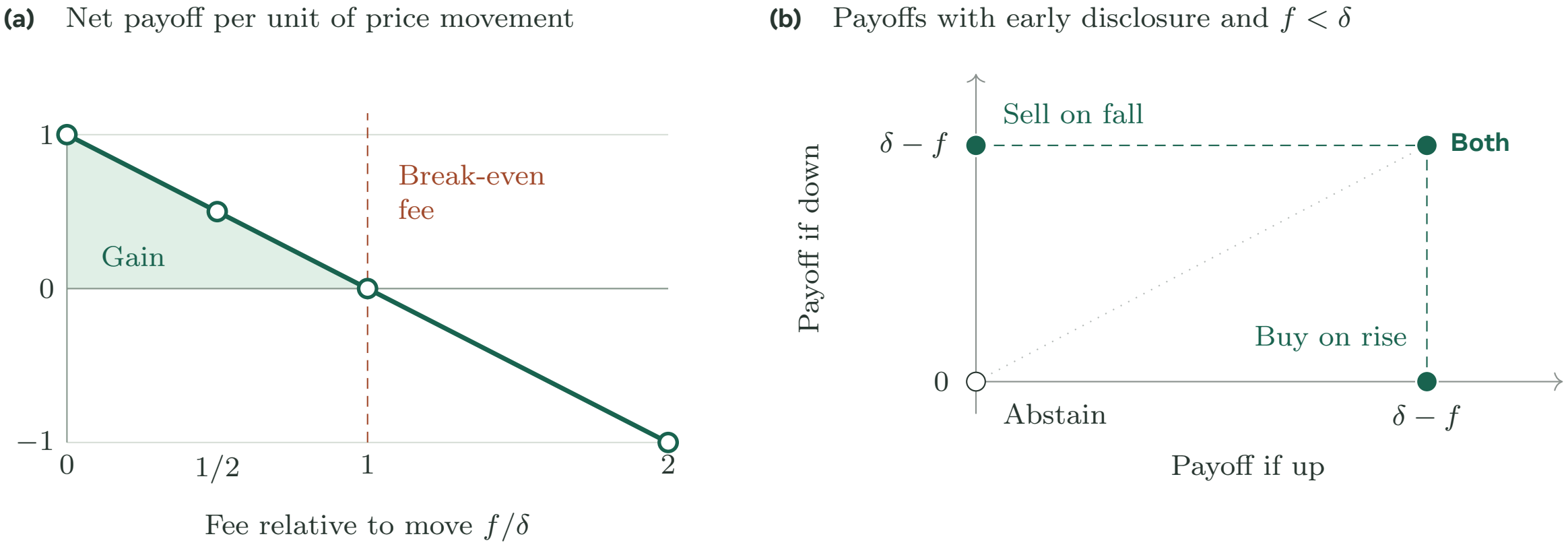

Figure~\ref{fig:fees} illustrates the distinction. When $\delta=2$
and $f=1$, buying on a rise and abstaining on a fall gives payoffs
$(1,0)$. The objective Both also requires permission to sell.

\textbf{Why an action pair is enough.}
In Lean the existential variable ranges over dated decisions. The lemma \code{implementable} reduces that variable to two
actions satisfying the information constraint. One direction evaluates a policy
at the two states. For the other, when a signal is available, use its value to
choose one action or the other. If the actions agree, use a constant policy.
This construction proves that the action search covers every implementable
outcome and that any pair it accepts can be executed. In particular the solver
cannot simply maximize the payoff separately in the two states when the state
is hidden.

The agent observes seven Boolean features
\begin{equation}
 \feat(r)=(E,B,S,R,\ind[f<\delta],\ind[f\leq\delta],\ind[f=0]).
 \label{eq:features}
\end{equation}
For each of the 16 flag settings, we select four $(\delta,f)$ pairs.
They are $(1,0)$, $(2,1)$, $(1,1)$, and $(1,2)$. Write $D$ for these 64 markets.
The first two pairs permit a gain on a correctly directed order at a fixed strike,
the third breaks even, and the last incurs a loss.

\textbf{Searching formulas.}
Each of the seven features can be absent, required true, or required false. This gives
$3^7=2{,}187$ syntactic conjunctions. The execution model supplies labels by enumerating
at most nine action pairs per market. The search removes any literal false on any
positive training example. Every exact conjunction must satisfy this test because each
of its literals is necessary for its own truth. It then enumerates subsets in increasing
length and stops at the first exact fit or at the budget. A lack of positive examples
leaves this particular learner unresolved.

If $p$ literals survive the scan, at most $2^p$ subsets remain. With at least
one positive observation each feature can contribute at most one sign. The
ordering is deterministic given the ordering of the features. Several shortest
rules may fit the observations, and the order then acts as a choice among them.
We use that dependence as an experimental intervention.

\subsubsection{Challenge the proposal with one market}

Suppose the observed markets include trades with a gain and trades with
a loss, but none at break-even. The two fee conditions $f<\delta$ and
$f\leq\delta$ then make identical predictions. The agent compares the
predictions of the surviving rules on unlabeled markets in a fixed
order. It requests the first outcome on which they disagree. In this
example, changing the fee to $\delta$ distinguishes the claims only if
the other trading conditions still permit a gain before fees.

\textbf{Using the answer.}
For the goal Both, the distinguishing market gives an early signal, both
permissions, a fixed strike and $f=\delta=1$. Buying on a rise or selling
on a fall earns exactly zero. If the agent proposed the weak bound, this
market refutes it. The agent records the outcome, refits the rule and
submits the strict bound. Section~\ref{sec:e3} reports the same test for
both one-sided objectives.

\textbf{Two forms of feedback.}
A membership query asks for the outcome in a market the agent selects.
An exhaustive checker can instead select a market where the current
rule is wrong and return it to the agent. Section~\ref{sec:feedback}
measures the value of returning this information. In either case, if
two markets have the same visible inputs and opposite outcomes, no
revision of the rule can resolve the conflict. The agent must recover
an omitted field or leave the question unresolved.

\subsubsection{Check a proof or a counterexample}

A positive example establishes that a feasible order exists. For a
negative example the checker has to rule out \emph{every} feasible
order. In the forward model it enumerates the admissible pairs and
checks the signs of their payoffs. A failed proof attempt leaves the
claim open. We report a refutation only when Lean accepts a separate
proof of a violation.

\textbf{When does a grid suffice?}
Agreement on a finite list of markets generally leaves infinitely many
others untested. In this model, a structural property of the payoff
function makes the 64 representatives sufficient.

\begin{theorem}[Coverage]\label{thm:cells}
For each of the three goals and any predicate $h$ of the seven features,
\begin{equation}
 \big[\forall r\in D,\ \op_g(r)\iff h(\feat(r))\big]\quad\Longleftrightarrow\quad
 \big[\forall r,\ \op_g(r)\iff h(\feat(r))\big],
 \label{eq:cover}
\end{equation}
where the right side ranges over all admissible rational markets in this model.
\end{theorem}
\begin{proof}
Every market shares its features with a representative. The four fee bands are zero,
strictly between zero and $\delta$, equal to $\delta$, and above $\delta$.
Within a feature cell, disclosure and permissions preserve exactly the admissible
order pairs. For each state and order, \eqref{eq:payoff} is one of
$0,-f,\delta-f,-\delta-f$. Its strict and weak signs are fixed within the cell.
Consequently the same order pairs witness success throughout the cell. Agreement on
the representative transfers to every member. Restriction to $D$ gives the converse.
\end{proof}

The Lean theorem \code{sufficient\_grid} formalizes this argument
independently of which rule the agent selects.

\textbf{What breaks the reduction?}
Replace a strict gain with a gain of at least two dollars. Consider
two informed traders facing the same fixed-strike rule and both
permissions. At $(\delta,f)=(2,1)$ and $(4,1)$ their best gains are
one and three. All seven comparisons agree, yet the answers differ.
Even a complete set of labels for the original cells would leave this
new question unresolved.

\textbf{What the proof certifies.}
For Both the agent supplies the right side of the equivalence below.
The researcher supplies \code{Opportunity} and the tactic
\code{solve\_market}. The generated theorem quantifies over all
admissible rational moves and fees.

\begin{quote}
\ttfamily\raggedright
theorem result (r : Rules) :\\
\quad Opportunity r .guaranteed $\leftrightarrow$\\
\qquad r.early = true $\land$ r.buy = true $\land$ r.sell = true $\land$\\
\qquad r.reset = false $\land$ r.fee < r.move := by\\
\quad solve\_market
\end{quote}

The experiments vary how much feedback the agent receives. In a
fixed evaluation we freeze its first proposal before checking any
withheld cases. In an interactive run the agent can revise the proposal
within its budget. A release always states the domain of the certificate.
The trees of Section~\ref{sec:feedback} have finite certificates.
The price rule of Section~\ref{sec:primitive} uses a general lifting
argument supplied by the researchers. \appref{app:examples} follows
these distinctions through five examples.

\subsubsection{Searching a fixed set of comparisons}
\label{sec:e3}

E2 shows which observations can carry the answer. In E3 we restore all
seven features and ask whether a search procedure can find a rule for
each objective without receiving the rule itself.

\textbf{Budgeted search.}
We cross length-ordered and random search with and without positive-example pruning.
The budget counts conjunctions inspected per objective after preprocessing. It excludes
label generation, pruning, and proof checking. Random orders are shared across objectives
within a seed and restricted to the surviving candidates for the pruned runs. We use
1,000 seeds and report sample standard deviations over seed-level totals. We separately
audit every distinct formula that could be returned on the full grid.

Pruning reduces the candidate sets from 2,187 to 64, 32, and 32 for Both, Up, and Down.
In length order the first verified rules occur at ranks 58, 27, and 27 after pruning,
versus 942, 446, and 542 beforehand. At 16 proposals, random order within the pruned
pool does better than length order. At 64, both pruned methods solve all three goals
but random order returns only $1.53\pm0.89$ shortest rules on average, compared
with three for length order.
Each goal has two matching expressions. The longer one adds a redundant weak fee bound.

\begin{figure}[!ht]
\centering
\resizebox{\linewidth}{!}{
\begin{tikzpicture}[x=1pt,y=1pt,font=\footnotesize]
\begin{scope}[xshift=0pt]
\node[font=\small] at (98,122) {\textbf{(a) All formulas}};
\draw[flrule] (0,0)--(193,0);
\node[anchor=east] at (0,0) {0};
\draw[flrule] (0,35)--(193,35);
\node[anchor=east] at (0,35) {1};
\draw[flrule] (0,70)--(193,70);
\node[anchor=east] at (0,70) {2};
\draw[flrule] (0,105)--(193,105);
\node[anchor=east] at (0,105) {3};
\node[anchor=north] at (0.00,0.00) {0};
\node[anchor=north] at (45.18,0.00) {512};
\node[anchor=north] at (90.37,0.00) {1024};
\node[anchor=north] at (135.55,0.00) {1536};
\node[anchor=north] at (193.00,0.00) {2187};
\draw[flaxis] (0,106)--(0,0)--(193,0);
\node at (96,-24) {Proposals per objective};
\draw[lake,line width=1.25pt] (0.00,0.00)--(39.36,0.00)--(39.36,35.00)--(47.83,35.00)--(47.83,70.00)--(83.13,70.00)--(83.13,105.00)--(193.00,105.00);
\draw[rust,thick,densely dashed] (0.00,0.00)--(1.68,1.82)--(3.35,3.62)--(5.03,5.40)--(6.71,7.17)--(8.38,8.93)--(10.06,10.66)--(11.74,12.39)--(13.41,14.09)--(15.09,15.78)--(16.77,17.46)--(18.44,19.11)--(20.12,20.76)--(21.80,22.38)--(23.47,23.99)--(25.15,25.59)--(26.83,27.17)--(28.50,28.73)--(30.18,30.28)--(31.86,31.81)--(33.53,33.33)--(35.21,34.82)--(36.89,36.31)--(38.56,37.78)--(40.24,39.23)--(41.92,40.67)--(43.59,42.09)--(45.27,43.49)--(46.95,44.88)--(48.63,46.25)--(50.30,47.61)--(51.98,48.95)--(53.66,50.28)--(55.33,51.59)--(57.01,52.88)--(58.69,54.16)--(60.36,55.42)--(62.04,56.66)--(63.72,57.89)--(65.39,59.11)--(67.07,60.31)--(68.75,61.49)--(70.42,62.66)--(72.10,63.81)--(73.78,64.94)--(75.45,66.06)--(77.13,67.17)--(78.81,68.25)--(80.48,69.32)--(82.16,70.38)--(83.84,71.42)--(85.51,72.44)--(87.19,73.45)--(88.87,74.44)--(90.54,75.42)--(92.22,76.38)--(93.90,77.33)--(95.57,78.26)--(97.25,79.17)--(98.93,80.07)--(100.60,80.95)--(102.28,81.81)--(103.96,82.66)--(105.63,83.50)--(107.31,84.31)--(108.99,85.12)--(110.66,85.90)--(112.34,86.67)--(114.02,87.43)--(115.69,88.17)--(117.37,88.89)--(119.05,89.60)--(120.72,90.29)--(122.40,90.96)--(124.08,91.62)--(125.75,92.26)--(127.43,92.89)--(129.11,93.50)--(130.78,94.10)--(132.46,94.68)--(134.14,95.24)--(135.81,95.79)--(137.49,96.32)--(139.17,96.84)--(140.84,97.34)--(142.52,97.83)--(144.20,98.30)--(145.88,98.75)--(147.55,99.19)--(149.23,99.61)--(150.91,100.01)--(152.58,100.40)--(154.26,100.78)--(155.94,101.13)--(157.61,101.48)--(159.29,101.80)--(160.97,102.11)--(162.64,102.41)--(164.32,102.69)--(166.00,102.95)--(167.67,103.20)--(169.35,103.43)--(171.03,103.64)--(172.70,103.84)--(174.38,104.03)--(176.06,104.19)--(177.73,104.35)--(179.41,104.48)--(181.09,104.60)--(182.76,104.71)--(184.44,104.80)--(186.12,104.87)--(187.79,104.92)--(189.47,104.97)--(191.15,104.99)--(192.82,105.00)--(193.00,105.00);
\draw[draw=rust,fill=white,line width=.95pt] (11.30,11.83) circle (2pt);
\draw[draw=rust,fill=white,line width=.95pt] (45.18,42.18) circle (2pt);
\draw[draw=rust,fill=white,line width=.95pt] (90.37,73.81) circle (2pt);
\draw[draw=rust,fill=white,line width=.95pt] (193.00,105.00) circle (2pt);
\draw[flplum,thick,densely dotted] (0.00,0.00)--(1.68,0.91)--(3.35,1.81)--(5.03,2.70)--(6.71,3.59)--(8.38,4.46)--(10.06,5.33)--(11.74,6.19)--(13.41,7.05)--(15.09,7.89)--(16.77,8.73)--(18.44,9.56)--(20.12,10.38)--(21.80,11.19)--(23.47,12.00)--(25.15,12.79)--(26.83,13.58)--(28.50,14.37)--(30.18,15.14)--(31.86,15.90)--(33.53,16.66)--(35.21,17.41)--(36.89,18.15)--(38.56,18.89)--(40.24,19.61)--(41.92,20.33)--(43.59,21.04)--(45.27,21.75)--(46.95,22.44)--(48.63,23.13)--(50.30,23.80)--(51.98,24.48)--(53.66,25.14)--(55.33,25.79)--(57.01,26.44)--(58.69,27.08)--(60.36,27.71)--(62.04,28.33)--(63.72,28.95)--(65.39,29.55)--(67.07,30.15)--(68.75,30.75)--(70.42,31.33)--(72.10,31.90)--(73.78,32.47)--(75.45,33.03)--(77.13,33.58)--(78.81,34.13)--(80.48,34.66)--(82.16,35.19)--(83.84,35.71)--(85.51,36.22)--(87.19,36.73)--(88.87,37.22)--(90.54,37.71)--(92.22,38.19)--(93.90,38.66)--(95.57,39.13)--(97.25,39.58)--(98.93,40.03)--(100.60,40.47)--(102.28,40.91)--(103.96,41.33)--(105.63,41.75)--(107.31,42.16)--(108.99,42.56)--(110.66,42.95)--(112.34,43.34)--(114.02,43.71)--(115.69,44.08)--(117.37,44.44)--(119.05,44.80)--(120.72,45.14)--(122.40,45.48)--(124.08,45.81)--(125.75,46.13)--(127.43,46.45)--(129.11,46.75)--(130.78,47.05)--(132.46,47.34)--(134.14,47.62)--(135.81,47.90)--(137.49,48.16)--(139.17,48.42)--(140.84,48.67)--(142.52,48.91)--(144.20,49.15)--(145.88,49.37)--(147.55,49.59)--(149.23,49.80)--(150.91,50.01)--(152.58,50.20)--(154.26,50.39)--(155.94,50.57)--(157.61,50.74)--(159.29,50.90)--(160.97,51.06)--(162.64,51.20)--(164.32,51.34)--(166.00,51.48)--(167.67,51.60)--(169.35,51.71)--(171.03,51.82)--(172.70,51.92)--(174.38,52.01)--(176.06,52.10)--(177.73,52.17)--(179.41,52.24)--(181.09,52.30)--(182.76,52.35)--(184.44,52.40)--(186.12,52.43)--(187.79,52.46)--(189.47,52.48)--(191.15,52.50)--(192.82,52.50)--(193.00,52.50);
\draw[draw=flplum,fill=white,line width=.95pt] (11.30,6.12) ++(-1.8,-1.8) rectangle ++(3.6,3.6);
\draw[draw=flplum,fill=white,line width=.95pt] (45.18,21.56) ++(-1.8,-1.8) rectangle ++(3.6,3.6);
\draw[draw=flplum,fill=white,line width=.95pt] (90.37,37.73) ++(-1.8,-1.8) rectangle ++(3.6,3.6);
\draw[draw=flplum,fill=white,line width=.95pt] (193.00,53.41) ++(-1.8,-1.8) rectangle ++(3.6,3.6);
\end{scope}
\begin{scope}[xshift=241pt]
\node[font=\small] at (98,122) {\textbf{(b) Positive-example pruning}};
\draw[flrule] (0,0)--(193,0);
\node[anchor=east] at (0,0) {0};
\draw[flrule] (0,35)--(193,35);
\node[anchor=east] at (0,35) {1};
\draw[flrule] (0,70)--(193,70);
\node[anchor=east] at (0,70) {2};
\draw[flrule] (0,105)--(193,105);
\node[anchor=east] at (0,105) {3};
\node[anchor=north] at (0.00,0.00) {0};
\node[anchor=north] at (48.25,0.00) {16};
\node[anchor=north] at (96.50,0.00) {32};
\node[anchor=north] at (144.75,0.00) {48};
\node[anchor=north] at (193.00,0.00) {64};
\draw[flaxis] (0,106)--(0,0)--(193,0);
\node at (96,-24) {Proposals per objective};
\draw[lake,line width=1.25pt] (0.00,0.00)--(81.42,0.00)--(81.42,35.00)--(81.42,35.00)--(81.42,70.00)--(174.91,70.00)--(174.91,105.00)--(193.00,105.00);
\draw[rust,thick,densely dashed] (0.00,0.00)--(3.02,5.47)--(6.03,10.78)--(9.05,15.93)--(12.06,20.92)--(15.08,25.76)--(18.09,30.44)--(21.11,34.95)--(24.12,39.31)--(27.14,43.51)--(30.16,47.56)--(33.17,51.44)--(36.19,55.16)--(39.20,58.73)--(42.22,62.14)--(45.23,65.39)--(48.25,68.48)--(51.27,71.41)--(54.28,74.19)--(57.30,76.80)--(60.31,79.26)--(63.33,81.56)--(66.34,83.70)--(69.36,85.68)--(72.38,87.51)--(75.39,89.17)--(78.41,90.68)--(81.42,92.03)--(84.44,93.22)--(87.45,94.25)--(90.47,95.12)--(93.48,95.83)--(96.50,96.39)--(99.52,96.93)--(102.53,97.45)--(105.55,97.95)--(108.56,98.44)--(111.58,98.91)--(114.59,99.36)--(117.61,99.79)--(120.62,100.21)--(123.64,100.61)--(126.66,100.99)--(129.67,101.35)--(132.69,101.70)--(135.70,102.03)--(138.72,102.34)--(141.73,102.64)--(144.75,102.92)--(147.77,103.18)--(150.78,103.42)--(153.80,103.65)--(156.81,103.85)--(159.83,104.05)--(162.84,104.22)--(165.86,104.38)--(168.88,104.51)--(171.89,104.64)--(174.91,104.74)--(177.92,104.83)--(180.94,104.90)--(183.95,104.95)--(186.97,104.98)--(189.98,105.00)--(193.00,105.00);
\draw[draw=rust,fill=white,line width=.95pt] (48.25,67.20) circle (2pt);
\draw[draw=rust,fill=white,line width=.95pt] (96.50,96.00) circle (2pt);
\draw[draw=rust,fill=white,line width=.95pt] (193.00,105.00) circle (2pt);
\draw[flplum,thick,densely dotted] (0.00,0.00)--(3.02,2.73)--(6.03,5.39)--(9.05,7.97)--(12.06,10.46)--(15.08,12.88)--(18.09,15.22)--(21.11,17.48)--(24.12,19.66)--(27.14,21.76)--(30.16,23.78)--(33.17,25.72)--(36.19,27.58)--(39.20,29.37)--(42.22,31.07)--(45.23,32.69)--(48.25,34.24)--(51.27,35.71)--(54.28,37.09)--(57.30,38.40)--(60.31,39.63)--(63.33,40.78)--(66.34,41.85)--(69.36,42.84)--(72.38,43.75)--(75.39,44.59)--(78.41,45.34)--(81.42,46.01)--(84.44,46.61)--(87.45,47.12)--(90.47,47.56)--(93.48,47.92)--(96.50,48.19)--(99.52,48.46)--(102.53,48.72)--(105.55,48.98)--(108.56,49.22)--(111.58,49.45)--(114.59,49.68)--(117.61,49.90)--(120.62,50.10)--(123.64,50.30)--(126.66,50.49)--(129.67,50.68)--(132.69,50.85)--(135.70,51.02)--(138.72,51.17)--(141.73,51.32)--(144.75,51.46)--(147.77,51.59)--(150.78,51.71)--(153.80,51.82)--(156.81,51.93)--(159.83,52.02)--(162.84,52.11)--(165.86,52.19)--(168.88,52.26)--(171.89,52.32)--(174.91,52.37)--(177.92,52.41)--(180.94,52.45)--(183.95,52.47)--(186.97,52.49)--(189.98,52.50)--(193.00,52.50);
\draw[draw=flplum,fill=white,line width=.95pt] (48.25,34.69) ++(-1.8,-1.8) rectangle ++(3.6,3.6);
\draw[draw=flplum,fill=white,line width=.95pt] (96.50,48.58) ++(-1.8,-1.8) rectangle ++(3.6,3.6);
\draw[draw=flplum,fill=white,line width=.95pt] (193.00,53.41) ++(-1.8,-1.8) rectangle ++(3.6,3.6);
\end{scope}
\draw[lake,line width=1.25pt] (2,-43)--(20,-43) node[anchor=west,deep] {Length order};
\draw[rust,thick,densely dashed] (122,-43)--(140,-43) node[anchor=west,deep] {Random, any valid rule};
\draw[draw=rust,fill=white,line width=.95pt] (131,-43) circle (2pt);
\draw[flplum,thick,densely dotted] (286,-43)--(304,-43) node[anchor=west,deep] {Random, shortest rule};
\draw[draw=flplum,fill=white,line width=.95pt] (293.2,-44.8) rectangle ++(3.6,3.6);
\end{tikzpicture}}
\caption{Number of forward goals solved out of three versus proposals per goal.
Panels use different horizontal scales. Solid steps show exact first-match
ranks. Random order can return either of two valid rules. The dashed curve
gives the expected number of valid rules from \eqref{eq:random} and the dotted
curve counts only shortest rules. Markers give means from 1,000 permutations
at selected budgets.}
\label{fig:budgets}
\end{figure}
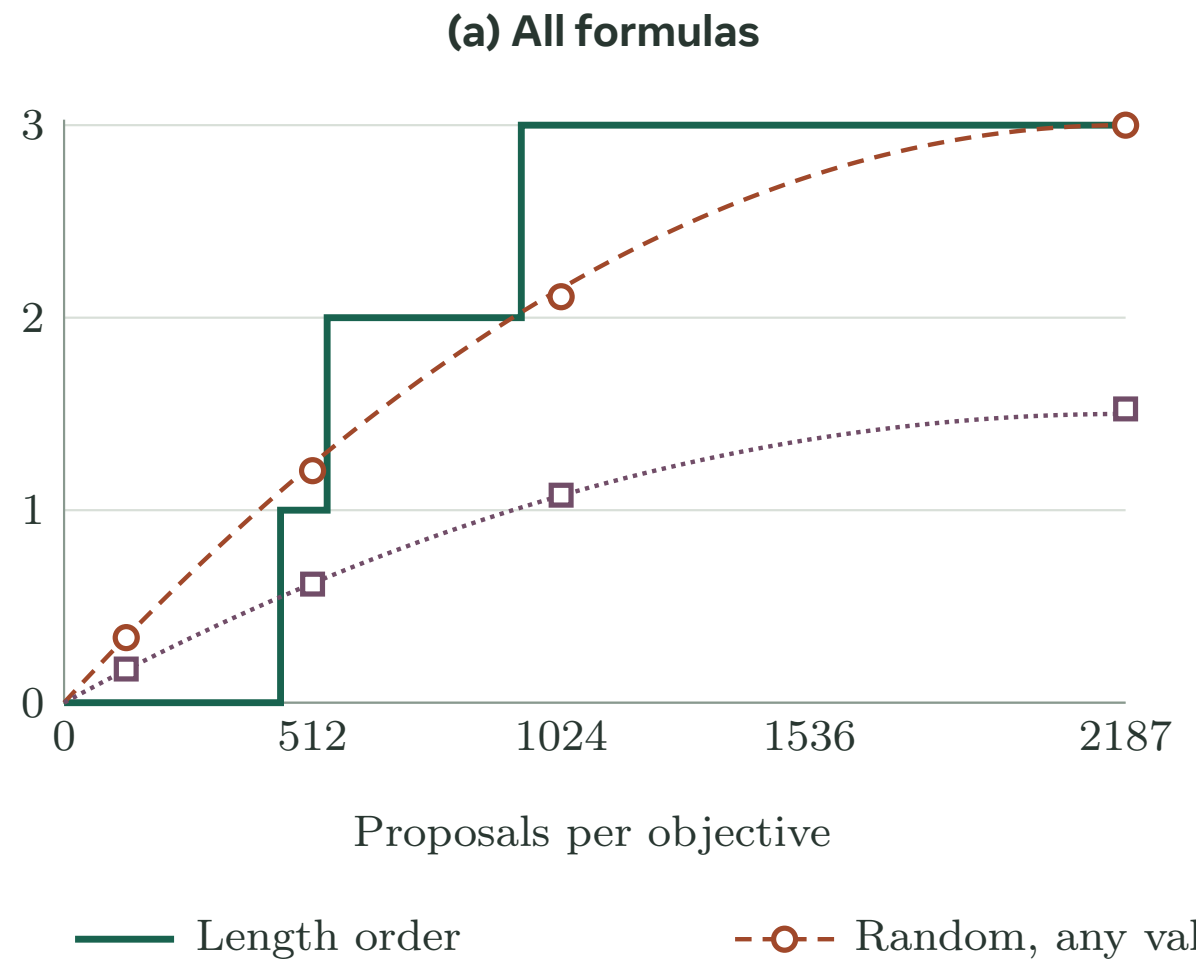

The shape of the curves in Figure~\ref{fig:budgets} follows from the grammar.
Before pruning, all formulas of length below four must fail. A random permutation
can reach a long expression immediately, though only two of 2,187 proposals solve
any one objective. After pruning, the larger pool for Both contains the subsets
of six surviving literals. The 57 subsets of size at most four precede every
five-literal solution. For a one-sided goal, five literals survive and the first
26 subsets have size at most three. These counts explain the plateaus at small
budgets and the jumps when length order reaches the first viable size.

A simpler baseline is available because the family consists of
conjunctions. Find-S \citep{finds} takes all signed literals shared by
the positive examples. Whenever some conjunction separates the classes,
this one must also exclude every negative. We check it once and then try
deleting each literal, retaining deletions that preserve the fit. This
takes just 7, 6 and 6 checks and returns the same three shortest
rules. Greedy deletion ensures that no remaining literal can be removed.
Exhaustive search establishes minimum length in this particular grammar.
The direct method is preferable on the complete grid.

\textbf{What the three formulas say.}
Define $C=E\land\neg R\land(f<\delta)$. The shortest rules are
\begin{equation}
 \op_{\rm Both}\iff C\land B\land S,\qquad
 \op_{\rm Up}\iff C\land B,\qquad
 \op_{\rm Down}\iff C\land S .
 \label{eq:rules}
\end{equation}
Lean checks all three equivalences, 192 grid judgments, and 13 single-literal deletion
witnesses. Permission to sell drops out for Up because the trader may abstain in the
down state. Equation~\eqref{eq:rules} describes a committed counterparty. It leaves
open how that counterparty would set prices in equilibrium.

\textbf{Boundary ablation.}
Remove all 16 break-even markets, train on the remaining 48, and interchange the
enumeration order of $f<\delta$ and $f\leq\delta$. Both orders fit all 144 training
labels. Trying the weak comparison first yields 15/16, 14/16, and 14/16 correct
held-out labels. Lean refutes all three proposed equivalences. With early disclosure,
both permissions, a fixed quote and $f=\delta=1$, a correctly directed order breaks
even and cannot earn a strict gain. Trying the strict comparison first gives 48/48
and three valid rules. Restoring equality cases makes both orders succeed.

All held-out labels here are negative. An always-negative predictor also scores 48/48
on this slice while missing all ten positive labels in the full grid. The ablation
tests whether the chosen examples distinguish neighboring claims. Its accuracy alone
cannot validate a universal statement.

\textbf{What would a random split test?}
Suppose two fixed rules disagree on $d$ of the $N$ markets and we hold
out $h$ markets uniformly without replacement. Training cannot
distinguish the rules exactly when all $d$ disagreements are held out.
For $d\leq h$ this has probability
\begin{equation}
 \Pr(\text{no disagreement in training})
 =\frac{\binom{N-d}{h-d}}{\binom{N}{h}}
 =\frac{\binom{h}{d}}{\binom{N}{d}} .
 \label{eq:miss}
\end{equation}
The strict and weak rules disagree on one market for Both and two each
for Up and Down. With $N=64$ and $h=16$, the probabilities are $1/4$,
$5/84$ and $5/84$. Holding out every equality makes all three pairs
indistinguishable by construction. These probabilities concern a fixed
pair of rules and do not measure overall search accuracy.

\textbf{A one-query replay.}
We ran the loop in Figure~\ref{fig:loop} separately for each objective,
starting from the same 48 labeled markets and the weak-first order.
The agent chooses the first unlabeled market on which the surviving
rules disagree. In all three runs, one outcome suffices. Lean checks
three refutations and three corrected universal equivalences. Only
one of the 16 possible queries would distinguish the two predictions
for Both, and two would do so for each one-sided goal. This replay
isolates a single missing boundary. It leaves the original frozen
scores unchanged. We next start with no labels.

\subsubsection{Choosing informative markets}
\label{sec:e4}

In E4 we charge one unit per label and hold the candidate family fixed.
For this comparison, we merge formulas with identical predictions on
$D$. Let $\vs$ denote the distinct functions consistent with the
observations so far. A query $(r,y)$ eliminates every $h$ for which
$h(\phi(r))\ne y$. A balanced policy uses generalized binary search
\citep{gbs} to split the remaining predictions as evenly as possible,
\begin{equation}
 r^\star\in\arg\min_{r\in D}\left|2\sum_{h\in\vs}\ind[h(\feat(r))]-|\vs|\right|.
 \label{eq:query}
\end{equation}
Here the oracle is noiseless and the family contains each of the three
target functions.
We compare a random permutation of the grid, the same permutation with unanimous cells
skipped, and the balanced split in \eqref{eq:query} with uniform tie breaking.
All policies stop at exact identification and see a label only upon querying it.
Their common hypothesis set contains one representative per distinct function.
Only the offline evaluator and the teacher have access to the complete label table.

\textbf{The cost with an informed teacher.}
The four fee bands form an ordered set. Each fee literal selects a prefix or suffix,
so a nonempty conjunction selects an interval of bands and a subcube of flag settings.
Conversely, the three available cuts and their complements express every such interval.
There are $3^4\binom{5}{2}+1=811$ functions, including the always-false function.
A teacher knows which function to identify.

\begin{proposition}[Minimum teaching set]\label{prop:teacher}
For a nonempty target, let $d$ be the number of fixed flags, $[\ell,h]\subseteq
\{0,1,2,3\}$ its band interval, and $m$ its number of positive grid cells. The minimum
number of labeled cells that distinguish it from every other function is
\begin{equation}
 d+\ind[\ell>0]+\ind[h<3]+1+\ind[m>1].
 \label{eq:teaching}
\end{equation}
The empty target requires 64 labels.
\end{proposition}
Opposite positive corners force coverage of the target. One negative example for each
possible one-coordinate expansion rules out every strict enlargement. We give the
matching lower bound in \appref{app:teaching}. A teacher's minimum and the cost of a
learner without access to the answer measure different quantities.

\begin{figure}[ht]
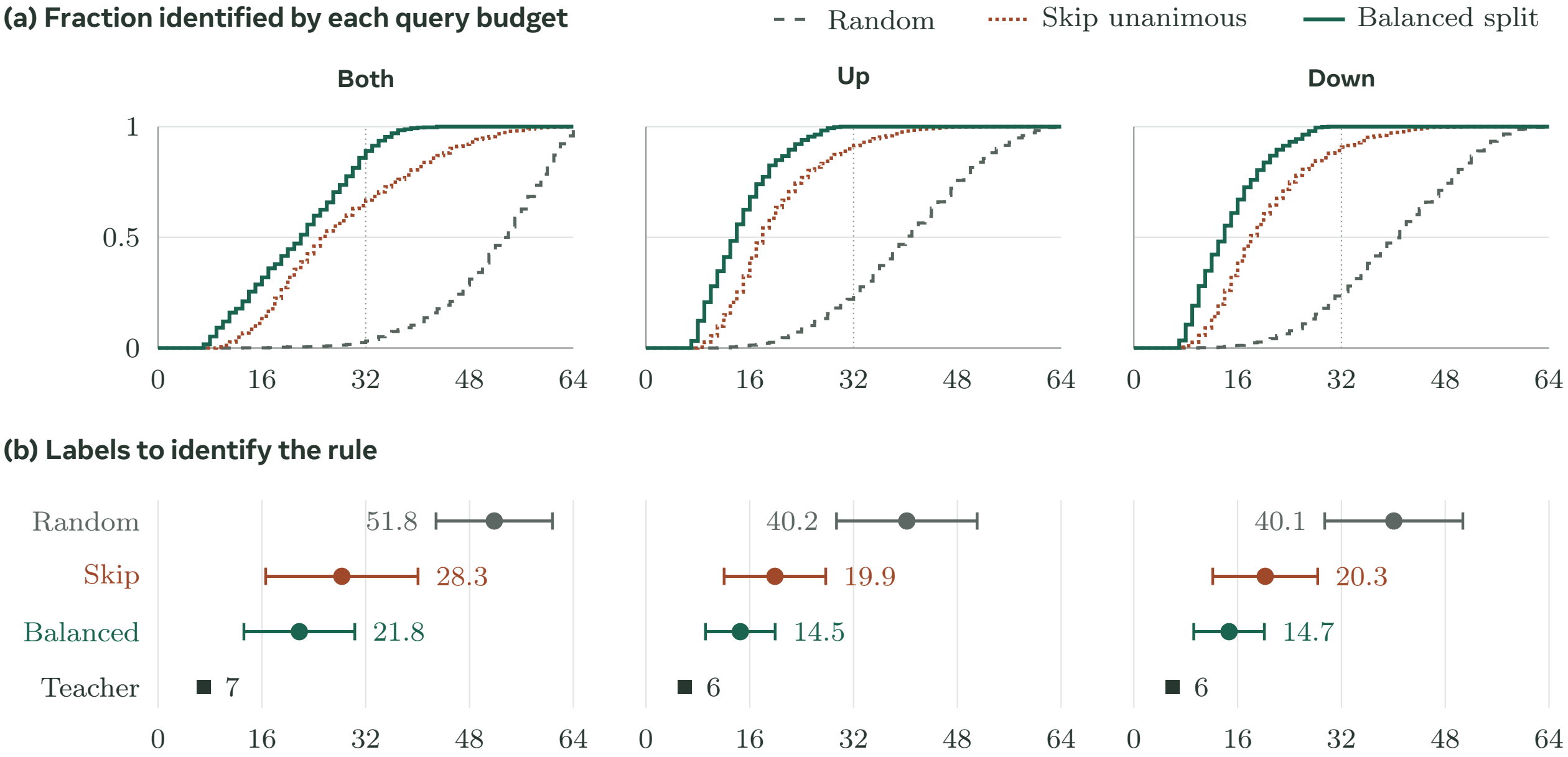

\centering
\resizebox{\linewidth}{!}{\queryPlot}
\caption{Identifying the correct trading rule. The top panels give the fraction
of runs that finish by each label budget. Dotted vertical guides mark 32 labels.
The lower panels show means and one sample standard deviation across the same
1,000 runs. A teacher who knows the target can choose a minimum set directly.}
\label{fig:query}
\end{figure}

For Both, random sampling uses 51.8 labels on average. Skipping markets
on which all remaining functions agree lowers the mean to 28.3. The
balanced policy further lowers it to 21.8. This comparison isolates the
benefit of choosing among markets where the learner still has a question.
The distributions
in Figure~\ref{fig:query} vary considerably across runs. Only two markets are positive
for Both, compared with four each for Up and Down. A random order can spend many queries
before revealing a positive example. A teacher needs only seven, six, and six examples,
respectively. The gap reflects the teacher's access to the answer.

As a stress test we use each of the 811 functions as a synthetic target.
Balanced splitting averages 15.89 queries, compared with $20.25\pm0.48$ for
skipping unanimous labels and 38.46 for random sampling. The worst case stays
at 64 queries because the empty target forces every exact strategy to visit
all 64 markets.

\textbf{What a hard label budget buys.}
At 32 queries, the balanced policy has identified Both in 890 of 1,000 runs,
compared with 668 for skipping unanimous cells and 32 for random sampling.
For each one-sided goal, all 1,000 balanced runs finish within the same
budget. The two-sided rule requires both permissions at once, so fewer
queries can elicit a positive answer. The empty target in the synthetic sweep gives only negative answers and
still requires a full search, regardless of the average savings.

A single run can reverse this average ranking.
Figure~\ref{fig:trace} in \appref{app:controls} follows one such run
through the query that identifies the correct fee comparison.

\textbf{An upper bound with one query.}
With all fields visible, hide the labels of the 16 equality cases for
every distinct function in the forward grammar. Grouping functions by the
remaining 48 labels yields 243 singleton groups, 243 pairs and a group of
82 with no positive training label. The learner abstains on the last
group. Exhaustive comparison shows that each possible query splits those
82 into groups of 16 and 66. Neither answer can identify the target.
One disagreement query per ambiguous pair identifies all 486 targets
in pairs. Including the singletons gives 729 of 811 exact identifications.
A uniformly chosen equality row instead gives 339 in expectation, counting
the same singletons and abstentions. Any disagreement query resolves a
pair, so this test provides no evidence for a particular tie breaker.

\subsubsection{Separating missing observations from missing fields}
\label{sec:omission}

A label can reveal that two markets require different decisions even
when the learner has no way to tell them apart. For instance, hiding
the strict fee comparison merges a profitable trade with a break-even
trade (\appref{case:forward}). We vary labels and fields separately
to distinguish these failures. The three forward objectives share a market.
A fourth objective asks whether a short-sale ban raises the price in
432 two-investor markets (Section~\ref{sec:exchange}).

For each objective we either retain all fields or omit one, and we
either keep all labels or withhold every equality case. The forward
tasks have seven fields and the price task has 18, yielding
$2[3(1+7)+(1+18)]=86$ settings. Success requires a unique surviving
prediction vector on the entire grid that agrees with every label.

Let $z_S(x)$ record the fields of market $x$ visible to the learner.
Even a complete set of labels cannot separate markets with identical
records. Which additional fields resolve all observed conflicts?
Let $A$ be a set of fields recoverable from the
source and $D(x,x')$ the fields on which $x$ and $x'$ differ.
The next criterion is the discernibility condition for decision
tables \citep{discernibility}.

\begin{proposition}[Repair]\label{prop:repair}
On any domain a predicate of $z_{S\cup A}$ agrees with $Y$ everywhere
if and only if $D(x,x')\cap A\ne\varnothing$ for each pair with
$Y(x)\ne Y(x')$ and $z_S(x)=z_S(x')$.
\end{proposition}
\begin{proof}
A successful predicate must separate every such pair. Conversely, return
true on a record exactly when some positive market has that record.
The condition excludes a negative market with the same record.
\end{proof}

The source auditor returns a smallest set of available columns satisfying
the criterion for the observed pairs. With one omitted field there is
only one possible repair. Each policy can request at most one additional label. We consider
unlabeled rows on which the surviving rules disagree and unlabeled
copies of positive records, preferring those nearest to an observed
positive. Why probe a record even when the surviving rules agree?
With the strict fee test and the equality labels hidden, all
surviving rules agree within each forward objective. Each predicts
a gain at break-even for some market. Probing an unlabeled copy
of a positive record exposes the error and authorizes a repair.

\textbf{What accounts for perfect recovery?}
The fixed record identifies 33 of 86 prediction vectors. Querying
alone identifies 58 and repairing alone 47. Restoring all omitted
columns before querying and restoring only on conflict both identify
all 86. The latter uses 28 columns and 39 labels compared with 78
and 43. These are input savings under a favorable specification.
Table~\ref{tab:controlled} reports the costs and the types of failures.
This comparison gives the learner access to the original columns and
guarantees that the rule family contains a correct expression after
restoration. We next examine the consequences of weakening those
conditions.

\subsection{Transfer to Nine Financial Tasks}
\label{sec:transfer}

\subsubsection{Markets, decisions and risks}

We asked three isolated Codex sessions to construct
new questions from the existing financial library without seeing the
manuscript or the learner. We kept all nine, including tasks outside
the original rule family. The generators could inspect the model
definitions. All three used the same model family, so these questions
test transfer within the existing library.

\textbf{Trading and participation.}
The auction varies the focal value, bid and rival bid over four levels
and assigns ties to either participant (128 rows). We ask whether the
focal bidder realizes strictly positive surplus. The bank example
varies insurance, a complete contingent plan, the selected depositor
and a payout requirement (64 rows). The dealer example tests a buy or
sell limit against a competitive quote, varying the informed share
and limit in quarter steps (50 rows). Both the auction and the dealer model represent each numeric field by a
series of threshold comparisons.

\textbf{Contract and investment decisions.}
A call and a put on different assets must jointly cover a payment
of 15 at expiry (64 rows). The binomial experiment compares the
premium with the replication cost for two state payments (128 rows).
The investment experiment compares immediate exercise with waiting
to learn demand, allowing abandonment at zero and exercising now at a
tie (64 rows). Each input takes two values.

\textbf{Risk and financing.}
The portfolio must meet a variance limit as the two volatilities,
weight, correlation and limit vary (64 rows). A credit portfolio
with three mutually exclusive loss events must meet a bound on
expected shortfall at 95\% or 97.5\% confidence (128 rows).
The funding experiment tests both interim balances on a deterministic
two-date path with a bid--ask spread and a credit line, without
imposing terminal solvency (128 rows). The exact amounts and units
are in each task's archived description.

\textbf{Matched observations.}
Independent Python and Lean computations
agree on all 818 binary outcomes. For each question we draw 100 masks
and label splits. Each hides two randomly chosen fields and reveals
half the labels. All policies share these starting points. The resulting
900 trials measure sensitivity to missing information on nine fixed
grids (\appref{app:transfer}).

\subsubsection{What fails after the question changes?}

\textbf{The rule learner fails to transfer.}
With the original conjunctions, on-demand repair and one available
query, the agent abstains on all 900 trials. Relaxing the rule family
allows a simple alternative. Predict the observed label in a cell
when it is consistent. Return a complete vector only when every cell
has evidence and none contains a conflict. We compare uniform queries
with a coverage policy that visits large unseen cells first, then probes
duplicates. We allow up to eight queries and cross each policy with
three levels of access to the source. A learner can restore all omitted
fields at the start, restore fields on conflict or stop at a conflict
without retrieving any fields.

\textbf{Coverage can produce false confidence.}
With conflict-triggered restoration, coverage returns 70 complete
vectors, of which 69 are wrong (Table~\ref{tab:cell}). In the option
task alone, 29 trials reach every visible cell while missing an
opposite outcome inside one. Restoring all fields makes every row
distinct, leaving too many unseen cells to return any complete vector.
A fully labeled check confirms that 189 of 204 possible pairs of
omitted fields require restoring both. Fourteen require one and only
one requires neither.

\textbf{Does the representation still help prediction?}
As a post hoc control we fit an unpruned decision tree to each observed
sample, using exactly the fields and queries in the recorded run.
First hold all labels fixed. On the entire initially hidden half
(40,900 row occurrences), accuracy rises from 71.64\% to 83.39\%
with conflict-triggered restoration, improving on all nine questions
(Figure~\ref{fig:transfer}b). Restoring everything gives 83.44\%.
Next allow eight queries. On the smaller common set in
Table~\ref{tab:cell}, the two on-demand query policies differ by one
correct prediction in 32,640. Even the best tree result recovers
only 17 complete grids at the final budget in 900 trials. Predicting
the typical outcome gives little protection against a single exception.

\subsubsection{Auditing a record under a label budget}
\label{sec:record-audit}

A single collision rules out exact prediction. The size of the
unavoidable loss matters, too. For instance, an omitted tie rule
might change one auction or affect a large share of a market.
Here we drop the assumption that a short list of candidate rules
is available. We ask how precisely we can measure the smallest
possible number of mistakes on a fixed record.

Fix a finite list of markets. The visible records are known for all
rows, while some outcomes remain hidden. For a completion $y$ of the
labels, let $z_S(x)$ denote the record $\rho(x)$ restricted to the
available fields $S$. Write
\[
 E_S(y)=\min_{h}\ \sum_i \mathbf{1}\{h(z_S(x_i))\ne y_i\}.
\]
The minimum ranges over all Boolean functions. It measures errors
forced by the representation, even for a learner given all labels.
For the audit we let every missing binary label vary freely.
Known economic relations among the missing outcomes could tighten
the bounds. Group rows with identical visible records into cells.

\begin{theorem}[Sharp audit under a label budget]\label{thm:audit}
In cell $j$ let $a_j,b_j,u_j$ count observed positive, observed negative
and unlabeled rows. Suppressing $j$, put
\[
 L=\min(a,b),\qquad
 U=\min\{a+u,b+u,\lfloor(a+b+u)/2\rfloor\},\qquad w=U-L .
\]
The possible values of $E_S$ are exactly the integers from $\sum_j L_j$
to $\sum_j U_j$. With a budget of $B$ additional single-row labels,
the smallest worst-case width of this interval is
\[
 W^*(B)=
 \min_{\substack{q_j\in\{0,\ldots,u_j\}\\\sum_j q_j\le B}}
 \sum_j \min\{w_j,u_j-q_j\}.
\]
A fixed allocation attains this bound even against policies that adapt to
every reply.
\end{theorem}
\begin{proof}
If $k$ missing rows are positive, the best constant prediction makes
$\min(a+k,b+u-k)$ errors. Assigning all unknowns to the majority gives
$L$. Balancing the counts as closely as possible gives $U$. Changing
$k$ by one changes the loss by at most one. The cells can be completed
independently, proving the first claim.

After $q$ answers the interval is nested in the old one and at most
$u-q$ outcomes can still change. Thus its width is at most
$\min(w,u-q)$. Assign every unknown row in a cell to its \emph{initial}
majority, breaking ties toward positive. The lower bound stays fixed.
Substitution in $U$ attains the width bound for every prefix $q$.
The key is that the adversary fixes every answer before the first query.
It never needs to change an answer in response to the policy.
Whatever the agent learns along the way, its final query counts still
form a feasible allocation, so the remaining width is at least $W^*(B)$.
A fixed allocation that minimizes the expression attains this bound for
every sequence of answers.
\end{proof}

\textbf{How to use the bound.}
Suppose two visible records each occur twice. For one record we have
a positive and an unknown outcome. For the other, both are unknown.
Each cell contributes a possible zero or one error. Querying the
first cell settles its contribution. Querying the second leaves both
possibilities open. A cell has upper endpoint zero exactly when it has
at most one row or all its labels are known and agree.

\textbf{Computing an allocation.}
For $j$ cells and $b$ queries, initialize $F(0,0)=0$ and all other
entries in row zero to infinity. The recursion for using exactly $b$
queries is
\[
 F(j,b)=\min_{0\le q\le\min(b,u_j)}
 \{F(j-1,b-q)+\min(w_j,u_j-q)\}.
\]
Every allocation has one such last-cell count, and every feasible
prefix can be extended by that count. This proves the recursion.
Spend up to $B$ labels by minimizing over $b\le B$. Additional
answers cannot enlarge the interval, so the implementation uses the
full available budget. With $J$ cells, the recursion costs $O(JB^2)$ time.
The guarantee concerns uncertainty in $E_S$. It permits abstention about
the labels of individual rows. Lean checks the interval endpoints and
the common worst-case completion for arbitrary finite lists.
\appref{app:budget} specifies the boundary between those proofs and
the implementation of the allocation algorithm.

\subsubsection{How many errors does the record force?}

\textbf{Testing the guarantee on the nine questions.}
Keep the masked record fixed and ask how many errors are unavoidable.
Under complete labels 893 of the 900 masked grids force at least one
error. Half the labels already certify this in 867 trials. The
remaining uncertainty concerns the \emph{size} of the loss. By
Theorem~\ref{thm:audit}, the initial interval has width 32.70 errors
on average. We compare allocations of eight labels from exactly this
starting point, without any field restoration.

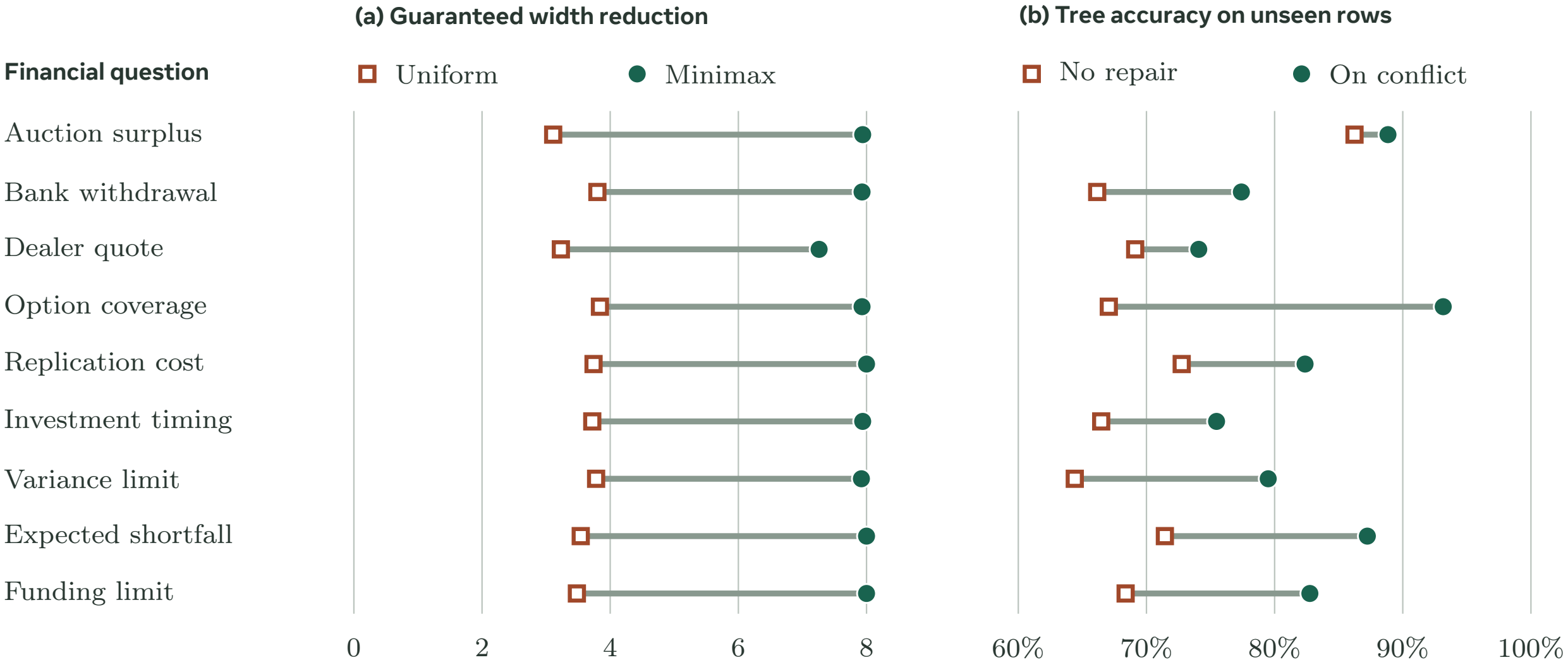
\begin{figure}[!htb]
\centering
\resizebox{\linewidth}{!}{
\begin{tikzpicture}[x=1pt,y=1pt,every node/.style={inner sep=0pt,text=deep,font=\footnotesize}]
\path[use as bounding box] (0,0) rectangle (470,203);
\node[anchor=west] at (104,195) {\textbf{(a) Guaranteed width reduction}};
\draw[fill=white,draw=flclay,line width=1.2pt] (105.900,175.9) rectangle (110.100,180.1);
\node[anchor=west] at (116,178) {Uniform};
\filldraw[fill=flpine,draw=white,line width=.55pt] (188.000,178) circle (2.8pt);
\node[anchor=west] at (196,178) {Minimax};
\node[] at (104,8) {0};
\draw[flaxis!58,line width=.42pt] (104,18) -- (104,167);
\node[] at (142,8) {2};
\draw[flaxis!58,line width=.42pt] (142,18) -- (142,167);
\node[] at (180,8) {4};
\draw[flaxis!58,line width=.42pt] (180,18) -- (180,167);
\node[] at (218,8) {6};
\draw[flaxis!58,line width=.42pt] (218,18) -- (218,167);
\node[] at (256,8) {8};
\draw[flaxis!58,line width=.42pt] (256,18) -- (256,167);
\node[anchor=west] at (301,195) {\textbf{(b) Tree accuracy on unseen rows}};
\draw[fill=white,draw=flclay,line width=1.2pt] (302.900,175.9) rectangle (307.100,180.1);
\node[anchor=west] at (313,178) {No repair};
\filldraw[fill=flpine,draw=white,line width=.55pt] (385.000,178) circle (2.8pt);
\node[anchor=west] at (393,178) {On conflict};
\node[] at (301,8) {60\%};
\draw[flaxis!58,line width=.42pt] (301,18) -- (301,167);
\node[] at (339,8) {70\%};
\draw[flaxis!58,line width=.42pt] (339,18) -- (339,167);
\node[] at (377,8) {80\%};
\draw[flaxis!58,line width=.42pt] (377,18) -- (377,167);
\node[] at (415,8) {90\%};
\draw[flaxis!58,line width=.42pt] (415,18) -- (415,167);
\node[] at (453,8) {100\%};
\draw[flaxis!58,line width=.42pt] (453,18) -- (453,167);
\node[anchor=west] at (0,178) {\textbf{Financial question}};
\node[anchor=west] at (0,160) {Auction surplus};
\draw[flaxis,line width=1.75pt] (163.090,160) -- (254.860,160);
\draw[fill=white,draw=flclay,line width=1.2pt] (160.990,157.9) rectangle (165.190,162.1);
\filldraw[fill=flpine,draw=white,line width=.55pt] (254.860,160) circle (2.8pt);
\draw[flaxis,line width=1.75pt] (400.691,160) -- (410.606,160);
\draw[fill=white,draw=flclay,line width=1.2pt] (398.591,157.9) rectangle (402.791,162.1);
\filldraw[fill=flpine,draw=white,line width=.55pt] (410.606,160) circle (2.8pt);
\node[anchor=west] at (0,143) {Bank withdrawal};
\draw[flaxis,line width=1.75pt] (176.200,143) -- (254.670,143);
\draw[fill=white,draw=flclay,line width=1.2pt] (174.100,140.9) rectangle (178.300,145.1);
\filldraw[fill=flpine,draw=white,line width=.55pt] (254.670,143) circle (2.8pt);
\draw[flaxis,line width=1.75pt] (324.394,143) -- (367.144,143);
\draw[fill=white,draw=flclay,line width=1.2pt] (322.294,140.9) rectangle (326.494,145.1);
\filldraw[fill=flpine,draw=white,line width=.55pt] (367.144,143) circle (2.8pt);
\node[anchor=west] at (0,126) {Dealer quote};
\draw[flaxis,line width=1.75pt] (165.370,126) -- (241.940,126);
\draw[fill=white,draw=flclay,line width=1.2pt] (163.270,123.9) rectangle (167.470,128.1);
\filldraw[fill=flpine,draw=white,line width=.55pt] (241.940,126) circle (2.8pt);
\draw[flaxis,line width=1.75pt] (335.656,126) -- (354.504,126);
\draw[fill=white,draw=flclay,line width=1.2pt] (333.556,123.9) rectangle (337.756,128.1);
\filldraw[fill=flpine,draw=white,line width=.55pt] (354.504,126) circle (2.8pt);
\node[anchor=west] at (0,109) {Option coverage};
\draw[flaxis,line width=1.75pt] (176.960,109) -- (254.670,109);
\draw[fill=white,draw=flclay,line width=1.2pt] (174.860,106.9) rectangle (179.060,111.1);
\filldraw[fill=flpine,draw=white,line width=.55pt] (254.670,109) circle (2.8pt);
\draw[flaxis,line width=1.75pt] (327.837,109) -- (426.994,109);
\draw[fill=white,draw=flclay,line width=1.2pt] (325.737,106.9) rectangle (329.938,111.1);
\filldraw[fill=flpine,draw=white,line width=.55pt] (426.994,109) circle (2.8pt);
\node[anchor=west] at (0,92) {Replication cost};
\draw[flaxis,line width=1.75pt] (175.060,92) -- (256.000,92);
\draw[fill=white,draw=flclay,line width=1.2pt] (172.960,89.9) rectangle (177.160,94.1);
\filldraw[fill=flpine,draw=white,line width=.55pt] (256.000,92) circle (2.8pt);
\draw[flaxis,line width=1.75pt] (349.450,92) -- (386.025,92);
\draw[fill=white,draw=flclay,line width=1.2pt] (347.350,89.9) rectangle (351.550,94.1);
\filldraw[fill=flpine,draw=white,line width=.55pt] (386.025,92) circle (2.8pt);
\node[anchor=west] at (0,75) {Investment timing};
\draw[flaxis,line width=1.75pt] (174.680,75) -- (254.860,75);
\draw[fill=white,draw=flclay,line width=1.2pt] (172.580,72.9) rectangle (176.780,77.1);
\filldraw[fill=flpine,draw=white,line width=.55pt] (254.860,75) circle (2.8pt);
\draw[flaxis,line width=1.75pt] (325.581,75) -- (359.781,75);
\draw[fill=white,draw=flclay,line width=1.2pt] (323.481,72.9) rectangle (327.681,77.1);
\filldraw[fill=flpine,draw=white,line width=.55pt] (359.781,75) circle (2.8pt);
\node[anchor=west] at (0,58) {Variance limit};
\draw[flaxis,line width=1.75pt] (175.820,58) -- (254.480,58);
\draw[fill=white,draw=flclay,line width=1.2pt] (173.720,55.9) rectangle (177.920,60.1);
\filldraw[fill=flpine,draw=white,line width=.55pt] (254.480,58) circle (2.8pt);
\draw[flaxis,line width=1.75pt] (317.744,58) -- (375.100,58);
\draw[fill=white,draw=flclay,line width=1.2pt] (315.644,55.9) rectangle (319.844,60.1);
\filldraw[fill=flpine,draw=white,line width=.55pt] (375.100,58) circle (2.8pt);
\node[anchor=west] at (0,41) {Expected shortfall};
\draw[flaxis,line width=1.75pt] (171.260,41) -- (256.000,41);
\draw[fill=white,draw=flclay,line width=1.2pt] (169.160,38.9) rectangle (173.360,43.1);
\filldraw[fill=flpine,draw=white,line width=.55pt] (256.000,41) circle (2.8pt);
\draw[flaxis,line width=1.75pt] (344.462,41) -- (404.491,41);
\draw[fill=white,draw=flclay,line width=1.2pt] (342.362,38.9) rectangle (346.562,43.1);
\filldraw[fill=flpine,draw=white,line width=.55pt] (404.491,41) circle (2.8pt);
\node[anchor=west] at (0,24) {Funding limit};
\draw[flaxis,line width=1.75pt] (170.120,24) -- (256.000,24);
\draw[fill=white,draw=flclay,line width=1.2pt] (168.020,21.9) rectangle (172.220,26.1);
\filldraw[fill=flpine,draw=white,line width=.55pt] (256.000,24) circle (2.8pt);
\draw[flaxis,line width=1.75pt] (332.825,24) -- (387.450,24);
\draw[fill=white,draw=flclay,line width=1.2pt] (330.725,21.9) rectangle (334.925,26.1);
\filldraw[fill=flpine,draw=white,line width=.55pt] (387.450,24) circle (2.8pt);
\end{tikzpicture}%
}
\caption{\textbf{Auditing information loss and predicting outcomes.}
(a) Average guaranteed decrease in the range of unavoidable error counts
with eight additional labels. The uniform guarantee conditions on the
sampled rows. (b) Decision-tree accuracy with
identical training labels, before any queries, on the entire hidden half. Each line compares policies on
100 paired masks and splits of one financial question.}
\label{fig:transfer}
\end{figure}

The minimax allocation guarantees a mean reduction of 7.88 errors,
leaving width 24.82. Uniformly sampled allocations guarantee 3.58
and achieve 4.15 with the actual financial labels. The minimax
guarantee is larger in every paired trial (Figure~\ref{fig:transfer}a).
These gains narrow an interval. They do not count corrected predictions.

\textbf{When is a simpler policy enough?}
A greedy query maximizing the immediate guaranteed reduction matches
the optimal guarantee on all nine grids. We derived the minimax
allocation after observing the transfer failures. Its value here is
to certify how close a policy comes to the best possible guarantee.
To see where greedy can fail, consider two unlabeled cells with two
and six rows and two queries. Every first query guarantees zero
reduction. Greedy breaks ties toward the larger cell. One remaining
query can no longer guarantee progress. Spending both in the smaller
cell instead settles its contribution and guarantees a reduction of one.

\subsubsection{When does the optimal allocation matter?}

The small example extends to any even budget $B\ge 2$. Give the
agent two completely unlabeled cells of sizes $B$ and $2B$.
On the all-positive path, one-step greedy with the same tie rule
continues querying the larger cell. Until the budget is spent, its
remaining size exceeds $B$ and its worst immediate gain is zero.
The first query in either cell leaves its width unchanged for
either answer. After one positive in the larger cell a negative
answer there would narrow its interval, so the secondary criterion
also favors staying. The larger cell retains width $B$ even after
$B$ positive answers.
Exhausting the smaller cell would guarantee a reduction of $B/2$.
Thus a tie on the nine original grids leaves open an arbitrarily
large gap on other designs.

\textbf{A controlled change to the observations.}
We reran the audit with two, three or four hidden fields and an
initial half or quarter of the labels. Each of the six settings
uses the same nine tasks and 100 permutations per task. We keep
the original two omitted columns and select extra columns from a
second fixed permutation. At eight queries we enumerate all $2^8$
answer paths of the adaptive greedy policy. The initial-majority
completion from Theorem~\ref{thm:audit} attains the bound for a fixed
allocation. An adaptive heuristic can make worse choices on another
path. With three fields hidden and one quarter labeled, this happens
in 25 trials.

\textbf{Two simpler allocations.}
The guaranteed gain after $q$ queries in a cell is
$\max\{0,q-(u-w)\}$. For $u>0$ we therefore test two static policies that exhaust cells
in order of increasing delay $u-w$, or decreasing width per missing
label $w/u$, preferring greater width on ties. The baselines are the optimal allocation and the greedy policy that
maximizes the gain at the next step.

\begin{figure}[!htb]
\centering
\resizebox{\linewidth}{!}{
\begin{tikzpicture}[x=1pt,y=1pt,every node/.style={inner sep=0pt,text=deep,font=\footnotesize}]
\node[anchor=west] at (0,140) {\textbf{Hidden fields}};
\node[anchor=west] at (0,124) {Initial labels};
\node[anchor=west] at (102,140) {\textbf{One-step greedy}};
\node[anchor=west] at (102,124) {0};
\node[anchor=east] at (196,124) {900};
\node[anchor=west] at (0,107) {2 fields, 50\%};
\fill[flfog,rounded corners=.6pt] (102,102.5) rectangle ++(94.000,9);
\node[anchor=west] at (201,107) {0};
\node[anchor=west] at (0,90) {2 fields, 25\%};
\fill[flfog,rounded corners=.6pt] (102,85.5) rectangle ++(94.000,9);
\fill[flterra,rounded corners=.6pt] (102,85.5) rectangle ++(0.940,9);
\node[anchor=west] at (201,90) {9};
\node[anchor=west] at (0,68) {3 fields, 50\%};
\fill[flfog,rounded corners=.6pt] (102,63.5) rectangle ++(94.000,9);
\fill[flterra,rounded corners=.6pt] (102,63.5) rectangle ++(14.936,9);
\node[anchor=west] at (201,68) {143};
\node[anchor=west] at (0,51) {3 fields, 25\%};
\fill[flfog,rounded corners=.6pt] (102,46.5) rectangle ++(94.000,9);
\fill[flterra,rounded corners=.6pt] (102,46.5) rectangle ++(71.022,9);
\node[anchor=west] at (201,51) {680};
\node[anchor=west] at (0,29) {4 fields, 50\%};
\fill[flfog,rounded corners=.6pt] (102,24.5) rectangle ++(94.000,9);
\fill[flterra,rounded corners=.6pt] (102,24.5) rectangle ++(40.942,9);
\node[anchor=west] at (201,29) {392};
\node[anchor=west] at (0,12) {4 fields, 25\%};
\fill[flfog,rounded corners=.6pt] (102,7.5) rectangle ++(94.000,9);
\fill[flterra,rounded corners=.6pt] (102,7.5) rectangle ++(81.362,9);
\node[anchor=west] at (201,12) {779};
\node[anchor=west] at (230,140) {\textbf{Width per label}};
\node[anchor=west] at (230,124) {0};
\node[anchor=east] at (324,124) {900};
\fill[flfog,rounded corners=.6pt] (230,102.5) rectangle ++(94.000,9);
\node[anchor=west] at (329,107) {0};
\fill[flfog,rounded corners=.6pt] (230,85.5) rectangle ++(94.000,9);
\fill[flmauve,rounded corners=.6pt] (230,85.5) rectangle ++(0.418,9);
\node[anchor=west] at (329,90) {4};
\fill[flfog,rounded corners=.6pt] (230,63.5) rectangle ++(94.000,9);
\fill[flmauve,rounded corners=.6pt] (230,63.5) rectangle ++(0.313,9);
\node[anchor=west] at (329,68) {3};
\fill[flfog,rounded corners=.6pt] (230,46.5) rectangle ++(94.000,9);
\fill[flmauve,rounded corners=.6pt] (230,46.5) rectangle ++(4.178,9);
\node[anchor=west] at (329,51) {40};
\fill[flfog,rounded corners=.6pt] (230,24.5) rectangle ++(94.000,9);
\fill[flmauve,rounded corners=.6pt] (230,24.5) rectangle ++(5.118,9);
\node[anchor=west] at (329,29) {49};
\fill[flfog,rounded corners=.6pt] (230,7.5) rectangle ++(94.000,9);
\fill[flmauve,rounded corners=.6pt] (230,7.5) rectangle ++(6.998,9);
\node[anchor=west] at (329,12) {67};
\node[anchor=west] at (358,140) {\textbf{Shortest delay}};
\node[anchor=west] at (358,124) {0};
\node[anchor=east] at (452,124) {900};
\fill[flfog,rounded corners=.6pt] (358,102.5) rectangle ++(94.000,9);
\node[anchor=west] at (457,107) {0};
\fill[flfog,rounded corners=.6pt] (358,85.5) rectangle ++(94.000,9);
\fill[flpine,rounded corners=.6pt] (358,85.5) rectangle ++(0.104,9);
\node[anchor=west] at (457,90) {1};
\fill[flfog,rounded corners=.6pt] (358,63.5) rectangle ++(94.000,9);
\fill[flpine,rounded corners=.6pt] (358,63.5) rectangle ++(0.313,9);
\node[anchor=west] at (457,68) {3};
\fill[flfog,rounded corners=.6pt] (358,46.5) rectangle ++(94.000,9);
\fill[flpine,rounded corners=.6pt] (358,46.5) rectangle ++(0.731,9);
\node[anchor=west] at (457,51) {7};
\fill[flfog,rounded corners=.6pt] (358,24.5) rectangle ++(94.000,9);
\fill[flpine,rounded corners=.6pt] (358,24.5) rectangle ++(5.640,9);
\node[anchor=west] at (457,29) {54};
\fill[flfog,rounded corners=.6pt] (358,7.5) rectangle ++(94.000,9);
\fill[flpine,rounded corners=.6pt] (358,7.5) rectangle ++(0.522,9);
\node[anchor=west] at (457,12) {5};
\end{tikzpicture}}
\caption{\textbf{How often a policy leaves avoidable uncertainty.}
Each bar counts trials out of 900 in which the worst remaining
interval is strictly wider than the optimal interval after eight
labels. All three policies attain the optimum on the original setting
in the first row. The plots use a common scale.}
\label{fig:stress}
\end{figure}
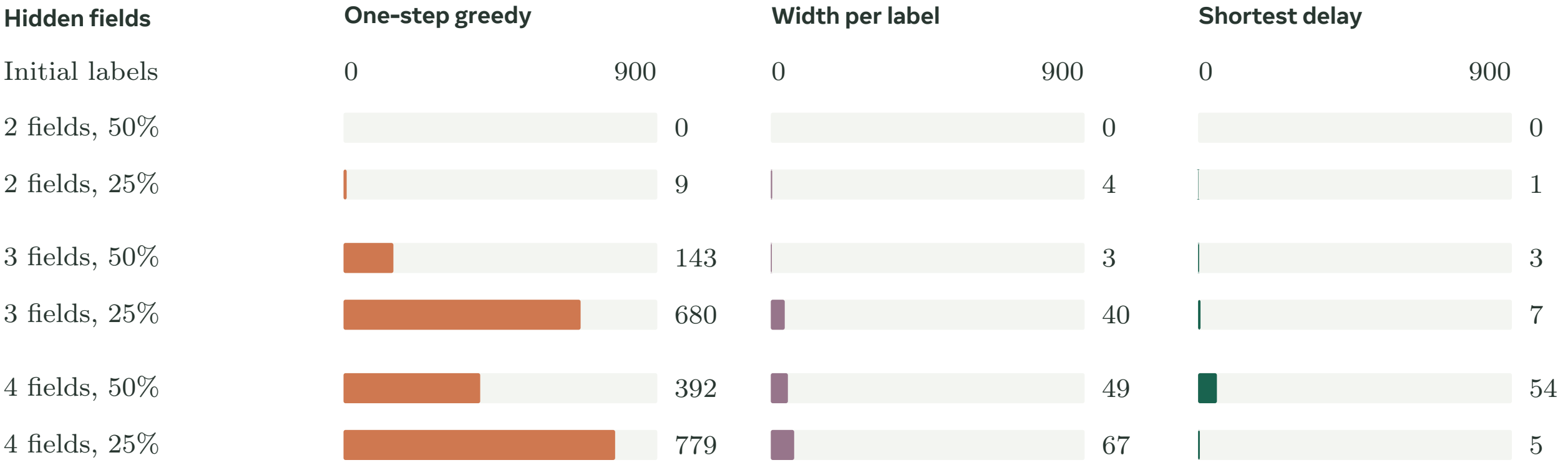

With three fields hidden and a quarter labeled, greedy misses the
optimum on 680 trials. Its average worst remaining width is 37.78
errors, versus 34.74 for the optimum. Ordering by delay misses the
optimum on just seven trials, with a total excess width of seven
errors over all 900. With four fields hidden and half labeled, that
same heuristic misses on 54 trials. The dynamic program supplies a
certificate of the best guarantee even in regimes where a simple
ordering is nearly as effective (Figure~\ref{fig:stress}).
\FloatBarrier

\subsection{Record Access and Counterexample Feedback}
\label{sec:feedback}

In a second-price auction, two identical bids can lead to opposite
profits if a tie goes to a different bidder. A checker can show an
agent the auction it got wrong. The example can teach a rule that
uses priority only if the agent can observe priority. We now measure
how often this qualification matters.

\textbf{A paired experiment.}
We return to the original 900 trials with two hidden columns and
half the labels observed. We cross four field policies with two
forms of feedback. Each run uses the same starting labels and row
order as its paired controls. As in Section~\ref{sec:transfer}, the
learner fits an unpruned tree by minimizing weighted Gini impurity.
A separate checker tests every prediction on the grid. After a
failure the pass/fail arm requests the next unseen label in shuffled
order. The counterexample arm receives the first misclassified
market in that order and its true label. Each run stops at the first exact fit or after eight new labels and nine
full checks.

\textbf{Four field policies.}
We keep both fields hidden, restore both at the start, restore both
at the first observed collision, or restore the fewest fields that
resolve all currently observed collisions. In the last policy a
source auditor inspects the hidden columns on already labeled rows,
breaking ties by column order. A later conflict can require a second
visit. If a known conflict cannot be repaired the learner stops
before fitting. We added the three policies that start with hidden
fields after examining the full-record comparison.

\begin{figure}[!htb]
\centering
\begin{tikzpicture}[x=.01\linewidth,y=1mm,every node/.style={font=\small\sffamily,inner sep=0pt}]
\path (0,0) rectangle (100,1);
\fill[flclay] (30,35) rectangle (31.55,37.2);\node[anchor=west,text=deep] at (32.6,36) {Pass/fail and uniform query};
\fill[flpine] (72,35) rectangle (73.55,37.2);\node[anchor=west,text=deep] at (74.6,36) {Counterexample};
\node[anchor=west,text=deep] at (1,28) {Keep masked};
\fill[flclay] (31,28.5) rectangle (31.0,31.0);
\node[anchor=west,text=flclay,font=\footnotesize\sffamily\bfseries] at (32.0,29.75) {0};
\fill[flpine] (31,25.0) rectangle (31.833,27.5);
\node[anchor=west,text=flpine,font=\footnotesize\sffamily\bfseries] at (32.833,26.25) {7};
\node[anchor=west,text=deep] at (1,20) {Restore at start};
\fill[flclay] (31,20.5) rectangle (33.618,23.0);
\node[anchor=west,text=flclay,font=\footnotesize\sffamily\bfseries] at (34.618,21.75) {22};
\fill[flpine] (31,17.0) rectangle (91.095,19.5);
\node[anchor=west,text=flpine,font=\footnotesize\sffamily\bfseries] at (92.095,18.25) {505};
\node[anchor=west,text=deep] at (1,12) {Both on conflict};
\fill[flclay] (31,12.5) rectangle (33.499,15.0);
\node[anchor=west,text=flclay,font=\footnotesize\sffamily\bfseries] at (34.499,13.75) {21};
\fill[flpine] (31,9.0) rectangle (91.452,11.5);
\node[anchor=west,text=flpine,font=\footnotesize\sffamily\bfseries] at (92.452,10.25) {508};
\node[anchor=west,text=deep] at (1,4) {Fewest on conflict};
\fill[flclay] (31,4.5) rectangle (33.38,7.0);
\node[anchor=west,text=flclay,font=\footnotesize\sffamily\bfseries] at (34.38,5.75) {20};
\fill[flpine] (31,1.0) rectangle (91.69,3.5);
\node[anchor=west,text=flpine,font=\footnotesize\sffamily\bfseries] at (92.69,2.25) {510};
\end{tikzpicture}
\caption{\textbf{How many complete grids does feedback recover?}
Each bar counts exact predictions over all rows of a grid within
eight revisions, across the same 900 trials. Table~\ref{tab:access}
reports labels, fields restored and verification costs.}
\label{fig:access}
\end{figure}
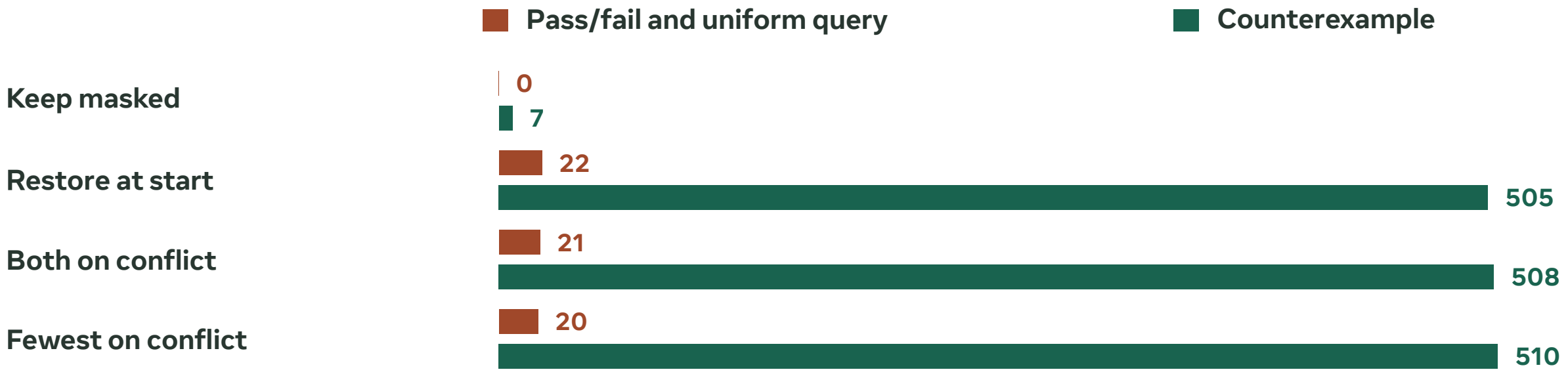
\FloatBarrier

\textbf{How many successes require richer records?}
With both fields restored at the start, counterexamples recover
505 grids. For each of these same trials we group the original
masked rows and inspect their target labels after the experiment.
In 501 of the 505 successes, two equal records have opposite outcomes.
Even a learner given every label could not reproduce the predictions
on these inputs. In 475 of the 505, restoring either column alone
still leaves a conflict. Keeping both columns hidden yields just
seven exact grids across all 900 trials, matching the ceiling implied
by the 893 conflicts in Section~\ref{sec:transfer}.

\textbf{How much can selective access save?}
Across the 900 complete grids, exact prediction requires both columns
in 853 trials, one in 40 and neither in seven. Thus at least 1,746
field openings would be needed to make every trial representable.
The selective counterexample policy uses 1,743 openings, but solves
only 510 trials. Compared with opening both at the start it gains
nine successes and loses four. The dealer question accounts for 55
of the 57 saved openings and all nine gains. Excluding that question
leaves 444 versus 446 successes. Restoring both fields at the first conflict
already solves 508 trials. Selecting the fewest fields saves another
43 openings but calls the source auditor 1,124 times. Its small saving in exposed columns
could be outweighed by the work needed to choose them.

\begin{figure}[!htb]
\centering
\resizebox{\linewidth}{!}{
\begin{tikzpicture}[x=1pt,y=1pt,every node/.style={inner sep=0pt,text=deep,font=\footnotesize}]
\path[use as bounding box] (0,0) rectangle (470,159);
\draw[flclay,dash pattern=on 4pt off 2pt,line width=1.2pt] (120,152) -- (142,152);
\draw[flclay,fill=white,line width=1pt] (128.70,149.70) rectangle (133.30,154.30);
\node[anchor=west] at (148.00,152.00) {Pass/fail + uniform query};
\draw[flpine,line width=1.2pt] (267,152) -- (289,152);
\filldraw[fill=flpine,draw=white,line width=.45pt] (278.00,152.00) circle (2.1pt);
\node[anchor=west] at (295.00,152.00) {Counterexample};
\node[anchor=west] at (5.00,132.00) {\textbf{(a) Exact recoveries across 900 trials}};
\node[anchor=east] at (17.00,29.00) {0};
\draw[flrule,line width=.5pt] (24,29.0) -- (208,29.0);
\node[anchor=east] at (17.00,56.00) {150};
\draw[flrule,line width=.5pt] (24,56.0) -- (208,56.0);
\node[anchor=east] at (17.00,83.00) {300};
\draw[flrule,line width=.5pt] (24,83.0) -- (208,83.0);
\node[anchor=east] at (17.00,110.00) {450};
\draw[flrule,line width=.5pt] (24,110.0) -- (208,110.0);
\node[] at (24.00,17.00) {0};
\node[] at (47.00,17.00) {1};
\node[] at (70.00,17.00) {2};
\node[] at (93.00,17.00) {3};
\node[] at (116.00,17.00) {4};
\node[] at (139.00,17.00) {5};
\node[] at (162.00,17.00) {6};
\node[] at (185.00,17.00) {7};
\node[] at (208.00,17.00) {8};
\node[] at (116.00,4.00) {Revisions};
\draw[flclay,dash pattern=on 4pt off 2pt,line width=1.25pt] (24.00,30.08) -- (47.00,30.26) -- (70.00,30.26) -- (93.00,30.44) -- (116.00,30.98) -- (139.00,31.34) -- (162.00,31.34) -- (185.00,32.24) -- (208.00,32.96);
\draw[flclay,fill=white,line width=1pt] (21.70,27.78) rectangle (26.30,32.38);
\draw[flclay,fill=white,line width=1pt] (44.70,27.96) rectangle (49.30,32.56);
\draw[flclay,fill=white,line width=1pt] (67.70,27.96) rectangle (72.30,32.56);
\draw[flclay,fill=white,line width=1pt] (90.70,28.14) rectangle (95.30,32.74);
\draw[flclay,fill=white,line width=1pt] (113.70,28.68) rectangle (118.30,33.28);
\draw[flclay,fill=white,line width=1pt] (136.70,29.04) rectangle (141.30,33.64);
\draw[flclay,fill=white,line width=1pt] (159.70,29.04) rectangle (164.30,33.64);
\draw[flclay,fill=white,line width=1pt] (182.70,29.94) rectangle (187.30,34.54);
\draw[flclay,fill=white,line width=1pt] (205.70,30.66) rectangle (210.30,35.26);
\node[anchor=west,text=flclay] at (214.00,32.96) {\textbf{22}};
\draw[flpine,line width=1.25pt] (24.00,30.08) -- (47.00,34.76) -- (70.00,42.14) -- (93.00,49.34) -- (116.00,59.60) -- (139.00,71.66) -- (162.00,86.24) -- (185.00,101.54) -- (208.00,119.90);
\filldraw[fill=flpine,draw=white,line width=.45pt] (24.00,30.08) circle (2.1pt);
\filldraw[fill=flpine,draw=white,line width=.45pt] (47.00,34.76) circle (2.1pt);
\filldraw[fill=flpine,draw=white,line width=.45pt] (70.00,42.14) circle (2.1pt);
\filldraw[fill=flpine,draw=white,line width=.45pt] (93.00,49.34) circle (2.1pt);
\filldraw[fill=flpine,draw=white,line width=.45pt] (116.00,59.60) circle (2.1pt);
\filldraw[fill=flpine,draw=white,line width=.45pt] (139.00,71.66) circle (2.1pt);
\filldraw[fill=flpine,draw=white,line width=.45pt] (162.00,86.24) circle (2.1pt);
\filldraw[fill=flpine,draw=white,line width=.45pt] (185.00,101.54) circle (2.1pt);
\filldraw[fill=flpine,draw=white,line width=.45pt] (208.00,119.90) circle (2.1pt);
\node[anchor=west,text=flpine] at (214.00,119.90) {\textbf{505}};
\node[anchor=west] at (247.00,132.00) {\textbf{(b) Errors in one 128-row auction grid}};
\node[anchor=east] at (259.00,29.00) {0};
\draw[flrule,line width=.5pt] (266,29) -- (450,29);
\node[anchor=east] at (259.00,59.00) {2};
\draw[flrule,line width=.5pt] (266,59) -- (450,59);
\node[anchor=east] at (259.00,89.00) {4};
\draw[flrule,line width=.5pt] (266,89) -- (450,89);
\node[anchor=east] at (259.00,119.00) {6};
\draw[flrule,line width=.5pt] (266,119) -- (450,119);
\node[] at (266.00,17.00) {0};
\node[] at (289.00,17.00) {1};
\node[] at (312.00,17.00) {2};
\node[] at (335.00,17.00) {3};
\node[] at (358.00,17.00) {4};
\node[] at (381.00,17.00) {5};
\node[] at (404.00,17.00) {6};
\node[] at (427.00,17.00) {7};
\node[] at (450.00,17.00) {8};
\node[] at (358.00,4.00) {Revisions};
\draw[flclay,dash pattern=on 4pt off 2pt,line width=1.25pt] (266.00,119.00) -- (289.00,119.00) -- (312.00,119.00) -- (335.00,119.00) -- (358.00,119.00) -- (381.00,119.00) -- (404.00,119.00) -- (427.00,119.00) -- (450.00,119.00);
\draw[flclay,fill=white,line width=1pt] (263.70,116.70) rectangle (268.30,121.30);
\draw[flclay,fill=white,line width=1pt] (286.70,116.70) rectangle (291.30,121.30);
\draw[flclay,fill=white,line width=1pt] (309.70,116.70) rectangle (314.30,121.30);
\draw[flclay,fill=white,line width=1pt] (332.70,116.70) rectangle (337.30,121.30);
\draw[flclay,fill=white,line width=1pt] (355.70,116.70) rectangle (360.30,121.30);
\draw[flclay,fill=white,line width=1pt] (378.70,116.70) rectangle (383.30,121.30);
\draw[flclay,fill=white,line width=1pt] (401.70,116.70) rectangle (406.30,121.30);
\draw[flclay,fill=white,line width=1pt] (424.70,116.70) rectangle (429.30,121.30);
\draw[flclay,fill=white,line width=1pt] (447.70,116.70) rectangle (452.30,121.30);
\node[anchor=west,text=flclay] at (456.00,119.00) {\textbf{6}};
\draw[flpine,line width=1.25pt] (266.00,119.00) -- (289.00,119.00) -- (312.00,74.00) -- (335.00,44.00) -- (358.00,44.00) -- (381.00,29.00);
\filldraw[fill=flpine,draw=white,line width=.45pt] (266.00,119.00) circle (2.1pt);
\filldraw[fill=flpine,draw=white,line width=.45pt] (289.00,119.00) circle (2.1pt);
\filldraw[fill=flpine,draw=white,line width=.45pt] (312.00,74.00) circle (2.1pt);
\filldraw[fill=flpine,draw=white,line width=.45pt] (335.00,44.00) circle (2.1pt);
\filldraw[fill=flpine,draw=white,line width=.45pt] (358.00,44.00) circle (2.1pt);
\filldraw[fill=flpine,draw=white,line width=.45pt] (381.00,29.00) circle (2.1pt);
\node[anchor=west,text=flpine] at (387.00,29.00) {\textbf{0}};
\end{tikzpicture}%
}
\caption{\textbf{How a failed market changes the next rule.}
(a) Number of trials with a complete pass by each revision budget.
(b) Number of wrong predictions after each fit in the first auction trial
(seed zero). The counterexample run ends at its first exact tree.
Only the evaluator sees the error counts.}
\label{fig:feedback}
\end{figure}
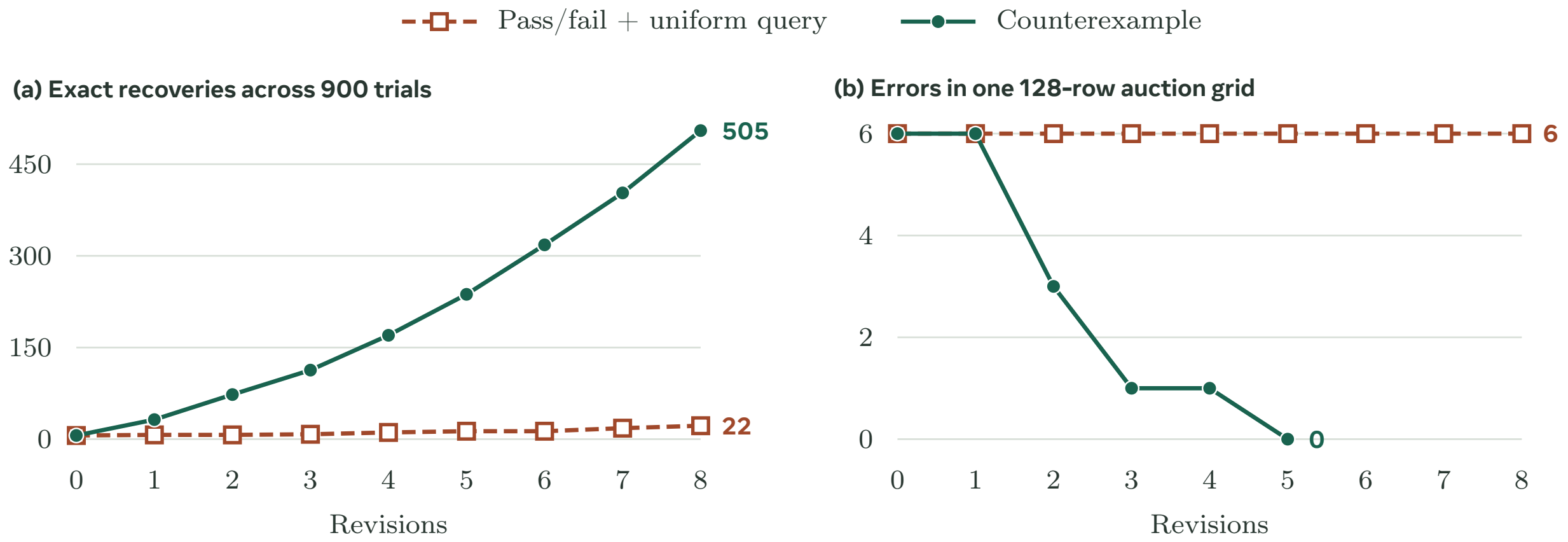

\textbf{What does a counterexample add once the record is complete?}
With both columns restored at the start, 22 trials pass with either
form of feedback, 483 only with counterexamples and 395 with neither.
The improvement occurs on eight of nine questions
(Table~\ref{tab:by-task}). The counterexample arm solves all 100
option coverage trials and only 17 funding trials. Neither arm
recovers replication cost. Figure~\ref{fig:feedback} follows this
full-record comparison through individual revisions.

\textbf{What changes at the first revision?}
We examined the saved traces after the experiment. Of 894 initially
failed checks, both arms add the same market in 154 trials. In the
other 740 the uniform query asks for an outcome the current tree
already predicts correctly. Among those 740 trials, 26 trees pass
immediately after adding the counterexample and one passes after
adding the uniform query. The first revision isolates the choice of
example because both arms still start from the same tree.

Later, even an unchanged error count can hide a change in the rule.
In Figure~\ref{fig:feedback}b the fourth revision corrects one tied
auction but introduces an error on the same bids with opposite
priority. Showing the learner both auctions forces it to use priority
on that pair (\appref{case:auction}).

\textbf{What the checker contributes.}
The checker can inspect outcomes hidden from the learner. In total it
compares 628,976 rows in the counterexample arm and 731,056 in the
control. Earlier passes reduce both the number of comparisons and the
number of new examples, from 7,117 to 5,848. In Figure~\ref{fig:feedback}a
we count the first exact fit. Continuing to refit through a fixed budget,
as in Table~\ref{tab:cell}, can lose that fit. Across all eight combinations in
Table~\ref{tab:access}, Lean checks all 376 distinct grid--tree pairs
from the 1,593 successful runs (\appref{app:feedback}). These
certificates establish exact agreement on the specified grids.
We next ask how far such conclusions extend when the number of investors
changes.

\subsection{Disclosure Timing and Information Cascades}
\label{sec:disclosure}

The preceding checks hold the set of markets fixed. In this and the
next experiment we ask what happens when the population changes.
In the first case a small counterexample leads to a characterization
of all population sizes. In the second case increasing the population
lets the agent distinguish two price rules.

E5 begins with a policy question. If every investor could see the decisions of
all predecessors, would the population make as few mistakes as possible?
Additional observations can help the next investor. But a decision that follows
a public consensus can reveal little about the new private information on which
later investors depend. We ask the agent to look for a finite counterexample
and then investigate whether it identifies a persistent effect or a short-lived
one. This section distinguishes the automated search, the exact enumeration,
and the separate argument that extends beyond the enumerated populations.

\subsubsection{The information released by an action}
In an adaptation of \citet{bhw}, a binary state has equal prior probabilities.
Investors observe conditionally independent binary signals with accuracy $2/3$ and
choose the state most likely to be correct. At a posterior tie they either follow their
own signal or flip an independent fair coin. We compare immediate disclosure of every
action with an initial batch of $k$ investors who act in isolation before revealing
all their actions. Subsequent actions are public in both protocols.

Write $L$ and $H$ for the joint masses of a public history and the low and
high states. After a private high signal an investor compares $2H$ with $L$.
After a low signal the comparison is between $H$ and $2L$. The least favorable
signal for a high action is therefore low. The action is certainly high under
either signal if and only if $H>2L$. At equality the low signal leads to a
tie. Under one convention the investor chooses low, and under the other the
investor can still choose low with positive probability. Neither action is
certainly high.

\textbf{Finding the local boundary.}
We run the coefficient procedure of Section~\ref{sec:coefficient} on $rL<H$
for integers $r=1,\ldots,6$. Its first candidate, $L<H$, asserts that a
strict public majority is enough. The proof attempt fails, and the witness
$(L,H)=(1,2)$ with signal ties refutes the equivalence. For the next candidate
Lean checks the equivalence by considering both tie rules and evaluating the
two possible signals. This establishes when both signals lead to a high action
with certainty. The witness routine uses the known two-to-one boundary to
flag a disagreement. Lean checks the witness directly from the action rule.
This example tests proposal and certificate handling with an informed
witness generator. The population search below computes losses from the
model without being given a reversal threshold.

\textbf{Why the tie rule can matter.}
Consider a high first action followed by a low signal. The first action reveals
a high signal, giving public odds of two. The second investor is indifferent.
Following the signal reveals the disagreement. Flipping a coin can instead
generate a second high action. An observer who knows the coin rule must allow
for this event when updating. Counting high actions as if they were independent
high signals would double count evidence from the first investor. The
transition probabilities below incorporate what each action actually reveals.

\subsubsection{Finding and checking population-level reversals}
We measure loss as the expected total number of incorrect choices, with unit
weight on each investor. For a fixed $k=4$ the witness search considers
$n=4,5,\ldots$ in increasing order. It retains the first verified population
for each of three questions. Can a batch improve on immediate disclosure under
signal ties? Can it do so under coin ties? Can immediate disclosure win with signal ties while batching wins with coin ties? For every proposed witness the code checks the
four loss values and the required inequalities in Lean. A failed witness
leaves that question pending.

For $n=1,\ldots,12$ and $0\leq k\leq n$, we compute the expected number of mistakes
under each tie rule. Python groups histories by the number of early high actions.
Lean separately evaluates a recurrence over action histories and checks all 180 rational
values. For each tie rule, we compare the 78 pairs $(n,k)$ with $1\leq k\leq n$
to immediate disclosure at the same $n$ (\appref{app:recurrence}).

\begin{figure}[ht]
\centering
\socialPlot
\caption{Sign of expected mistakes under batch disclosure minus immediate disclosure.
Rows index population $n$ and columns index batch size $k$. A minus sign favors the
batch. Each sign follows from an exact comparison of expected mistakes at that
population and batch size.}
\label{fig:disclosure}
\end{figure}

Batching wins 8 times under signal ties and 45 under coin ties, with 23 and
14 draws. All 27 strict reversals favor immediate disclosure under signal
ties and batching under coin ties (Figure~\ref{fig:disclosure}).

\textbf{The first reversal.}
For the first four investors in isolation the expected number of mistakes is
$4/3$. The fifth investor sees four independent actions conditional on the
state. With probability $8/27$ these actions split evenly, and with probability
$1/9$ the majority is wrong and decisive. Thus the fifth investor adds
$1/9+(8/27)(1/3)=17/81$ expected mistakes. The total is $375/243$ under
either tie rule. Immediate disclosure gives $343/243$ with signal ties and
$376/243$ with coin ties. The first two investors bear exactly the same
expected loss under both tie rules. The additional $33/243$ mistakes
fall entirely on the next three investors and reverse the policy
ranking by a margin of $1/243$ (\appref{case:disclosure}).

The search has now settled two questions. It still has no witness against
immediate disclosure with signal ties. That witness first appears at $n=11$.
Two L3 tasks use these policies. The proposition in \code{tie-reversal}
supplies $n=10$ and $k=4$. In \code{full-disclosure} the solver must refute
universal optimality under signal ties and receives no population or schedule.
The same loss recurrence supports a third question beyond either task.
For which populations does each protocol win? Answering it requires an
argument about what happens as more investors arrive.

\subsubsection{From a counterexample to population and accuracy thresholds}
Let $p$ denote the probability that a private signal is correct.
Let $\Delta$ be expected total mistakes under batching minus expected
total mistakes under immediate disclosure.
For $k=4$ and $p=2/3$, the five-investor calculation gives
$\Delta_{\rm signal}=32/243$ and $\Delta_{\rm coin}=-1/243$.
We first vary the number of investors at fixed accuracy, then vary accuracy
for five investors.

\begin{theorem}[Population and signal accuracy]\label{thm:four}
With the first four investors isolated and $p=2/3$, batching strictly
reduces expected mistakes exactly for $n\geq11$ under signal ties and
$n\geq5$ under coin ties. Thus the rankings disagree exactly at
$5\leq n\leq10$. For five investors and $1/2<p<1$, the rankings strictly
disagree exactly when $p<(1+1/\sqrt{5})/2$.
\end{theorem}

\textbf{Why the reversal ends at ten.}
For $p=2/3$ let $d_t(m)=\Delta_t(m+4)$ for tie rule $t$.
Expanding the next two actions yields a recurrence for each tie rule,
\[
 d_{\rm signal}(m+2)=\tfrac49d_{\rm signal}(m)+\tfrac{12-4m}{243},
 \qquad
 d_{\rm coin}(m+2)=\tfrac29d_{\rm coin}(m)-\tfrac{24+17m}{243}.
\]
Starting at $m=0$, the signal gap stays positive through $m=6$,
then is negative at 7 and 8. The coin gap is negative at 1 and 2.
Each recurrence preserves negativity thereafter by induction on each
parity. Lean verifies the population result and the five-investor
formulas for rational accuracy. The irrational cutoff follows
analytically (Appendices~\ref{app:induction} and~\ref{app:accuracy}).

\begin{figure}[!ht]
\centering
\resizebox{\linewidth}{!}{\input{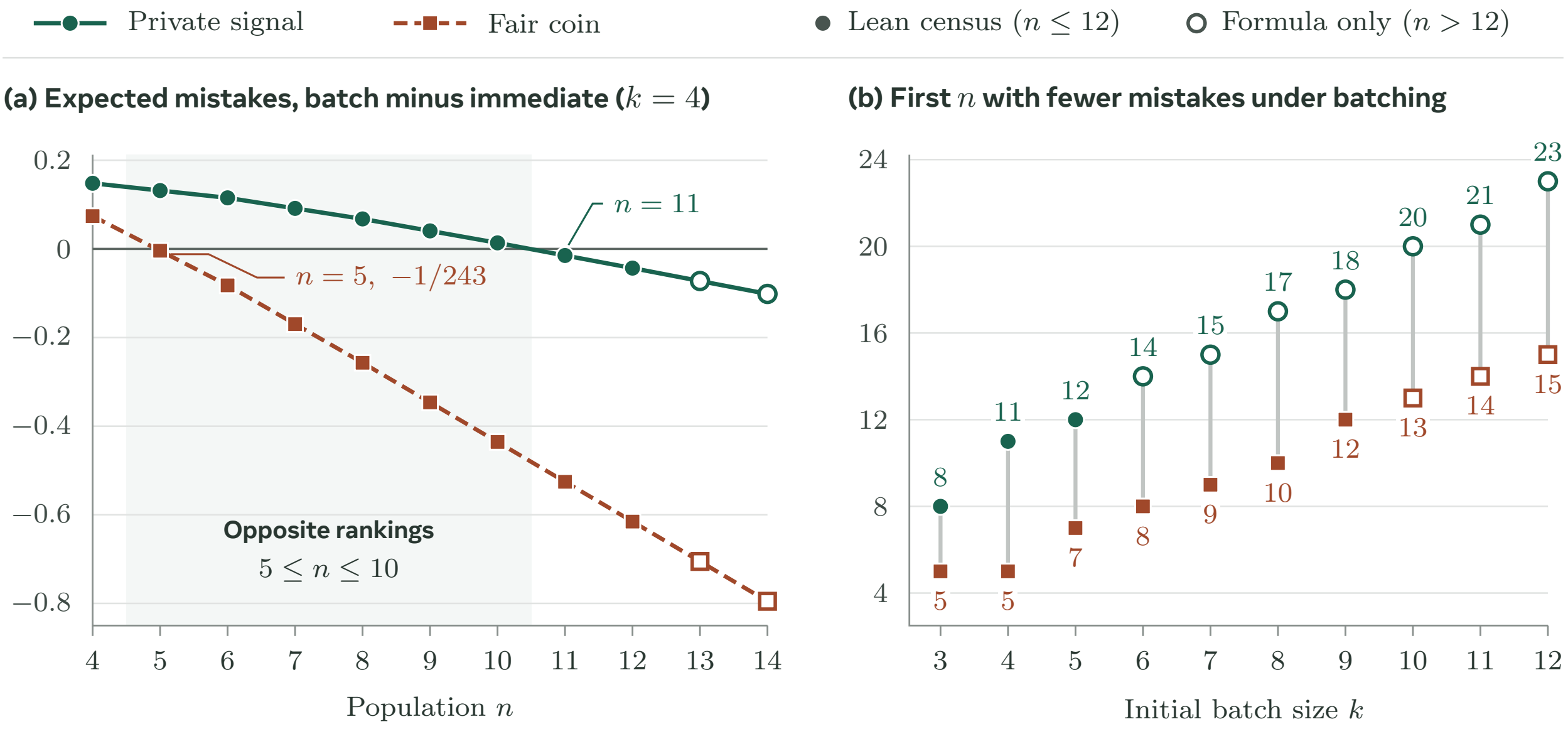}}
\caption{Population thresholds in the disclosure model. A negative gap favors
batching. Shading marks populations with opposite strict rankings. Filled markers
fall within the finite Lean calculation. Open markers use the derived formula
beyond $n=12$. For $k=4$ the Lean induction also certifies the ranking at every
larger population.}
\label{fig:horizon}
\end{figure}

The four isolated investors give up the chance to learn from each other. In return,
later investors see four conditionally independent signals before a cascade can begin. The first
cost is fixed. The expected reduction in mistakes per additional investor
approaches $4/135$ under signal ties and $17/189$ under coin ties
(\appref{sec:horizon}). A coin can end learning
after two identical actions even when the underlying signals disagree.

\textbf{Why the cutoff moves.}
Writing $r=p(1-p)$, conditioning on the first two public actions gives
\[
 \Delta_{\rm signal}(5)=r(2p-1)(2-r),\qquad
 \Delta_{\rm coin}(5)=\tfrac12 r(2p-1)(1-5r).
\]
Two matching actions start a cascade. A split restarts the learning
process with equal public odds. A coin can start a cascade even when
the signals disagree. Increasing accuracy to $3/4$ makes both gaps
positive. The coin gap is then $3/1024$. Figure~\ref{fig:frontier}a
shows how sensitive the five-person witness is to this parameter.

\textbf{Changing the number of isolated investors.}
For any fixed $k\geq3$, the excess expected mistakes under batching
start positive, decrease weakly and eventually turn negative
(Proposition~\ref{prop:crossing} in \appref{sec:horizon}).
We check this analytical calculation against all 180 enumerated values.
Figure~\ref{fig:horizon} shows the effect of increasing the initial batch.
For $k=6$ the signal rule first favors batching at 14 investors. For $k=12$
it first favors batching at 23. Neither crossing appears in the finite
enumeration. A longer wait allows more independent decisions to accumulate
before public actions influence choices. It also increases the number of
individuals who forgo learning from earlier investors. The two costs accrue
at different points in the sequence.

\subsection{Short-Sale Constraints and Market Clearing}
\label{sec:exchange}

\subsubsection{From a profitable order to a change in market price}

In the forward market of E3, a counterparty commits to a quoting rule. A trader who learns
the state can exploit a stale quote if allowed to take the profitable side of the trade. In E6, both
investors take the quote as given when choosing their orders, but the quote must clear
the market. Removing an order from one investor's choice set can therefore change the
price paid by the other. Can the same search procedure identify when that happens?

\begin{figure}[!htb]
\centering
\resizebox{\linewidth}{!}{
\begin{tikzpicture}[x=1pt,y=1pt,every node/.style={inner sep=0pt,font=\footnotesize},
  free/.style={draw=lake,line width=1.35pt},
  ban/.style={draw=rust,line width=1.35pt,dash pattern=on 4pt off 2pt},
  axis/.style={draw=deep!60,line width=.5pt},
  guide/.style={draw=deep!48,line width=.5pt,densely dotted}]
\node[anchor=west,font=\small] at (0.00,291.00) {\textbf{(a) Clearing price}};
\fill[lake!4!white] (26.00,158.00) rectangle (164.00,274.00);
\draw[deep!13,line width=.4pt] (26.00,158.00) -- (210.00,158.00);
\node[anchor=east,text=deep!85] at (20.00,158.00) {$1$};
\draw[deep!13,line width=.4pt] (26.00,187.00) -- (210.00,187.00);
\node[anchor=east,text=deep!85] at (20.00,187.00) {$2$};
\draw[deep!13,line width=.4pt] (26.00,216.00) -- (210.00,216.00);
\node[anchor=east,text=deep!85] at (20.00,216.00) {$3$};
\draw[deep!13,line width=.4pt] (26.00,245.00) -- (210.00,245.00);
\node[anchor=east,text=deep!85] at (20.00,245.00) {$4$};
\draw[deep!13,line width=.4pt] (26.00,274.00) -- (210.00,274.00);
\node[anchor=east,text=deep!85] at (20.00,274.00) {$5$};
\draw[axis] (26.00,274.00) -- (26.00,158.00) -- (210.00,158.00);
\draw[axis] (49.00,158.00) -- (49.00,155.00);
\node[text=deep] at (49.00,148.00) {$1$};
\draw[axis] (72.00,158.00) -- (72.00,155.00);
\node[text=deep] at (72.00,148.00) {$2$};
\draw[axis] (118.00,158.00) -- (118.00,155.00);
\node[text=deep] at (118.00,148.00) {$4$};
\draw[axis] (164.00,158.00) -- (164.00,155.00);
\node[text=deep] at (164.00,148.00) {$6$};
\draw[axis] (210.00,158.00) -- (210.00,155.00);
\node[text=deep] at (210.00,148.00) {$8$};
\node[] at (118.00,134.00) {Aggregate supply $Q$};
\draw[guide] (118.00,158.00) -- (118.00,216.00);
\draw[guide] (164.00,158.00) -- (164.00,187.00);
\draw[free] (37.50,250.80) -- (118.00,210.20) -- (164.00,187.00) -- (210.00,163.80);
\draw[ban] (37.50,266.75) -- (118.00,216.00) -- (164.00,187.00) -- (210.00,163.80);
\draw[free] (130.00,268.00) -- (146.00,268.00);
\node[anchor=west,text=lake] at (152.00,268.00) {Unrestricted};
\draw[ban] (130.00,255.00) -- (146.00,255.00);
\node[anchor=west,text=rust] at (152.00,255.00) {Short-sale ban};
\filldraw[fill=lake,draw=white,line width=.6pt] (118.00,210.20) circle (2.4pt);
\filldraw[fill=rust,draw=white,line width=.6pt] (118.00,216.00) circle (2.4pt);
\node[anchor=east,text=lake] at (112.00,200.20) {$14/5$};
\node[anchor=west,text=rust] at (124.00,226.00) {$3$};
\filldraw[fill=deep,draw=white,line width=.6pt] (164.00,187.00) circle (2.4pt);
\node[anchor=west,text=deep] at (170.00,197.00) {$2$};
\node[anchor=west,font=\small] at (234.00,291.00) {\textbf{(b) Price increase under the ban}};
\fill[lake!4!white] (260.00,158.00) rectangle (398.00,274.00);
\draw[deep!13,line width=.4pt] (260.00,158.00) -- (444.00,158.00);
\node[anchor=east,text=deep!85] at (254.00,158.00) {$0$};
\draw[deep!13,line width=.4pt] (260.00,196.00) -- (444.00,196.00);
\node[anchor=east,text=deep!85] at (254.00,196.00) {$0.2$};
\draw[deep!13,line width=.4pt] (260.00,234.00) -- (444.00,234.00);
\node[anchor=east,text=deep!85] at (254.00,234.00) {$0.4$};
\draw[deep!13,line width=.4pt] (260.00,272.00) -- (444.00,272.00);
\node[anchor=east,text=deep!85] at (254.00,272.00) {$0.6$};
\draw[axis] (260.00,274.00) -- (260.00,158.00) -- (444.00,158.00);
\draw[axis] (283.00,158.00) -- (283.00,155.00);
\node[text=deep] at (283.00,148.00) {$1$};
\draw[axis] (306.00,158.00) -- (306.00,155.00);
\node[text=deep] at (306.00,148.00) {$2$};
\draw[axis] (352.00,158.00) -- (352.00,155.00);
\node[text=deep] at (352.00,148.00) {$4$};
\draw[axis] (398.00,158.00) -- (398.00,155.00);
\node[text=deep] at (398.00,148.00) {$6$};
\draw[axis] (444.00,158.00) -- (444.00,155.00);
\node[text=deep] at (444.00,148.00) {$8$};
\node[] at (352.00,134.00) {Aggregate supply $Q$};
\draw[guide] (352.00,158.00) -- (352.00,274.00);
\draw[guide] (398.00,158.00) -- (398.00,274.00);
\draw[free] (271.50,262.50) -- (352.00,196.00) -- (398.00,158.00) -- (444.00,158.00);
\filldraw[fill=lake,draw=white,line width=.6pt] (352.00,196.00) circle (2.4pt);
\filldraw[fill=deep,draw=white,line width=.6pt] (398.00,158.00) circle (2.4pt);
\node[anchor=west,text=lake] at (359.00,206.00) {$1/5$};
\node[anchor=west,text=deep] at (405.00,168.00) {$0$};
\node[fill=white,inner sep=2pt,text=deep] at (398.00,257.00) {$Q^\star=6$};
\node[anchor=east,text=lake,fill=lake!4!white] at (389.00,238.00) {Price rises};
\node[anchor=west,text=deep] at (406.00,238.00) {Same price};
\draw[deep!18,line width=.4pt] (0.00,115.00) -- (450.00,115.00);
\node[anchor=west,font=\small] at (0.00,101.00) {\textbf{(c) Which comparison changes at the threshold?}};
\filldraw[fill=lake,draw=white,line width=.6pt] (317.00,101.00) circle (2.4pt);
\node[anchor=west] at (326.00,101.00) {$Q=4$};
\draw[rust,line width=1pt] (385.00,97.00) rectangle (393.00,105.00);
\node[anchor=west] at (398.00,101.00) {$Q=6$};
\node[anchor=east,text=deep] at (24.00,56.00) {True};
\node[anchor=east,text=deep] at (24.00,33.00) {False};
\node[text=deep] at (95.00,79.00) {Compare $ q_L$ to};
\draw[deep!18,line width=.55pt] (32.00,56.00) -- (158.00,56.00);
\draw[deep!18,line width=.55pt] (32.00,33.00) -- (158.00,33.00);
\node[font=\scriptsize,text=deep] at (42.50,16.00) {$ <1.5$};
\filldraw[fill=lake,draw=white,line width=.6pt] (42.50,33.00) circle (2.4pt);
\draw[rust,line width=1pt] (38.50,29.00) rectangle (46.50,37.00);
\node[font=\scriptsize,text=deep] at (63.50,16.00) {$ \leq1.5$};
\filldraw[fill=lake,draw=white,line width=.6pt] (63.50,33.00) circle (2.4pt);
\draw[rust,line width=1pt] (59.50,29.00) rectangle (67.50,37.00);
\node[font=\scriptsize,text=deep] at (84.50,16.00) {$ <6$};
\filldraw[fill=lake,draw=white,line width=.6pt] (84.50,56.00) circle (2.4pt);
\draw[rust,line width=1pt] (80.50,52.00) rectangle (88.50,60.00);
\node[font=\scriptsize,text=deep] at (105.50,16.00) {$ \leq6$};
\filldraw[fill=lake,draw=white,line width=.6pt] (105.50,56.00) circle (2.4pt);
\draw[rust,line width=1pt] (101.50,52.00) rectangle (109.50,60.00);
\node[font=\scriptsize,text=deep] at (126.50,16.00) {$ <7.5$};
\filldraw[fill=lake,draw=white,line width=.6pt] (126.50,56.00) circle (2.4pt);
\draw[rust,line width=1pt] (122.50,52.00) rectangle (130.50,60.00);
\node[font=\scriptsize,text=deep] at (147.50,16.00) {$ \leq7.5$};
\filldraw[fill=lake,draw=white,line width=.6pt] (147.50,56.00) circle (2.4pt);
\draw[rust,line width=1pt] (143.50,52.00) rectangle (151.50,60.00);
\node[text=deep] at (236.00,79.00) {Compare $ q_H$ to};
\draw[deep!18,line width=.55pt] (173.00,56.00) -- (299.00,56.00);
\draw[deep!18,line width=.55pt] (173.00,33.00) -- (299.00,33.00);
\node[font=\scriptsize,text=deep] at (183.50,16.00) {$ <1.5$};
\filldraw[fill=lake,draw=white,line width=.6pt] (183.50,33.00) circle (2.4pt);
\draw[rust,line width=1pt] (179.50,29.00) rectangle (187.50,37.00);
\node[font=\scriptsize,text=deep] at (204.50,16.00) {$ \leq1.5$};
\filldraw[fill=lake,draw=white,line width=.6pt] (204.50,33.00) circle (2.4pt);
\draw[rust,line width=1pt] (200.50,29.00) rectangle (208.50,37.00);
\node[font=\scriptsize,text=deep] at (225.50,16.00) {$ <6$};
\filldraw[fill=lake,draw=white,line width=.6pt] (225.50,56.00) circle (2.4pt);
\draw[rust,line width=1pt] (221.50,52.00) rectangle (229.50,60.00);
\node[font=\scriptsize,text=deep] at (246.50,16.00) {$ \leq6$};
\filldraw[fill=lake,draw=white,line width=.6pt] (246.50,56.00) circle (2.4pt);
\draw[rust,line width=1pt] (242.50,52.00) rectangle (250.50,60.00);
\node[font=\scriptsize,text=deep] at (267.50,16.00) {$ <7.5$};
\filldraw[fill=lake,draw=white,line width=.6pt] (267.50,56.00) circle (2.4pt);
\draw[rust,line width=1pt] (263.50,52.00) rectangle (271.50,60.00);
\node[font=\scriptsize,text=deep] at (288.50,16.00) {$ \leq7.5$};
\filldraw[fill=lake,draw=white,line width=.6pt] (288.50,56.00) circle (2.4pt);
\draw[rust,line width=1pt] (284.50,52.00) rectangle (292.50,60.00);
\node[text=deep] at (377.00,79.00) {Compare $ Q$ to};
\draw[deep!18,line width=.55pt] (314.00,56.00) -- (440.00,56.00);
\draw[deep!18,line width=.55pt] (314.00,33.00) -- (440.00,33.00);
\node[font=\scriptsize,text=deep] at (324.50,16.00) {$ <1.5$};
\filldraw[fill=lake,draw=white,line width=.6pt] (324.50,33.00) circle (2.4pt);
\draw[rust,line width=1pt] (320.50,29.00) rectangle (328.50,37.00);
\node[font=\scriptsize,text=deep] at (345.50,16.00) {$ \leq1.5$};
\filldraw[fill=lake,draw=white,line width=.6pt] (345.50,33.00) circle (2.4pt);
\draw[rust,line width=1pt] (341.50,29.00) rectangle (349.50,37.00);
\fill[sand] (358.50,24.00) rectangle (374.50,65.00);
\draw[rust,->,line width=.8pt] (366.50,51.00) -- (366.50,39.00);
\node[font=\scriptsize,text=rust] at (366.50,16.00) {$ <6$};
\filldraw[fill=lake,draw=white,line width=.6pt] (366.50,56.00) circle (2.4pt);
\draw[rust,line width=1pt] (362.50,29.00) rectangle (370.50,37.00);
\node[font=\scriptsize,text=deep] at (387.50,16.00) {$ \leq6$};
\filldraw[fill=lake,draw=white,line width=.6pt] (387.50,56.00) circle (2.4pt);
\draw[rust,line width=1pt] (383.50,52.00) rectangle (391.50,60.00);
\node[font=\scriptsize,text=deep] at (408.50,16.00) {$ <7.5$};
\filldraw[fill=lake,draw=white,line width=.6pt] (408.50,56.00) circle (2.4pt);
\draw[rust,line width=1pt] (404.50,52.00) rectangle (412.50,60.00);
\node[font=\scriptsize,text=deep] at (429.50,16.00) {$ \leq7.5$};
\filldraw[fill=lake,draw=white,line width=.6pt] (429.50,56.00) circle (2.4pt);
\draw[rust,line width=1pt] (425.50,52.00) rectangle (433.50,60.00);
\node[text=rust] at (225.00,0.00) {At $Q=6$, only the strict supply test $Q<6$ switches from true to false.};
\end{tikzpicture}}
\caption{Two markets separated by one comparison. For $(L,H)=(2,5)$ and
$(\tau_L,\tau_H)=(1/2,2)$, panels (a) and (b) plot the analytical prices and their
difference as supply varies. Dots mark two grid economies with equal initial shares. Lean checks the
prices at $Q=4$ and $Q=6$. (c) Overlapping markers denote identical
inputs. Only one of 18 comparisons separates the two markets.}
\label{fig:exchange}
\end{figure}
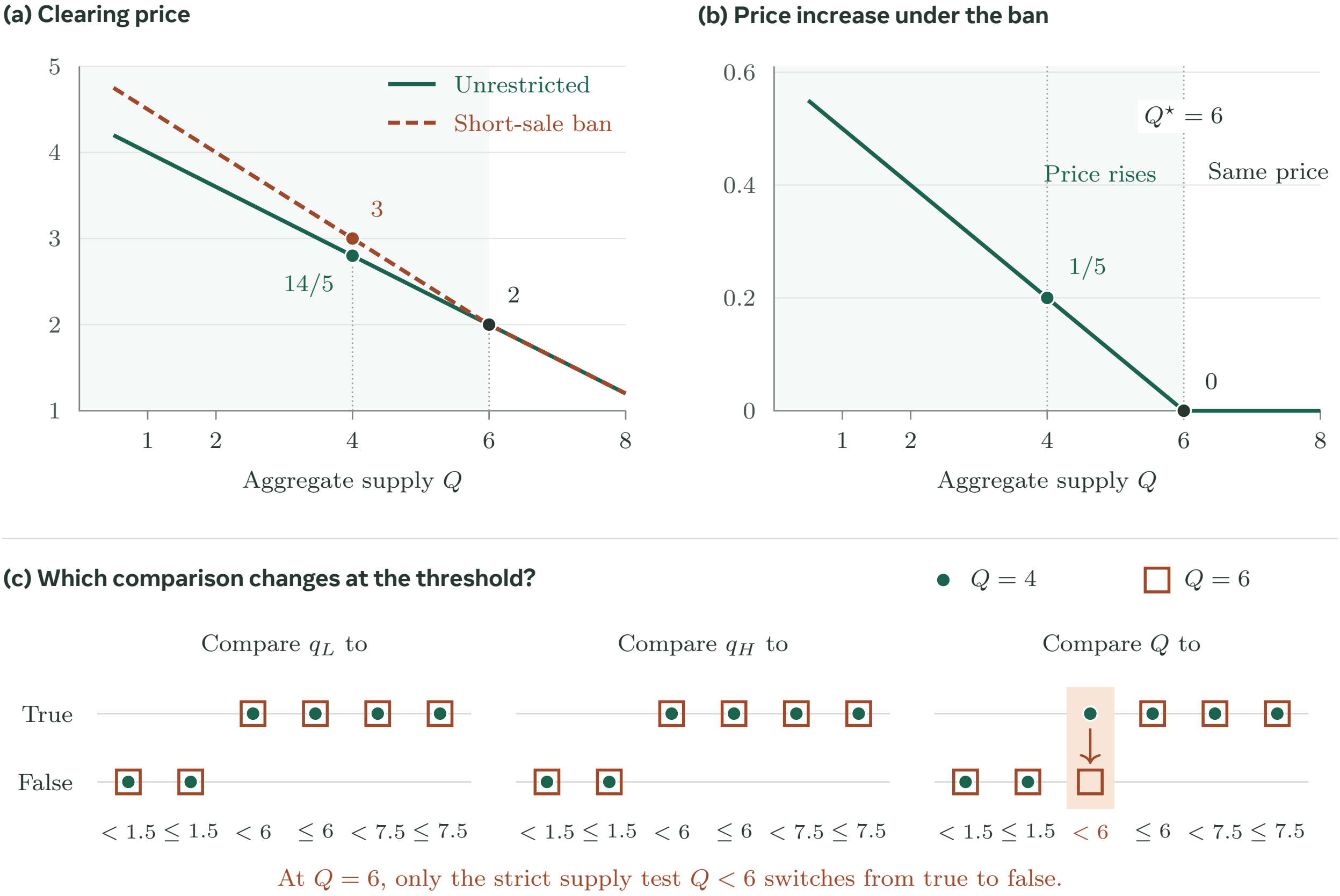

Disagreement alone gives an incomplete answer. Suppose one investor values a share at
2 and the other at 5. Give them risk tolerances of $1/2$ and 2, respectively.
At a price of 2, the more optimistic investor is willing to hold six shares. If
only four shares exist, the other investor sells short in the unrestricted equilibrium.
With six shares available, that same investor holds exactly zero shares even when
shorting is legal. Figure~\ref{fig:exchange} shows what a learner would have to
observe to tell these markets apart.

Motivated by the interaction of disagreement and short-sale restrictions
\citep{miller}, we study a one-date exchange of a divisible risky asset for cash.
The L3 task \code{short-ban-repricing} asks for one economy in which a ban raises
the price. Here the task is to characterize all such economies in a specified family.
Investors have valuations $L\leq H$, positive risk tolerances $\tau_L,\tau_H$,
cash endowments $c_i$, and initial holdings $q_i\geq0$ with $Q=q_L+q_H>0$.
At quote $p$, investor $i$ chooses final holdings $x_i$ to maximize
\begin{equation}
 2\tau_i\big[c_i-p(x_i-q_i)+v_i x_i\big]-x_i^2,
 \qquad i\in\{L,H\},\quad v_L=L,\quad v_H=H .
 \label{eq:exchangeUtility}
\end{equation}
A short-sale ban requires $x_i\geq0$. An investor may still sell all endowed shares.
Cash borrowing is unrestricted, and the model permits nonpositive quotes.

Completing the square gives unrestricted demand $x_i=\tau_i(v_i-p)$. Under the ban
the investor chooses $\max\{0,\tau_i(v_i-p)\}$. Initial wealth affects the level
of utility but drops out of both demand schedules. Transferring a share between the
two initial endowments therefore leaves the clearing price unchanged. This property
will let us test whether a learner can distinguish aggregate supply from either
individual endowment.

At $p=L$, the lower-valuation investor wants zero shares and the higher-valuation
investor wants $Q^\star=\tau_H(H-L)$. If supply falls short of $Q^\star$, the
price must rise above $L$ to clear the market. Unrestricted trading then allows the
lower-valuation investor to sell short. A ban removes this extra supply, and the
price must rise further until the higher-valuation investor alone demands $Q$ shares.
At $Q=Q^\star$ both regimes clear at $L$. At higher supply, both investors want positive positions. The price rises
precisely when
\begin{equation}
 p_{\rm ban}>p_{\rm free}\quad\Longleftrightarrow\quad Q<\tau_H(H-L).
 \label{eq:ban}
\end{equation}
The size of the change follows by solving the two clearing equations. Writing
$z^+=\max\{z,0\}$ gives
\begin{equation}
 p_{\rm free}=\frac{\tau_L L+\tau_H H-Q}{\tau_L+\tau_H},
 \qquad p_{\rm ban}-p_{\rm free}=
 \frac{\tau_L}{\tau_L+\tau_H}\left(H-L-\frac{Q}{\tau_H}\right)^+ .
 \label{eq:pricegap}
\end{equation}
Thus the risk tolerance of the investor with valuation $L$ affects the magnitude of a positive price
change even though it drops out of the classification in \eqref{eq:ban}.
Equation~\eqref{eq:pricegap} is an analytical derivation for interpreting the learned
rule. The search receives neither price formula.

\subsubsection{Searching over comparisons of demand and supply}

We reuse the conjunction learner from E3. We change the input vocabulary, the
procedure that computes labels, and the proof routine. Each input records whether
a quantity in $\{q_L,q_H,Q\}$ is strictly below or weakly below a multiple of the valuation gap.
The multipliers are $\tau_L$, $\tau_H$, and $\tau_L+\tau_H$. Pairing the three
quantities with the three multipliers and the two comparison signs yields 18 bits.
The learner sees these bits and a label indicating whether the price rose. The
vocabulary includes both the strict and the weak versions of the economic threshold.
This experiment tests whether search can select among these proposals.

We cross $L\in\{-1,2\}$, $H-L\in\{0,1,3\}$, $\tau_L,\tau_H\in\{1/2,2\}$
independently, $Q\in\{1/2,1,3/2,2,4,6\}$, and $q_L/Q\in\{0,1/2,1\}$. Both
investors start with five units of cash. For each of the 432 markets, Python sorts
investors by valuation and evaluates candidate clearing prices first for the higher valuation alone
and then for both investors. Lean independently enumerates investor subsets and checks
both reported prices and the resulting label. Prices rise in 120 markets.

The learner can require, negate, or omit each comparison. Of the 18 comparisons,
12 have constant truth values on all positive examples. A conjunction that fits
every positive example can use only those 12, each with a single admissible sign.
Pruning therefore reduces the number of candidate expressions from $3^{18}$ to
$2^{12}$. Each run has a budget of 128 proposals. In practice every run stops at
a single comparison.

The candidate ranks depend on enumeration order. We take the quantities and
multipliers in the order listed above, try both comparison signs for each pair,
and count the empty conjunction first. With strict comparisons first,
\eqref{eq:ban} uses the fifteenth bit. Trying each bit and then its negation yields
raw rank $1+2(15-1)+1=30$. Pruning brings this rank to 10. Trying the weak
comparison first increases these ranks to 32 and 11. Both orders select the strict
condition on the full grid.

\textbf{From a fitted rule to a theorem.}
The verifier substitutes the selected expression into a statement about the two
clearing prices. It expands the demand sums in the unrestricted and constrained
markets and supplies the order relations between valuations and prices scaled by
each positive tolerance. Lean's \code{grind} tactic closes the resulting arithmetic
goal. The proof uses the library's market-clearing results and establishes
\eqref{eq:ban} for all admissible rational parameters. It does not invoke the
library's characterization of price invariance.

\subsubsection{Distinguishing missing observations from missing comparisons}

\textbf{Withholding equality cases.}
We reserve the 48 markets with $Q=\tau_H(H-L)$ and freeze the selected expression
before evaluating it on them. The experimenter uses the threshold to construct
this split. The learner receives no indicator of membership. On the remaining
384 markets, both signs fit every example. Either order stops at the tenth
pruned proposal, which is the thirtieth in the original order. Trying $<$
first recovers \eqref{eq:ban} and correctly predicts all 48 held-out labels
(Table~\ref{tab:modules}). Trying $\leq$ first gives a
rule that predicts a rise in all 48 reserved markets, where the actual price
never changes. A single checked equality case refutes the proposed equivalence.
In this model all 48 equality markets distinguish the two rules.
By \eqref{eq:miss}, a uniformly random holdout of 48 out of 432 markets
would hide the distinction from training with probability
$1/\binom{432}{48}$. Our split withholds the entire boundary, which a random split would almost
always expose during training.

\textbf{Removing one comparison.}
Now restore every market but remove the strict supply test in \eqref{eq:ban}.
Figure~\ref{fig:exchange} shows why the extra labels cannot compensate. Give
each investor half the shares and set $(\tau_L,\tau_H)=(1/2,2)$ in the opening
example. At $Q=4$, the unrestricted price is $14/5$. The investors want
$-2/5$ and $22/5$ shares. Under the ban they hold zero and four, and the
price rises to 3. At $Q=6$, both prices are 2 and the higher-valuation investor
holds all six shares. Lean verifies the two price pairs, the opposite outcomes,
and equality of the remaining 17 inputs. The weak comparison $Q\leq6$ is true
in both markets.

Applying \eqref{eq:collision} to the 432 observations with the remaining
inputs gives 38 distinct patterns.
Three contain conflicting labels, with counts of unchanged and increased prices
$(8,4)$, $(4,4)$ and $(4,84)$. Any deterministic function of these inputs must
make at least $4+4+4=12$ errors. Assigning each pattern its majority label, breaking
the tie either way, attains the bound. This count comes from the finite grid.
The checked pair alone suffices to rule out a universally correct function of the
17 bits. Deleting any other single comparison leaves the strict test available.

\subsubsection{Constructing a price threshold from investor records}
\label{sec:primitive}

A column scan already solves the 18-bit task. We therefore remove all 18
comparisons and give the learner each investor's holdings $q_i$, tolerance
$\tau_i$ and valuation $v_i$. We supply two modeling choices. The learner
may compute the lowest and highest valuation, and it sums a common expression
over investors. It receives neither a demand formula nor the valuation gap.
It builds linear and quadratic monomials from these five fields, adds up
to four distinct monomials with coefficients $\pm1$, and tests whether the
sum over investors is positive or nonnegative.

\textbf{Representation changes the search.}
On the 432 two-investor markets, the best of 60 direct comparisons
between raw fields makes 120 errors. Linear pooled expressions make at
least 72. Exactly one of 174,880 linear and quadratic tests fits.
Keeping only terms with matching units leaves 1,224 tests and the same
unique fit. Removing the 48 equality cases leaves two fits in each
grammar, differing only in strictness. Over 1,000 runs, balancing the
remaining predictions takes 16.06 labels on average without the unit
restriction and 7.11 with it. On the same restricted task, a simpler
policy needs only 6.56 labels on average. It visits markets in random
order and skips those on which the surviving predictions agree.

\textbf{A structural ambiguity.}
Here panel separation in Theorem~\ref{thm:identify} depends on the
number of investors, even with complete records.
The selected score is $\sum_i(-q_i+\tau_i v_i-\tau_i v_{\min})$.
We supply a rival that replaces every intermediate valuation by the
minimum. Both rules predict a price rise when demand at $v_{\min}$
exceeds supply $Q=\sum_i q_i$. They differ in whose demand they count.
\[
 D_{\rm all}=\sum_i\tau_i(v_i-v_{\min}),\qquad
 D_{\rm top}=\sum_{i:v_i=v_{\max}}\tau_i(v_i-v_{\min}).
\]
With two investors, anyone below the maximum has valuation $v_{\min}$
and contributes zero. No further observation from a two-investor
market can distinguish the rules.

\textbf{Choosing a third investor.}
The predictions differ exactly when $D_{\rm top}\le Q<D_{\rm all}$.
Of 105 unlabeled three-investor markets, nine meet this condition.
The agent queries the first. With unit holdings and tolerances and
valuations $(-1,0,2)$, the highest valuation contributes three units
of demand, exactly equal to supply. The middle investor contributes
one more. In the unrestricted market the lowest valuation investor
sells short. The ban leaves only the other two investors active.
Solving for the two prices gives
\[
 1-3p_{\rm free}=3,\qquad 2-2p_{\rm ban}=3,
 \qquad p_{\rm ban}-p_{\rm free}=-\tfrac12+\tfrac23=\tfrac16 .
\]
As a control, lower only the middle valuation to $-1$. Both regimes
then clear at $-1$ (\appref{case:price}). The extremes and supply are unchanged. The middle investor's demand
explains the price difference.

\begin{figure}[!htb]
\centering
\resizebox{\linewidth}{!}{
\begin{tikzpicture}[x=1pt,y=1pt,every node/.style={inner sep=0pt,text=deep,font=\footnotesize}]
\path[use as bounding box] (0,0) rectangle (470,194);
\node[anchor=west,font=\small\bfseries] at (0.000,187.000) {(a) Disclosure policy by signal accuracy};
\node[anchor=west,font=\small\bfseries] at (249.000,187.000) {(b) Do short-sale bans raise the price?};
\draw[deep!18,line width=.4pt] (237.000,4.000) -- (237.000,192.000);
\fill[flsage] (0.000,166.000) rectangle (10.000,174.000);
\node[anchor=west] at (14.000,170.000) {Batch wins};
\fill[flplum!87] (65.000,166.000) rectangle (75.000,174.000);
\node[anchor=west] at (79.000,170.000) {Reversal};
\fill[flpeach] (127.000,166.000) rectangle (137.000,174.000);
\node[anchor=west] at (141.000,170.000) {Immediate wins};
\node[anchor=west] at (249.000,170.000) {Correct predictions on 500 markets per size};
\node[anchor=east] at (22.000,37.000) {4};
\fill[flpeach] (29.890,31.400) rectangle (215.110,42.600);
\node[anchor=east] at (22.000,49.500) {5};
\fill[flplum!87] (29.890,43.900) rectangle (112.523,55.100);
\fill[flpeach] (112.523,43.900) rectangle (215.110,55.100);
\node[anchor=east] at (22.000,62.000) {6};
\fill[flplum!87] (29.890,56.400) rectangle (215.110,67.600);
\node[anchor=east] at (22.000,74.500) {7};
\fill[flplum!87] (29.890,68.900) rectangle (215.110,80.100);
\node[anchor=east] at (22.000,87.000) {8};
\fill[flplum!87] (29.890,81.400) rectangle (215.110,92.600);
\node[anchor=east] at (22.000,99.500) {9};
\fill[flplum!87] (29.890,93.900) rectangle (215.110,105.100);
\node[anchor=east] at (22.000,112.000) {10};
\fill[flsage] (29.890,106.400) rectangle (67.690,117.600);
\fill[flplum!87] (67.690,106.400) rectangle (215.110,117.600);
\node[anchor=east] at (22.000,124.500) {11};
\fill[flsage] (29.890,118.900) rectangle (105.490,130.100);
\fill[flplum!87] (105.490,118.900) rectangle (215.110,130.100);
\node[anchor=east] at (22.000,137.000) {12};
\fill[flsage] (29.890,131.400) rectangle (124.390,142.600);
\fill[flplum!87] (124.390,131.400) rectangle (215.110,142.600);
\node[rotate=90] at (4.500,87.000) {Investors $n$};
\node[] at (122.500,5.000) {Private signal accuracy $p$};
\draw[deep!55,line width=.4pt] (28.000,30.000) -- (28.000,27.000);
\node[] at (28.000,19.000) {50\%};
\draw[deep!55,line width=.4pt] (65.800,30.000) -- (65.800,27.000);
\node[] at (65.800,19.000) {60\%};
\draw[deep!55,line width=.4pt] (103.600,30.000) -- (103.600,27.000);
\node[] at (103.600,19.000) {70\%};
\draw[deep!55,line width=.4pt] (141.400,30.000) -- (141.400,27.000);
\node[] at (141.400,19.000) {80\%};
\draw[deep!55,line width=.4pt] (179.200,30.000) -- (179.200,27.000);
\node[] at (179.200,19.000) {90\%};
\draw[deep!55,line width=.4pt] (217.000,30.000) -- (217.000,27.000);
\node[] at (217.000,19.000) {100\%};
\draw[white,line width=1.8pt] (91.000,31.000) -- (91.000,146.000);
\draw[deep,line width=.8pt,dash pattern=on 2pt off 1.5pt] (91.000,31.000) -- (91.000,146.000);
\node[] at (91.000,153.000) {$p=2/3$};
\filldraw[draw=rust,fill=white,line width=1pt] (112.523,49.500) circle (2.25pt);
\draw[rust,line width=.7pt] (114.773,49.500) -- (124.523,49.500);
\node[anchor=west,text=rust] at (127.523,49.500) {$p_\star\approx 72.36\%$};
\draw[deep!14,line width=.45pt] (280.000,34.000) -- (454.000,34.000);
\node[anchor=east] at (273.000,34.000) {40\%};
\draw[deep!14,line width=.45pt] (280.000,68.400) -- (454.000,68.400);
\node[anchor=east] at (273.000,68.400) {60\%};
\draw[deep!14,line width=.45pt] (280.000,102.800) -- (454.000,102.800);
\node[anchor=east] at (273.000,102.800) {80\%};
\draw[deep!14,line width=.45pt] (280.000,137.200) -- (454.000,137.200);
\node[anchor=east] at (273.000,137.200) {100\%};
\node[] at (365.000,5.000) {Investors $n$};
\node[] at (280.000,19.000) {2};
\node[] at (322.500,19.000) {3};
\node[] at (365.000,19.000) {4};
\node[] at (407.500,19.000) {5};
\node[] at (450.000,19.000) {6};
\draw[flpine,line width=1.5pt] (280.000,137.200) -- (450.000,137.200);
\draw[rust,line width=1.2pt,dash pattern=on 4pt off 1.75pt] (280.000,137.200) -- (322.500,109.336) -- (365.000,77.000) -- (407.500,56.016) -- (450.000,36.752);
\filldraw[draw=white,fill=flpine,line width=.6pt] (280.000,137.200) circle (2.8pt);
\draw[draw=rust,line width=.9pt] (280.000,137.200) circle (4.2pt);
\filldraw[draw=white,fill=flpine,line width=.6pt] (322.500,137.200) circle (2.8pt);
\filldraw[draw=white,fill=rust,line width=.55pt] (320.000,106.836) rectangle (325.000,111.836);
\node[text=rust] at (327.500,120.836) {83.8\%};
\filldraw[draw=white,fill=flpine,line width=.6pt] (365.000,137.200) circle (2.8pt);
\filldraw[draw=white,fill=rust,line width=.55pt] (362.500,74.500) rectangle (367.500,79.500);
\node[text=rust] at (370.000,88.500) {65\%};
\filldraw[draw=white,fill=flpine,line width=.6pt] (407.500,137.200) circle (2.8pt);
\filldraw[draw=white,fill=rust,line width=.55pt] (405.000,53.516) rectangle (410.000,58.516);
\node[text=rust] at (412.500,67.516) {52.8\%};
\filldraw[draw=white,fill=flpine,line width=.6pt] (450.000,137.200) circle (2.8pt);
\filldraw[draw=white,fill=rust,line width=.55pt] (447.500,34.252) rectangle (452.500,39.252);
\node[text=rust] at (455.000,48.252) {41.6\%};
\node[anchor=east,text=flpine] at (453.000,150.000) {\textbf{All investors}\quad 100\%};
\node[anchor=west,text=rust] at (281.000,62.000) {\textbf{Endpoints only}};
\draw[rust,line width=.65pt] (337.000,62.000) -- (357.000,62.000) -- (369.000,71.000);
\end{tikzpicture}%
}
\caption{\textbf{Testing the scope of a discovery.}
(a) With four initially isolated investors, dark bands mark where immediate
disclosure wins under signal ties and batching wins under coin ties.
The other colors indicate agreement. Columns sample accuracies from
51\% to 99\% in one-point steps. The five-person cutoff is analytical.
(b) Two rules agree on every two-investor market. Points give the
fraction correct on 500 new markets per population size.}
\label{fig:frontier}
\end{figure}
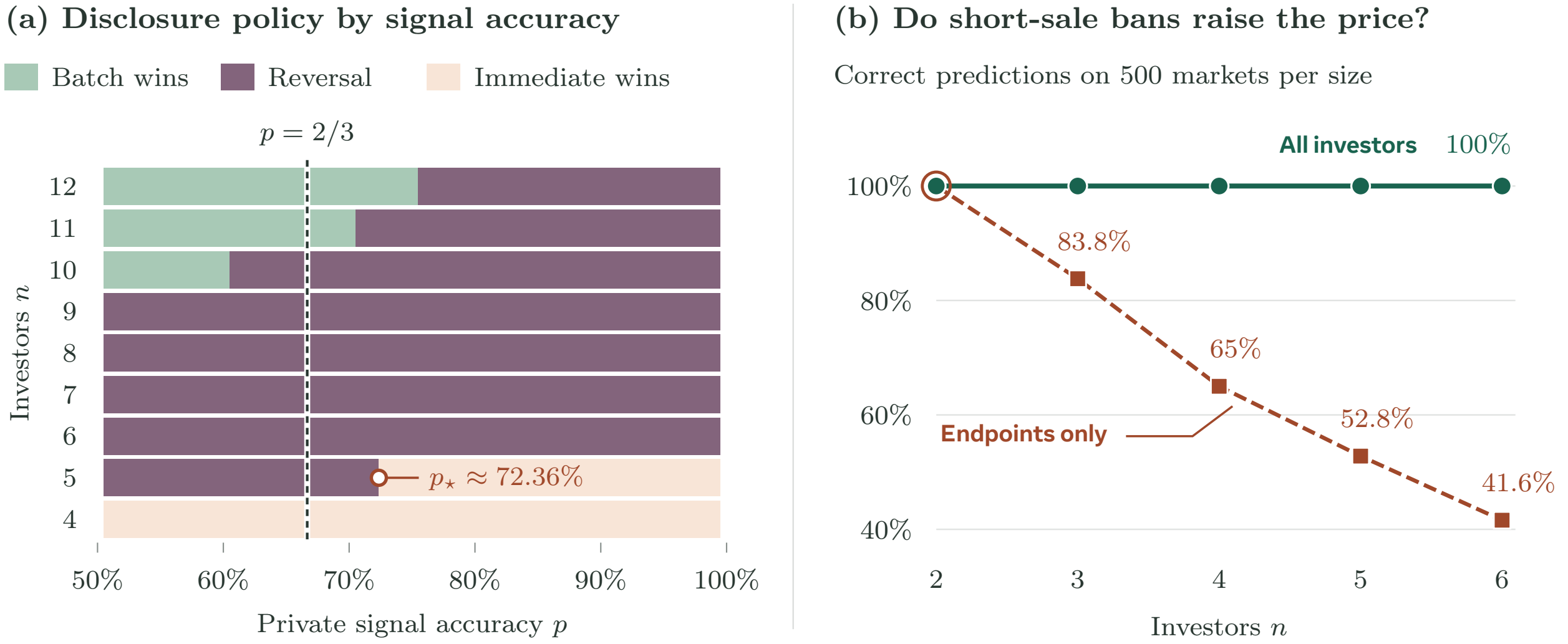

\textbf{Transfer to larger markets.}
On 2,000 fresh markets with three to six investors, the selected
rule gets 2,000 correct and the alternative gets 1,216
(Figure~\ref{fig:frontier}b and \appref{app:primitive}).

\FloatBarrier

\begin{theorem}[Supply threshold for a finite population]\label{thm:population}
For any nonempty finite population with this quadratic objective
and positive supply, let $v_{\min}=\min_i v_i$. Then
\[
 p_{\rm ban}>p_{\rm free}
 \quad\Longleftrightarrow\quad
 Q<\sum_i\tau_i(v_i-v_{\min}).
\]
\end{theorem}
\begin{proof}
The ban changes the price exactly when some unrestricted position is
negative, equivalently when $p_{\rm free}>v_{\min}$. Aggregate unrestricted
demand is strictly decreasing and equals $Q$ at $p_{\rm free}$. Comparing
its value at $v_{\min}$ with $Q$ gives the result, including equality.
\end{proof}
The learner constructs the inequality and selects the extrapolation.
We wrote the general proof in Lean. A generated theorem connects the
actual signed expression to that proof for rational parameters.
The transfer test varies population size within one utility model.

\clearpage
\section{Discussion}
\label{sec:discussion}

\textbf{Which experiment changes the conclusion?}
The two short-sale experiments require different additions to the market. To test a pricing rule, the new
investor must contribute demand that a rule based on the extreme
valuations ignores (Section~\ref{sec:primitive}). To test whether one inspection always suffices, we need three long accounts
in addition to the short seller (Section~\ref{sec:scale}). After the first
inspection, two holdings can still vary. The three long accounts can have
identical risk tolerances.

\textbf{Which assumptions should be repaired?}
An entry after the last interim trade can change the translated
ledger verdict even when every cash flow is unchanged. We can
remove this dependence because the task fixes the accounting
convention (\appref{case:ledger}). In contrast, either tie rule
in the disclosure model is consistent with the indifferent investor's
incentives. The rules lead later investors to draw different
inferences. Here the useful result is a separate policy ranking
under each convention (\appref{case:disclosure}). A counterexample
shows where the interpretations diverge. Evidence about investor
behavior is needed to choose between them.

\textbf{Where does Lean add evidence?}
An exhaustive interpreter reproduces every public program verdict,
and every tested swap conflict on those data can be found by one
transposition. Lean checks the relationship between the enumerator
and arbitrary permutations, exposes the limit of local testing,
and proves an impossibility statement for each disputed input.
For prices, the guarantee extends to arbitrary rational allocations
and population sizes. The parsers, economic specifications and
interface between observations and certificates still require review.

\textbf{What does FinQA measure?}
Each comparison has a reproducible answer because the original
calculation supplies it. A correct hint becomes cheaper to check
when the agent can reserve more questions for a wrong turn.
The seven failures in Table~\ref{tab:main} expose a different problem.
The target response was missing from the library. A better search
order alone could never have returned it.

\textbf{What is autonomous?}
The agent chooses which market to query, which fact to request or
which expression survives a test. We supply the financial primitives,
grammars and general proofs. The two-order check can catch an omitted
proposal, but it also releases 953 wrong answers under a change in
exposure. The subsequent extension to continuous intensity was a
researcher intervention. Even this model assumes one common intensity
and one common cutoff. Neither a certificate nor more tests on an
unrepresentative panel can justify those assumptions.

\textbf{External validity.}
The reporting programs originate outside the project. They test a
controlled loss of information with a known computation. The market
experiments reuse four controlled designs and nine other grids,
with many shared rows. Their repeated runs measure sensitivity to
the observation order. They do not estimate performance across the
financial literature. A prospective study should withhold sources
and mechanisms together and obtain an independent economic reading
of each disputed assumption (\appref{app:prospective}).

\section{Conclusion}
\label{sec:conclusion}

A short-sale ban can push the price above a threshold in one market
and leave it below that threshold in another, even when both records
list the same holdings and risk tolerances. FinLean formalizes the
missing correspondence and proves exactly how many holdings an
inspector needs to see.

The experiment also separates discovering a formula from justifying
its scope. One carefully chosen market distinguished the two formulas
that fit the training examples. Allowing a fixed ceiling on the number
of inspections produces a rival for every finite sample. For any proposed
ceiling, our proof gives the smallest market in which an inspector
can be forced to exceed it.

The agent selects experiments within a model supplied by researchers.
A central open problem is to extract the admissible markets from
a new paper and detect when the formalization has excluded a case
that would change the financial conclusion.

\clearpage
\phantomsection
\addcontentsline{toc}{section}{References}
\bibliographystyle{plainnat}
\bibliography{references}
\clearpage
\appendix
\section{Worked Examples}
\label{app:examples}
\begingroup
\colorlet{exLean}{flink}
\newcommand{\exBody}{\fontfamily{qhv}\fontseries{m}\fontsize{8}{10}\selectfont}
\newcommand{\exBold}{\sffamily\bfseries\fontsize{9}{10}\selectfont}
\newcommand{\exSmall}{\fontfamily{qhv}\fontseries{m}\fontsize{7.35}{8.9}\selectfont}
\newcommand{\exMark}[1]{{\setlength{\fboxsep}{.55pt}%
  \raisebox{0pt}[6.1pt][1.7pt]{\colorbox{flgold}{\strut #1}}}}
\newcommand{\exCode}[1]{{\fontfamily{qcr}\fontseries{b}\fontsize{8}{10}\selectfont #1}}
\newcommand{\exToken}[1]{\textcolor{exLean}{\exCode{#1}}}
\newcommand{\exLead}[1]{{\exBold #1}\enspace}
\newcommand{\exMeta}[1]{{\exSmall\color{flslate}#1}}
\newcommand{\exDecision}[1]{{\exBold\color{exNow}#1}\enspace}
\newdimen\exHeight

\newcommand{\exIcon}[3]{%
  \begin{scope}[shift={(15,#1)},line cap=round,line join=round]
  \colorlet{exRing}{#3}
  \colorlet{exSymbol}{#3}
  \colorlet{exDisc}{white}
  \ifnum#2=3 \colorlet{exDisc}{exLean}\colorlet{exRing}{exLean}\colorlet{exSymbol}{white}\fi
  \ifnum#2=6 \colorlet{exDisc}{exLean}\colorlet{exRing}{exLean}\colorlet{exSymbol}{white}\fi
  \draw[draw=exRing!78,fill=exDisc,line width=.85pt] (0,0) circle[radius=10pt];
  \begin{scope}[draw=exSymbol,fill=exSymbol,line width=1.05pt]
  \ifcase#2\relax
  \or 
    \fill (-5,-3.8) to[bend left=13] (-.45,-3.15) -- (-.45,4.1)
      to[bend right=12] (-5,3.25) -- cycle;
    \fill (5,-3.8) to[bend right=13] (.45,-3.15) -- (.45,4.1)
      to[bend left=12] (5,3.25) -- cycle;
  \or 
    \draw[line width=1.5pt] (-1.35,-1.3) circle[radius=3.05pt];
    \draw[line width=1.9pt] (1,1.05)--(4.5,4.55);
  \or 
    \fill (-4.7,4.8)--(-3.65,-1.1)--(.85,-3.35)--(3.35,-.85)--(1.1,3.65)--cycle;
    \draw[line width=2.4pt] (2.3,-4.4)--(4.4,-2.3);
    \draw[exLean,line width=.6pt] (-4.7,4.8)--(-1,1.05);
    \fill[exLean] (-1,1.05) circle[radius=.95pt];
  \or 
    \draw (0,-2)--(0,-.1) (-4.7,1.9)--(-4.7,-.1)--(4.7,-.1)--(4.7,1.9)
          (0,-.1)--(0,1.9);
    \fill[rounded corners=.45pt] (-1.85,-5.05) rectangle (1.85,-1.95);
    \foreach \xx in {-4.7,0,4.7}
      \fill[rounded corners=.45pt] (\xx-1.6,1.7) rectangle (\xx+1.6,4.7);
  \or 
    \fill[rounded corners=.6pt] (-4.1,-3.4)--(-1.1,-3.4)--(-1.1,4.3)--(-5.6,4.3)--cycle;
    \fill[rounded corners=.6pt] (4.1,-3.4)--(1.1,-3.4)--(1.1,4.3)--(5.6,4.3)--cycle;
    \draw (-2,-.4)--(2,-.4) (-3.5,-4.6)--(-1.8,-4.6) (3.5,-4.6)--(1.8,-4.6);
  \or 
    \draw[line width=2pt] (-4.55,4.6)--(1.45,-1.4);
    \fill[rounded corners=.6pt] (-2.8,-4.8)--(.6,-4.8)--(5.15,-.25)--(2.6,2.25)
      --(1.05,.7)--(1.45,.25)--(-1.35,-2.55)--(-4.45,-2.55)--cycle;
  \or 
    \draw[line width=1.2pt] (-4.8,4.4)--(4.8,4.4) (-4.8,2)--(.4,2);
    \draw[line width=1.35pt] (-.7,4.2) .. controls (5.5,4.2) and (5.6,-2.65) .. (-.85,-2.65);
    \fill[rounded corners=.6pt] (-3.55,-4.8) rectangle (-.8,.4);
    \draw (-2.25,-5.45)--(-2.25,-4);
  \or 
    \draw (0,-4)--(0,4.05) (-3,4.1)--(3,4.1) (-4.8,-3.1)--(4.8,-3.1);
    \fill (0,-3.1) circle[radius=1.1pt];
    \foreach \xx in {-3.65,3.65}{
       \draw[line width=.72pt] (\xx-2,.95)--(\xx,-3.05)--(\xx+2,.95);
       \fill (\xx-2.35,.85) .. controls (\xx-2,3.25) and (\xx+2,3.25) .. (\xx+2.35,.85)--cycle;}
  \or 
    \fill[rounded corners=.6pt] (-4.45,-1.8) rectangle (4.45,4.2);
    \fill[rounded corners=.35pt] (-5.1,-4.3) rectangle (5.1,-2.45);
    \draw[white,line width=.75pt] (-1.1,-.3)--(1.1,-.3);
  \fi
  \end{scope}
  \draw[draw=exRing!80,line width=.68pt,fill=white] (7.8,8.8) circle[radius=4.55pt];
  \node[font=\sffamily\bfseries\fontsize{7.4}{8}\selectfont,text=exRing] at (7.8,8.85) {#2};
  \end{scope}}

\makeatletter
\newcommand{\exHeading}[2]{%
  \refstepcounter{subsection}%
  \def\@currentlabelname{#2}\label{case:#1}%
  \addcontentsline{toc}{subsection}{\protect\numberline{\thesubsection}#2}}
\makeatother
\newenvironment{exTrace}[4]{%
  \figurelinks
  \par\exHeading{#1}{#2}\noindent
  \hyphenpenalty=10000\relax
  \exhyphenpenalty=10000\relax
  \begin{tikzpicture}[x=1pt,y=-1pt,inner sep=0pt,outer sep=0pt,
      font=\exBody,text=flink,line width=.52pt,
      exChip/.style={anchor=west,rounded corners=2pt,inner xsep=3.4pt,inner ysep=2pt,
        font=\exBold,text=##1,fill=##1!10}]
  \path[use as bounding box] (0,0) rectangle (471,554);
  \draw[draw=flrule,fill=flfog,rounded corners=7.5pt] (.5,.5) rectangle (470.5,43.5);
  \node[anchor=west,font=\sffamily\bfseries\fontsize{10.7}{12}\selectfont]
     at (8,11.5) {\thesubsection\quad #3};
  \node[anchor=west,align=flush left,text width=281pt,font=\exBody,text=flslate] at (8,29) {#4};
  \node[exChip=flplum] at (301,11.5) {propose};
  \node[exChip=flclay] at (345,11.5) {challenge};
  \node[exChip=flpine] at (395,11.5) {check};
  \node[anchor=west,text=flslate,font=\exSmall] at (429,11.5) {stages};
  \node[anchor=west,text=flslate,font=\exSmall] at (302,24.9)
     {\exMark{term} carried into a later step};
  \fill[exLean] (305,35.5) circle[radius=3.15pt];
  \node[anchor=west,text=flslate,font=\exSmall] at (311.5,35.6) {Lean statement or proof};
  \draw[flrule,line width=6.4pt] (15,61)--(15,545);
  \foreach \yy in {90,253,406,530}
     \draw[draw=flslate!36,line width=.95pt,line join=round,line cap=round]
       (12.7,\yy-1.25)--(15,\yy+1.05)--(17.3,\yy-1.25);
  \draw[draw=flink,line width=1.5pt,fill=white] (15,61) circle[radius=6pt];
}{\end{tikzpicture}\par}
\newcommand{\exSource}[2]{%
  \draw[draw=flslate!34,fill=white,rounded corners=3.6pt] (28.5,52) rectangle (468,93);
  \node[anchor=west,text width=428pt,align=flush left] at (33.5,72.5)
      {\exLead{from the task}#1\\[1.35pt]#2};}
\newcommand{\exStage}[4]{%
  \colorlet{exNow}{#2}%
  \draw[draw=#2!27,fill=#2!5,rounded corners=7.4pt] (.5,#3) rectangle (470.5,#4);
  \fill[flrule!64!#2!46!white] (11.8,#3) rectangle (18.2,#4);
  \draw[draw=#2!29,fill=white,rounded corners=3.5pt] (105.3,#3+3.2) rectangle (467.8,#4-3.2);
  \node[exChip=#2] at (27.7,#3-2.1) {#1};
  \pgfmathsetmacro{\exRowStart}{#3+3.2}%
  \pgfmathsetmacro{\exStageEnd}{#4-3.2}}
\newcommand{\exPropose}{\exStage{propose}{flplum}{103}{248}}
\newcommand{\exChallenge}{\exStage{challenge}{flclay}{261}{401}}
\newcommand{\exCheck}{\exStage{check}{flpine}{414}{526}}
\newcommand{\exRow}[5]{%
  \pgfmathsetmacro{\exRowEnd}{#2}%
  \pgfmathsetmacro{\exMid}{.5*(\exRowStart+\exRowEnd)}%
  \ifdim\exRowEnd pt<\exStageEnd pt
     \draw[draw=exNow!20,line width=.42pt] (110,\exRowEnd)--(463,\exRowEnd);
  \fi
  \exIcon{\exMid}{#1}{exNow}
  \node[anchor=west,text width=74pt,align=flush left] at (29.5,\exMid)
    {{\fontfamily{qhv}\fontseries{m}\fontsize{9}{10.3}\selectfont #3}\\[-.2pt]\exMeta{#4}};
  \node[anchor=west,text width=352pt,align=flush left] (exRowNode) at (110.5,\exMid)
    {\hyphenpenalty=10000\relax #5};
  \pgfextracty{\exHeight}{\pgfpointdiff{\pgfpointanchor{exRowNode}{south}}%
    {\pgfpointanchor{exRowNode}{north}}}
  \pgfmathsetmacro{\exSpace}{\exRowEnd-\exRowStart-\the\exHeight}%
  \ifdim\exSpace pt<5pt
     \PackageWarning{FinLean}{Check spacing in example \thesubsection, row #1}%
  \fi
  \let\exRowStart\exRowEnd}
\newcommand{\exVerdict}[2]{%
  \draw[draw=flpine!39,fill=flpine!5,rounded corners=3.5pt] (28.5,534.5) rectangle (468,553.5);
  \fill[flpine] (15,544) circle[radius=6pt];
  \draw[white,line width=1.6pt,line join=round,line cap=round] (11.9,544)--(14.2,546.25)--(18.5,541.8);
  \node[anchor=west,text=flpine,font=\exBold] at (33.5,544) {#1};
  \node[anchor=west] at (110.5,544) {#2};}
\newcommand{\exCaption}[3]{%
  \captionsetup{hypcap=false}\captionof{figure}{\textbf{#2} \protect\figurelinks #3}\label{fig:case-#1}}

\begin{exTrace}{ledger}{Self-Financing and the Liquidation Date}
  {How a ledger gained an extra date}
  {Both translations agree, yet one unused entry changes the verdict. Follow the deadline from the task to the corrected Lean type.}
\exSource{\exCode{funding-ledger}\quad\exMeta{L2 trading model motivated by \citet{jouini1995}}}
  {``Show that an interim cash ledger is self-financing exactly when it agrees with the \mbox{recursively computed balances \exMark{before
liquidation}}.''}
\exPropose
\exRow{1}{146}{read the task}{accounting rule}
  {A trader finances each order from the account. The interim ledger records
   the balance after each trade. Closing the position at date $T$ has its own
   cash flow, so the last interim entry belongs to date $T-1$ when $T>0$.}
\exRow{2}{190}{set the dates}{reference test}
  {Let $b_{\omega t}$ be the submitted balance and $B_{\omega t}$ the balance implied
   by the trades. The model's answer to the brief prompt stops at the final interim trade.\\[1pt]
   \exMeta{Reference}\quad $\forall\,\omega,\ \forall\,t<T,\quad b_{\omega t}=B_{\omega t}$.\qquad\exMeta{Deadline}\quad \exMark{$t<T$}}
\exRow{3}{\exStageEnd}{translate}{scoped output}
  {With the scope note, the model includes the date of liquidation. The
   note assigns the closing trade to a separate record, so this new
   equality needs a test.\\[2pt]
   \exCode{m.SelfFinancing w p T b $\leftrightarrow$}\\
   \quad\exCode{$\forall$ $\omega$ t, \exMark{t $\leq$ T} $\to$ b $\omega$ t = m.balance w p $\omega$ t}}
\exChallenge
\exRow{4}{306}{translate back}{English rendering}
  {The English rendering says ``at every time \exMark{up to and including the
   horizon}.'' A fresh translation recovers $t\leq T$ again. The round trip
   has preserved the extra date.\\[1pt]
   \exDecision{Audit choice} Test a ledger on which the two deadlines give different answers.}
\exRow{5}{349}{isolate a date}{fixed cash flows}
  {Take $T=2$. Keep all orders and payments fixed. If the last entry also
   matches, both tests pass, so change just that unused entry by one unit.\\[1pt]
   $b_0=B_0$\hspace{19pt}$b_1=B_1$\hspace{19pt}\exMark{$b_2=B_2+1$}\qquad\exMeta{No deposit was made.}}
\exRow{6}{\exStageEnd}{prove the gap}{counterexample}
  {Only the translation rejects this ledger, because it reads $b_2$. Lean
   checks the same construction for every horizon and every nonempty state space.\\[1pt]
   \exToken{theorem} \exCode{ledger\_counterexample}\quad\exMeta{in FinLean.Identification}\\
   \quad\exCode{if t = T then $\langle$(m.balance w p $\omega$ t).amount \exMark{+ 1}$\rangle$ else m.balance w p $\omega$ t}}
\exCheck
\exRow{7}{455}{check a control}{exchange task}
  {Would a change in notation also justify rejection? In the exchange
   task, the return pass uses demand at $p$ in place of demand at $p^\star$.
   Both statements require $p=p^\star$. Substitution proves agreement for every allocation.}
\exRow{8}{486}{decide scope}{source review}
  {\textcolor{flpine}{Reject the ledger translation. Accept the price substitution.}
   The task separates liquidation from interim trades, so the extra date changes the question.}
\exRow{9}{\exStageEnd}{restrict the type}{library proof}
  {The new ledger stops before $T$. Lean proves that it preserves
self-financing.\\[-.1pt]
   \exCode{$\Omega$ $\to$ (t : \exMark{Fin T}) $\to$ Cash c t.val}}
\exVerdict{corrected}{\exCode{FinLean.Funding.Interim.restrict\_iff}\qquad
  \textcolor{flpine}{all horizons}}
\end{exTrace}
\exCaption{ledger}{The ledger audit.}
  {All five cases reconstruct decisions from recorded inputs, outputs and proof files.}

\medskip
\noindent\textbf{Why agreement can mislead.}
Editing an unused entry moves no cash, yet both translations reject
the ledger after the edit. Of 42 pairs in Section~\ref{sec:e1},
41 were stable and 41 preserved the reference. A stability check alone
accepts the faulty ledger and flags the harmless price substitution.
Once a reviewer confirms the deadline, \code{Fin T} keeps the closing
entry out of the audit.

\clearpage
\begin{exTrace}{forward}{Break-Even Fees in Forward Trading}
  {Which fee should the agent test?}
  {Three formulas fit the same 48 observations. Only one of the 16 remaining markets can separate a strict profit from breaking even.}
\exSource{\exCode{disclosure-bound}\quad\exMeta{L4 forward model motivated by \citet{grossman1980}}}
  {``Characterize exactly when a trader can earn \exMark{strictly positive} net payoffs in both states.'' The fixed task gives the condition. In this replay the agent receives the market rules and observations.}
\exPropose
\exRow{1}{146}{read the goal}{payoff test}
  {The terminal price moves $\delta>0$ above or below the strike. The trader
   may buy, sell or abstain. A one-unit trade costs $f$. A correct order earns $\delta-f$.
   The word \exMark{strictly} rules out any plan that merely avoids a loss in one state.}
\exRow{2}{190}{compare rules}{48 known labels}
  {The agent fits three formulas. Two require $f<\delta$, one of them also
   requiring the redundant $f\leq\delta$. The third allows equality. All 48
   markets have $f\ne\delta$, so no observed payoff decides between them.\\[1pt]
   \exDecision{Decision} Retain every fit until a market gives different predictions.}
\exRow{3}{\exStageEnd}{state a claim}{first proposal}
  {The search order puts the weak bound first. This choice matters at
   break-even. With an early signal, both trading permissions and a fixed
   strike, the proposed rule predicts a strict gain even when $f=\delta$.\\[1pt]
   \exCode{r.early = true $\land$ r.buy = true $\land$ r.sell = true $\land$}\\
   \quad\exCode{r.reset = false $\land$ \exMark{r.fee $\leq$ r.move}}}
\exChallenge
\exRow{4}{306}{choose a test}{16 hidden labels}
  {The agent compares predictions on 16 break-even markets. In 15 another
   condition already fails. Without permission to sell, for instance, even
   a free trade cannot profit on a fall. All three formulas say no in these markets.}
\exRow{5}{349}{ask the model}{one disagreement}
  {Only one market keeps the early signal, both permissions and the fixed
   strike at \exMark{$f=\delta=1$}. The weak rule predicts a gain while the strict rule
   predicts none.\\[1pt]
   \exDecision{Query} Request the one label that can eliminate a candidate.}
\exRow{6}{\exStageEnd}{refute the rule}{Lean witness}
  {Buying on a rise or selling on a fall earns $1-1=0$. A wrong order loses
   two and abstaining earns zero. Lean checks every admissible pair of orders.
   None earns a positive amount in both states.\\[1pt]
   \exToken{rw} \exCode{[implementable]}\qquad\exMeta{final proof step}\ \exToken{decide} \exCode{+kernel}}
\exCheck
\exRow{7}{455}{refit the rule}{two survivors}
  {The negative label rules out the weak bound alone. Both survivors require
   \exMark{$f<\delta$}. The strict inequality implies the weak one. The search returns
   the shorter expression, which makes exactly the same predictions.}
\exRow{8}{493}{verify scope}{all rational inputs}
  {\textcolor{flpine}{Lean verifies both directions.} The surviving formulas now agree on the full grid. The agent stops querying and asks the supplied tactic to prove the rule for all admissible rational fees and moves.}
\exRow{9}{\exStageEnd}{record the rule}{final Lean clause}
  {\exCode{r.reset = false $\land$ \exMark{r.fee < r.move} :=} \exToken{by solve\_market}\\
   \exMeta{The signal and permission clauses in step 3 remain unchanged.}}
\exVerdict{verified}{\exCode{Opportunity r .guaranteed}\qquad\textcolor{flpine}{one query, one revised bound}}
\end{exTrace}
\exCaption{forward}{One query at break-even.}
  {The held-out scores in Section~\ref{sec:e3} exclude this interactive replay.}

\medskip
\noindent\textbf{When does another observation help?}
With a fee of one, the trader earns one if the price moves by two
and breaks even if it moves by one. In the replay, the agent can
distinguish these markets because it sees whether $f<\delta$.
Now hide that comparison. The six remaining indicators agree, and
the agent never sees the raw amounts. Any rule on those inputs must
give the same answer in both markets. Revealing the break-even outcome
narrows the minimum error on this pair from $[0,1]$ to $[1,1]$
(Theorem~\ref{thm:audit}). The query now certifies an unavoidable
error. Restoring the strict comparison makes both outcomes predictable.

\clearpage
\begin{exTrace}{auction}{Tie-Breaking in Second-Price Auctions}
  {One error remains, but it moves}
  {Two trees start with the same six mistakes. What does the learner gain from seeing the auction it got wrong?}
\exSource{\exCode{auction-surplus}\quad\exMeta{Finite transfer task based on \citet{vickrey1961}}}
  {``Does the focal bidder realize \exMark{strictly positive surplus} in the sealed-bid auction?'' The winner pays the rival's bid. Both bids are fixed and neither bidder has to bid truthfully.}
\exPropose
\exRow{1}{146}{read the bids}{auction inputs}
  {The value and both bids range from zero to three. When bids coincide,
   the priority flag determines who wins. The learner sees this flag in
   every record, so the input can distinguish the two ways of settling a tie.}
\exRow{2}{190}{fit the tree}{shared starting set}
  {Both arms of the first paired trial receive the same 64 labels. Each
   fits an unpruned tree. It matches those 64 but fails on six of the 128
   auctions. Only the evaluator sees how many errors remain.\\[1pt]
   \exDecision{Next step} Both runs add one labeled auction and refit after a failed check.}
\exRow{3}{\exStageEnd}{specify payoff}{Lean evaluator}
  {The checker uses the same payoff rule in both arms. The Boolean $i$
   records which bidder has priority. A tied bid wins only when $i$ is true.
   A winner still needs a value above the payment to earn a surplus.\\[1pt]
   \exToken{def} \exCode{surplus (i : Bool) (v bid other : Rat) : Rat :=}\\
   \quad\exToken{if} \exCode{other < bid $\lor$ (other = bid $\land$ \exMark{i = true})} \exToken{then} \exCode{v - other} \exToken{else} \exCode{0}}
\exChallenge
\exRow{4}{306}{request a case}{revisions 1--3}
  {The checker returns the first mistaken auction in a fixed shuffled order.
   After rows 32, 96 and 74, one error remains. With value three and both bids
at two, the tree predicts no gain for either tie rule.}
\exRow{5}{349}{refit on a win}{revision 4}
  {Row 117 gives the focal bidder priority. She wins, pays two and earns
   $3-2=1$. After refitting, the tree predicts a gain under \emph{both}
   priorities. Row 117 now passes and row 116 fails. The tree still makes exactly one
error.}
\exRow{6}{\exStageEnd}{test both ties}{revision 5}
  {The checker returns row 116. It agrees with row 117 on all nine value and bid
   indicators. The opposite labels force the refitted tree to use priority on this pair.\\[1pt]
   \exCode{Vickrey.surplus \exMark{true} 3 2 2 = 1}\qquad\exMeta{row 117}\\
   \exCode{Vickrey.surplus \exMark{false} 3 2 2 = 0}\quad\enspace\exMeta{row 116}}
\exCheck
\exRow{7}{455}{compare arms}{same budget}
  {The control sees only failure and asks for the next unseen row. All
   eight requests happen to confirm outcomes the current tree predicts
   correctly. The control still makes six mistakes at the budget limit.\\[1pt]
   \exDecision{Stop} The control has used all eight revisions. No exact tree is released.}
\exRow{8}{490}{check the grid}{128 decisions}
  {\textcolor{flpine}{The fifth tree passes every row.} Python encodes
   the grid as bit masks. Lean checks that the tree output and the target
   agree on every encoded auction.}
\exRow{9}{\exStageEnd}{limit the claim}{finite certificate}
  {The learner releases the first tree to pass. The certificate covers this
   payment rule and grid. New bids or a new tie convention would require another check.}
\exVerdict{grid verified}{\exCode{feedback\_0\_0}\qquad\textcolor{flpine}{128 of 128 auctions correct after five revisions}}
\end{exTrace}
\exCaption{auction}{Two tied auctions with different winners.}
  {The trace follows the first paired trial in Figure~\ref{fig:feedback}b.}

\medskip
\noindent\textbf{What the flat part of the learning curve hides.}
Before revision four the tree predicts no gain for the winner. Afterward
it predicts a gain for the loser. Both trees make one mistake, so the
error count conceals the change. Once the checker returns the second
auction, every rule that ignores priority contradicts a known outcome.
The learner has had access to priority all along. What it lacked was
evidence that priority mattered at these bids. Across 100 paired
auction trials with up to nine checks each, returning a counterexample
yields 84 exact trees and uniform queries yield none
(Table~\ref{tab:by-task}).

\clearpage
\begin{exTrace}{disclosure}{Investor Indifference and Disclosure Policy}
  {A tie today changes decisions tomorrow}
  {The second investor is indifferent. The agent looks for the smallest group for which her tie rule changes the preferred policy.}
\exSource{\exCode{tie-reversal}\quad\exMeta{L3 diagnostic adapted from \citet{bhw}}}
  {``Show a reversal of the ranking of disclosure policies under a change of \exMark{tie rule}.'' The benchmark gives ten investors. In the search, the agent receives the batch size of four and must find a population.}
\exPropose
\exRow{1}{146}{set the policies}{same signals}
  {Each investor guesses a binary state. Both states have prior probability
   $1/2$. Signals are independent given the state and correct with probability
   $2/3$. Publish each action immediately or reveal the first four together.}
\exRow{2}{190}{define a tie}{two conventions}
  {A high first action and a low private signal leave the second investor
   indifferent. Following her signal reveals disagreement. A fair coin can
   produce a second high action, even with opposite signals.\\[1pt]
   \exDecision{Comparison} Keep signal accuracy and population fixed. Vary only the tie rule.}
\exRow{3}{\exStageEnd}{set the target}{Lean predicate}
  {The agent looks for fewer errors under immediate disclosure with signal ties
   and fewer under batching with coin ties. Here $k=4$ and $0$ means immediate.\\[1pt]
   \exToken{def} \exCode{Reversal (n k : Nat) := k $\leq$ n $\land$}\\
   \quad\exCode{loss \exMark{.signal} n 0 < loss .signal n k $\land$ loss \exMark{.coin} n k < loss .coin n 0}}
\exChallenge
\exRow{4}{306}{try four people}{first admissible size}
  {With four investors the batch loss is $4/3=36/27$. Immediate disclosure
   gives $32/27$ with signal ties and $34/27$ with coin ties.\\[1pt]
   \exDecision{Continue} Both rules favor immediate disclosure. No reversal exists here.}
\exRow{5}{349}{add one person}{first disagreement}
  {In the batch, investor five sees four actions that reveal private signals.
   Her own signal makes a tie impossible. Both tie rules give a batch loss of $375/243$. Immediate disclosure yields
$343/243$ with signal ties and $376/243$ with coin ties.}
\exRow{6}{\exStageEnd}{submit a proof}{five investors}
  {Rounding to tenths hides the gap of \exMark{$1/243$}. The agent submits all four exact losses.\\[1pt]
   \exToken{theorem} \exCode{result : Reversal \exMark{5 4} :=} \exToken{by}\\
   \quad\exToken{unfold} \exCode{Reversal}\\
   \quad\exToken{decide} \exCode{+kernel}}
\exCheck
\exRow{7}{455}{locate the cost}{later investors}
  {The first two investors make $2/3$ mistakes in expectation either way.
   Under immediate disclosure, a coin raises the probability of two matching
   wrong actions from $1/9$ to $2/9$. The extra mistakes occur among the final three investors.}
\exRow{8}{490}{rank policies}{last three losses}
  {\textcolor{flpine}{Signal ties favor immediate disclosure. Coin ties favor batching.}
   Subtract the common first two losses to see why $181/243 < \exMark{$213/243$} < 214/243$.}
\exRow{9}{\exStageEnd}{prove the range}{researcher induction}
  {The researchers prove when the reversal persists. Lean checks the full range.\\
   \exToken{theorem} \exCode{reversal\_four\_iff (n : Nat) : Reversal n 4 $\leftrightarrow$ 5 $\leq$ n $\land$ n $\leq$ 10}}
\exVerdict{verified}{\exCode{FinLean.Cascade.reversal\_four\_iff}\qquad\textcolor{flpine}{batch four, accuracy $2/3$}}
\end{exTrace}
\exCaption{disclosure}{A reversal at five investors.}
  {The batch size and signal accuracy stay fixed as the tie rule changes.}

\medskip
\noindent\textbf{Who bears the cost of the coin toss?}
The second investor is indifferent, but her action changes what the
third investor can learn. With coin ties, two high actions occur with
probability $5/9$ in the high state and $2/9$ in the low state. Even
a private low signal leaves the third investor with odds of five to
four in favor of high. She chooses high either way, so her action
reveals nothing about her signal. Batching preserves that information
and reduces the expected number of mistakes by just $1/243$.
At accuracy $3/4$ both tie rules favor immediate disclosure for five
investors (Theorem~\ref{thm:four}).

\clearpage
\begin{exTrace}{price}{Identifying a Price Rule with Three Investors}
  {The investor who separates two price rules}
  {A rule fits all 432 two-investor markets. To distinguish it from a rival, the agent requests a market with a valuation between the two extremes.}
\exSource{\exCode{short-ban-repricing}\quad\exMeta{L3 starting point\quad \citet{sharpe1964} and \citet{miller}}}
  {``Refute universal invariance of the one-asset clearing price to \exMark{banning short positions}.'' The search goes further and asks which markets in the quadratic model have a strictly higher price under the ban.}
\exPropose
\exRow{1}{146}{read the market}{investor records}
  {For each investor the agent receives initial shares $q_i$, risk tolerance
   $\tau_i$ and valuation $v_i$. Researchers permit sums and valuation extrema.
   The agent must build a price test without a demand formula or a valuation gap.}
\exRow{2}{190}{find a rule}{1,224 candidates}
  {Linear tests miss at least 72 markets. Of 1,224 tests allowing products
   with matching units, only one fits all 432 labels. It predicts a rise if
   demand at the lowest valuation exceeds the available shares.\\[1pt]
   \exDecision{Retain} \exMark{$Q<\sum_i\tau_i(v_i-v_{\min})$}\qquad $Q=\sum_i q_i$\qquad $v_{\min}=\min_i v_i$}
\exRow{3}{\exStageEnd}{encode the test}{generated Lean}
  {The sign of the pooled expression determines the prediction. Index $j$
   selects an investor with the lowest valuation. One fit within a restricted
   family leaves open how it will behave with more investors.\\[1pt]
   \exCode{0 < total (fun i => (0 : Rat) - ((a i).shares) + ((a i).tolerance *}\\
   \quad\exCode{(a i).estimate.amount) - ((a i).tolerance * \exMark{(a j).estimate.amount}))}}
\exChallenge
\exRow{4}{306}{compare a rival}{supplied alternative}
  {The researchers supply a rival that counts only the highest valuations.
   With two investors, all others demand zero at $v_{\min}$. Both rules always agree.\\[1pt]
   \exDecision{Test needed} A third valuation strictly between the two extremes.}
\exRow{5}{349}{select a market}{9 of 105 disagree}
  {The agent skips markets where the two predictions agree and queries the
   first disagreement. Holdings and tolerances are all one. For valuations
   $(-1,0,2)$ demand at $-1$ is $(0,\exMark{$1$},3)$. The full rule gives $3<4$. The rival gives $3<3$.}
\exRow{6}{\exStageEnd}{check prices}{three shares}
  {Unrestricted demand is $1-3p$. The ban removes the first investor's
   short position, leaving demand $2-2p$ at the new equilibrium. Lean checks both prices.\\[1pt]
   \exCode{(freePrice a).amount = \exMark{-2/3} $\land$ (longPrice a).amount = \exMark{-1/2}}\\
   \exMeta{Holdings}\quad $(-1/3,2/3,8/3)\ \longrightarrow\ (0,1/2,5/2)$\qquad\exMeta{Price increase}\quad $1/6$}
\exCheck
\exRow{7}{455}{alter one value}{researcher control}
  {Could the two extreme valuations explain the rise? Lower only the middle
   valuation to $-1$. Now the optimist holds all three shares at $-1$ and nobody
   sells short. Lean checks that the free and restricted prices both equal $-1$.}
\exRow{8}{490}{select the rule}{one queried label}
  {\textcolor{flpine}{The observed increase rules out the rival.}
   The agent retains the full sum. A third investor can contribute positive demand
   even when someone else values the asset more.}
\exRow{9}{\exStageEnd}{extend the proof}{researcher theorem}
  {The researchers prove the threshold using market clearing. The generated
   proof rewrites the expression in step 3 to apply that theorem.}
\exVerdict{verified}{\exCode{FinLean.Exchange.price\_threshold}\qquad\textcolor{flpine}{finite population, $Q>0$}}
\end{exTrace}
\exCaption{price}{Two price rules, one distinguishing market.}
  {The researchers supply the rival and the agent selects the test.}

\medskip
\noindent\textbf{Why the middle investor matters.}
At the lowest valuation, the optimist alone would hold all three
shares. The middle investor wants one more. To clear the market,
the price must rise above the pessimist's valuation, inducing a short
sale. Banning that sale removes supply and raises the price by $1/6$.
This mechanism explains why the rival fails despite a perfect fit
on two-investor markets. On 2,000 new markets with three to six
investors, the full rule makes no errors. The rival predicts 1,216
outcomes correctly (Figure~\ref{fig:frontier}b). Theorem~\ref{thm:population}
extends the result to all finite populations with positive supply in
the quadratic model, which permits borrowing and negative prices.

\endgroup

\clearpage
\section{Financial Models and Proofs}
\subsection{Teaching Sets and Trading Rules}
\label{app:teaching}

\textbf{Proof of Proposition~\ref{prop:teacher}.}
Index the fee bands in increasing order by $0,1,2,3$.
A positive literal for any fee feature is a prefix of the bands, and its negation
is the complementary suffix. Each cut between neighboring bands occurs in the feature
set. Thus each nonempty conjunction describes exactly a box $Q\times[\ell,h]$,
where $Q$ is defined by fixing some of four Boolean coordinates. A contradictory
pair of fee restrictions such as $f=0$ and $f>\delta$ yields the empty set.
Every nonempty box is expressible, including singleton cells.

\begin{proof}
For an upper bound choose two positive examples at opposite corners. They
differ at all free Boolean coordinates and take the two extreme fee bands. If
the target is a singleton, a single positive example suffices. Any box containing
the chosen examples must contain the entire target. For every fixed coordinate
take a negative example by flipping that coordinate at one positive point.
If $\ell>0$, add a negative point at band $\ell-1$ with the flags unchanged.
If $h<3$, do the same at $h+1$. Every strict enlargement of the box includes at
least one of these negative examples. The resulting teaching set has the size in
\eqref{eq:teaching}.

For the lower bound, consider dropping one fixed Boolean restriction at a time,
or extending an interval endpoint by one band when possible. Relative to the
target, these enlarged boxes add pairwise disjoint sets of cells. A teaching set
must contain a negative example in each added set. At least one positive example
is required to distinguish the target from the empty set. If a flag is free,
fixing it to zero and fixing it to one give two smaller boxes whose differences
from the target are disjoint. Each difference requires a positive example.
If all flags are fixed but the interval has multiple bands, deleting the bottom
or top band gives the same two-example lower bound. These positive and negative
requirements add, proving minimality. Finally, distinguishing the empty target
from every singleton requires querying all 64 cells, and those cells suffice.
\end{proof}

\textbf{Exhaustive cross-check.}
For each of the 811 functions, the enumeration in \code{teaching.py} checks a
separating set and an equal number of pairwise disjoint disagreement sets from
actual alternative functions. The sizes $2,3,4,5,6,7,8,64$ occur respectively
$1,14,75,200,312,192,16,1$ times. This is a finite Python cross-check of the
mathematical proof above. The Lean proof of grid coverage is separate.

\textbf{Proof of the trading rules.}
We prove \eqref{eq:rules} directly.
When disclosure is late, the same position is taken in both states. Each nonzero
position then loses in at least one state, while no trade yields zero in both.
With early disclosure and repricing, every nonzero position pays $-f\leq 0$.
With early disclosure and a fixed quote, the largest possible strictly positive
payoff in a state is $\delta-f$. It requires buying in the up state or selling
in the down state, respectively. A strict gain therefore requires the corresponding
permission and $f<\delta$. If these conditions hold, take the required position in
each state where a strict gain is needed and abstain elsewhere. This proves both
directions for each objective.

The Lean declaration \code{implementable} first proves that admissible policy
existence is equivalent to a feasible pair of actions subject to the information
restriction. The \code{solve\_market} tactic expands all three actions in each
state. The generated equivalences use the model module alone. In the separate
grid proof, \code{same\_signs}, \code{same\_goal}, and \code{covers} yield
\code{sufficient\_grid} in \code{FinLean/Proofs/Cells.lean}.

\textbf{Example of a minimum teaching set.}
For Both, fix $E=B=S=1$ and $R=0$. Supply two positive cells with $(\delta,f)$
equal to $(1,0)$ and $(2,1)$. Flip each of the four flags separately at $(1,0)$ to
produce four negative cells. A fifth negative keeps the original flags and takes
$(\delta,f)=(1,1)$. These seven examples eliminate every competing function.
Without the last example the weak fee inequality remains consistent. The learner
does not receive this teaching set in E4.

\clearpage
\subsection{Financing Constraints and Risk Measures}
\label{app:scope}
\textbf{Proof of the financing comparison.}
We establish \eqref{eq:mandate} for the following discrete market.
There is a single risky asset and one cash account. Initial wealth is cash only.
At date $t$ the trader chooses a rational holding $x_t$ for the next interval.
For trade $z$ and cash balance $b$, the execution cost and bank balance
evolve according to
\begin{equation}
 C_t(z)=
 \begin{cases}a_tz&z\geq0\\b_t^{\rm bid}z&z<0,\end{cases}
 \qquad
 G_t(b)=
 \begin{cases}R_t^{\rm lend}b&b\geq0\\R_t^{\rm borrow}b&b<0.\end{cases}
 \label{eq:cost}
\end{equation}
Here $b_t^{\rm bid}\leq a_t$ and $0<R_t^{\rm lend}\leq R_t^{\rm borrow}$.
All quotes, rates and dividends are observable when used. No external transfers
are permitted. With dividend $D_{t+1}$ per incoming unit and initial cash $w$,
the self-financing recursion for a positive horizon $T$ is
\begin{equation}
 b_0=w-C_0(x_0),\qquad
 b_{t+1}=G_t(b_t)+x_tD_{t+1}-C_{t+1}(x_{t+1}-x_t),\qquad x_T=0 .
 \label{eq:ledger}
\end{equation}
Wealth is $b_T$. With $T=0$ it is $w$. Position and cash lower bounds apply at all
dates strictly before $T$, in every state. Bounds and initial cash are held fixed.

For the improved market, \eqref{eq:cost} gives $C'_t(z)\leq C_t(z)$ and
$G'_t(b)\geq G_t(b)$ for both signs of their arguments. Each bank map is increasing.
The same strategy is implementable because information is unchanged. Induction
in \eqref{eq:ledger} gives $b'_t\geq b_t$ in every state, including at liquidation.
All interim bounds remain satisfied.

Let $P$ and $P_i$ be finite-support laws on the same states, with rational weights.
For rational $0<\alpha<1$ we implement expected shortfall for loss $L$ as
\begin{equation}
 \operatorname{ES}_{\alpha,P}(L)
 =\min_{z\in\mathbb Q}\left(z+
 \frac{\mathbb E_P[(L-z)^+]}{1-\alpha}\right).
 \label{eq:es}
\end{equation}
A lower quantile attains this minimum even for distributions with atoms
\citep{rockafellar2002}. Indeed the left and right slopes at $z$ are
$(P(L<z)-\alpha)/(1-\alpha)$ and $(P(L\leq z)-\alpha)/(1-\alpha)$.
At the first support point whose cumulative mass reaches $\alpha$, these slopes
bracket zero. The objective is convex and piecewise linear. Since each threshold
cost is monotone in the loss, the minimum is monotone as well. Hence
$\operatorname{ES}_{\alpha,P}(-b'_T)\leq\operatorname{ES}_{\alpha,P}(-b_T)$.
Any previously feasible strategy still meets the same capital limit. Weakly increasing
utility implies a weak increase in its expected utility under $P_i$. Apply this
comparison to an old optimum and then maximize over the new feasible set. This proves
\eqref{eq:mandate} without equating $P$ and $P_i$. The Lean proof is
\code{Mandate.optimal\_comparison}. It assumes attainment in both markets.

\textbf{Examples and external libraries.}
The reference tasks include a rational portfolio variance decomposition
\citep{markowitz}, a failure of value-at-risk subadditivity and extensions of
coherent risk measures \citep{artzner}. In the counterexample, two disjoint losses
of 100 each occur with probability 0.04. At confidence 0.95 each individual lower
quantile is zero while the pooled lower quantile is 100. This witness is supplied
in the fixed question.

The optional MathFinLib adapter recompiles local contract definitions under Lean
4.36.0. Eight checked statements cover translation of single-date payoffs, pathwise
present values, parity, observation dependencies, measurability, integrability under
boundedness assumptions, conditional values, and expected-value parity. The adapter
does not show that a supplied probability law prices every traded asset. The
LeanContracts comparison evaluates seven numerical checks, including cases where
rounding prevents exact agreement. These comparisons receive no proof credit.
Both upstream projects use Apache-2.0. The integration guide records pinned revisions,
licenses and reproduction commands. Our time-indexed reports are an independent
implementation of timing constraints inspired by \citet{filtration}.

\clearpage
\subsection{Expected Errors under Delayed Disclosure}
\label{app:recurrence}
Let $(L,H)$ denote unnormalized joint mass at a public history under the low and
high states. We start at $(1,1)$. A low private signal yields scores $(2L,H)$ and
a high signal yields $(L,2H)$. Let $x$ and $y$ count the number of two equiprobable
tie outcomes that yield a high action after a low and high signal, respectively.
The higher score determines the action. In a tie the private-signal rule uses
the signal and the fair-coin rule contributes one high vote. For an isolated investor $x=0$ and $y=2$. The branch masses satisfy
\begin{align}
 (L_0,H_0)&=\big((2(2-x)+2-y)L,\ ((2-x)+2(2-y))H\big),\\
 (L_1,H_1)&=\big((2x+y)L,\ (x+2y)H\big).
 \label{eq:branches}
\end{align}
Their sum is $(6L,6H)$. For $j>0$ remaining investors, the current error term is
$(H_0+L_1)6^{j-1}$. Add the recursive totals from the two successor histories,
decrementing the count of remaining isolated investors with a floor at zero.
The base case with no remaining decisions contributes zero. Divide the initial
total by $2\cdot 6^n$. A history of mass zero contributes zero throughout.

The Python computation instead starts with $k/3$ expected mistakes from the batch.
For $a$ high actions in the batch the low-state joint probability is
$\binom{k}{a}(1/3)^a(2/3)^{k-a}/2$. The high-state expression exchanges the two
signal probabilities. Subsequent histories propagate exact rational probabilities.
The Lean checker recomputes the integer recurrence and checks each reported
fraction by cross multiplication. Agreement is established for the enumerated grid.
A generic proof equating the Python algorithm to the recurrence for all $n$ remains
outside this experiment.

\textbf{A check at the first potential cascade.}
Consider two immediate high actions. The first action reveals a high signal,
so the public masses become $(2,4)$ in the integer recurrence. A low signal
now yields a tie. Under the private-signal rule the second high action
requires another high signal. The masses become $(4,16)$. Under the coin
rule a low signal can also generate a high action. The high-action branch
then has masses $(8,20)$. Both histories start a cascade but the conditional
error probabilities are $1/5$ and $2/7$, respectively. This calculation gives
the two limiting probabilities in \eqref{eq:marginal} by a separate route.

\subsection{Population Thresholds for Batch Disclosure}
\label{sec:horizon}
For a fixed tie rule let $I(n)$ and $B_k(n)$ be the expected numbers of mistakes
under immediate and batch disclosure, and write $\Delta_k(n)=B_k(n)-I(n)$.
All quantities here use the equal prior and signal accuracy $2/3$ of
Section~\ref{sec:disclosure}.

\begin{proposition}[Single crossing]\label{prop:crossing}
For either tie rule and every $k\geq3$, the gap $\Delta_k(n)$ starts positive at
$n=k$, is nonincreasing, and eventually becomes strictly negative. The two policies can tie at only one population size, if at all.
\end{proposition}
\begin{proof}
Write $e_j=I(j)-I(j-1)$. After two immediate actions the public posterior either
returns to equal odds or determines every later action regardless of the next signal.
Let $q$ be the probability of returning and $w$ the probability of locking onto
the wrong action. With signal ties, a split pair returns to equal odds and the
other pairs give odds of $4$ or $1/4$. With coin ties, after a high first action the
next action is high with probabilities $5/6$ and $2/3$ in the high and low states.
The odds then become $5/2$ after high or $1$ after low. Symmetry covers a low first
action. Thus $(q,w)$ equals $(4/9,1/9)$ or $(2/9,2/9)$, respectively.
Since $e_1=e_2=1/3$ and $e_{j+2}=w+qe_j$, we obtain
\begin{equation}
 e_j=p+(1/3-p)q^{\lfloor(j-1)/2\rfloor},
 \qquad p=\frac{w}{1-q}\in\{1/5,2/7\}.
 \label{eq:marginal}
\end{equation}

Write $k=2b+d$ with $d\in\{0,1\}$ and let $S$ count high actions minus low actions
in the batch. The public odds are $2^S$. When $|S|\geq2$, every subsequent investor
follows the batch majority. Let $W$ be the probability of this event with a wrong
majority. When $|S|=d$, the posterior is equivalent, up to symmetry, to that after
$d$ immediate actions. This event has probability $R=\binom{k}{b}(2/9)^b$ by the
binomial law. The mistake probability of the $h$th investor after the batch is
$W+Re_{h+d}$. Subtracting \eqref{eq:marginal} at $j=k+h$ gives
\begin{equation}
 \Delta_k(k+h)-\Delta_k(k+h-1)
 = W-(1-q^b)p+(R-q^b)e_{h+d},\qquad h\geq1 .
 \label{eq:crossing}
\end{equation}
For $k\geq3$, $\binom{k}{b}>2^b$ and $q\leq4/9$, so $R>q^b$. The increments
are nonincreasing. The first increment is nonpositive because the first investor after the
batch observes all previous signals through the isolated actions. Given these signals
and her own, she could simulate immediate disclosure, including any random coins.
Her Bayesian choice has at most that error. By $h=3$ the increment is strictly negative
since $e_{3+d}<e_{1+d}$. Finally $\Delta_k(k)=k/3-I(k)>0$ since $e_3<1/3$.
Once the gap starts falling, it decreases strictly and eventually crosses
zero.
\end{proof}

\textbf{Small batches.}
At $k=1$ the regimes coincide. At $k=2$, both batched actions follow private
signals, exactly as under immediate disclosure with signal ties. With coin ties
$\Delta_2(2)=0$, and \eqref{eq:crossing} gives a strictly negative increment from
the third investor onward.

\textbf{Proof of Theorem~\ref{thm:four}.}
For $k=4$, $W=1/9$ and $R=8/27$, giving
$B_4(n)=4/3+(n-4)/9+(8/27)I(n-4)$.
Under signal ties the gaps at ten and eleven are $268/19683$ and $-2632/177147$.
Under coin ties the gaps at four and five are $2/27$ and $-1/243$.
Proposition~\ref{prop:crossing} gives the stated cutoffs.
By \eqref{eq:marginal}, the error probability of the next investor tends
to $p$ under immediate disclosure and $W+Rp$ after the batch. The limiting
saving is $(1-R)p-W$, giving $4/135$ under signal ties and $17/189$
under coin ties.

\subsection{Lean Proof for a Batch of Four Investors}
\label{app:induction}
The proof in \code{DisclosureHorizon.lean} works directly with the integer
mass in \appref{app:recurrence}. Let $F_t(m)=2\cdot 6^m I_t(m)$ be the
immediate loss numerator under rule $t$. Scaling both public masses by a
positive integer scales every future error mass by the same factor. At a
history with public odds above two, every remaining action is high, so the
future loss is the mass of the low state multiplied by the remaining horizon
and the appropriate power of six. A symmetric statement handles a low cascade.
Expanding the next two public actions gives separate recurrences for the
two tie rules,
\begin{align}
 F_{\rm signal}(m+2)&=(48+8m)6^m+16F_{\rm signal}(m),\\
 F_{\rm coin}(m+2)&=(48+16m)6^m+8F_{\rm coin}(m).
 \label{eq:publicSteps}
\end{align}
The respective coefficients 16 and 8 count the surviving mass of histories
that return to equal odds, measured relative to the initial mass. Expanding
four hidden actions similarly gives the numerator
$(3456+288m)6^m+384F_t(m)$ at population $m+4$.

For example, write $D(m)=2\cdot 6^{m+4}\Delta_4(m+4)$ under signal ties.
Subtracting the immediate numerator from the batch numerator yields
\begin{equation}
 D(m+2)=16D(m)+128(36-12m)6^m.
 \label{eq:signalStep}
\end{equation}
The second term is nonpositive for $m\geq3$. Once $D(7)$ and $D(8)$ are
strictly negative, separate induction on the two parities covers all larger
populations. The implementation uses addition on both sides to avoid
truncated subtraction of natural numbers. It also checks the smaller
populations and an analogous recurrence for coin ties. These arguments
yield \code{reversal\_four\_iff} for arbitrary $n$.

\textbf{Counting wins on a finite grid.}
Let $c_t(k)$ be the first population with a strict batch advantage under
tie rule $t$, with $c_t(k)=\infty$ when no such population exists.
Proposition~\ref{prop:crossing} and the small-batch cases imply that the
number of wins through horizon $N$ at fixed $k$ is
\[
   W_t(k,N)=\max\{0,N+1-c_t(k)\},
   \qquad W_t(k,N)=0\ \text{if }c_t(k)=\infty .
\]
For example, the first three finite signal cutoffs in Figure~\ref{fig:horizon}b
are 8, 11 and 12. They contribute five, two and one wins through $N=12$.
Larger batches add none. For coin ties, $k=2$ alone contributes ten wins.
Summing over $k$ gives the two E5 counts in Table~\ref{tab:modules}.

\textbf{Why the search horizon matters.}
For $k=4$ and private-signal ties, a search through ten investors
does not find a population for which the batch beats immediate disclosure. At eleven
investors, batching reduces expected mistakes by $2632/177147$. Under the fair-coin
rule the first strict improvement at this batch size already occurs at five investors.
A budget of ten therefore produces different search verdicts for the two tie rules.
It cannot justify universal optimality under either rule.

\subsection{Signal Accuracy and Policy Reversals}
\label{app:accuracy}

Let $p\in(1/2,1)$ be the probability of a correct signal, $q=1-p$ and $r=pq$.
Keep the equal prior, conditional independence and the batch of four.
Write $I_t(n)$ for the expected mistakes under immediate disclosure and $B_t(n)$
for those under the batch. The first public decision reveals a private signal.
The second investor faces a tie exactly when the new signal disagrees with
the first action. The expected number of mistakes in the first pair is $2q$
under either rule, since both available actions have the same conditional loss at a tie.

After a split pair the public odds return to one. Two matching actions make the
public odds strong enough to determine all later actions. For example, under coin
ties two high actions give likelihood ratio $p(2p+q)/[q(2q+p)]>p/q$.
Let $\rho_t$ be the probability of a split and $w_t$ the probability that both
actions agree on the wrong state. Thus for any $m\geq 0$,
\begin{align*}
 (\rho_{\rm signal},w_{\rm signal})&=(2r,q^2),&
 (\rho_{\rm coin},w_{\rm coin})&=(r,q^2+r/2),\\
 I_t(m+2)&=2q+m w_t+\rho_t I_t(m),&
 I_t(0)&=0,\qquad I_t(1)=q .
\end{align*}
The four isolated decisions give six balanced histories. All other histories
fix the action of every remaining investor. Counting the histories with three
or four wrong decisions gives
\[
 B_t(m+4)=4q+m(4pq^3+q^4)+6r^2 I_t(m).
\]
In particular, the fifth investor takes the majority of all five signals.
Substituting $m=1$ in the batch recurrence and expanding $I_t(5)$ twice gives
\begin{align*}
 B_{\rm signal}(5)-I_{\rm signal}(5)&=r(2p-1)(2-r),\\
 B_{\rm coin}(5)-I_{\rm coin}(5)&=\tfrac12 r(2p-1)(1-5r).
\end{align*}
The first gap is positive. The second changes sign at
$p_\star=(1+1/\sqrt{5})/2$, where the coin policies tie.
Thus only $1/2<p<p_\star$ gives a strict reversal.

\textbf{What Lean checks.}
In \code{DisclosureAccuracy.lean} each signal has $a$ correct and $c$
incorrect tickets, with integers $a>c>0$. The posterior scores after a low
signal are $(aL,cH)$ and after a high signal are $(cL,aH)$.
The lemma \code{mass\_balance} checks that each step multiplies the total
mass by $2(a+c)$, including two tie tickets.
The proof derives both recurrences from the action tree for every horizon,
using integer numerators with denominator $2[2(a+c)]^n$.
The lemma \code{cost\_two\_one} recovers the original loss at $(a,c)=(2,1)$
for every population and initial batch size.
The lemmas \code{signal\_gap} and \code{coin\_gap} establish the two factorizations
after clearing denominators. The theorem \code{reversal\_iff} gives the exact test
$(a+c)^2<5ac$ for every rational accuracy $p=a/(a+c)$ in the stated range.
The lemma \code{no\_equality} excludes an exact tie at rational accuracy by descent.
An integer solution to $(a+c)^2=5ac$ with $a>c>0$ would satisfy $2c<a<3c$
and yield a smaller solution $(c,3c-a)$. The real-valued derivation above
also covers the irrational equality point.

\clearpage
\section{Source Audits and Statement Translation}
\subsection{A Counterexample to Bubble Necessity}
\label{app:source-audit}

\textbf{Source and choice of parameters.}
We use the notation of \citet[Sections~2--4]{phamToda},
arXiv:2507.12477v3. Their Proposition~C establishes a counterexample
for sufficiently small initial capital. Their Theorem~1 gives sufficient
conditions for bubble necessity, including a lower bound on initial
capital and an upper bound on detrended dividends. The uniform floor
on \emph{all} dates tested here is a distinct restriction.
We give an explicit sufficient interval for the counterexample.
With population growth $G=2$, dividend growth $G_d=1$, saving rate
$\beta=1/2$ and productivity $A=16$, their condition (3.6) holds
since $\max\{2G/\beta,(G/\beta)^2/G_d\}=16$.
The existence argument in the proof of Proposition~C(ii) applies to
any positive initial capital here. Once per-worker capital converges
to zero, their Lemma~2.3 yields uniqueness. We use these results
externally so that the conditional path bound has a nonempty domain.

\textbf{What enters the checker.}
Let $k_t$ denote capital per worker and $P_t$ the aggregate price of
one share. The dividend per share is one at every date. The gross return
at capital $x$ is $R(x)=16[\log(1+1/x)-1/(1+x)]$.
Applying the saving rule in (2.5) to the wage in (3.3) and using
(2.1c,d) gives the two equations in \code{SourceAudit.Path},
\[
 (2^{t+1} k_{t+1} + P_t)(1+k_t) = 8\cdot 2^t k_t,
 \qquad R(k_{t+1})P_t = 1+P_{t+1}.
\]
A path has $k_t>0$ and $P_t\geq 0$ for all $t$. The code works over a
linearly ordered field. The supplied logarithm is monotone and additive
on products of positive arguments. It satisfies
$2x\log x\le x^2-1$ for $x\ge 1$, obtained by integrating the secant
upper bound for $1/u$ over $[1,x]$. With the asset removed, positive
steady capital satisfies $2k(1+k)=8k$, so $k=3$.
Applying the log bound at $4/3$ yields $R(3)\le 2/3<1$.

\textbf{Induction.}
Write $s=2^t$. If $2048s^2k_t\le 1$, market clearing gives
$P_t\le 8sk_t\le 1/(256s)$. The pricing equation then implies
$R(k_{t+1})\ge 256s$. Suppose $k_{t+1}\ge 1/(8192s^2)$.
Then $1+1/k_{t+1}\le 2^{14}s^2$ and
\[
 R(k_{t+1})\le 16\log(2^{14}s^2)\le 224s.
\]
The last inequality follows by induction using $\log 2\le 1$.
The contradiction proves the next capital bound.
For $V_t(0)=0$ and $V_t(n+1)=(1+V_{t+1}(n))/R(k_{t+1})$,
subtracting from the price recursion discounts the residual at each
step by a factor at most $1/256$. The price bound contributes another
factor of $1/2$ per date. This proves the stated residual bound.

\textbf{Scope.}
In \code{FinLean.SourceAudit}, \code{collapse}, \code{separation} and
\code{residual} prove these finite inequalities for arbitrary dates
and horizons. With the Archimedean property in the form
$\forall\epsilon>0\;\exists m\;512^m\epsilon>1$,
\code{bubbleless} proves convergence uniformly in $t$, and
\code{no\_floor} rules out a positive uniform lower bound on capital.
The model translation, properties of the real logarithm, derivation
of household and firm behavior, and existence and uniqueness of the
equilibrium remain outside these proofs. The file \code{code/data/source\_audit.json} links the assumptions and
conclusions to the source passages.

\subsection{Translation and Back-Translation Protocol}
\label{app:translation}

\textbf{Information presented to the model.}
We use every executable record in \code{data/tasks.jsonl}. We supply
the outer universal binders up to the first top-level comma, if present,
and a task-specific vocabulary in \code{data/translation\_api.json}.
The vocabulary supplies operator names and examples of valid calls.
It sometimes specifies argument order, witness conventions or constants.
The model writes the remainder of a proposition. For a task without
universal binders it writes the entire term. It sees no reference body,
proof or compiler feedback. This scaffolding simplifies symbol retrieval
and can reveal parts of a solution. We evaluate the resulting specification
against our reference, independently of fidelity to a historical source.

\textbf{Collection.}
We shuffled the 44 records with seed 42 into 11 batches of four.
We used the same batches for four operations in separate ephemeral
Codex sessions (GPT-6.3 Astra, medium reasoning, CLI 0.179.0,
web and shell disabled). Brief uses the question alone with the
scaffold. Scoped appends the existing scope field. The English reader
receives only the generated scoped statement and vocabulary, including
any terms that fail to elaborate. It is asked to preserve the scope
in at most 55 words. The final formalizer receives this rendering
with the original scaffold. This holds the outer binders fixed, so
the experiment cannot detect an error in a supplied binder.
One batch initially used a comma inside a typeclass binder as the
split point. We fixed the parser and regenerated that entire batch
in every condition. The discarded inputs and outputs remain in
the archive. We retain one completion per task and condition, without
selection based on Lean outcomes. A single run does not characterize
sampling variability or generalization to unseen papers.

\textbf{Scoring.}
From \code{code/}, \code{python3 experiments/translation\_score.py}
rechecks the archived prompts, answers and exact matches without a
model call. The comparison uses reflexivity of equality between
propositions, with the definitions from \code{FinLean.Models}.
Each condition keeps all 44 tasks in the denominator. Across brief
and scoped prompts, 23 match both references by definition, 13 match
only with scope, two only without it and six in neither condition.
We do not interpret a failed definitional comparison as a false
financial claim. We audit the remaining well-typed changes for the
scoped and return conditions below. The unsupported rational notation
in the safer-asset example and the attempted comparison of a dated
spot amount with an untyped zero in replication both fail elaboration
on both passes.

\textbf{A stable wrong boundary.}
The scoped ledger answer includes $t=T$. Its English description
explicitly includes the horizon, and the return pass repeats the
same comparison. In \code{Identification.ledger\_counterexample},
the extra terminal dollar is a change to an unused ledger cell,
not a feasible external deposit. In \code{Funding.Interim.restrict\_iff}
we show that cutting a ledger back to dates in \code{Fin T} preserves
self-financing in both directions. This interface was added after
the observed error. We have not estimated how frequently a new
model would make such an error with the revised interface.

Use \code{python3 experiments/translation\_wrappers.py} to reconstruct
the audited pairs from the saved terms and check the local proofs
and their transitive axioms. A separate explicit collection command
in \code{experiments/translate.py} requires model access. Offline
replay uses the archived outputs.

\subsection{Equivalence Checks for Lean Statements}
\label{app:translation-audit}

A proof of each of two closed theorems would give a logical equivalence
even if the theorems answered unrelated questions. Instead,
\code{TranslationAudit.lean} imports only the model definitions and fixes
the financial objects before comparing the changed predicates. We lift each
local equivalence through the unchanged clauses and binders. Five changes
occur in the scoped pass and persist after back-translation.

\textbf{Three changes of order.}
For the inside-price bound, the assumption ranges over every date and state.
Exchanging these two universal quantifiers preserves the same price test.
For the dealer spread, swapping the existential witnesses for bid and ask
and the corresponding quote equalities preserves the strict inequality
between the same two numbers. For the Bayesian best response, the proof
that a signal has positive probability is independent of the candidate
action. Moving that proof before the action and its admissibility condition
leaves the conditional payoff comparison intact. The separate feasibility
requirement still applies at signals of probability zero.

\textbf{A threshold and a witness.}
For covariance the test $2c<a+b$ is equivalent to $c<(a+b)/2$ for every
rational triple. For the lower quantile, let $Q$ be the routine's output
and $L$ the loss. For each fixed $z$, Lean proves
\[
 Q=\mathrm{some}(z)
 \quad\Longleftrightarrow\quad
 Q=\mathrm{some}(z)\ \land\
 \bigl(\Pr[L<z]<\alpha\leq\Pr[L\leq z]\bigr).
\]
The extra clause is exactly the test passed by an element returned by
\code{List.find?}. The proof uses that test directly and never assumes
that a search succeeds.

\textbf{One change on the return pass.}
The finite-exchange answer evaluates orders at the candidate price $p$
in place of the proposed clearing price $p^\star$. Both answers require
$p=p^\star$. Substituting this equality makes the allocation conditions identical for
every price and allocation. The argument uses no market-clearing theorem.

\clearpage
\section{Evaluation Protocols and Reproducibility}
\label{app:reproduce}
\subsection{Experimental Setup and Resources}

\textbf{Extended experiments.}
From \code{code/}, run \code{python3 experiments/extended.py}.
This audits the additional Lean proofs, scores the archived model outputs,
checks the local translation equivalences, reruns the omission study,
rebuilds the search over individual records and executes the nine
transfer grids. It also runs the record-access comparison, budget
stress test and four-model study. It regenerates Table~\ref{tab:controlled}
from \code{repair.json}. Run \code{python3 paper/evidence.py} for
Table~\ref{tab:access} and Figures~\ref{fig:panel} and~\ref{fig:stress}.
Run \code{python3 paper/feedback\_table.py} for
Table~\ref{tab:by-task} and Figure~\ref{fig:feedback}. Run
\code{python3 paper/transfer\_plot.py} for
Table~\ref{tab:cell} and Figure~\ref{fig:transfer}, and
\code{python3 paper/frontier.py} for Figure~\ref{fig:frontier}.
The file \code{experiments/results/extended.json} records CPU host wall
times by stage, excluding model inference and the initial build.

\textbf{Interactive forward replay.}
Run \code{python3 experiments/agent\_loop.py} from \code{code/}
to start with 48 outcomes per trading objective. The script stores
the labeled query, the rule before and after the update and the
outcome of both Lean checks in \code{experiments/results/agent\_loop.json}.
The replay uses the E3 weak-first ordering. It is separate from the
frozen holdout comparison.

\textbf{Entry point.}
Run \code{python3 experiments/run.py} from \code{code/} with the specified Lean toolchain.
The script replays all references and runs E1--E6. It then checks the worked
examples, feature omissions in Section~\ref{sec:loss} and witness search
outside the timed stages. The option
\code{-{}-render-only} uses saved results to rebuild the data panels with the
Python standard library. Figure~\ref{fig:overview} is a supplied vector illustration.
To reproduce E6 alone, run \code{python3 experiments/exchange\_search.py}
for the prices, ranks, conflicts and Lean certificates, then
\code{python3 paper/exchange.py} for Figure~\ref{fig:exchange}.

\textbf{Proof acceptance.}
E1 attempts import \code{FinLean.Models}. Reference replay uses the full library.
E2--E4 generate checks against model definitions. E5 uses \code{FinLean.Cascade}
for finite calculations and separately audits the all-horizon theorems.
The fixed-vocabulary E6 comparison imports \code{FinLean.Proofs.Exchange}. Its proof uses \code{free\_clears\_iff}
and \code{long\_clears}, expands both demand sums, and supplies order comparisons
scaled by each positive tolerance to \code{grind}. It never invokes the library's
price-invariance characterization. The learner sees features and labels only.
Checks run in fresh Lean processes with warnings as errors and implicit variable
creation disabled. We audit transitive axioms against \code{propext},
\code{Classical.choice}, and \code{Quot.sound}. Scripts assume trusted local input.

For E1 we set four million heartbeats, recursion depth 8,192, and a 180-second
wall limit per attempt. Five workers run one Lean thread each. The two expansion
strategies inspect the elaborated target, take ordinary FinLean definitions in
first-appearance order, and attempt one unfold per name. They do not traverse the
bodies to choose more definitions. The four direct strategies solve $0,1,0,0$
targets in the order listed in Section~\ref{sec:tactics}. One expanded
\code{grind} attempt reaches the simplifier step limit. We count every attempt, including runs that exhaust the step limit.

\textbf{Randomization.}
The baseline E1, E2, E5 and E6 calculations in Table~\ref{tab:modules} are deterministic. E3 uses seeds 0 through 999 for permutations
without replacement. Each objective has exactly two matching expressions.
If $N$ is the pool size, the probability of finding a match by budget $B$ is
\begin{equation}
 1-\binom{\max(N-B,0)}{2}\big/\binom{N}{2}.
 \label{eq:random}
\end{equation}
Both matching expressions must fall outside the inspected prefix for failure.
Conditional on a hit, the shorter expression comes first with probability one half.
The recorded means can thus be compared with exact expectations. E4 uses seeds
0 through 999 for economic goals and 0 through 99 for the synthetic sweep, with
an independent restart for each target. We report dispersion over random orders
and tie choices. We evaluate every specified task or cell. The variation reflects search
order within this collection.

\begin{table}[!ht]
\centering
\caption{Measured stage costs with cached Lean dependencies. Linux reports maximum
resident memory of the largest child process, which excludes simultaneous memory
use by other workers. Elapsed time includes checking the models and generating the Lean
certificates.}
\label{tab:resources}
\small
\renewcommand{\arraystretch}{1.22}
\begin{tabular}{@{}lrr@{}}
\toprule
Stage & Wall time (seconds) & Maximum child RSS (MiB)\\
\midrule
\resourceRows
\bottomrule
\end{tabular}
\end{table}

\textbf{Resources and tooling.}
Table~\ref{tab:resources} uses an AMD EPYC 9654 host, Python 3.10.12, and Lean
4.37.1 on Linux. E5 uses up to three workers. The baseline calculations in Table~\ref{tab:modules} use CPUs only.
AI coding assistants helped construct models, proofs, experiments, and prose.
The evaluated search procedures use fixed code and no language-model calls.
The authored examples and scope annotations have yet to undergo an independent
financial review. Neither execution logs nor kernel acceptance establish novelty.

\textbf{Replaying the panel study.}
The design in \code{experiments/PANEL.md} describes the four supplied
candidate families and six controls. Run \code{python3 experiments/panel.py}
from \code{code/} to regenerate the results. For each family and row
order (seeds zero to nine), the program filters the shuffled grid to
the allowed panel and takes its first four markets. It shuffles
the four prediction vectors, withholds the target index and passes
a single-row label function to the selector. The full target is
used only by that function and the evaluator. A post hoc rerun
removes the correct vector. We report its outcomes separately because the true vector lies outside the
restricted family.

\textbf{Checking a release.}
The file \code{panel\_traces.json} records the initial row indices,
each requested market and answer, any witnessed collision, and the
released rule index for each policy. For the omitted-rule test the
file also records the unseen grid size, number of mistakes, spare
budget and exact probability of missing all mistakes. The uniform
check assumes access to the full design, including markets outside
the original panel. Its reported expectation uses all spare
labels even when the ordinary search would have stopped early.
The data and proof generator are separate from the language-model
translation archive.

\subsection{Proposed Evaluation on Unseen Papers}
\label{app:prospective}
This protocol describes a future comparison. No score in
Table~\ref{tab:modules} uses held-out papers or a language model.
The public tasks serve as development examples. Before running a
comparison, group new tasks by source and by shared economic model,
reserve entire groups for testing, and freeze the permitted imports,
prompts, model versions, budgets and stopping rules. Remove reference
proofs and any imported result that supplies the target directly.

\textbf{Formalization.}
Give each system the same source passage, definitions and context.
Compare direct translation into Lean with translation using the
\fl{} interfaces. Have two reviewers inspect anonymized statements
against the original passage. Record altered quantifiers, timing,
participants, feasibility, probability roles and omitted boundary
conditions. Ask reviewers to evaluate the back-translation separately.
Report elaboration success and agreement with the source. Retain disputed
predictions for a separate review.

\textbf{Proof.}
With each formal target held fixed, compare a single generation,
independent attempts and iterative repair using Lean feedback.
Use the same underlying model, imports and total token and time limits
for the two multiple-attempt conditions. Report first-attempt and
within-budget solve rates, kernel calls, tokens and elapsed time.
Keep timeouts in the denominator. Replay reference proofs separately.

\textbf{Discovery.}
Supply the same model, question and comparison vocabulary without
the target rule. Compare random proposals, ordered search and
counterexample-guided revision at the same proposal and observation
budgets. Freeze a proposal before testing it on reserved boundary cases.
For a characterization, require proofs of both directions. For a
refutation, require an admissible witness and a proof of the violation.
Report verified claims, refuted proposals and unresolved questions
separately. Pair outcomes by question and report equal-source and
equal-model-family averages alongside task averages. Report the cost of
constructing each model separately from the cost of solving its tasks.

\subsection{Inferring Price Rules from Investor Records}
\label{app:primitive}

Run \code{python3 experiments/primitive\_search.py} from \code{code/}.
The script regenerates \code{primitive\_search.json}, the Lean
statement for the synthesized score and an exact certificate for
the three-investor probe. It imports \code{FinLean.Proofs.ExchangeThreshold}.
The hand-written proof \code{price\_threshold} uses the characterization
of price invariance and strict decrease of aggregate unrestricted demand.
\code{lowest\_exists} supplies a minimizing index even with ties.
The generated statement checks the signed sum directly by distributing
products and comparing totals. The proof for two investors in the original
18-comparison experiment instead uses the clearing equations directly.

\paragraph{Hypotheses.}
We use all five linear monomials and 15 degree-two monomials including
squares. For each support of size $1\leq k\leq 4$, there are $2^k$ signs
and two tests against zero. The full count is
$2\sum_{k=1}^4\binom{20}{k}2^k=174{,}880$.
The unit filter gives a share the exponent pair $(1,0)$, a quote
$(0,1)$ and a tolerance $(1,-1)$. It adds exponents under multiplication
and permits addition only within an exponent pair. This is a search
restriction, independent of Lean type checking. The largest group has
six terms. Allowing every nonempty support within each group yields
1,736 tests and again only the same exact fit.
Two ablations keep the four-term limit and omit the unit filter.
Linear tests with the extrema give 420 candidates. Quadratic and linear
tests without extrema give 5,700 candidates and at least 88 errors.
The raw scan tries $<$ and $\leq$ on all ordered pairs of distinct fields
of the two investors, ranked by valuation.

\paragraph{Query cost.}
Enumerating all predictions on the unlabeled grid gives 74,764 distinct
vectors without unit filtering and 142 with it. Each vector has one
vote. Policies observe labels only on request and stop at a single vector.
For seeds 0 through 999, the unfiltered mean and sample standard deviation
are $27.20\pm11.04$ for a random order, $17.40\pm4.13$ for skipping
unanimous votes, and $16.06\pm0.39$ for a balanced split with random
tie breaking. With units these become $12.56\pm7.34$, $6.56\pm1.42$
and $7.11\pm0.31$. These costs exclude enumerating expressions and
the additional three-investor query. The target labels stay fixed.

\paragraph{Transfer protocol.}
The probe grid uses the 35 nondecreasing triples from
$\{-1,0,1,2,3\}$ in lexicographic order, unit tolerances, and common
holdings $1/2,1,3/2$ in that order. The competing predictor keeps all
maximizers and replaces every other valuation by the minimum. The
market solver always sees the original valuations.
For each $n=2,\ldots,6$ we draw 500 new markets with Python seed $876+n$.
Each investor draws holdings uniformly from $\{0,\ldots,30\}/7$,
tolerance from $\{1,\ldots,20\}/7$ and valuation from
$\{-12,\ldots,12\}/3$, independently. We require positive total supply
and check disjointness up to permutation of investors. The exact price
solver yields $207,303,380,425,461$ positive cases, respectively.
The full rule gets all 500 correct at each size. The competitor gets
$500,419,325,264,208$ correct. The general Lean proof covers the selected
claim for every admissible population. The 2,500 additional price pairs serve as numerical checks and have no
individual Lean certificates.

\subsection{Recovery of Missing Conditions}
\label{app:repair}

Run \code{python3 experiments/repair.py} from \code{code/}. The resulting
\code{repair.json} reports \code{controls\_86}, individual decisions by
objective and omission, full-grid witness indices, and a synthetic stress test.

\begin{table}[!ht]
\centering
\caption{\textbf{Recovery under controlled omissions.}
Each row uses the same 86 variations of four questions.
Exact means only the correct prediction vector survives. Multiple
vectors are ambiguous, an empty set is inconsistent, and a unique
incorrect vector is wrong. Costs count additional labels and full
columns restored across all settings.}
\label{tab:controlled}
\small
\setlength{\tabcolsep}{4pt}
\begin{tabular*}{\linewidth}{@{\extracolsep{\fill}}lrrrrrr@{}}
\toprule
&\multicolumn{4}{c}{Outcome counts}&\multicolumn{2}{c}{Additional inputs}\\
\cmidrule(lr){2-5}\cmidrule(lr){6-7}
Policy & Exact & Ambig. & Incons. & Wrong & Labels & Fields\\
\midrule
\repairRows
\bottomrule
\end{tabular*}
\end{table}

\paragraph{Information and cost.}
We cross the intact representation and each single-field omission with
two label sets, either every label or all labels away from equality.
The three forward objectives have seven fields each and the price objective
has 18. This gives $2[3(1+7)+(1+18)]=86$ interventions. The forward learner
starts with 64 or 48 labels. The exchange learner starts with 432 or 384.
The experimenter chooses the withheld rows. The learner sees projected
inputs for every row and only the initial labels. All policies use the
same signed conjunctions. We merge expressions with identical predictions
on the whole design. Success requires a single surviving prediction vector
equal to the full target. An empty set, several vectors and a unique wrong
vector count separately. This is a finite identification criterion.

When a positive and negative row coincide on visible fields, an auditor
with access to the authorized source columns computes their difference
set. The auditor tries subsets of omitted columns by increasing size until
every such pair is separated, following Proposition~\ref{prop:repair}.
Each column returned costs one restoration. The learner refits on the
expanded inputs. We do not charge for the auditor's inspection of the
archive. With a single omission the only possible repair is to restore
that field. Without access to the missing field, the learner stops when two matching
records disagree.

A query can target either a row on which surviving vectors disagree or
an unlabeled copy of a positive record. We minimize the Hamming distance
to any observed positive over these rows, breaking ties by grid order.
We allow one query per setting and check again for conflicts after
receiving its answer. Both the combined policy and restoring every
omission before this query rule identify all 86 targets. The former
requests 28 columns and 39 extra labels, the latter 78 columns and
43 extra labels. These are counts of two separate resources on designed
interventions. They do not measure end-to-end cost on new theories.

\paragraph{Why query a unanimous prediction?}
When both equality labels and the strict comparison are missing,
the three forward objectives each have one surviving function. Each
is wrong. An unlabeled copy of a positive record reveals an opposite
label and triggers a repair. With every field visible and only equality
labels hidden, each forward objective has two surviving functions.
For exchange, 3,072 expressions induce five surviving functions, even
though only two individual comparisons fit. In either withholding
condition the fraction of uniformly chosen single queries that lead
to exact identification with repair is $1/16$, $2/16$, $2/16$ and
$16/48$ respectively. We enumerate all choices.

\paragraph{Every subset of fields.}
On a fully labeled grid, a pair differing in one bit forces the inclusion
of that bit. The script finds all such bits and checks that no oppositely
labeled pair coincides when only these bits are kept. Thus all and only
supersets of the forced bits admit an exact deterministic predictor.
The numbers of sufficient subsets for Both, Up and Down are 4, 8 and 8
out of 128. For price increases 131,072 of 262,144 subsets suffice.
These counts allow arbitrary Boolean functions. They do not require a
conjunction representation.

\subsection{Replaying the Certificate Experiments}
\label{app:program-replay}

\textbf{Program proposals and probes.}
The train file and \code{example\_predictions.json} come from the same
FinQA revision as the test file below. Run
\code{python3 experiments/program\_queries.py --lean} from \code{code/}.
The fixture retains frequencies by ordered expression and the proposed
calculations keyed by public identifiers. The optional \code{--import-raw}
rebuilds it from the checksum-pinned originals. In the 124-behavior
library the 164 two-fact training expressions contribute at most two
orientations each. Seventeen of the 5,242 instances have an undefined
probe. No test instance does. For a proposed reply we try the smallest surviving branch
first, then the most balanced split. Remaining ties use the order of
input pairs and thresholds. We stop at the first feasible continuation
for the specified proposal depth. A seven-question search first establishes the optimal
worst-case budget. The eight-question run adds one unit of slack.
The compact library uses a separate dynamic program that breaks ties
by training-frequency-weighted path length. These experiments were
designed after inspection of the public collections and their aggregate
discrepancies. The larger library and feasibility-aware controls followed
the compact study. The 124 behaviors are learned from the training
programs alone. Neither trial is a prospective blind evaluation.

\textbf{Verification boundary.}
The bit position encodes one comparison and each leaf names a complete
response vector. \code{Tree.reserve} proves~\eqref{eq:leaf} for any
finite binary tree by induction. \code{Tree.optimal} specializes it to
the 27-behavior lower bound. Lean checks tree height, query range,
proposal depth and the answer for each input. Python supplies the
mapping from arithmetic programs to bit positions. We compute all 144 replies from an annotated formula. The query count
excludes the cost of obtaining that formula and building the trees.

\textbf{Reporting programs.}
The inputs are the public FinQA test file at commit
\code{0f16e286} and the TAT-QA test file with released answers at
\code{870accc4}. The interpreter expands FinQA intermediate references,
keeps explicit constants fixed and normalizes percentages to rational
values. Numerically equal facts share one reference. This conservative
choice cannot detect a swap between equal values from different sources.
TAT-QA supplies facts and constants separately. We parse the derivation
using only literal arithmetic and require the referenced facts to match
the annotation. We exclude collisions between numerical constants and
facts and duplicate annotated fact values. This procedure need not
recover the intended source locations in free text. It defines the
intervention on the annotated program.

We exclude 42 FinQA programs with table operations or powers and 54
outside the two-to-six slot range. From TAT-QA we exclude 964
non-arithmetic items and, in mutually exclusive categories, 19 by arity,
nine by syntax, five by repeated or colliding values and two by unmapped
facts. No included expression is undefined on any assignment.
We compare each reference execution with the supplied answer at absolute
tolerances $5\cdot10^{-6}$ for FinQA and $0.005$ for TAT-QA, coding
yes and no by one and zero. These tolerances apply only to reproduction
of published answers. The invariance tests compare exact rational values.

From \code{code/}, run \code{python3 experiments/bindings.py} with
\code{--lean} for offline replay from the included program records.
The optional \code{--import-raw} flag retrieves the two original
files and checks their digests before rebuilding the records.
Each generated theorem certifies one constant value or rules out every
constant value with a specified pair. The query tree search and
filtering code are independently tested in Python. A program with
$m$ distinct facts can have $m!$ assignments. This factorial growth limits direct enumeration to calculations with few
distinct inputs.

\textbf{Orders and assumptions.}
Run the script \code{order\_audit.py} in \code{experiments/} and
then \code{check\_order.py} with the \code{--lean} option.
The two-order experiment was designed after observing the original
omission failures. We added the continuous model after the
half-exposure failure. The JSON archive retains the selected rows
for each guided search, and the separate checker reconstructs
the observed labels, verifies consistency and checks the opposite
of each remaining label. The theorem in \code{AffineAudit.lean}
is universal over the two pairs of rational scores. The code
connecting them to the markets is part of the trusted input.

\begin{table}[!htb]
\centering
\caption{\textbf{When does trusting a proposal help?}
The first three blocks allow four additional queries. The last allows
eight. Exact and Wrong count released rules. Held combines contradictions
and exhausted budgets. Cost is the mean number of additional labels,
including checks of conflicting records. Fit uses only the proposals.
The other policies share the same admissible cuts within each block.
Continuous uses the exposure family in~\eqref{eq:affine}.}
\label{tab:orders}
\small
\setlength{\tabcolsep}{1.8pt}
\begin{tabular*}{\linewidth}{@{\extracolsep{\fill}}lrrrrrrrr@{}}
\toprule
& \multicolumn{4}{c}{Proposal present (1,920)} & \multicolumn{4}{c}{Proposal missing (640)}\\
\cmidrule(lr){2-5}\cmidrule(lr){6-9}
Search and stopping & Exact & Wrong & Held & Cost & Exact & Wrong & Held & Cost\\
\midrule
Fit three proposals & 1,920 & 0 & 0 & 1.15 & 0 & 417 & 223 & 0.66 \\
\midrule
Two orders, uniform & 363 & 0 & 1,557 & 3.69 & 121 & 0 & 519 & 3.69 \\
Two orders, first & 1,305 & 0 & 615 & 3.00 & 435 & 0 & 205 & 3.00 \\
Two orders, proposals first & 1,460 & 0 & 460 & 2.84 & 433 & 0 & 207 & 3.02 \\
Two orders, balanced & 1,497 & 0 & 423 & 3.16 & 499 & 0 & 141 & 3.16 \\
Two orders, guided & 1,910 & 0 & 10 & 2.15 & 460 & 0 & 180 & 3.07 \\
\midrule
Continuous, first & 1,137 & 0 & 783 & 3.24 & 379 & 0 & 261 & 3.24 \\
Continuous, balanced & 1,158 & 0 & 762 & 3.45 & 386 & 0 & 254 & 3.45 \\
Continuous, guided & 1,860 & 0 & 60 & 2.48 & 313 & 0 & 327 & 3.59 \\
\midrule
\multicolumn{9}{l}{\emph{Eight additional queries}}\\
Continuous, first & 1,869 & 0 & 51 & 4.12 & 623 & 0 & 17 & 4.12 \\
Continuous, balanced & 1,920 & 0 & 0 & 4.16 & 640 & 0 & 0 & 4.16 \\
Continuous, guided & 1,920 & 0 & 0 & 2.51 & 636 & 0 & 4 & 4.60 \\
\bottomrule
\end{tabular*}

\end{table}
\FloatBarrier

\newpage
\textbf{Price and discovery.}
Run \code{python3 experiments/price\_disclosure.py} and
\code{python3 experiments/discover\_disclosure.py --lean}.
The grammar has one optional zero-cost guard. It compares one
of $S,Q,T$ with the minimum, mean, maximum or sum of the $c_i$
using any strict or weak inequality, giving $1+3\cdot4\cdot4=49$
choices. Its 33 atoms are $0,1,2,n,n-1$ and the 28 counts comparing
$c_i$ with any of the seven quantities above. Choose one atom or
the minimum or maximum of two distinct atoms. This gives
$33+2\binom{33}{2}=1{,}089$ syntactic bodies before simplification.
We count syntax trees, which may be equivalent as functions.
The search is a retrospective test of expression selection.
Only the compiled expression that matches the general theorem
by definition is accepted. Use \code{python3 paper/certificates.py}
to rebuild Tables~\ref{tab:main} and~\ref{tab:orders} and
Figures~\ref{fig:orderstress}, \ref{fig:bindings} and~\ref{fig:access} from
the archived results.

\section{Supplementary Experiments and Results}
\subsection{Task Design and Transfer Results}
\label{app:transfer}

\textbf{Task construction and separation of roles.}
The study in Section~\ref{sec:transfer} follows the development of the
four controlled objectives. Three prompt-isolated sessions generated
the additional grids from the existing library. The generators could
consult model definitions and task metadata. They had no access to the
learning algorithm or draft. We kept every question, field and row.
These sessions used the same model family. The experiment measures transfer
within that library. Independent human validation and evaluation on unseen
sources remain open.

The study directory \code{transfer/} contains the local design record
\code{PLAN.md} and implementation choices in \code{METHOD.md}, written
before scoring. Neither is an external preregistration. The design
specified the signed learner, a cell-based extension, full-label
checks and the budgets. The second file specified the greedy width
diagnostic. The decision tree and the minimax analysis followed our
inspection of the transfer failures. They are exploratory comparisons.
The solver supplies exact binary outcomes for individual markets.
All inputs, labels, costs and per-trial masks are archived in
\code{experiments/results/transfer.json}.

The scripts \code{markets.py}, \code{claims.py} and \code{risk.py} use
integer or rational arithmetic. The accompanying Lean files evaluate
the same grids using the library definitions. We check the returned
labels for all 818 rows. This tests computation conditional on the
stated models. It does not prove that the grids represent the original
papers in full.

\textbf{Observation, restoration and scoring.}
For each task and integer seed 0 through 99 we use Python's
\code{Random(seed)} to sample two different field indices and then
shuffle the row indices. The first half are labeled. The remaining
order supplies uniform draws without replacement and breaks ties in
the cell policy. This permits repeated masks. We record outcomes at
0, 1, 2, 4 and 8 additional labels, always on the same initial split.
The transferred conjunction learner retains its original limit of
one query and original order for resolving ties. It makes no new
queries and requests 1,486 fields in total. No task has a conflicting
pair at identical full records.

On-demand restoration takes place only on observed conflicts. The
source auditor sees the full archive and returns the smallest subset
of the omitted fields separating all such pairs, breaking ties by
column order. The learner receives only those columns. Inspection and
storage are unpriced. A complete-record impossibility would require
a witnessed pair with opposite labels and identical full inputs.
A conflict at a masked input only rules out an exact fit on that view.

The cell policy prioritizes the unseen cell with the most unknown rows.
After every cell has evidence, it probes the cell with the most remaining
unknown rows while fields are still hidden. The uniform comparator
uses the same stopping rule. With no restoration allowed, an observed
conflict ends the run. Uniform and coverage use fewer than eight labels
on average in this condition. At each budget the predictor returns a
vector only if the evidence is consistent and every cell represented.
A later query may falsify an earlier prediction. Wrong denotes such a
complete but incorrect vector at the reported budget. The full-label
study separately considers all unordered pairs of omitted fields on
each grid. All 14 one-field repairs and the one case requiring no
repair occur in the dealer task.

\begin{table}[!htb]
\centering
\caption{\textbf{Can additional evidence recover the answers?}
Each row starts from the same 900 trials. The budget is eight labels
per trial after the initial half, or zero for None. Inputs are
totals. A cell predictor may abstain, whereas a decision tree always
predicts. Exact requires every grid label to be right. Tree accuracy
uses only the 32,640 row occurrences unseen by all compared policies.}
\label{tab:cell}
\small
\setlength{\tabcolsep}{2.3pt}
\begin{tabular*}{\linewidth}{@{\extracolsep{\fill}}llrrrrrrr@{}}
\toprule
\multicolumn{2}{c}{Acquisition policy}&\multicolumn{2}{c}{Extra inputs}&
\multicolumn{3}{c}{Cell predictor}&\multicolumn{2}{c}{Decision tree}\\
\cmidrule(lr){1-2}\cmidrule(lr){3-4}\cmidrule(lr){5-7}\cmidrule(lr){8-9}
Restore & Query & Labels & Fields & Exact & Wrong & Abstain & Exact & Acc.\ (\%)\\
\midrule
\transferRows
\bottomrule
\end{tabular*}
\end{table}

\paragraph{Prediction control.}
An unpruned binary decision tree splits on the visible field minimizing
weighted Gini impurity. We permit zero-gain splits, use column order
to break ties and predict negative at a tied leaf. Training uses only
initial and queried outcomes. At budget eight, on-demand restoration
with coverage queries leaves 33,700 of the original 40,900 unlabeled
row occurrences unqueried. The tree gets 28,688 of these correct.
To compare policies, Table~\ref{tab:cell} excludes the union of rows
queried by any of the six acquisition policies within each trial.
The remaining 32,640 row occurrences are common to the comparisons.
Their composition depends on the policies. The training-majority
baseline for on-demand coverage gets 18,071 correct (55.36\%).
The tree gets 27,757 correct with coverage and 27,758 with uniform
queries. We also release accuracies averaged across trials instead of
pooling row occurrences in \code{tree\_control.json}.

\subsection{Error Bounds and Label Budgets}
\label{app:budget}
Theorem~\ref{thm:audit} is distribution free. Nothing requires labels
within a visible cell to agree. The cell is a partition of the finite
design by the observations available to a predictor. The lower endpoint
uses the most favorable completion and the upper endpoint the least
favorable one, each evaluated using its own best predictor.
A cell has upper endpoint zero precisely if it has at most one row,
or all labels are known and agree. Thus a homogeneous observed sample
need not certify lossless representation.

\paragraph{Greedy control.}
The greedy policy maximizes the smaller one-step reduction over both
answers, then the sum of the reductions, then the number of unknowns.
With two hidden fields and half the outcomes initially known,
it matches the minimax guarantee through eight queries, as confirmed
by enumerating all binary answer paths. Its realized width reduction at eight labels averages 7.89.

\paragraph{Stress test.}
In \code{budget\_stress.py} the initial sample size is rounded down.
We use each trial's seed plus 1,429 to shuffle the remaining columns
and append the required omissions. Ties for each static ordering
use the original order of first appearance of the cells. Each
adaptive query uses the shuffled row order as its final tie-breaker.
We enumerate both answers recursively, removing the queried row at
each step. Every path is feasible because the unseen labels may vary
independently. We store the worst residual at each depth through
eight in \code{budget\_stress.json}.

\paragraph{Verification.}
In \code{FinLean/Proofs/Envelope.lean}, \code{attainable\_iff} and
\code{total\_iff} establish all integer losses between the endpoints.
In \code{Minimax.lean}, \code{residual\_le} and
\code{residual\_majority} give the per-cell bound and a single
attaining answer rule. The theorem \code{minimax} proves existence
of a fixed allocation with a matching lower bound against any feasible
allocation under the majority response. The adaptive corollary follows
by taking the allocation reached on that response. The Python dynamic
program is a separate implementation. Its archived runs check the
bound against both the majority completion and observed outcomes.

\newpage
\subsection{Feedback from Failed Verification}
\label{app:feedback}

\begin{table}[!htb]
\centering
\caption{\textbf{When can a counterexample change a financial rule?}
Each entry aggregates 900 trials on the same nine questions.
\textbf{Exact} counts completely correct grids. Labels count extra
examples, fields count columns restored per trial summed over trials,
and checks count exhaustive grid evaluations. Early stopping affects
all three costs.}
\label{tab:access}
\small
\setlength{\tabcolsep}{2pt}
\begin{tabular*}{\linewidth}{@{\extracolsep{\fill}}lrrrrrrrr@{}}
\toprule
& \multicolumn{4}{c}{Pass/fail and uniform query}
& \multicolumn{4}{c}{Counterexample}\\
\cmidrule(lr){2-5}\cmidrule(lr){6-9}
Record access & Exact & Labels & Fields & Checks & Exact & Labels & Fields & Checks\\
\midrule
\accessRows
\bottomrule
\end{tabular*}
\end{table}

\begin{table}[!htb]
\centering
\caption{\textbf{Full records from the first fit.}
Each question has 100 paired trials. The middle columns count trials
with a fully correct rule within four or eight revisions. Both arms
start with the same tree. The final columns count exhaustive grid
checks through eight revisions, stopping on success.}
\label{tab:by-task}
\small
\setlength{\tabcolsep}{3pt}
\begin{tabular*}{\linewidth}{@{\extracolsep{\fill}}lrrrrrrr@{}}
\toprule
& & \multicolumn{2}{c}{Pass/fail} & \multicolumn{2}{c}{Counterexample}
& \multicolumn{2}{c}{Grid checks}\\
\cmidrule(lr){3-4}\cmidrule(lr){5-6}\cmidrule(lr){7-8}
Question & Initial & 4 & 8 & 4 & 8 & Pass/fail & Counterex.\\
\midrule
\feedbackRows
\bottomrule
\end{tabular*}
\end{table}
\FloatBarrier

The full-record comparison followed the transfer study
(\code{transfer/FEEDBACK.md}). Both arms share the initial tree,
all input columns and the order of rows. The uniform control follows
the eager policy in Table~\ref{tab:cell} until its first pass.
Continuing to refit to a fixed budget can lose an earlier success.
The checker sees the full grid. The learner starts with half the
labels and receives feedback after each failed check.
At caps of 0, 1, 2, 4 and 8, first passes number
$(6,7,7,11,22)$ under uniform sampling and $(6,32,73,170,505)$
under counterexample feedback. An arm without a pass abstains.

The script \code{experiments/feedback\_check.py} packs each binary
input column and the label vector into natural numbers with one bit
per grid row. For a split on mask $x$ with left and right predictions
$\ell$ and $r$, it combines the bits of $\ell$ on the complement of
$x$ with the bits of $r$ on $x$. The all-ones mask is limited to
the grid size. Lean verifies the resulting equality with the archived
target by kernel computation for every distinct released tree.
The 527 successful runs yield 351 distinct grid--tree pairs.
The conversion to masks and the enumeration of rows are external
to these equality proofs. These are finite certificates.

\paragraph{Changing record access.}
The script \code{experiments/record\_access.py} replays the original
partitions and checks agreement with every full-record query and
stopping time. For the other policies it trains on projected columns
and translates the split indices back to the original column order.
For every observed conflict it uses only available labels for repair.
A separate pass uses complete labels to compute the retrospective
minimum number of required fields. It verifies that number by both
enumerating subsets and separating pairs of opposite labels.
\code{record\_traces.json} maps all 1,593 successes across the eight
arms to the 376 distinct Lean checks, including the original 351.

\newpage
\subsection{Controlled Comparisons and Query Traces}
\label{app:controls}
These experiments isolate proof automation, indexing, and the effect of a fixed
search vocabulary. Table~\ref{tab:modules} records the original search orders.
Section~\ref{sec:results} compares them with direct conjunction construction
and extends the price search to expressions built from investor records.
\begin{table}[!ht]
\centering
\caption{\textbf{Fixed statements and controlled comparisons.} A and B use the same inputs within each row.
Arrows and shading indicate the preferred direction where applicable.
E1 allows two tactics per task in each setting. E3 uses 64 proposals per
goal. In the boundary tests in E3 and E6 the search sees no equality cases.
E4 compares skipping unanimous markets with balanced queries, reporting
mean and sample standard deviation over 1,000 seeds for each trading goal
and 100 seeds for the synthetic average. E5 changes only the tie rule.}
\label{tab:modules}
\small
\setlength{\tabcolsep}{4pt}
\renewcommand{\arraystretch}{1.21}
\begin{tabularx}{\linewidth}{@{}llX>{\centering\arraybackslash}m{58pt}>{\centering\arraybackslash}m{58pt}}
\toprule
Study & Comparison (A $\to$ B) & Measure & A & B\\
\midrule
\mainRows
\bottomrule
\end{tabularx}
\end{table}

\textbf{A common failure across markets.}
In E3 and E6, strict and weak inequalities fit the training data equally
well when equality cases are withheld. The weak rules correctly classify
43 of 48 held-out forward labels and none of the 48 held-out exchange
labels. Lean refutes all four rules. A single admissible counterexample
settles each claim even where predictive accuracy is high.

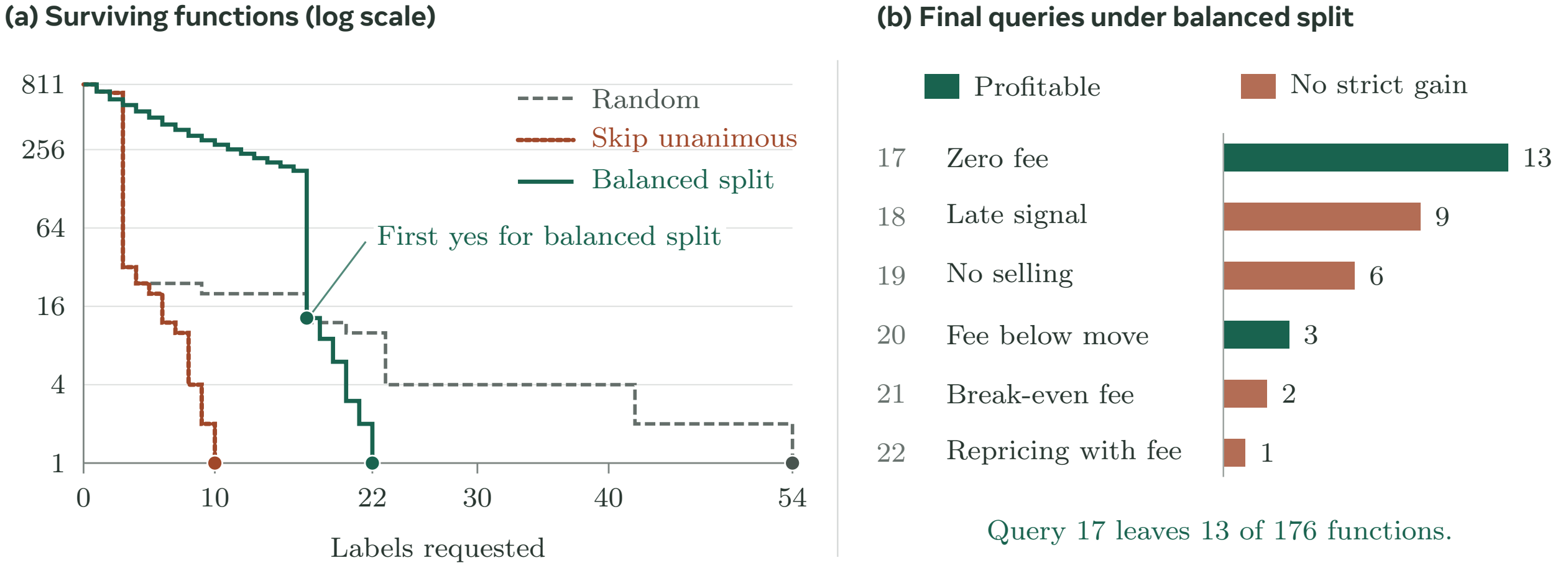
\begin{figure}[!ht]
\centering
\resizebox{\linewidth}{!}{
\begin{tikzpicture}[x=1pt,y=1pt,every node/.style={inner sep=0pt,font=\footnotesize},
  rnd/.style={draw=deep!72,line width=1pt,dash pattern=on 3pt off 1.25pt},
  skipagree/.style={draw=rust,line width=1.25pt,densely dotted,line cap=round},
  split/.style={draw=lake,line width=1.2pt}]
\node[anchor=west,font=\small] at (0.00,157.00) {\textbf{(a) Surviving functions (log scale)}};
\node[anchor=west,font=\small] at (251.00,157.00) {\textbf{(b) Final queries under balanced split}};
\draw[draw=deep!14,line width=.4pt] (23.00,29.00) -- (227.00,29.00);
\node[anchor=east,text=deep] at (18.00,29.00) {1};
\draw[draw=deep!14,line width=.4pt] (23.00,51.56) -- (227.00,51.56);
\node[anchor=east,text=deep] at (18.00,51.56) {4};
\draw[draw=deep!14,line width=.4pt] (23.00,74.12) -- (227.00,74.12);
\node[anchor=east,text=deep] at (18.00,74.12) {16};
\draw[draw=deep!14,line width=.4pt] (23.00,96.68) -- (227.00,96.68);
\node[anchor=east,text=deep] at (18.00,96.68) {64};
\draw[draw=deep!14,line width=.4pt] (23.00,119.24) -- (227.00,119.24);
\node[anchor=east,text=deep] at (18.00,119.24) {256};
\draw[draw=deep!14,line width=.4pt] (23.00,138.00) -- (227.00,138.00);
\node[anchor=east,text=deep] at (18.00,138.00) {811};
\draw[draw=deep!60,line width=.5pt] (23.00,138.00) -- (23.00,29.00) -- (227.00,29.00);
\draw[draw=deep!60,line width=.5pt] (23.00,29.00) -- (23.00,26.00);
\node[] at (23.00,19.00) {$0$};
\draw[draw=deep!60,line width=.5pt] (136.33,29.00) -- (136.33,26.00);
\node[] at (136.33,19.00) {$30$};
\draw[draw=deep!60,line width=.5pt] (174.11,29.00) -- (174.11,26.00);
\node[] at (174.11,19.00) {$40$};
\draw[draw=deep!60,line width=.5pt] (227.00,29.00) -- (227.00,26.00);
\node[] at (227.00,19.00) {$54$};
\draw[draw=deep!60,line width=.5pt] (60.78,29.00) -- (60.78,26.00);
\node[] at (60.78,19.00) {$10$};
\draw[draw=deep!60,line width=.5pt] (106.11,29.00) -- (106.11,26.00);
\node[] at (106.11,19.00) {$22$};
\node[] at (125.00,4.00) {Labels requested};
\draw[rnd] (23.00,138.00) -- (26.78,138.00) -- (26.78,135.95) -- (30.56,135.95) -- (30.56,135.58) -- (34.33,135.58) -- (34.33,85.40) -- (38.11,85.40) -- (38.11,80.72) -- (41.89,80.72) -- (41.89,80.72) -- (45.67,80.72) -- (45.67,80.72) -- (49.44,80.72) -- (49.44,80.72) -- (53.22,80.72) -- (53.22,80.72) -- (57.00,80.72) -- (57.00,77.75) -- (60.78,77.75) -- (60.78,77.75) -- (64.56,77.75) -- (64.56,77.75) -- (68.33,77.75) -- (68.33,77.75) -- (72.11,77.75) -- (72.11,77.75) -- (75.89,77.75) -- (75.89,77.75) -- (79.67,77.75) -- (79.67,77.75) -- (83.44,77.75) -- (83.44,77.75) -- (87.22,77.75) -- (87.22,69.44) -- (91.00,69.44) -- (91.00,69.44) -- (94.78,69.44) -- (94.78,69.44) -- (98.56,69.44) -- (98.56,66.47) -- (102.33,66.47) -- (102.33,66.47) -- (106.11,66.47) -- (106.11,66.47) -- (109.89,66.47) -- (109.89,51.56) -- (113.67,51.56) -- (113.67,51.56) -- (117.44,51.56) -- (117.44,51.56) -- (121.22,51.56) -- (121.22,51.56) -- (125.00,51.56) -- (125.00,51.56) -- (128.78,51.56) -- (128.78,51.56) -- (132.56,51.56) -- (132.56,51.56) -- (136.33,51.56) -- (136.33,51.56) -- (140.11,51.56) -- (140.11,51.56) -- (143.89,51.56) -- (143.89,51.56) -- (147.67,51.56) -- (147.67,51.56) -- (151.44,51.56) -- (151.44,51.56) -- (155.22,51.56) -- (155.22,51.56) -- (159.00,51.56) -- (159.00,51.56) -- (162.78,51.56) -- (162.78,51.56) -- (166.56,51.56) -- (166.56,51.56) -- (170.33,51.56) -- (170.33,51.56) -- (174.11,51.56) -- (174.11,51.56) -- (177.89,51.56) -- (177.89,51.56) -- (181.67,51.56) -- (181.67,40.28) -- (185.44,40.28) -- (185.44,40.28) -- (189.22,40.28) -- (189.22,40.28) -- (193.00,40.28) -- (193.00,40.28) -- (196.78,40.28) -- (196.78,40.28) -- (200.56,40.28) -- (200.56,40.28) -- (204.33,40.28) -- (204.33,40.28) -- (208.11,40.28) -- (208.11,40.28) -- (211.89,40.28) -- (211.89,40.28) -- (215.67,40.28) -- (215.67,40.28) -- (219.44,40.28) -- (219.44,40.28) -- (223.22,40.28) -- (223.22,40.28) -- (227.00,40.28) -- (227.00,29.00);
\filldraw[draw=white,line width=.5pt,fill=deep!85] (227.00,29.00) circle (2.15pt);
\draw[rnd] (148.00,134.00) -- (164.00,134.00);
\node[anchor=west,text=deep!85] at (169.00,134.00) {Random};
\draw[skipagree] (23.00,138.00) -- (26.78,138.00) -- (26.78,135.95) -- (30.56,135.95) -- (30.56,135.58) -- (34.33,135.58) -- (34.33,85.40) -- (38.11,85.40) -- (38.11,80.72) -- (41.89,80.72) -- (41.89,77.75) -- (45.67,77.75) -- (45.67,69.44) -- (49.44,69.44) -- (49.44,66.47) -- (53.22,66.47) -- (53.22,51.56) -- (57.00,51.56) -- (57.00,40.28) -- (60.78,40.28) -- (60.78,29.00);
\filldraw[draw=white,line width=.5pt,fill=rust] (60.78,29.00) circle (2.15pt);
\draw[skipagree] (148.00,122.00) -- (164.00,122.00);
\node[anchor=west,text=rust] at (169.00,122.00) {Skip unanimous};
\draw[split] (23.00,138.00) -- (26.78,138.00) -- (26.78,135.95) -- (30.56,135.95) -- (30.56,133.71) -- (34.33,133.71) -- (34.33,132.06) -- (38.11,132.06) -- (38.11,130.23) -- (41.89,130.23) -- (41.89,128.45) -- (45.67,128.45) -- (45.67,126.46) -- (49.44,126.46) -- (49.44,124.92) -- (53.22,124.92) -- (53.22,123.22) -- (57.00,123.22) -- (57.00,121.92) -- (60.78,121.92) -- (60.78,120.64) -- (64.56,120.64) -- (64.56,119.30) -- (68.33,119.30) -- (68.33,118.05) -- (72.11,118.05) -- (72.11,116.77) -- (75.89,116.77) -- (75.89,115.54) -- (79.67,115.54) -- (79.67,114.38) -- (83.44,114.38) -- (83.44,113.14) -- (87.22,113.14) -- (87.22,70.74) -- (91.00,70.74) -- (91.00,64.76) -- (94.78,64.76) -- (94.78,58.16) -- (98.56,58.16) -- (98.56,46.88) -- (102.33,46.88) -- (102.33,40.28) -- (106.11,40.28) -- (106.11,29.00);
\filldraw[draw=white,line width=.5pt,fill=lake] (106.11,29.00) circle (2.15pt);
\draw[split] (148.00,110.00) -- (164.00,110.00);
\node[anchor=west,text=lake] at (169.00,110.00) {Balanced split};
\filldraw[draw=white,line width=.5pt,fill=lake] (87.22,70.74) circle (2.15pt);
\draw[lake!75,line width=.55pt] (88.92,72.44) -- (104.22,92.74);
\node[anchor=west,text=lake,fill=white,inner sep=1pt] at (106.22,93.74) {First yes for balanced split};
\draw[deep!18,line width=.45pt] (240.00,2.00) -- (240.00,145.00);
\fill[lake] (265.00,134.00) rectangle (275.00,141.00);
\node[anchor=west] at (279.00,137.50) {Profitable};
\fill[rust!80] (356.00,134.00) rectangle (366.00,141.00);
\node[anchor=west] at (370.00,137.50) {No strict gain};
\node[anchor=west,text=deep!70] at (251.00,117.00) {17};
\node[anchor=west] at (271.00,117.00) {Zero fee};
\fill[lake] (351.00,113.00) rectangle (432.90,121.00);
\node[anchor=west,text=deep] at (436.90,117.00) {13};
\node[anchor=west,text=deep!70] at (251.00,100.00) {18};
\node[anchor=west] at (271.00,100.00) {Late signal};
\fill[rust!80] (351.00,96.00) rectangle (407.70,104.00);
\node[anchor=west,text=deep] at (411.70,100.00) {9};
\node[anchor=west,text=deep!70] at (251.00,83.00) {19};
\node[anchor=west] at (271.00,83.00) {No selling};
\fill[rust!80] (351.00,79.00) rectangle (388.80,87.00);
\node[anchor=west,text=deep] at (392.80,83.00) {6};
\node[anchor=west,text=deep!70] at (251.00,66.00) {20};
\node[anchor=west] at (271.00,66.00) {Fee below move};
\fill[lake] (351.00,62.00) rectangle (369.90,70.00);
\node[anchor=west,text=deep] at (373.90,66.00) {3};
\node[anchor=west,text=deep!70] at (251.00,49.00) {21};
\node[anchor=west] at (271.00,49.00) {Break-even fee};
\fill[rust!80] (351.00,45.00) rectangle (363.60,53.00);
\node[anchor=west,text=deep] at (367.60,49.00) {2};
\node[anchor=west,text=deep!70] at (251.00,32.00) {22};
\node[anchor=west] at (271.00,32.00) {Repricing with fee};
\fill[rust!80] (351.00,28.00) rectangle (357.30,36.00);
\node[anchor=west,text=deep] at (361.30,32.00) {1};
\draw[deep!45,line width=.45pt] (351.00,25.00) -- (351.00,124.00);
\node[text=lake] at (350.00,9.00) {Query 17 leaves 13 of 176 functions.};
\end{tikzpicture}}
\caption{Identification of Both at seed zero. (a) The three policies follow different
paths to a single surviving function. (b) The last six balanced queries.
Bar lengths count functions remaining after each answer. Descriptions give
the change relative to the market at query 17.}
\label{fig:trace}
\end{figure}

\textbf{An individual query sequence.}
A mean cost can hide a reversal between methods on one run. Figure~\ref{fig:trace}
follows the first seed of the Both experiment. The random order happens to hit a
positive market on its third query. Skipping markets with unanimous predictions
leaves only ten costly queries along that ordering. The balanced policy takes
22 labels on this run. It first receives a positive answer at query 17, when
the set of possible functions shrinks from 176 to 13.

Query 17 gives the trader early information, both permissions, a fixed
strike and $(\delta,f)=(1,0)$. Queries 18 and 19 separately remove early
information and permission to sell. Query 20 restores both at $(2,1)$,
leaving three functions. Query 21 sets $f=\delta=1$. The negative answer
excludes the weak fee bound. Query 22 returns to $(2,1)$ and allows
repricing. Its negative answer eliminates the rule that ignores repricing.
Only one of 811 functions survives. Its proof covers all admissible rational
markets.

\FloatBarrier
\subsubsection{Benchmark results by field}
\label{app:catalogue}

Section~\ref{sec:tactics} reports how proof coverage varies with the
unit of evaluation. Here we give the calculation for the field-level
average and its interpretation.

\textbf{Weighting fields.}
One can also give each represented field equal weight. Let $G_f$ collect
the goals in field $f$. The successful scripts solve one of six goals in
risk and insurance, one of four in social learning and one of five in
portfolio choice. Under this convention the solve rate is
\[
 \frac{1}{12}\sum_{f:\,|G_f|>0}\frac{\sum_{i\in G_f}z_i}{|G_f|}
 =\frac{1}{12}\left(\frac16+\frac14+\frac15\right)
 =\frac{37}{720}\approx5.1\%.
\]
The 37 fields without executable goals have no measured solve rate.
Counting those fields as failures would conflate two different questions,
whether a formal statement exists and whether a given script can prove it.

\textbf{Choosing an evaluation unit.}
Task weighting describes what happens when a solver draws one of the 44
goals uniformly. Source weighting corresponds to drawing a linked source
first, then drawing one of its goals. Field weighting instead selects a
represented field first. In the first scheme, a new task from an existing
source increases that source's weight. In the second scheme it changes
the mix of questions within the source while keeping its weight fixed.
All three calculations use the same proof attempts.

\end{document}